\documentclass[11pt]{article}
\usepackage[margin=1in]{geometry}

\usepackage{amsmath}
\usepackage{amssymb}
\usepackage{amsthm}
\usepackage{graphicx}
\usepackage{natbib}
\bibpunct{(}{)}{;}{a}{,}{,}
\usepackage[algo2e,ruled]{algorithm2e}
\usepackage[colorlinks,linkcolor=blue,citecolor=blue,urlcolor=blue]{hyperref}

\makeatletter
\newcommand{\floatconts}[3]{\def\@tempa{table}\ifx\@captype\@tempa
    {\setlength{\abovecaptionskip}{0pt}\setlength{\belowcaptionskip}{10pt}#2\label{#1}}{\centering #3\par}\else
    {\centering #3\par}#2\label{#1}\fi
}
\newcounter{subfigure}[figure]
\renewcommand{\thesubfigure}{(\emph{\alph{subfigure}})}
\renewcommand{\p@subfigure}{\thefigure}
\newsavebox{\subfig@contents}
\newsavebox{\subfig@caption}
\newcommand{\subfigure}[1][]{\begingroup\def\subfig@text{#1}\subfig@make}
\newcommand{\subfig@make}[2][b]{\advance\c@figure by 1\relax \refstepcounter{subfigure}\sbox\subfig@contents{#2}\sbox\subfig@caption{\thesubfigure\ifx\subfig@text\@empty\else\space\subfig@text\fi}\ifdim\wd\subfig@caption>\wd\subfig@contents
    \settowidth{\@tempdimb}{\thesubfigure\space}\@tempdima=\wd\subfig@contents \advance\@tempdima by -\@tempdimb
    \sbox\subfig@caption{\thesubfigure\space\parbox[t]{\@tempdima}{\subfig@text}}\fi
  \begin{tabular}[#1]{@{}c@{}}\usebox\subfig@contents\\\usebox\subfig@caption
  \end{tabular}\endgroup
}
\makeatother
\newenvironment{keywords}{\begin{quotation}\small\noindent\textbf{Keywords:}}{\end{quotation}}

\usepackage{booktabs}
\usepackage{multirow}
\usepackage{array}
\usepackage{colortbl}
\usepackage{adjustbox}
\usepackage{xspace}
\usepackage{xcolor}
\usepackage{enumitem}
\usepackage{titletoc}
\usepackage[capitalize,noabbrev]{cleveref}

\crefname{appendix}{Appendix}{Appendices}
\Crefname{appendix}{Appendix}{Appendices}

\newtheorem{definition}{Definition}

\newcommand{\clip}{\mathsf{clip}}
\newcommand{\Cpub}{C_{\pub}}
\newcommand{\Cpriv}{C_{\priv}}
\newcommand{\clippub}{\clip_{\Cpub}}
\newcommand{\clippriv}{\clip_{\Cpriv}}

\newcommand{\gpriv}{g_{\priv}}
\newcommand{\xpub}{x_{\pub}}
\newcommand{\xpriv}{x_{\priv}}

\newcommand{\E}{\mathbb{E}}
\newcommand{\R}{\mathbb{R}}

\newcommand{\calX}{\mathcal{X}}
\newcommand{\calY}{\mathcal{Y}}
\newcommand{\calM}{\mathcal{M}}
\newcommand{\pub}{\mathsf{pub}}
\newcommand{\priv}{\mathsf{priv}}
\newcommand{\MADP}{MADP\xspace}

\renewcommand{\epsilon}{\varepsilon}
\newcommand{\eps}{\epsilon}

\newcommand{\mypar}[1]{\smallskip
	\noindent{\textbf{{#1}.}}}

\newcommand{\name}{MedMAP\xspace}
\newcommand{\mimic}{MIMIC-\name}
\newcommand{\abide}{ABIDE-\name}
\newcommand{\pad}{PAD-\name}
\newcommand{\NaN}{\mathsf{NaN}}

\renewcommand{\cite}{\citep}

\title{\textbf{MedMAP: A \underline{Med}ically Grounded Multi-Modal Benchmark for \underline{M}odality-\underline{A}symmetric \underline{P}rivacy}}

\author{\begin{tabular}[b]{cc}
Kaushik Ningappa Doddamani\textsuperscript{1,5}\thanks{Equal contribution.} &
Karthick Krishna Mahendran\textsuperscript{4}\footnotemark[1] \\[0.4ex]
Janardhan Kulkarni\textsuperscript{2} &
Abhradeep Guha Thakurta\textsuperscript{3} \\[0.4ex]
Saurav Prakash\textsuperscript{4,5} &
Krishna Pillutla\textsuperscript{1,5}
\end{tabular}\\[2.2ex]
{\small
\textsuperscript{1}Wadhwani School of Data Science and AI, IIT Madras \quad
\textsuperscript{2}Microsoft Research \quad
\textsuperscript{3}Google DeepMind}\\[0.2ex]
{\small
\textsuperscript{4}Department of Electrical Engineering, IIT Madras \quad
\textsuperscript{5}Centre for Responsible AI, IIT Madras}\\[2.2ex]
}
\date{}

\begin{document}

\maketitle

\begin{abstract}
Multi-modal data is increasingly used in high-stakes domains such as healthcare, where different modalities often exhibit unequal privacy sensitivity. For example, clinical text reports or patient attributes may require stronger privacy protection than imaging data, while also containing highly informative signals for downstream prediction tasks. We study this setting of \emph{modality-asymmetric privacy}, where only a subset of modalities is endowed with strong differential privacy (DP) guarantees. We introduce \name, a medically grounded benchmark for modality-asymmetric privacy comprising multi-modal healthcare datasets (\emph{MIMIC-CXR}, \emph{ABIDE}, and \emph{PAD-UFES-20}) spanning diverse modalities, prediction tasks, and subpopulations. \name standardizes protected modalities, privacy units, baselines, and evaluation protocols, enabling reproducible evaluation of privacy-utility tradeoffs in this setting.

We find that the added utility of the protected modality varies substantially, yielding large gains for ABIDE and PAD, but modest gains for MIMIC.  Under formal privacy protection, how much of this additional utility is retained depends strongly on the task and privacy budget. None of the mechanisms we tested are uniformly dominant, and aggregate privacy-utility trends need not hold across heterogeneous subpopulations. These results show that conclusions about modality-specific privacy depend materially on the task, the predictive value of the protected modality, privacy budget, and subpopulations, motivating standardized evaluation across these conditions.
\end{abstract}

\mypar{Data and Code Availability}
The MIMIC-CXR, MIMIC-CXR-JPG, ABIDE, PAD-UFES-20 datasets are available to researchers via their own access and licensing terms (cf. \S\ref{app:B} for details). Our benchmark and code are publicly available at \url{https://github.com/cerai-iitm/MedMAP}.

\mypar{IRB}
N/A, we use existing de-identified public datasets.

\begin{figure*}[t]
\floatconts
  {fig:datasets}{\caption{Summary of datasets used in MedMAP.}}{
    \centering
    \includegraphics[trim={5cm 13cm 5cm 3cm},clip,width=0.95\linewidth]{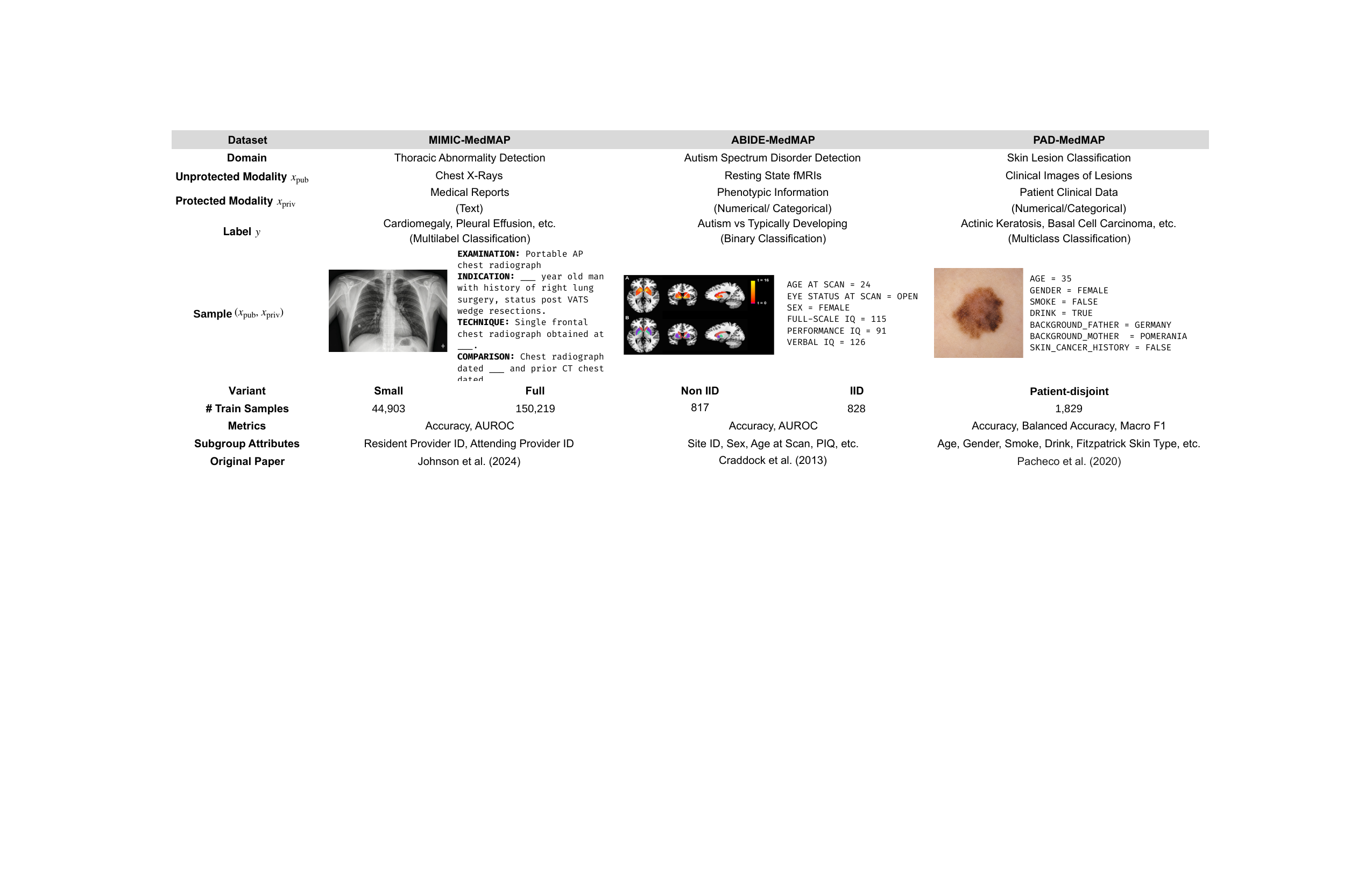}
  }
\end{figure*}

\section{Introduction}
\label{sec:intro}

Clinical decision-making is inherently multi-modal, as healthcare professionals combine information from medical imaging, clinical text reports, demographic and behavioral covariates, physiological measurements, and longitudinal health records to arrive at diagnoses and treatment decisions. Correspondingly, multi-modal AI systems have been shown to outperform unimodal predictors (e.g., imaging-only models) across a range of healthcare tasks, including diagnosis, prognosis, and operational prediction~\cite[e.g.][]{mohsen2022artificial,soenksen2022integrated,amal2022use,hsieh2023mdf,zhang2023improving,roest2024multimodal,hao2025multimodal}.

Privacy is a central challenge in healthcare AI, since medical data often contains highly sensitive personal information protected by legal, ethical, and regulatory requirements. While prior work on privacy-preserving machine learning typically assumes uniform privacy-sensitivity across all features or modalities, multi-modal healthcare data fundamentally has a different property: \emph{different modalities associated with the same patient are often not equally privacy-sensitive}. For example, free-text clinical reports may contain hidden patient identifiers and reveal incidental findings, comorbidities, or socially stigmatized conditions~\cite{li2017anonymizing,sarkar2024identification,ford2025patient,faustini2025identification}. Similarly, audio modality can be more privacy-sensitive, as voice acts as a strong biometric identifier~\cite{malo2026using}. 

We refer to this setting as \textbf{modality-asymmetric privacy}: multiple modalities associated with a single patient are jointly useful for prediction, but only a subset is endowed with stronger privacy protection. The key question in this setting is whether models can effectively use the protected modality while still providing formal privacy protections. 

As a concrete example, consider the detection of tuberculosis, the world's deadliest infectious disease and a major global health priority~\cite{WHO2025TB}. Existing AI systems based primarily on (de-identified) chest X-rays can fall short of WHO reliability standards~\cite{WHO2014_TB_TPP,nash2020deep}. However, clinicians often rely on richer patient context such as comorbidities and case history for accurate diagnosis. For instance, HIV infection can lead to atypical radiographic presentation~\cite{post1995pulmonary}, suggesting that access to this information could substantially improve AI models~\cite{rajpurkar2020chexaid}. However, HIV status is highly privacy-sensitive due to the social stigma associated with its disclosure. 

This illustrates the core privacy challenge: the second modality is clinically useful precisely because it contains richer patient information, and that is also what makes it harder to use safely in AI systems. More generally, other forms of rich patient data such as free text and paired multi-modal records are often under-used in practice due to privacy, consent, legal, and governance constraints~\cite{schwartz2015patient,jones2020toward,ford2025patient,malo2026using}, despite their potential to substantially improve predictions over typical imaging-only baselines.

\mypar{The Promise and Challenges of Formal Privacy Protection}
Removing direct identifiers from training records does not eliminate the risk that a trained model reveals a patient's sensitive attributes (e.g. HIV status) to an adversary who knows other information about that patient \citep{yeom2018privacy}.  This motivates formal privacy protections that provide mathematical guarantees limiting the information revealed about an individual from a trained model (without relying on any particular attack or model architecture). The advantage of a formal privacy guarantee is that its protection extends to potentially unknown future attack strategies (that are covered by the exact threat model).

Differential privacy (DP)~\cite{DMNS} is the gold standard framework for such protection. It bounds how much a model can change when an individual example is added, removed, or modified and thus limits how much an adversary can additionally learn about that example from the trained model. Thus, it is natural to ask whether DP can enable the use of sensitive modalities in modality-asymmetric settings while still improving downstream performance beyond models that rely only on less restricted data (e.g., imaging alone).

However, standard example-level DP can be overly restrictive in multi-modal settings because it applies the same protection level to the entire example, even when only a subset of modalities is highly sensitive. This motivates privacy mechanisms that provide modality-specific guarantees. A recent extension, feature DP~\cite{mahloujifar2025machinelearningprivacyprotected}, formalizes this setting by protecting a designated modality against attribute inference attacks, even when the adversary already knows the remaining modalities.

Although recent theoretical advances make modality-specific privacy guarantees possible, their practical utility in high-stakes multi-modal settings remains poorly understood. The prior literature is scattered, and evaluations are not standardized (cf. \S\ref{sec:prior}). For example, \citet{mahloujifar2025machinelearningprivacyprotected} only demonstrate feature DP with non-medical unimodal tabular or vision datasets (e.g. where public features are obtained by Gaussian blurring of images). Its effectiveness on realistic medical multi-modal data has not previously been systematically studied.

What is missing is a standardized benchmark for modality-asymmetric privacy in high-stakes domains, with protected modalities, baselines, data splits, and robustness evaluations in medically meaningful tasks. 

\mypar{Our Contributions}
We address this gap with \name, a benchmark standardizing modality-asymmetric privacy across multiple clinically grounded multi-modal tasks. \name is built around three basic questions:
\begin{itemize}[leftmargin=1.2em, topsep=0pt, itemsep=0.3pt, parsep=0pt]
    \item How much predictive value can a protected modality add beyond an unprotected modality?
    \item How much of that value can be retained when this modality is formally protected with DP?
    \item How stable is this conclusion across subgroups?
\end{itemize}
To this end, we make the following contributions.

\mypar{\name Benchmark Datasets}
As shown in \Cref{fig:datasets}, \name includes standardized versions of 3 carefully curated medical multi-modal datasets whose modalities are naturally occurring and clinically relevant, with realistic privacy risks associated with the use of the protected modality. These datasets span diverse scales, modality types  (image/neuroimage + text/tabular), label structures (binary, multi-class, multi-label), and distribution heterogeneity (non-IID splits). We take particular care to prevent label leakage and pair each task with suitable evaluation metrics.

\mypar{Modality Value vs. Privacy Cost}
For each task, we compare models using only the unprotected modality, non-private multi-modal models, full DP training, and feature-DP training to protect only the designated protected modality. For each task, this lets us measure (i) how much predictive information the protected modality contributes and (ii) how much of this gain survives formal privacy protection. 

We find that the value of the protected modality varies substantially: it provides large non-private gains on some tasks but only modest gains on others. Feature DP often retains more of this additional utility at tighter privacy budgets, while full DP can match or outperform it in other regimes. Subpopulation evaluations further show that aggregate rankings do not hold uniformly across subgroups. These results motivate evaluating modality-asymmetric privacy as a function of the task, the information carried by each modality, the privacy budget, and the deployment requirements. 

\mypar{Standardization \& Software}
\name provides standardized data splits, evaluation protocols, and code for data preparation, baselines, and population- and subgroup-level evaluation. \name is extensible, allowing new datasets and algorithms to be easily incorporated. It also includes scaled-down settings (e.g., subsampled datasets, small models) that can run on a single commodity GPU within a day, improving accessibility and reproducibility. The \name software is publicly available at \url{https://github.com/cerai-iitm/MedMAP}.

\mypar{Related Work}
See \S\ref{sec:prior} for detailed related work. Prior benchmarks have separately studied clinically realistic medical data, multi-modal learning, differential privacy, and robustness under distribution shift~\cite{johnson2023mimiciv,hayat2022medfuse,terrail2022flamby,koh2021wilds}. However, existing work does not standardize the setting where multiple clinically relevant modalities are available but one modality is subject to stronger formal privacy protection than the others. \name fills this gap by benchmarking modality-asymmetric privacy across diverse medically-grounded tasks, privacy mechanisms, and deployment conditions.

\section{Setting}
\label{sec:setting}

We consider multi-modal datasets $D \subset \calX_\pub \times  \calX_\priv \times \calY$, where each data point $(x_\pub, x_\priv, y)$ consists of an unprotected modality $x_\pub \in \calX_\pub$, a protected modality $x_\priv \in \calX_\priv$, and a label $y \in \calY$. The dataset $D$ is used to produce a trained model $\theta$. 

We consider a threat model where an adversary has access to the trained model $\theta$ (either through its predictions or via the model parameters) and the unprotected modality $x_\pub$ and label $y$ for a particular datapoint. Such access may arise when trained models are released externally or deployed through APIs. The adversary's goal is to infer a sensitive attribute contained in $x_\priv$, such as HIV status in the tuberculosis example of \S\ref{sec:intro}; this is also known as attribute inference \citep{fredrikson2014privacy,yeom2018privacy}. This goal is different from re-identifying the data. Inference of sensitive attributes is a serious privacy risk even if direct identifiers are removed.

Our approach is to \emph{formally} endow the protected modality $x_\priv$ with a suitable privacy guarantee, independent of the model architecture or attack strategy. This can be formalized using the framework of feature DP~\cite{mahloujifar2025machinelearningprivacyprotected}, which we specialize to our setting as modality-asymmetric DP:

\begin{definition}
\label[definition]{def:madp}
    Two datasets $D, D' \subset \calX_\pub \times \calX_\priv \times \calY$ are said to be adjacent (in the replace-one adjacency) if $D \setminus D' = \{(x_\pub, x_\priv, y)\}$ and $D' \setminus D = \{(x_\pub, x_\priv', y)\}$, where the non-protected attributes $(x_\pub, y) \in \calX_\pub \times \calY$ are the same, but the protected attributes $x_\priv, x_\priv' \in \calX_\priv$ are arbitrary. A mechanism $\calM$ satisfies $(\eps, \delta)$ \textbf{modality-asymmetric DP (\MADP)} w.r.t. $\calX_\priv$ in the replace-one adjacency if for all adjacent datasets and all sets $S$, we have,
    \[
    \mathbb{P}(\calM(D) \in S) \le e^{\eps} \, \mathbb{P}(\calM(D') \in S) + \delta \,.
    \]
\end{definition}

This definition is a specialization of feature DP to formally protect only the specified modality $x_\priv \in \calX_\priv$ in the modality-asymmetric setting that we consider. It basically says that changing the sensitive information $x_\priv$ (e.g. HIV positive) with any other $x_\priv'$ (e.g. HIV negative) does not change the distribution of the outcome of the algorithm by too much, as quantified by $\varepsilon, \delta$. Smaller values of $\varepsilon$ and $\delta$ correspond to stronger privacy properties. In contrast, regular DP also protects $(x_\pub, y)$ together with $x_\priv$, even though that is not necessary under our threat model. Naturally, the stronger full DP implies \MADP \citep[Prop. 2]{mahloujifar2025machinelearningprivacyprotected}.

\MADP rigorously protects against attribute inference attacks on the protected modality $x_\priv$~\cite[Theorem 4]{mahloujifar2025machinelearningprivacyprotected}. Note that \MADP does not protect all information associated with a patient; it protects information about $x_\priv$ that is not already inferable from $x_\pub$. \Cref{def:madp} can be extended to add-remove adjacency (which we use in experiments), after accounting for the fact that the unprotected features $x_\pub, y$ can be known to an adversary after $(x_\pub, x_\priv, y)$ is removed; see \citep{mahloujifar2025machinelearningprivacyprotected} for details.

\section{Tasks and Datasets}
\label{sec:datasets}

We now describe the 3 datasets supported by \name. We append ``\name'' to dataset names to disambiguate them from other versions in the literature (with potentially different splits). We select these datasets for their naturally occurring modalities where the protected modality carries both (i) clinically relevant predictive information, and (ii) real patient information and privacy risks from its usage. These datasets are reasonably sized and available publicly (potentially with credentialing), and together cover diverse tasks and modalities. See \S\ref{app:B} for precise dataset selection criteria (and other public datasets that do not meet them completely), the license information for these datasets, and details of a proxy publicly available, non-healthcare ImageNet-Captions~\cite{fang2022data} dataset for development, debugging, and getting started.

\subsection{Predicting Thoracic Abnormalities from Chest X-rays \& Reports}

Chest X-ray imaging is widely used for automated AI-based detection, triage, and decision support for thoracic abnormalities such as heart and lung conditions~\cite{kim2021applications,CALLI2021102125,cohen2022torchxrayvision,hwang2025ai}, with such models also deployed clinically in various countries~\cite{nguyen2022deployment,sridharan2024real,subramanian2025autonomous}. Beyond imaging, radiology reports are clinically meaningful documents: they communicate diagnostic findings from radiologists to clinicians and influence downstream clinical decision-making~\cite{farmer202enhancing}. Clinical text and related context can aid chest X-ray interpretation~\cite{castillo2021effect} and directly improve AI models~\cite{hsieh2023mdf}. However, clinical text can be highly privacy-sensitive; for example, even de-identified clinical notes remain susceptible to membership inference attacks~\cite{sarkar2024identification}. Thus, clinical text could benefit AI models, but it comes with greater privacy concerns.

\mypar{Dataset Description}
We construct the \mimic from the MIMIC-CXR~\cite{PhysioNet-mimic-cxr-2.1.0} and MIMIC-CXR-JPG~\cite{PhysioNet-mimic-cxr-jpg-2.1.0} datasets. Each example is a study represented by a tuple $(x_\pub, x_\priv, y)$ where the non-protected modality $x_\pub$ is a chest X-ray, the protected modality $x_\priv$ is the corresponding radiology report, and $y \in \{0, 1, \NaN\}^K$ is a vector of $K=12$ thoracic conditions.\footnote{
    We map uncertain or missing labels in the original data to NaNs; they are excluded from loss/accuracy calculation.
} 
This leads to a multi-label classification task from image and text modalities. Our privacy unit is an example $(x_\pub, x_\priv, y)$, which corresponds to a ``study'' in the parlance of MIMIC-CXR. This is distinct from patient-level DP, which would require jointly protecting the sensitive parts of all studies from the same patient (this is also known as user-level DP~\cite{levy2021learning,charles2024finetuning}).

\mypar{Evaluation Metrics}
We use the strict criterion of exact-match accuracy over all non-NaN labels. That is, predicted labels $\hat y \in \{0, 1\}^K$ are treated as correct relative to true labels $y \in \{0, 1, \NaN\}^K$ only if $\hat y_i = y_i$ for all classes $i$ such that $y_i \neq \NaN$. We also report macro-averaged AUROC in \S\ref{app:D}. We also evaluate accuracies on subgroups defined by (a) the de-identified resident radiologist ID and (b) attending provider IDs associated with each study, when available. The dataset documentation notes inter-reporter variability in report structure, suggesting differences in reporting style, in addition to possible differences in patient mix or clinical workflow.

\mypar{Preprocessing}
Each study in the original MIMIC-CXR dataset potentially contains multiple images (e.g., different views), with one text report $x_\priv$ and one set of labels. We deterministically pick one image $x_\pub$ per study to obtain an $(x_\priv, x_\pub, y)$ triplet as a datapoint. The precise image selection procedure is described in \S\ref{sec:a:mimic}; it favors frontal radiographs, which are commonly the primary view in clinical use and have also been adopted in related MIMIC-based benchmarks~\cite{elsharief2025medmod}.

We obtain the study label $y$ from the MIMIC-CXR-JPG dataset, which was in turn derived from the report using the CheXpert system~\cite{irvin2019chexpert}. Thus, we have to take extra care to prevent label-leakage via the text modality in \name. 

In particular, these labels were generated from the Impression section, the Findings section when no Impression was available, or the final section when neither was available. To prevent label leakage, we exclude studies that do not have a usable Impression or Findings section ($\sim 4.5\%$). For each report, we then remove both the Impression and Findings sections, including their headers, to obtain the text input $x_\priv$. Thus, the portion of the report used to generate $y$ is not included in $x_\priv$. To prevent any unintended leakage, we additionally mask all class-related tokens selected by the official MIMIC-CXR-JPG procedure. Finally, we also exclude datapoints where all 12 target labels are missing or uncertain ($\sim29.2\%$).

\mypar{Dataset Variants}
We provide two versions of \mimic: a \emph{Small} version using the \texttt{p10}--\texttt{p12} shards and a \emph{Full} version using all shards (\texttt{p10}--\texttt{p19}). They respectively contain 45,921 (44,903 train, 427 validation, and 591 test) and 153,893 examples (150,219 train, 1,224 validation, and 2,450 test). Each version uses the official patient-disjoint split.

\mypar{Caveats and Gaps}
While the final report text $x_\priv$ may contain pre-existing clinical context like symptoms, medical history, etc., we extract them here from the radiology report, which is only available after the fact in the real world. Thus, \mimic does not map directly to radiology workflows. Instead, it is a controlled proxy for modality-asymmetric privacy.

\subsection{Predicting Autism from fMRI and Phenotypic Metadata}

Resting-state functional MRI (rs-fMRI) is a commonly used modality for ML studies of autism spectrum disorder (ASD) and other neurological conditions~\cite{di2014autism,dvornek2017identifying,heinsfeld2018identification,parisot2018disease}. Clinical diagnosis of ASD relies on developmental history, behavioral observations,  and cognitive/developmental testing rather than imaging alone~\cite{NICE_CG128_2011,NICE_CG142_2012,huerta2012diagnostic}. Such metadata can also improve or complement ASD prediction models when combined with rs-fMRI~\cite{parisot2018disease,dvornek2018combining}. In particular, the intelligence quotient (IQ) can be a confounder and using IQ information can improve prediction~\cite{lord2020autism}.

However, clinical and demographic metadata at the subject-level can be privacy-sensitive: combinations of de-identified demographic and clinical attributes can potentially reveal sensitive information~\cite{sweeney2000simple}. Thus, phenotypic and clinical context can be beneficial for ASD prediction, but it comes with greater privacy concerns.

\mypar{Dataset Description}
We use data from the Autism Brain Imaging Data Exchange (ABIDE), which provides multi-site rs-fMRI data from individuals with ASD and typically developing controls, together with phenotypic information~\cite{craddock2013neuro,di2014autism}. 

Each example $(x_\pub, x_\priv, y)$ corresponds to one subject where $x_\pub$ is the subject's resting-state fMRI (represented using functional-connectivity; described in detail below), $x_\priv$ is phenotypic metadata such as age, sex, IQ measures, and a binary label $y \in \{0, 1\}$ denoting ASD. This leads to a binary classification task from neuroimaging and tabular modalities.

Our main privacy unit is a subject $(x_\pub, x_\priv, y)$. This low-resource dataset has $\approx$1000 examples. While typical for fMRI, this is challenging for DP.

\mypar{Evaluation Metrics}
We evaluate binary classification performance using accuracy and AUROC. Also, since the source data is collected across multiple sites, we measure per-site accuracy and AUROC. We also create site-aware splits to measure generalization to unseen sites. Finally, we report subgroup metrics across age, sex, and IQ scores.

\mypar{Preprocessing}
The features $x_\pub$ of the rs-fMRI are based on standard connectome-based representations capturing functional connectivity between different parts of the brain~\cite{varoquaux2013learning}. Starting from the ABIDE-PCP preprocessed rs-fMRI data~\cite{craddock2013neuro}: we summarize each rs-fMRI scan into regional time series using the MSDL atlas~\cite{harrison2015large}. We compute a correlation-based functional-connectivity matrix and use its lower-triangular entries as feature representations. The protected modality $x_\priv$ consists of structured phenotypic variables such as age, sex, IQ measures as continuous or categorical tabular features. We exclude the label and any direct label encodings from $x_\priv$. We use site information only for constructing site-aware splits and for evaluation.

\mypar{Dataset Variants}
We provide two variants: (a) an IID split where the test data is taken as a uniformly random subset of all the available data; and (b) a site-wise split, where the training and test data come from different sites. The latter incorporates heterogeneity across scanners, recruitment, demographic, and diagnostic practices, so is more practical.

\mypar{Caveats \& Gaps}
Current clinical diagnosis of ASD is usually not based on neuroimaging but instead on gold standard scales based on developmental history and behavioral tests~\cite{huerta2012diagnostic,NICE_CG128_2011,NICE_CG142_2012}. The ABIDE dataset also provides the results of some clinical behavioral tests; however, we do not use these features to avoid label leakage. Finally, ABIDE phenotypic metadata is less sensitive than raw clinical notes or full electronic health records. Nevertheless, these variables are realistic proxies for structured clinical covariates.

\subsection{Skin Lesion Classification from Images and Clinical Metadata}

Clinical diagnosis of skin lesions often relies not just on visual appearance of the lesion but also on patient history and risk factors. Relevant clinical context can include anatomical location of the lesion and its history (e.g. how it has evolved), as well as factors such as prior (personal or family) cancer history, skin type, and environmental exposures~\cite{pacheco2020pad}. This is not fully captured in an image of the lesion alone, and can add substantial predictive value~\cite{pacheco2020impact,yap2018multimodal}.

However, this clinical metadata can be sensitive. Concretely, as per the privacy laws of Brazil, the country where the dataset PAD-UFES-20~\cite{pacheco2020pad} that we build upon was collected, health information is treated as sensitive personal information and is explicitly protected~\cite{brazil2018lgpd}. Thus, the clinical metadata can provide substantial signal but comes with greater privacy concerns.

\mypar{Dataset Description}
We construct \pad from the PAD-UFES-20 dataset~\cite{pacheco2020pad}, which contains 2.3K smartphone clinical images of skin lesions. Each example is represented by a tuple $(x_\pub,x_\priv,y)$, where the non-protected modality $x_\pub$ is a smartphone image of a skin lesion, and the protected modality $x_\priv$ is structured clinical metadata. The latter contains patient information such as age, gender, skin type, smoking and drinking habits, pesticide exposure, and personal or family cancer history, together with lesion information. This yields a six-class classification task (including three skin cancers and three other lesion categories) from image and structured-tabular modalities. We exclude a metadata field indicating biopsy confirmation, as it can leak the target (all cancer cases are biopsy-confirmed, while non-cancer classes rarely are).

Our privacy unit is an individual example $(x_\pub,x_\priv,y)$. Since a patient can contribute more than one example, this is distinct from patient-level DP, which would jointly protect the metadata of all examples from the same patient. However, to avoid train-test contamination from repeated patients (e.g. via similar metadata fields), we construct a split where each patient occurs in exactly one partition. 

\mypar{Evaluation Metrics}
Accounting for class imbalance, we report balanced accuracy and macro F1 in addition to overall accuracy. We also report per-class FPR/FNR in \S\ref{app:D} to evaluate per-class performance.

\mypar{Preprocessing}
The protected metadata is binned (for numerical values) and one-hot encoded as a 114-dimensional vector; cf. \S\ref{sec:a:pad} for details.

\section{Baselines for \MADP in Healthcare}
\label{sec:baselines}

We concretely instantiate \name with a set of baseline learning algorithms that capture different trade-offs between utility, privacy, and modality usage. These baselines range from ignoring protected modalities altogether to enforcing differential privacy across all inputs, as well as intermediate approaches that selectively privatize the protected modality.

\mypar{Non-protected only} 
We ignore the protected modality and only use the non-protected modality for training. This is a conservative baseline where the protected modality is unavailable at training and inference. Ideally, a privacy mechanism should use the protected modality with privacy guarantee and improve upon this baseline.
    
\mypar{Full DP-SGD} 
We train models using differentially private stochastic gradient descent (DP-SGD), enforcing privacy guarantees over all modalities. This implies \MADP with the same privacy parameters. As this approach enforces privacy on all modalities, including those that are not protected in our setting, it may incur unnecessary utility degradation.

\mypar{Feature DP-SGD (FDP-SGD)}
A variant of DP-SGD was proposed by \citet{mahloujifar2025machinelearningprivacyprotected} to achieve feature DP; we refer to it as FDP-SGD. 

In each step, two batches $B_{\pub}, B_{\priv}$ are sampled. FDP-SGD isolates the contribution of the protected modality to the gradient by computing the difference between the full gradient and a non-protected-only gradient on $B_\priv$; this is clipped and privatized with the Gaussian mechanism. Then, the non-protected-only gradient (on $B_\pub$) is used directly without a privacy cost; see \S\ref{sec:fdp-algo} for a precise description.

As a result, it achieves the same privacy guarantees as DP-SGD applied solely to the protected modality, while freely using information from the non-protected modality. However, this requires two gradient evaluations per update, resulting in a near $2 \times$ increase in compute cost over full DP-SGD.

With slight abuse of nomenclature, we use the terms DP-SGD/FDP-SGD even when gradients are computed using the full batch (for ABIDE and PAD).

\subsection{Experimental Setup}

\name provides implementations of the above baselines compatible with off-the-shelf PyTorch and HuggingFace transformers models. We use the per-example clipping provided by DP-transformers.\footnote{
\url{https://github.com/microsoft/dp-transformers}.
} 
We instantiate our benchmark on datasets paired with the following models of different scales and architectures (cf. \S\ref{app:C} for full details). We use a pretrained VLM for the larger MIMIC-CXR dataset and lightweight models for the smaller ABIDE and PAD.

\mypar{MIMIC + Gemma 3 4B}
{For clinically grounded vision-language evaluation, we finetune the Gemma 3 4B \cite{gemma3-techreport} model, a general purpose vision language model (VLM) using the \mimic dataset (small variant). This setup reflects medical multi-modal prediction where chest imaging and associated clinical text can be jointly handled by the same multi-modal model under asymmetric privacy constraints.
}

\mypar{ABIDE + Linear Classifier}
We use the ABIDE dataset (non-IID variant) to predict autism spectrum disorder. Combining features drawn from fMRI scans with a range of categorical and numerical phenotypic traits, we train a simple linear classifier. This provides insights into the efficiency of the algorithms in the limited-sample regime.

\mypar{PAD + MLP} 
We use the PAD dataset where images are encoded with a frozen ImageNet-pretrained EfficientNet-B3 to extract 1536-dimensional image embeddings and  the protected metadata is one-hot encoded into {114 features}. We train a multilayer perceptron (MLP) classifier on the combined features. 

Across all experiments, de-identified images, fMRIs, and medical scans (or their derived features) are treated as the unprotected modality, while captions, text reports, and phenotypic attributes are treated as the protected modality. Together, these models span classical learning methods to state-of-the-art small VLMs. \S\ref{app:D} also gives some results on the ImageNet-Captions dataset with a VLM model.

\mypar{Privacy Accounting}
{We report $(\varepsilon,\delta)$ privacy guarantees at the example-level: smaller $\varepsilon$ means stronger privacy, and we fix $\delta = N^{-1.1}$, where $N$ is the number of examples used to train the reported final model. For MIMIC, we use mini-batch DP-SGD with effective batch size $1,024$. ABIDE and PAD use full-batch DP-GD. Noise is calibrated using the R\'enyi DP (RDP) accountant. For MIMIC, we consider Poisson subsampling for privacy accounting, where each example is sampled independently with probability $q$, but actual training uses shuffled fixed-size batches. This technically incorrect approximation is standard~\cite{Ponomareva_2023}. DP-SGD and FDP-SGD, however, use the same sampling, noise multiplier, and training steps, so the empirical comparison is fair. More details are provided in \Cref{tab:dp_accounting_summary} and \S\ref{sec:a:impl-details}.}

\subsection{Empirical Results}
We now illustrate the use of \name in answering the scientific questions raised in the introduction.

\mypar{Utility of protected modality} 
We first measure the maximum additional predictive value available from using the protected modality $x_\priv$ without any privacy protections --- this gives the ceiling for the privacy mechanisms. \Cref{tab:main_results} shows a substantial jump in performance in ABIDE and PAD (around 8-20 pp) in these datasets  when using both modalities, compared to just the unprotected modality. The improvement for MIMIC is more modest, around 3.4 pp. \name thus covers qualitatively different regimes in terms of the additional predictive value of the protected modality.

\begin{table}[htbp]
\floatconts
  {tab:main_results}{\caption{Test performance (\%) without any \MADP requirements. The table shows the mean (with standard error as subscript) over 10 (resp. 3) random seeds for ABIDE and PAD (resp. MIMIC). MIMIC reports exact-match accuracy while PAD reports balanced accuracy.}}{\adjustbox{max width=\linewidth}{
\centering
\begin{tabular}{lcc}
\toprule
 \name dataset & Unprotected Only & + Protected  \\
\midrule
MIMIC & $69.32_{0.39}$ & $\mathbf{72.70_{0.48}}$\\
ABIDE   & $64.68_{0.00}$ & $\mathbf{72.94_{0.00}}$\\
PAD & $49.08_{0.47}$ & $\mathbf{68.80_{0.36}}$\\
\bottomrule
\end{tabular}
}
  }
\end{table}

\begin{figure*}[tb]
\floatconts
  {fig:main}{\caption{Test performance of baselines on \name datasets. The plots show the mean over 10 (resp.\ 3) random seeds for ABIDE and PAD (resp.\ MIMIC), while the shaded region denotes the standard error.
  }}{\centering

    \includegraphics[
      width=0.245\linewidth
    ]{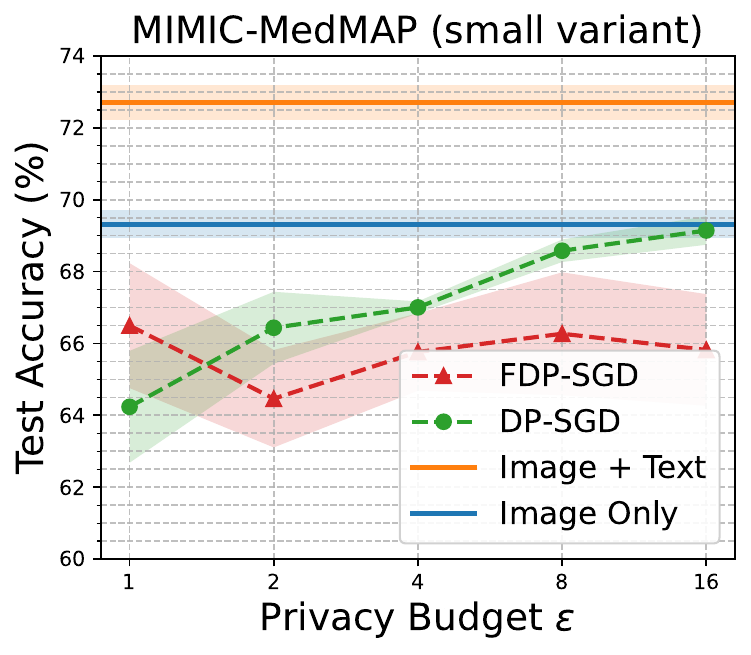}\hfill
    \includegraphics[
      width=0.245\linewidth
    ]{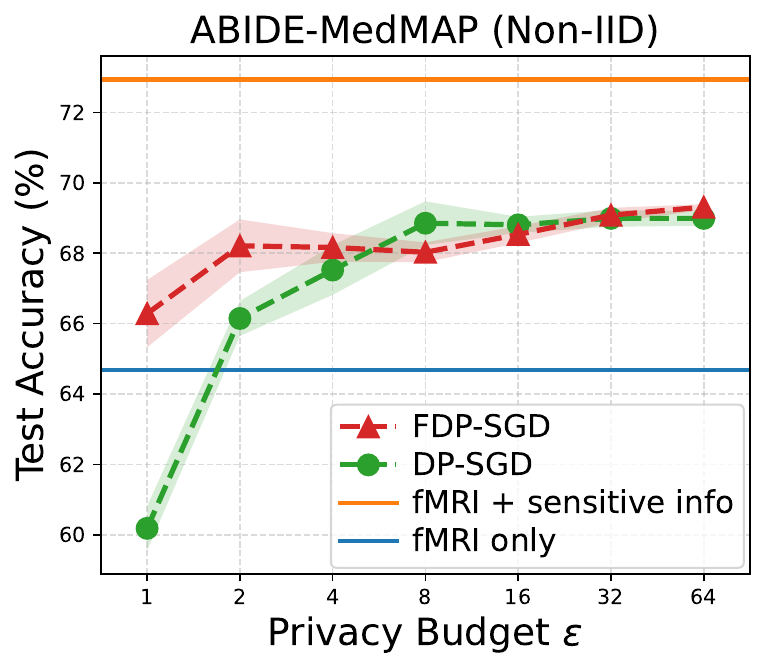}\hfill
    \includegraphics[
      width=0.245\linewidth
    ]{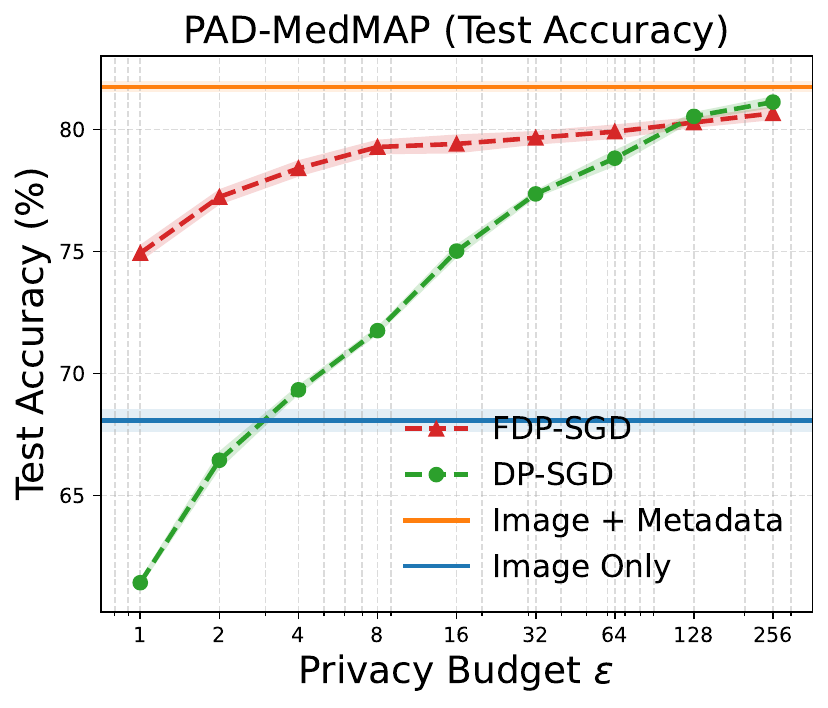}\hfill
    \includegraphics[
      width=0.245\linewidth
    ]{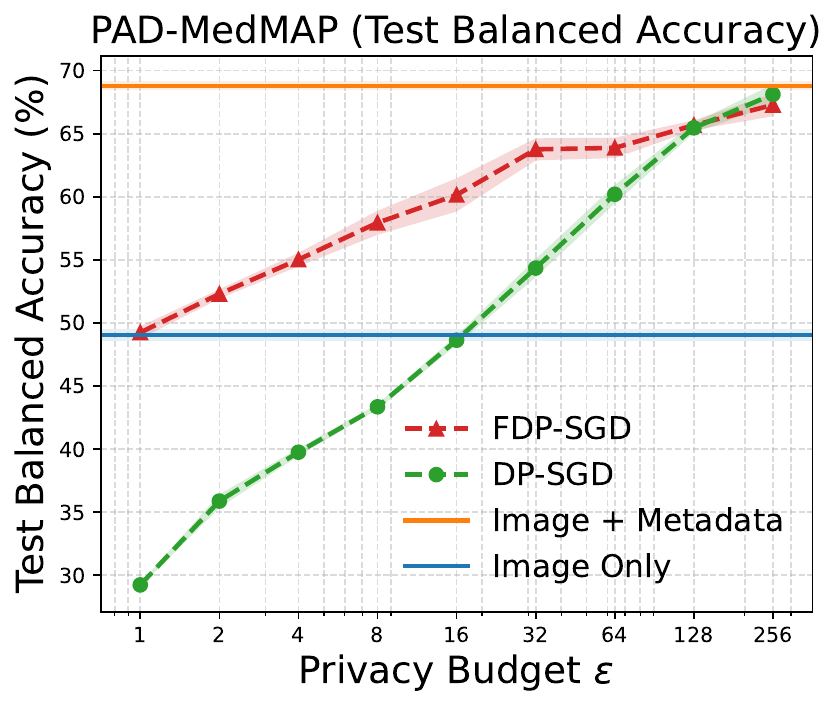}}
\end{figure*}

\begin{figure*}[tb]
\floatconts
  {fig:dist_shift}{\caption{Subgroup accuracy relative to the unimodal baseline for selected groups. The group sizes in the test set are $n=56,73,72$ respectively from left-to-right. Shaded areas are as in \Cref{fig:main}.
  }}{\centering
      \includegraphics[
        width=0.3\linewidth
      ]{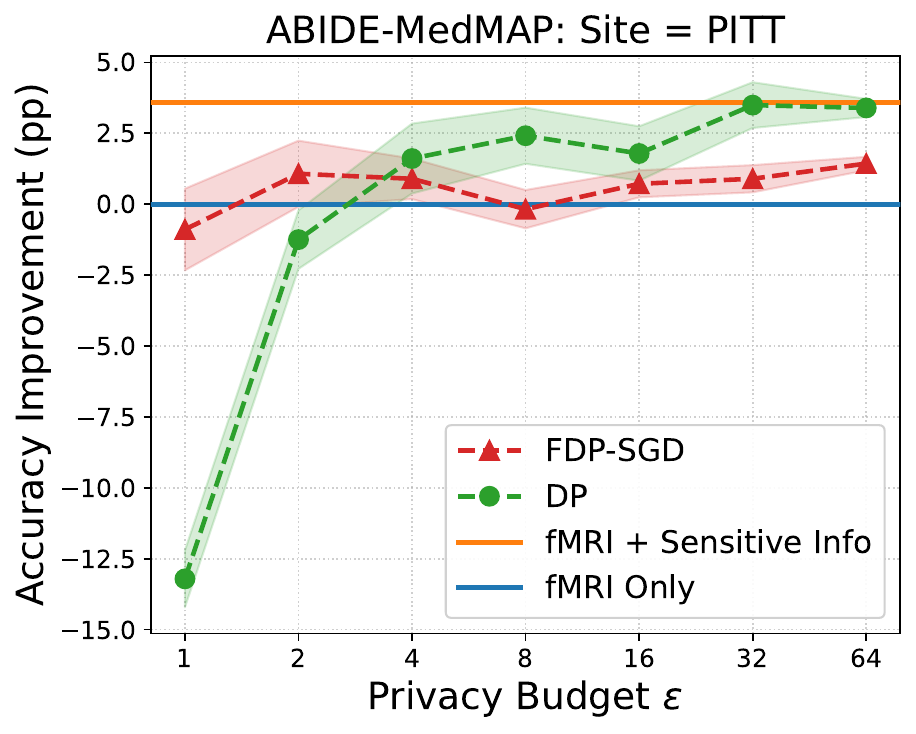}\hfill
      \includegraphics[
        width=0.3\linewidth
      ]{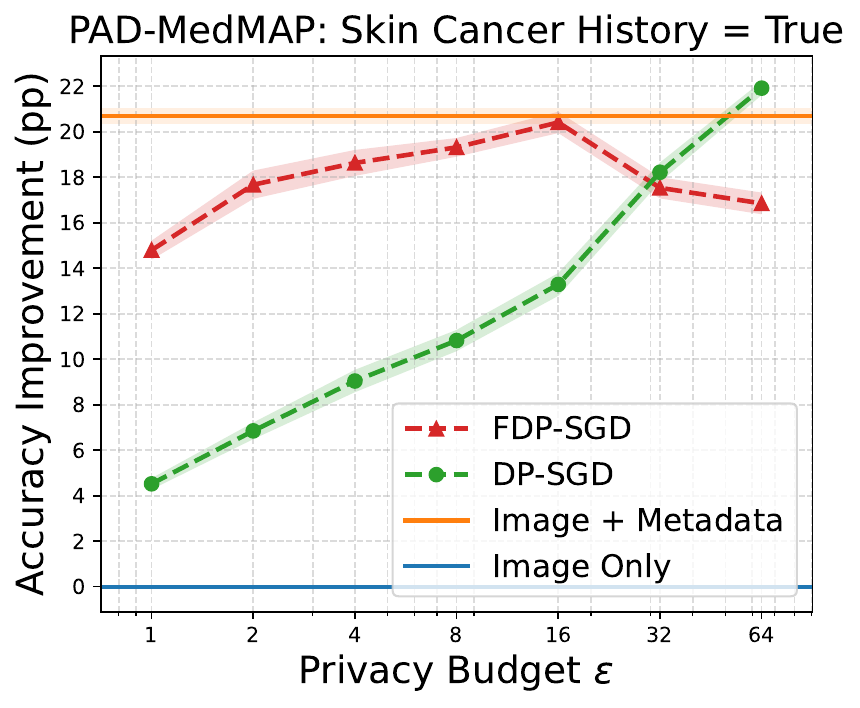}\hfill
      \includegraphics[
        width=0.29\linewidth
      ]{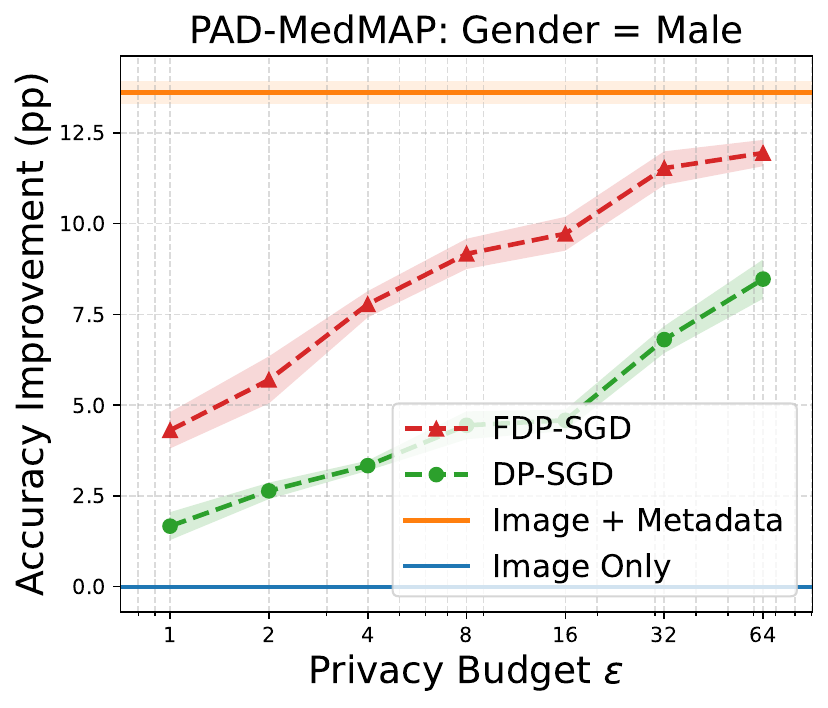}}
\end{figure*}

\mypar{Results under \MADP}
Next, \Cref{fig:main} shows how much of this incremental value provided by the protected modality is available under \MADP.

{On ABIDE and PAD, where the protected utility can add substantial value, \MADP algorithms can recover substantial utility gain from protected modality by $\varepsilon = 8$ (approx. 4.2 pp out of a possible 8.3 pp in accuracy for \abide, and approx. 8.9 pp out of a possible 19.7 pp in balanced accuracy and 11.2 pp out of a possible 13.7 pp in accuracy for \pad). On MIMIC, none of the privacy-preserving methods are able to cross the unprotected only baseline across all privacy budgets both in terms of accuracy or AUROC (\S\ref{app:D}). At the tighter budget $\varepsilon = 1$ FDP-SGD achieves higher exact-match accuracy than that of DP-SGD.} This suggests that protecting a modality selectively is potentially more useful when that modality contributes large incremental predictive signal.

Across tested settings, FDP-SGD tends to perform better at tighter privacy budgets, while full DP-SGD can sometimes match it for large $\varepsilon$ (e.g. $\varepsilon = 8$ for ABIDE). The relative performance between the two also depends on the amount of signal in the protected modality and hyperparameter tuning.

\mypar{Evaluations across subpopulations} 
Although we apply DP guarantees at the level of individual records, the clipping and noise can affect predictive utility unevenly across data subgroups, particularly when a group is smaller or differs from the population~\cite{bagdasaryan2019differential}. We therefore evaluate subgroup performance to test whether population-level privacy–utility trends still hold across heterogeneous subpopulations. For \pad, we restrict evaluations to subgroups with at least $16$ test examples, though performance estimates for small groups may still be unreliable.

We define subgroups based on attributes directly from the structured metadata (e.g., site and PIQ in ABIDE and patient history in PAD). We examine some subgroups in \Cref{fig:dist_shift}; full results are in \S\ref{app:D}. We observe that the protected metadata can notably recover subgroup performance in these settings for ABIDE and PAD. This is especially true for patients with prior skin cancer history in PAD. Second, the algorithm results are mixed. FDP-SGD tends to be better than DP-SGD at tight privacy budgets (small $\varepsilon$): for the PITT subgroup in \abide, FDP remains much closer to the fMRI-only baseline at small $\epsilon$, whereas full DP can incur substantial degradation. However, DP-SGD can sometimes be better than FDP-SGD, e.g. in \abide and \pad (skin cancer history = True) for large $\varepsilon$. For \pad (Gender=Male), FDP consistently outperforms DP-SGD over all $\varepsilon$ values.

Additional subgroup evaluations are given in \S\ref{app:D}: \Cref{tab:classwise_fpr_fnr_dp_fdp} shows that DP-SGD/FDP-SGD obtain very different class-wise FPR/FNR performances for PAD. In general, we find that the best-utility \MADP mechanism depends on both the privacy budget and the subpopulation.

\section{Conclusion}
\name allows us to measure modality-asymmetric privacy along three different axes. First, the potential benefit of a protected modality depends on the non-redundant information it adds; this can vary across medical tasks. Second, the privacy mechanism and budget can affect how much of this utility gain is retained under formal privacy protection. Third, aggregate metrics do not reveal performance across subpopulations. These observations highlight the importance of evaluating modality-asymmetric privacy across deployment conditions. \name provides a standardized benchmark for exactly this deployment-aware evaluation across tasks, modalities, and subpopulations.

We highlight some important questions for future work. First, real-world clinical data often contains multiple ($>2$) sensitive modalities with different privacy requirements. Extending feature DP to this setting requires appropriate privacy definitions, efficient algorithms, and principled ways to assign privacy budgets to different modalities. Second, achieving meaningful patient-level privacy guarantees, particularly when patients contribute multiple records, remains challenging. Third, further evaluations are needed to understand how privacy-utility trade-offs depend on the choice of privacy mechanism, model architecture, and clinical task. Augmenting and comparing the formal guarantees with empirical privacy attacks, and extending evaluations to more realistic clinical workflows and longitudinal patient data, are also promising directions for future work. We hope \name will provide a useful foundation for studying these questions systematically.

\mypar{Acknowledgments}
The authors are grateful to Rohit Satish, Nishant Chavan, Tanmaya Vyas, Tanuj Bhojwani, Gopikrishnan Sasikumar, Ashwani Sharma, Himanshu Sinha, and Manikandan Narayanan for fruitful discussions. The authors thank anonymous reviewers for constructive feedback. This work has been supported in part by ANRF (ANRF/ECRG/2024/005912/ENS, ANRF/ECRG/2024/004321/PMS), the AI2050 program at Schmidt Sciences (Grant G-25-69676), the startup compute grant of the Wadhwani School of Data Science \& AI (WSAI), IIT Madras, and faculty research awards. Karthick Krishna Mahendran is now at the University of Southern California.

\clearpage

\appendix

\startcontents[appendix]

\section*{Appendix Contents}

\printcontents[appendix]{}{1}[2]{}

\vspace{1em}

\section{Detailed Threat Model}
\label{sec:threat_model}

We now motivate and describe our privacy threat model in greater detail here. 

\mypar{Motivation}
Medical datasets are often de-identified by removing names, addresses, and other personal identifiers. However, de-identification alone does not guarantee privacy, as clinical records may still contain sensitive information such as diagnoses, medical histories, and treatment details. For example, an adversary may already know a patient's identity and some clinical information but not their HIV status. A model trained on such data could potentially reveal additional information about this sensitive attribute. Such privacy attacks are possible even on fully de-identified data, and even when the adversary does not have access to all of the training data.

Differential privacy (DP) provides a formal bound on the influence of an individual's training record on the released model, limiting information leakage independently of a particular attack strategy or model architecture~\cite{dwork2014algorithmic,vadhan2017complexity}.

\mypar{Threat Model}
We consider an adversary who has access to the trained model, either through its predictions or model parameters, and may have access to some auxiliary information about an individual. In our modality-asymmetric setting, the adversary is assumed to know the non-protected modality $x_\pub$ and label $y$, but seeks to infer the protected modality $x_\priv$. For example, the adversary may know a patient's chest X-ray and diagnosis and may try to recover additional sensitive information from the associated clinical report (e.g. HIV status). This is the attribute inference threat model.

Feature DP limits the additional information that the trained model can reveal about $x_\priv$, even when $x_\pub$ and $y$ are known. Formally, the privacy guarantee bounds the change in the distribution of the released model when the protected information of a single training record is changed, while the non-protected information remains fixed~\cite{mahloujifar2025machinelearningprivacyprotected}. 

Unlike empirical attack evaluations, such formal guarantees do not rely on a particular adversarial strategy or a model architecture. The formal guarantees hold against any possible attack strategy allowed by the threat model, including currently unknown stronger attacks designed in the future.

\mypar{Limitations}
These guarantees do not prevent an adversary from inferring sensitive information that is already predictable from the unprotected modality or label. Instead, they bound the incremental leakage from the contribution of the protected information into training. DP also does not protect information learned during non-private pre-training or sensitive inputs revealed at inference time. 

\section{Detailed Prior Work}
\label{sec:prior}
\mypar{Clinically Realistic Benchmarks}
Recent datasets with rich and clinically relevant data have been successful in biomedical AI applications. These datasets include electronic health records~\cite{johnson2023mimiciv}, chest X-rays~\cite{PhysioNet-mimic-cxr-2.1.0,PhysioNet-mimic-cxr-jpg-2.1.0,rsna_pneumonia_2018,siim_acr_pneumothorax_2019,irvin2019chexpert,bustos2020padchest,nguyen2022vindr}, neuroimaging~\cite{di2014autism,menze2014multimodal,de20242024}, histopathology~\cite{litjens20181399,bulten2022artificial}, general biomedical imaging~\cite{yang2023medmnistv2} and medical QA~\cite{jin2021whatdisease,openai2025healthbench} to name a few. The impact of these benchmarks reflects the importance of clinically grounded evaluation. While some of these are multi-modal, they do not surface modality-asymmetric privacy. We build upon MIMIC-CXR~\cite{PhysioNet-mimic-cxr-2.1.0,PhysioNet-mimic-cxr-jpg-2.1.0}, ABIDE~\cite{di2014autism}, and PAD-UFES-20~\cite{pacheco2020pad} to emphasize the modality-asymmetric privacy.

\mypar{Multi-modal Medical Benchmarks}
MedFuse~\cite{hayat2022medfuse} and MedMod~\cite{elsharief2025medmod} build multi-modal medical benchmarks based on MIMIC-CXR~\cite{PhysioNet-mimic-cxr-2.1.0} and MIMIC-IV~\cite{johnson2023mimiciv} datasets. These benchmarks focus on modeling, especially on fusion of information from multiple modalities for supervised tasks, and representation learning (see also the survey \cite{baltrusaitis2019multimodal}). In contrast, we focus on the privacy asymmetry between modalities. Further, we provide baselines with off-the-shelf models such as pretrained multi-modal VLMs or simple models over extracted features for easy  out-of-the-box use by non-experts.

\mypar{Privacy-Preserving ML Benchmarks}
Existing privacy-preserving ML benchmarks fall into three groups: standard DP benchmarks on non-sensitive vision/NLP datasets (e.g. CIFAR),\footnote{See~\cite{cummings2023advancing,tramer2024position} for a discussion on the shortcomings of this strategy.} clinically grounded studies that are mostly unimodal~\cite[e.g.][]{adnan2022federated,terrail2022flamby}, and multi-modal medical benchmarks that do not impose formal DP constraints~\cite{terrail2022flamby,feng2023fedmultimodal,chhetri2026med}; e.g. they are tailored to federated learning over decentralized data. \name attempts to fill the gap of a standardized benchmark for clinically grounded multi-modal learning under modality-asymmetric privacy constraints.

\mypar{Modality-Asymmetric Privacy}
\S\ref{sec:intro} gives several settings where one modality might be more privacy-sensitive (though it is clinically relevant). A natural threat model for this setting is \emph{attribute inference}: an adversary who observes a model output may try to infer a protected attribute or modality~\cite{jayaram2022attribute}. This risk has practical consequences; prior work has shown how protected attributes can often be recovered from other (unprotected) inputs, model outputs, or learned representations in unimodal and multi-modal settings~\cite{fredrikson2015model,staab2024beyond,tomekce2024private,cai2026learning}. As discussed in \S\ref{sec:intro}, feature DP~\cite{mahloujifar2025machinelearningprivacyprotected} provably protects against attribute inference attacks. However, existing empirical demonstrations of feature DP are limited to unimodal tabular or vision datasets, using artificially constructed public features such as blurred images from non-clinical public benchmarks. \name fills this gap in medically grounded modality-asymmetric privacy.

\mypar{Distribution Shift Benchmarks}
WILDS is the canonical benchmark for in-the-wild distribution shifts~\cite{koh2021wilds,sagawa2022wilds,yao2022wild}. This and related benchmarks~\cite{gulrajani2021search,santurkar2021breeds,zong2023medfair} have standardized evaluation under distribution shifts, and in some cases, fairness constraints. Our benchmark follows this emphasis on realistic splits and metadata-aware evaluation, but under modality-asymmetric privacy constraints.

\section{Baseline Algorithms}\label[appendix]{app:A}

In this section, we describe the three approaches compared in the paper: (i) non-private training with only the unprotected modality, (ii) standard DP training on the multi-modal data, (iii) decomposing gradients into approximate unprotected (informally also referred to as ``public'') and protected (informally also referred to as ``private'') components and selectively protecting the protected part, as done in \cite{mahloujifar2025machinelearningprivacyprotected}.

{We compare the methods to isolate the effect of asymmetric privacy constraints. Method (i) provides the strongest privacy, as it does not use any sensitive information at all. Method (ii) applies the usual example-level privacy uniformly to all modalities, including the unprotected one. Finally, Method (iii) aims to selectively protect only the sensitive features.}

\subsection{Setup and Notation}
We consider a dataset $D=\{(x_{i,\pub}, x_{i,\priv}, y_i)\}_{i=1}^N$, where $x_{i,\pub}$ denotes the unprotected modality, $x_{i,\priv}$ denotes the protected modality, and $y_i$ denotes the label. The model is parameterized by $\theta$, and the loss function is denoted by $f_\theta(\xpub, \xpriv, y)$. We assume that training is performed over mini-batches of  (expected) size $m$. Across all methods, gradients are clipped to a specified norm $C$ using the operation:
\[
\clip_C(g)
=
g\cdot\min\left(1,\frac{C}{\|g\|_2}\right).
\]

\subsection{Method 1: Non-Private Training with Unprotected Modality}

A natural baseline under privacy constraints is to discard the sensitive modality entirely and train using only the unprotected features.

\begin{algorithm2e}[htbp]
  \caption{SGD with Unprotected Features}
  \label{alg:gen_sgd}
  \DontPrintSemicolon
  \KwIn{dataset $D$ of size $N$, initial iterate $\theta^{(0)}$, loss function $f_\theta$, learning rate $\eta$, (expected) batch size $m$, number of updates $T$, optional clip norm $\Cpub \in (0, \infty]$}

  \For{$t=0$ \KwTo $T-1$}{
    Sample batch $B_t \leftarrow D$ of (expected) size $m$\;
    $g_t = \frac{1}{m} \sum_{j\in B_t}
    \clip_{\Cpub}\left(
    \nabla_\theta f_{\theta^{(t)}}\left(x_{j,\pub}, \bot, y_j\right)
    \right)$\;
    $\theta^{(t+1)} = \theta^{(t)} - \eta\, g_t$
    \tcp*[r]{or using other optimizers such as Adam}
  }
\end{algorithm2e}

{This has the strongest privacy properties since $x_\priv$ is never used. Its performance strongly depends on how informative the unprotected modality $x_\pub$ is relative to the protected features $x_\priv$.} {In some tasks the unprotected modality may have already captured most of the predictive signal, in which case this baseline can be highly competitive. In others, ignoring clinically meaningful covariates may lead to loss of important information, and thus poor performance.}

\subsection{Method 2: Standard DP Training}
\label{sec:fdp-algo}

In our second baseline, we use standard DP-SGD, jointly privatizing both modalities via gradient clipping and Gaussian noise addition.

\begin{algorithm2e}[htbp]
  \caption{Standard DP-SGD}
  \label{alg:gen_dp}
  \DontPrintSemicolon
  \KwIn{dataset $D$ of size $N$, initial iterate $\theta^{(0)}$, loss function $f_\theta$, learning rate $\eta$, (expected) batch size $m$, number of updates $T$, clipping constant $C$, noise multiplier $\sigma$}

  \For{$t=0$ \KwTo $T-1$}{
    Sample batch $B_t$ of (expected) size $m$ from $D$\;
    $g_t = \sum_{j\in B_t} \clip_C\left(\nabla_\theta f_{\theta^{(t)}}\left(x_{j,\pub}, x_{j,\priv}, y_j\right)\right)$\;
    $\hat{g}_t = \frac{1}{m}\left(g_t + \zeta_t\right), \quad \text{where } \zeta_t \sim \mathcal{N}\left(0, \sigma^2 C^2 I\right)$\;
    $\theta^{(t+1)} = \theta^{(t)} - \eta\,\hat{g}_t$
    \tcp*[r]{or using other optimizers such as Adam}
  }
\end{algorithm2e}

Standard DP accounting software can provide a value of $\sigma$ such that Algorithm \ref{alg:gen_dp} satisfies $(\varepsilon, \delta)$-DP with respect to the full example $(\xpub, \xpriv, y)$. However, this symmetric treatment can be inefficient in modality-asymmetric settings. Since clipping and noise calibration are applied to the full gradient, useful signal from the unprotected modality is also attenuated. This can result in an unnecessary loss of utility when the unprotected modality is highly informative.

\subsection{Method 3: Feature DP}

This method, adopted from \cite{mahloujifar2025machinelearningprivacyprotected}, rewrites the loss (and gradients) as a sum of an unprotected-only component and a protected-modality residual, thereby allowing more directed noising.

Formally, at each timestep $t$, two separate batches $B_{\pub}$ and $B_{\priv}$ of (expected) size $m$ are sampled. FDP-SGD computes gradients on the net loss defined as:
\[
\underbrace{
\frac{1}{m}
\sum_{(x_\pub, x_\priv, y)\in B_{\pub}}
f_\theta(x_\pub,\perp,y)
}_{\text{Public Loss}}
 \quad +
\quad
\underbrace{
\frac{1}{m}
\sum_{(x_\pub, x_\priv, y)\in B_{\priv}}
\Big[
f_\theta(x_\pub,x_\priv,y)
-
f_\theta(x_\pub,\perp,y)
\Big]
}_{\text{Private Loss}} .
\]
where $\theta \in \R^d$ represents the model parameters, $f$ is the loss function, and $\bot$ is a generic null value. Decomposing the total loss as above allows us to selectively clip and noise the gradients from the private loss, while retaining the information from the public part as is. It follows that this loss is an unbiased estimator of the full loss $\E_{(x_\pub, x_\priv, y) \sim D} [f_\theta (x_\pub, x_\priv, y)]$.

The gradient of an individual data point's loss $f_\theta (x_\pub, x_\priv, y)$ is then
\[
\nabla_\theta f_\theta(x_{\pub}, x_{\priv}, y)
=
\nabla_\theta f_\theta(x_{\pub}, \bot, y)
+
\Big[
\nabla_\theta f_\theta(x_{\pub}, x_{\priv}, y)
-
\nabla_\theta f_\theta(x_{\pub}, \bot, y)
\Big].
\]

The first term captures the gradient from the unprotected modality, while the second represents the additional contribution of the protected modality for a given input. We then clip these components separately and perturb only the protected-modality residual.

\begin{algorithm2e}[htbp]
  \caption{Feature DP-SGD}
  \label{alg:gen_sdp}
  \DontPrintSemicolon

  \KwIn{dataset $D$ of size $N$,
  initial iterate $\theta^{(0)}$,
  loss function $f_\theta$,
  learning rate $\eta$,
  (expected) batch size $m$,
  number of updates $T$,
  clipping constants
  $\Cpub \in (0,\infty]$,
  $\Cpriv \in (0,\infty)$,
  and noise multiplier $\sigma$.}

  \For{$t=0$ \KwTo $T-1$}{

    Sample batch
    $B_{t,\pub}$
    of expected size $m$ from $D$\;

    Sample batch
    $B_{t,\priv}$
    of expected size $m$ from $D$\;

    \[
    g_{t,\pub}
    =
    \sum_{j\in B_{t,\pub}}
    \clippub\Big(
    \nabla_\theta f_{\theta^{(t)}}(
    x_{j,\pub},
    \bot,
    y_j
    )
    \Big)
    \]\;

    \[
    g_{t,\priv}
    =
    \sum_{j\in B_{t,\priv}}
    \clippriv\Big(
    \nabla_\theta f_{\theta^{(t)}}(
    x_{j,\pub},
    x_{j,\priv},
    y_j
    )
    -
    \nabla_\theta f_{\theta^{(t)}}(
    x_{j,\pub},
    \bot,
    y_j
    )
    \Big)
    \]\;

    Set
    \[
    \hat g_t
    =
    \frac{1}{m}
    \left(
    g_{t,\pub}
    +
    g_{t,\priv}
    +
    \zeta_t
    \right),
    \quad \text{where} \quad
    \zeta_t
    \sim
    \mathcal{N}
    \left(
    0,
    \Cpriv^2 \sigma^2 I
    \right)
    \]\;

    Update
    \[
    \theta^{(t+1)}
    =
    \theta^{(t)}
    -
    \eta\,\hat g_t
    \]\;

    \emph{Or using other optimizers such as Adam.}\;
  }
\end{algorithm2e}

Algorithm \ref{alg:gen_sdp} requires two batches sampled per iteration, one for each component of the gradient. We also consider two separate clipping constants, $(\Cpub, \Cpriv)$, where $\Cpub$ has no effect on the variance of the noise added. This allows us to retain substantially more information from the public gradient than in Algorithm \ref{alg:gen_dp}. 

In Algorithms \ref{alg:gen_sgd} and \ref{alg:gen_sdp}, $\bot$ represents passing a null value in place of the protected features. In our VLM experiments, the text modality is considered protected. Since text input is optional, this corresponds to querying the model using only the unprotected image features and computing the gradients. In other models (e.g., linear models), we replace the protected features with zeros, i.e., $\bot = 0$, for \Cref{alg:gen_sdp}.

\section{Dataset Descriptions}\label[appendix]{app:B}

\subsection{MIMIC-CXR}
\label{sec:a:mimic}
MIMIC Chest X-ray (MIMIC-CXR) Database v2.1.0 is a large public dataset of chest X-ray images in DICOM format, with their associated free text reports. It contains a total number of 377,110 images related to 227,835 studies performed at the Beth Israel Deaconess Medical Center in Boston, MA \cite{PhysioNet-mimic-cxr-2.1.0}. Each study consists of one or more images of chest X-rays, usually taken from the front and side of the chest, along with the associated free text reports.

We use a processed version of MIMIC-CXR called MIMIC-CXR-JPG. This dataset is fully derived from MIMIC-CXR and contains X-rays in JPG format along with structured labels extracted from the associated free text reports~\cite{PhysioNet-mimic-cxr-jpg-2.1.0}. It also contains metadata files, suggested train-validation-test splits and study level labels using standard labellers for radiology reports such as CheXpert and NegBio.

The importance of this dataset is that it can be used as a standardised and easy-to-use computer vision benchmark. This has been achieved by converting the DICOM images into an easy-to-use format, whilst keeping the labels structured. This reduces any pre-processing required. Importantly, MIMIC-CXR-JPG v2.1.0 contains Radiologist annotations for a subset of the test reports across 14 different diagnostic classes, including \textit{No Findings}. These expert annotations provide a clinically grounded evaluation reference beyond automatically extracted labels. This makes this dataset useful for benchmarking medical image classification models and multi-modal learning models.

\paragraph{Structured report labels.}
MIMIC-CXR-JPG provides study-level structured labels in the compressed CSV files \nolinkurl{mimic-cxr-2.0.0-chexpert.csv.gz} and \nolinkurl{mimic-cxr-2.0.0-negbio.csv.gz}. These labels are extracted from the associated radiology reports using the CheXpert and NegBio labelers, respectively~\cite{PhysioNet-mimic-cxr-jpg-2.1.0,irvin2019chexpert,peng2018negbio}. In total, 227{,}827 studies are assigned labels, while eight studies could not be labeled because the corresponding reports did not contain a findings or impression section. Each row is indexed by \texttt{subject\_id}, which uniquely identifies a patient, and \texttt{study\_id}, which uniquely identifies a radiographic study. The remaining columns correspond to the 14 CheXpert categories: Atelectasis, Cardiomegaly, Consolidation, Edema, Enlarged Cardiomediastinum, Fracture, Lung Lesion, Lung Opacity, Pleural Effusion, Pneumonia, Pneumothorax, Pleural Other, Support Devices, and No Finding.

\paragraph{Label semantics.}
There are 4 possible values for each label in the label columns: 1.0, -1.0, 0.0 or empty. These can be interpreted as follows:
\begin{itemize}
    \item 1: Label has been positively mentioned and should be found in one or more of the corresponding images.
    \item 0: Label has been negatively mentioned and should not be found in any of the corresponding images.
    \item -1: Label has either (i) been mentioned with uncertainty within the report, meaning it may or may not be present to some extent within the corresponding image or (ii) been mentioned with ambiguous language within the report making it unclear whether pathology is present or not.
    \item Empty: No mention of the label was made.
\end{itemize}

The \textit{No Finding} label is assigned only when none of the 13 descriptive labels are present and the report does not mention any of the additional common findings we check for.

\definecolor{mimicHeader}{HTML}{D9EAF7}
\definecolor{mimicSubHeader}{HTML}{EAF3F8}
\definecolor{mimicReport}{HTML}{F7F7F7}
\definecolor{mimicLabel}{HTML}{EEF6E8}

\begin{figure*}[htbp]
\floatconts
  {fig:mimic_dataset_example}{\caption{Illustrative structure of a MIMIC-CXR/MIMIC-CXR-JPG study. Each study contains one or more chest x-rays along with free-text reports, image metadata and automatically extracted structured labels. To prevent label leakage we have removed the findings and impressions sections from the report and masked other related terms during preprocessing, as described in  \S\ref{sec:datasets}. This example is simply to illustrate the format of the multi-modal data.}}{\centering
\footnotesize
\setlength{\tabcolsep}{4pt}
\renewcommand{\arraystretch}{1.18}
\begin{adjustbox}{width=\textwidth}
\begin{tabular}{
  p{0.16\textwidth}
  >{\raggedright\arraybackslash}p{\dimexpr0.42\textwidth-3\tabcolsep\relax}
  >{\raggedright\arraybackslash}p{\dimexpr0.42\textwidth-3\tabcolsep\relax}
}
\toprule
\rowcolor{mimicHeader}
\textbf{Component} &
\textbf{MIMIC-CXR} &
\textbf{MIMIC-CXR-JPG} \\
\midrule
\textbf{Primary data} &
DICOM images of chest radiographs along with free text radiology reports & JPG images of chest radiographs from MIMIC-CXR dataset along with structured labels and standard splits. \\
\textbf{Scale} &
$377{,}110$ images from $227{,}835$ radiographic studies &
$377{,}110$ JPG images with structured labels derived from $227{,}827$ reports \\
\textbf{Study structure} &
Each study has its own unique \texttt{study\_id} and associated with a particular \texttt{subject\_id}. Each study could have multiple images &
Images have their own unique \texttt{dicom\_id}, which can be linked to their associated \texttt{subject\_id} and \texttt{study\_id} \\
\textbf{Text modality} &
Free-text radiology report, usually contains sections such as examination, indication, technique, comparison, findings, and impression &
Structured labels are extracted from the corresponding reports using labelers such as CheXpert and NegBio \\
\textbf{Label space} &
Free-text clinical description &
14 structured labels: Atelectasis, Cardiomegaly, Consolidation, Edema, Enlarged Cardiomediastinum, Fracture, Lung Lesion, Lung Opacity, Pleural Effusion, Pneumonia, Pneumothorax, Pleural Other, Support Devices, and No Finding \\
\textbf{Metadata} &
DICOM metadata describing acquisition and image properties &
Metadata CSVs include fields such as \texttt{ViewPosition}, \texttt{Rows}, \texttt{Columns}, and procedure-description fields \\
\bottomrule
\end{tabular}
\end{adjustbox}
\vspace{0.8em}
\begin{adjustbox}{width=\textwidth}
\begin{tabular}{
    @{}
    p{0.30\textwidth}
    p{0.43\textwidth}
    p{0.23\textwidth}
    @{}
}
\toprule
\rowcolor{mimicSubHeader}
\textbf{Example image} &
\textbf{Example of unprocessed free-text report} &
\textbf{Example structured fields} \\
\midrule
\begin{minipage}[t]{\linewidth}
\vspace{0.2em}
\endgraf
\centering
\endgraf
\includegraphics[
    width=\linewidth
]{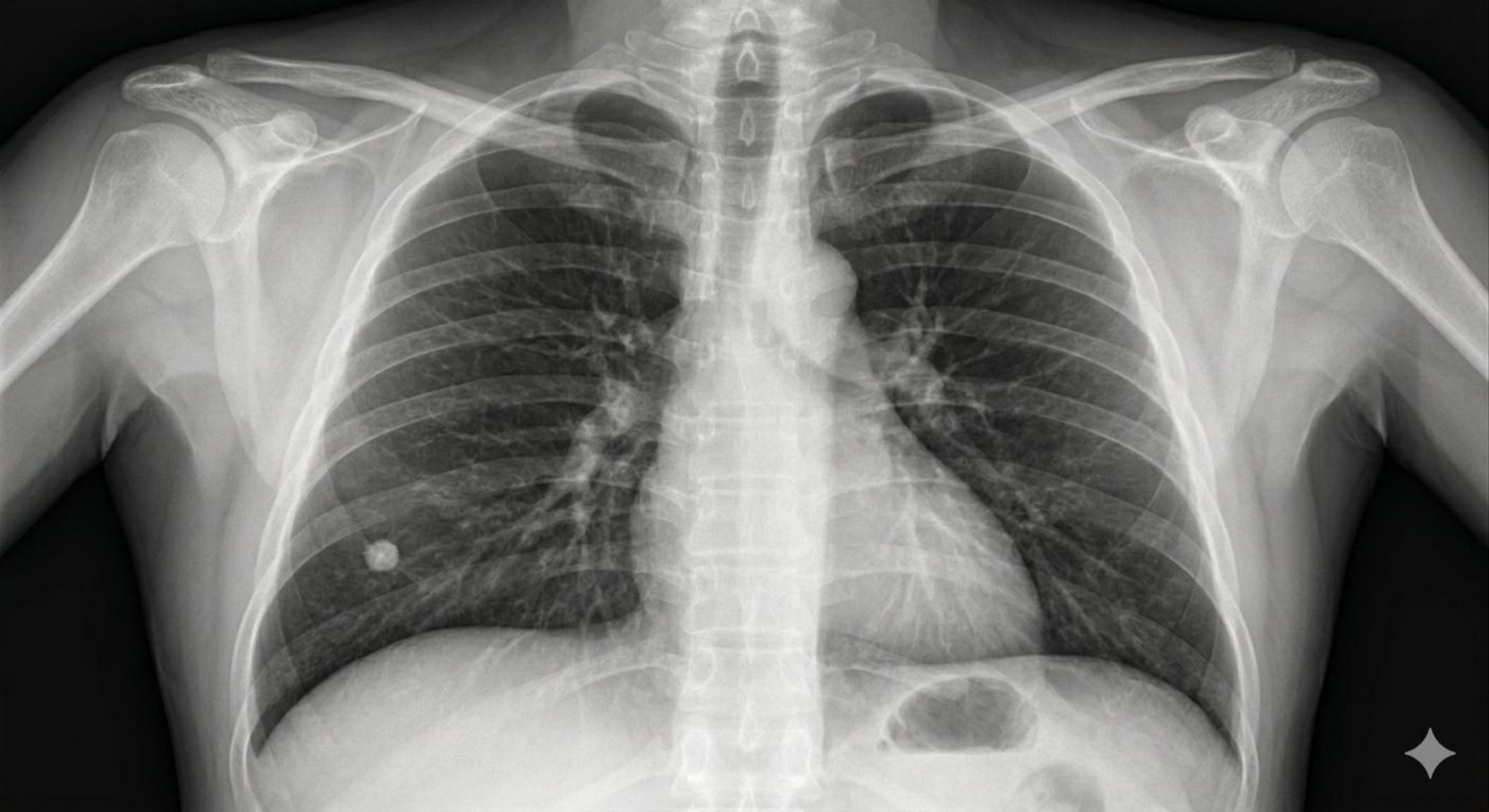}
\endgraf
\vspace{0.4em}
\endgraf
\scriptsize
Single frontal chest radiograph.
\endgraf
\end{minipage}
&
\begin{minipage}[t]{\linewidth}
\vspace{0.2em}
\endgraf
\scriptsize
\endgraf
\textbf{EXAMINATION:} Chest radiograph, frontal view.
\endgraf
\textbf{INDICATION:} Evaluation of chest findings.
\endgraf
\textbf{TECHNIQUE:} Single frontal chest radiograph obtained.
\endgraf
\textbf{COMPARISON:} No prior imaging available for comparison.
\endgraf
\textbf{FINDINGS:} The cardiomediastinal silhouette is mildly enlarged. The lungs are clear without focal air-space consolidation. No pleural effusion or pneumothorax is identified. No acute osseous abnormality is evident on this single view.
\endgraf
\textbf{IMPRESSION:} Mild enlargement of the cardiomediastinal silhouette. No focal consolidation, pleural effusion, or pneumothorax.
\endgraf
\end{minipage}
&
\begin{minipage}[t]{\linewidth}
\vspace{0.2em}
\endgraf
\scriptsize
\endgraf
\textbf{Identifiers:}
\begin{itemize}
    \setlength{\itemsep}{0.1em}
    \item \texttt{subject\_id}
    \item \texttt{study\_id}
    \item \texttt{dicom\_id}
\end{itemize}
\endgraf
\textbf{Image metadata:}
\begin{itemize}
    \setlength{\itemsep}{0.1em}
    \item \texttt{ViewPosition}
    \item \texttt{Rows}, \texttt{Columns}
    \item Procedure description
\end{itemize}
\endgraf
\textbf{Illustrative labels:}
\begin{itemize}
    \setlength{\itemsep}{0.1em}
    \item Cardiomegaly: positive
    \item Pleural Effusion: negative
    \item Pneumothorax: negative
    \item Consolidation: negative
\end{itemize}
\endgraf
\end{minipage}
\\
\bottomrule
\end{tabular}
\end{adjustbox}
  }
\end{figure*}

\mypar{License Information}
The original MIMIC-CXR and MIMIC-CXR-JPG datasets are available for scientific research purposes under the PhysioNet Credentialed Health Data License. Users should agree to the PhysioNet Credentialed Health Data Use Agreement. (See original dataset page on PhysioNet for more information.). Any user of \mimic must complete all required training and adhere to all the conditions set out in the above license. Once a user downloads the dataset from the official sources, \name provides scripts to prepare the dataset for easy use in a modality-asymmetric privacy context.

\subsubsection*{Dataset Setup}
In this dataset, the collection of images associated with a single report is referred to as a study. A random identifier was generated for each patient in the range 10,000,000 - 19,999,999, which is referred to as the subject\_id. A random identifier for each study in the range 50,000,000 - 59,999,999 was generated as an anonymized study identifier, referred to as the study\_id. Also, a random 40 character hash was generated for each individual image file. These hashes are unique to each image. A study can involve multiple images (for example one frontal and one lateral image). This means that there are multiple images in MIMIC-CXR with the same study\_id. Since the images are in DICOM format, we use the processed version of MIMIC-CXR, which provides the radiology images in JPG format. The aim of MIMIC-CXR-JPG is to provide a convenient processed version of MIMIC-CXR, as well as to provide a standard reference for data splits and image labels \cite{PhysioNet-mimic-cxr-jpg-2.1.0}. Each free-text report corresponds to a study containing potentially multiple radiographs~\cite{PhysioNet-mimic-cxr-jpg-2.1.0}. In order to create a single image per study benchmark, we deterministically select one radiograph by considering only the view information in the DICOM metadata. We select from the following priority order: posteroanterior (PA), anteroposterior (AP), lateral and other/unknown views. The priority ensures we are picking standard frontal radiographs (as in similar preprocessing protocols used for MIMIC-CXR ~\cite{elsharief2025medmod}), without any influence from the study label, text, image or model predictions.

\subsubsection*{Data Processing}

\mypar{Step 1: Shard-level filtering and image alignment}
The data within MIMIC-CXR and MIMIC-CXR-JPG is organised into ten top level directories: \texttt{p10} through \texttt{p19}. These do not provide any semantic information but instead form storage shards based on the anonymised patient ID. For example, a patient directory may be named p10000032 and would therefore be stored in the \texttt{p10/} directory due to the first three letters being p10. Similarly if a patient directory started with \texttt{p11}, \texttt{p12},..., \texttt{p19} these would be stored in the relevant top level directory ~\cite{PhysioNet-mimic-cxr-2.1.0,PhysioNet-mimic-cxr-jpg-2.1.0}.

In our preprocessing pipeline, we restrict attention to one shard, say \texttt{p10}, as an example and retain only the images corresponding to this shard. As a result we have the following:
\begin{itemize}
\item Total number of images within \texttt{p10} = 36681
\item Number of unique studies within \texttt{p10} = 22197
\end{itemize}

This shows that the data is naturally grouped into study levels and we have individual image files. One study can consist of more than one radiograph such as frontal and lateral. Within our filtered subset the average number of images per study is around 1.65 and therefore, a deterministic selection method must be used to select one image per study.

\mypar{Step 2: Image selection using metadata}
One image per study is chosen deterministically by using the metadata information. Specifically the image will be prioritised in this order: posteroanterior (PA) $>$ anteroposterior (AP) $>$ lateral $>$ Other/Unknown. The projection was determined by using the \texttt{ViewPosition} field, if this wasn’t available or known then the \texttt{ViewCodeSequence\_CodeMeaning} field was used as outlined above. Any images that were lateral, this included \texttt{LATERAL}, \texttt{LL} and \texttt{XTABLE LATERAL} and any lateral equivalents from the fallback field, were considered. The image with the highest priority is selected. If there were multiple images with the same priority then the image will be the one with the smallest lexicographic \texttt{dicom\_id} value. This entire process is deterministic and only uses information from the image metadata.

The priority of the projection for image $x$ is defined as $r(x)$, where posteroanterior (PA) = 0, anteroposterior (AP) = 1, Lateral = 2 and Other/Unknown = 3. The selected image can be represented as:
\[
x_s^\star
=
\underset{x\in\mathcal{I}_s}{\arg\min}
\left(r(x),\operatorname{dicom\_id}(x)\right),
\]
where the tuple is ordered lexicographically.

\mypar{Step 3: Leakage-controlled report preprocessing}
The target label \(y\) is obtained from the MIMIC-CXR-JPG CheXpert label file~\cite{PhysioNet-mimic-cxr-jpg-2.1.0,irvin2019chexpert}. The labels were based on the Impression section of the reports. When no Impression section was found, the Findings section was used. If no Impression or Findings section could be found, the final section of the report was used. Therefore, including the same text that was used to generate the labels (\(x_{\priv}\)) would cause target leakage.

A leakage-controlled version of the reports was created by following the official section parsing rules for MIMIC-CXR. Studies are excluded if they do not contain a usable Findings or Impression section. For each retained study, we remove both the Findings and Impression sections, including their headers. Thus, the report content used to derive the target labels is excluded from the model input.

After preprocessing reports, uncertain annotations (\texttt{-1}) are treated as missing. We further discard studies that do not have an explicit positive or negative annotation for any of the 12 retained targets. The number of studies retained after each filtering stage for both the Small and Full variants is summarized in \Cref{tab:mimic_variant_statistics}.

The rest of the report is typically composed of patient information that is provided to the radiologist such as the patient’s symptoms, medical history, and reason for the examination. It also includes technical/procedural information on how the images were obtained. Although this information was not used to derive the target labels, it may provide clinically relevant context. For example, cough or fever symptoms may be related to abnormalities in the chest. This data can plausibly be available to the radiologists before the report is written, though we retroactively extract it from the report in this case.

As an extra precaution, we apply the official CheXpert mention and unmention rules~\cite{irvin2019chexpert} and MIMIC-CXR NegBio include and exclude rules~\cite{peng2018negbio}, to the remaining sections of the report. Any matches were expanded to include full token boundaries and replaced with ``\texttt{\_\_\_}''. This ensures that any potential information about the labels is reduced. The resultant report is used as the protected text input \(x_{\priv}\).

\mypar{Step 4: Multi-modal alignment and label filtering}
We join the selected image, preprocessed report, and structured labels using \texttt{subject\_id} and \texttt{study\_id}, producing one $(x_{\pub}, x_{\priv}, y)$ triplet per retained study. Studies lacking a usable Findings or Impression section are removed before this join. We exclude the \texttt{No Finding} and \texttt{Support Devices} categories from the prediction targets. For the remaining 12 categories, uncertain labels with value \texttt{-1} are converted to \texttt{NaN} and ignored during loss computation. Studies for which all 12 target values are unavailable are discarded.

\mypar{Data Split}
We construct two variants of \mimic: a \emph{Small} variant using the \texttt{p10}--\texttt{p12} shards and a \emph{Full} variant using all shards (\texttt{p10}--\texttt{p19}). Both variants follow the same preprocessing pipeline, including deterministic image selection, report-section filtering, and removal of studies without valid target labels. \Cref{tab:mimic_variant_statistics} summarizes the number of studies retained at each stage and their final splits.

\begin{table}[htbp]
\floatconts
  {tab:mimic_variant_statistics}{\caption{Dataset statistics for the Small and Full variants of \mimic. Counts are reported at each preprocessing stage, followed by the final dataset splits.}}{\centering
  \adjustbox{max width=\linewidth}{\begin{tabular}{lrr}
  \toprule
  \textbf{Processing stage} & \textbf{Small} & \textbf{Full} \\
  \midrule
  Initial studies & 67{,}983 & 227{,}835 \\
  Excluded: No usable Findings or Impression section & 3{,}062 & 10{,}544 \\
  After report-section filtering & 64{,}921 & 217{,}291 \\
  Excluded: All 12 target labels missing or uncertain & 19{,}000 & 63{,}398 \\
  \midrule
  \textbf{Final examples} & \textbf{45{,}921} & \textbf{153{,}893} \\
  \midrule
  Training & 44{,}903 & 150{,}219 \\
  Validation & 427 & 1{,}224 \\
  Test & 591 & 2{,}450 \\
  \bottomrule
  \end{tabular}}
  }
\end{table}

For both variants, uncertain labels (\texttt{-1}) are treated as missing, and studies are excluded only when all 12 target labels are missing after this conversion. Both variants preserve the official patient-disjoint train, validation, and test splits of MIMIC-CXR-JPG. Our experiments use the Small variant.

\subsection{ABIDE}
The Autism Brain Imaging Data Exchange (ABIDE) \cite{di2014autism, di2017enhancing} is a large-scale open neuroimaging initiative created to support the study of autism spectrum disorder (ASD) using shared brain imaging data collected across many sites. The initiative aggregates functional and structural MRI data, along with accompanying phenotypic information, from more than 24 international laboratories, with the goal of enabling large-sample analyses of the neural bases of autism and improving comparability across studies. Since ASD is highly heterogeneous and individual studies are often limited by sample size, ABIDE provides an important benchmark resource for developing and evaluating data-driven methods in neuroimaging. In our work, we use the preprocessed version of ABIDE made available through the Preprocessed Connectomes Project (PCP), which provides standardized outputs generated using commonly used neuroimaging pipelines.

\paragraph{ABIDE I dataset.}
In our experiments, we use the ABIDE I dataset, which is particularly relevant for evaluation because it reflects real-world neuroimaging heterogeneity. The data vary across sites, scanners, acquisition protocols, participant demographics, and clinical assessment procedures, introducing both disease-relevant variation and nuisance site-specific effects. This allows us to evaluate models under realistic multi-site variation while retaining phenotypic and site-level information for subgroup and robustness analysis.

\mypar{License Information}
ABIDE is made available by the CC BY-NC-SA 3.0 license and its usage is unrestricted for non-commercial research. Any user of \abide must register with the 1000 Functional Connectomes Project and adhere to all the conditions specified there. Once a user downloads the dataset from the official sources, \name provides scripts to prepare the dataset for easy use in a modality-asymmetric privacy context.

\paragraph{Problem Setting.}
In our usage of ABIDE, each datapoint corresponds to a subject with resting-state fMRI data and associated phenotypic metadata. We load the preprocessed ABIDE-PCP release using the \texttt{cpac} pipeline and the \texttt{func\_preproc} derivative. This gives us subject-level preprocessed functional MRI volumes together with the phenotypic table. We then use the MSDL probabilistic atlas to summarize each subject's resting-state activity into atlas-level regional time series. Specifically, the atlas provides 39 probabilistic regions in MNI space, and we extract one representative time series per region using \texttt{NiftiMapsMasker}. During this step, we standardize the signals, detrend them, and apply temporal filtering with \texttt{low\_pass=0.1}, \texttt{high\_pass=0.01}, and \texttt{t\_r=2.0}. After obtaining the regional time series, we compute subject-wise functional connectivity features using \texttt{ConnectivityMeasure} with \texttt{kind="correlation"}, \texttt{vectorize=True}, and \texttt{discard\_diagonal=True}, so that each subject is represented by a vectorized lower-triangular correlation-based connectome. Finally, we derive the binary target from the phenotypic variable \texttt{DX\_GROUP}, where one class corresponds to ASD and the other to typically developing controls. For efficiency and reproducibility, these processed connectivity features and labels are dumped for downstream experiments.

\paragraph{Data Split.}
After constructing the subject-level functional connectivity features and retaining only subjects with valid diagnostic labels, we perform the data split at the \emph{subject level}. We evaluate two fixed splitting regimes. The IID split uses \texttt{StratifiedShuffleSplit} with seed $81$, producing 724 training, 104 validation, and 207 test subjects while preserving the ASD/TD class balance. Since ABIDE is a multisite dataset, the non-IID split uses 10-fold \texttt{StratifiedGroupKFold} with seed $21$ and \texttt{SITE\_ID} as the grouping variable. One fold is used for validation, two for testing, and seven for training, producing 727, 90, and 218 subjects, respectively. This ensures that subjects from the same site do not appear across partitions while approximately maintaining class balance, thereby reducing site leakage and providing a realistic estimate of out-of-site generalization. To improve reliability, each fixed split is reused across 10 independent training seeds, and we report the mean and variability of the resulting performance metrics. After hyperparameter selection, the validation partition is no longer needed for model selection. Because private learning is data-hungry and the ABIDE training set is small, we combine the training and validation partitions for final training, giving final training sizes of 828 for IID and 817 for non-IID, while keeping the test set held out for final evaluation.

Asymmetric Privacy Aspect: In this benchmark, we treat the phenotypic metadata (e.g., age, gender, IQ) as   the ``protected'' modality, whereas the derived connectivity features are treated as the ``unprotected'' modality. The goal is to maximize diagnostic utility while limiting the privacy leakage through the use of sensitive phenotypic data.

\subsection{PAD-UFES-20}
\label{sec:a:pad}

PAD-UFES-20 is a skin lesion dataset composed of patient metadata and clinical images collected from smartphones in a real-world clinical setting in Brazil. The dataset contains 2298 images collected from 1373 patients, spanning six diagnostic categories: three skin cancers -- Basal Cell Carcinoma (BCC), Squamous Cell Carcinoma (SCC), and Melanoma (MEL) -- and three other (pre-cancerous or non-malignant) lesions -- Actinic Keratosis (ACK), Seborrheic Keratosis (SEK), and Nevus (NEV). Each unique patient\_id has up to 10 records in the dataset.

\mypar{License Information}
PAD-UFES-20 is publicly available through Mendeley Data under the Creative Commons Attribution 4.0 International (CC BY 4.0) license \cite{pacheco2020pad}. The license permits use, redistribution, and adaptation of the dataset, provided appropriate attribution is given to the original creators and any modifications are indicated. We use the publicly released Version 1 of the dataset.

\mypar{Data Split} We create a patient-disjoint split of the dataset, ensuring that each unique patient\_id appears in only one split. We use \texttt{StratifiedGroupKFold} with 10 folds and a fixed split seed. One fold is used for testing, one fold for validation, and the remaining eight folds for training, resulting in an approximately $80/10/10$ train/validation/test split. The grouping constraint ensures that each patient occurs in exactly one of the three partitions, while stratification approximately preserves the class distribution across partitions. The resulting splits are as follows:
\begin{enumerate}
    \item Training set: 1829 image + metadata pairs
    \item Validation set: 230 image + metadata pairs
    \item Test set: 239 image + metadata pairs
\end{enumerate}

\begin{figure*}[htbp]
    \centering
    \subfigure[Classwise distribution.][t]{\begin{minipage}[t]{0.49\textwidth}
        \centering
        \includegraphics[width=\linewidth]
        {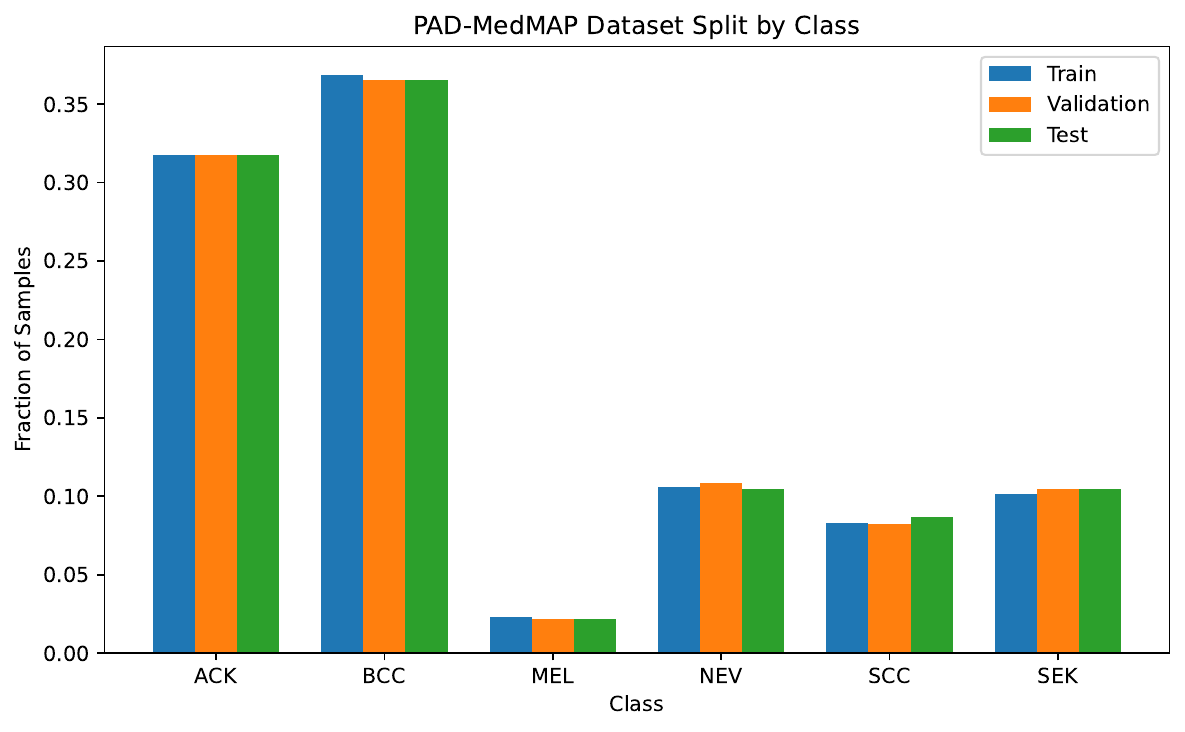}
      \end{minipage}\label{fig:pad_split}}
    \hfill
    \subfigure[Age distribution.][t]{\begin{minipage}[t]{0.49\textwidth}
        \centering
        \includegraphics[width=\linewidth]
        {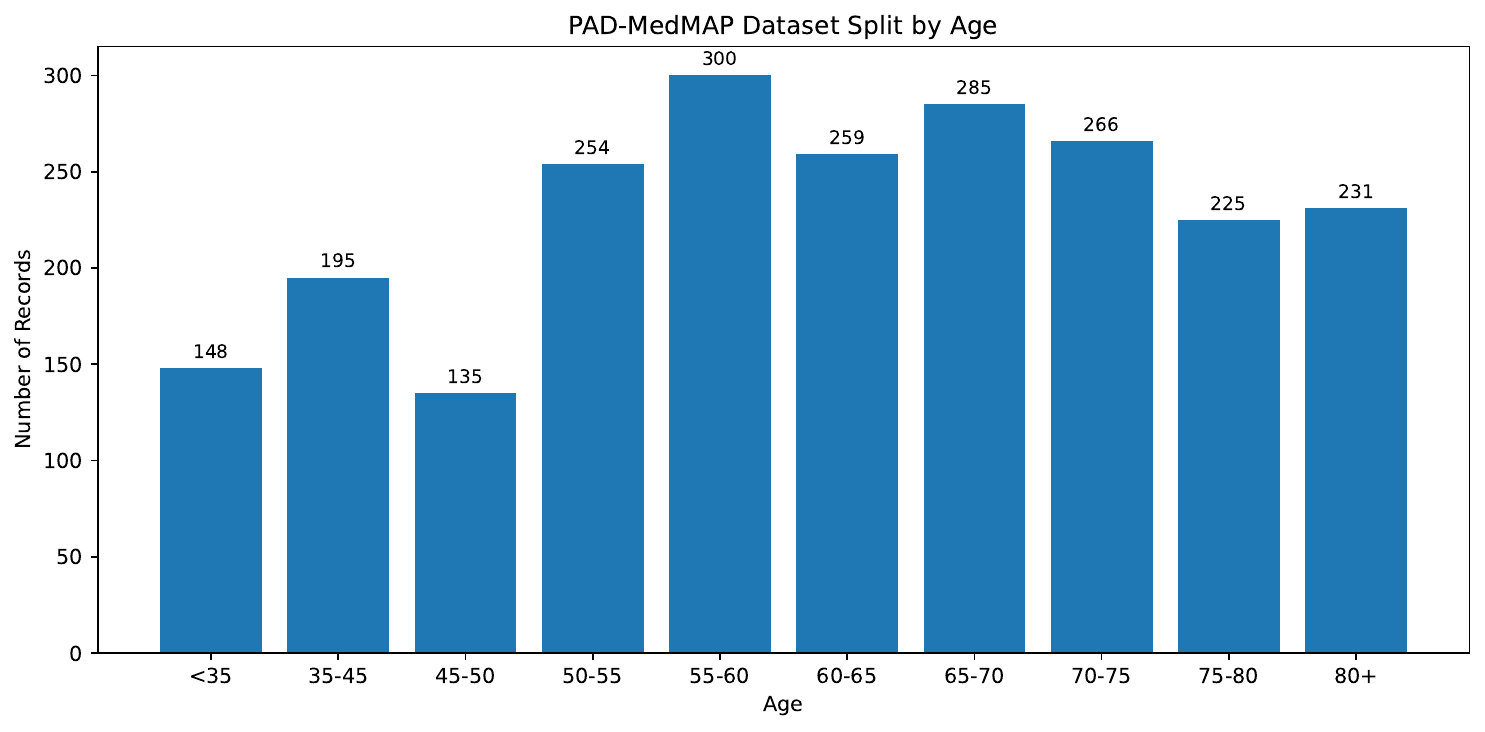}
      \end{minipage}\label{fig:pad_age_split}}
    \caption{Classwise and age distributions of \pad.}
    \label{fig:pad_distributions}
\end{figure*}

The classwise distribution of the resulting split is shown in Figure~\ref{fig:pad_split}.

\mypar{Metadata} We use the following metadata fields as auxiliary features:

\begin{itemize}
\item \texttt{smoke}: whether the patient smokes.
\item \texttt{drink}: whether the patient consumes alcohol.
\item \texttt{background\_father}: patient's father's reported ancestry/background.
\item \texttt{background\_mother}: patient's mother's reported ancestry/background.
\item \texttt{age}: patient's age.
\item \texttt{pesticide}: whether the patient uses pesticides.
\item \texttt{gender}: patient's gender.
\item \texttt{skin\_cancer\_history}: whether the patient (or their family) has a history of skin cancer.
\item \texttt{cancer\_history}: whether the patient (or their family) has a history of cancer.
\item \texttt{has\_piped\_water}: whether the patient's residence has piped water.
\item \texttt{has\_sewage\_system}: whether the patient's residence has a sewage system.
\item \texttt{fitzpatrick}: patient's Fitzpatrick skin type.
\item \texttt{region}: body part where the lesion is in.
\item \texttt{diameter\_1}: first measured diameter of the lesion.
\item \texttt{diameter\_2}: second measured diameter of the lesion.
\item \texttt{itch}: whether the lesion itches.
\item \texttt{grew}: whether the lesion has grown.
\item \texttt{hurt}: whether the lesion causes pain.
\item \texttt{changed}: whether the lesion has changed in appearance.
\item \texttt{bleed}: whether the lesion bleeds.
\item \texttt{elevation}: whether the lesion is elevated.
\end{itemize}

These fields capture demographic, environmental, family-history, medical-history, lesion-size, and lesion-symptom information associated with each example. We exclude the \texttt{biopsed} field, which indicates whether a biopsy was performed for the lesion, because the decision to perform a biopsy can reveal information about the suspected malignancy of the lesion and consequently leak information about the target label. In addition, the feature \texttt{diagnostic} is actually the label $y$ we wish to predict, so that is also excluded.

Several of the metadata attributes are privacy-sensitive. In particular, \texttt{background\_father}, \texttt{background\_mother}, \texttt{skin\_cancer\_history}, and \texttt{cancer\_history} contain information about an individual's family background and medical history. Such personal and health-related information is protected under data privacy laws in Brazil, where the dataset was collected, as well as under privacy regulations in other jurisdictions. Other demographic attributes, such as age, gender, and region, can also constitute sensitive personal information and may contribute to the identification or profiling of individuals. We therefore treat the entire metadata modality as protected information.

\mypar{Preprocessing} The non-diagnostic phenotypic attributes in the metadata contain missing values. Most attributes are either boolean or categorical. Therefore, we preprocess the dataset by filling missing values with a null class value.  For the attributes age, diameter\_1, and diameter\_2 (which characterize the size of the lesions), we produce a histogram of the data into predefined bins, and then use one-hot encoding to represent which bin each datapoint falls under. The age classes chosen this way and the number of records in each class are depicted in Figure~\ref{fig:pad_age_split}. This gives us a fixed-length 114-dimensional metadata vector per example. For the image modality, we extract features from a frozen EfficientNet-B3 backbone pretrained on ImageNet, yielding a fixed-length 1536-dimensional embedding per clinical photograph. Images are transformed using the preprocessing associated with the ImageNet-pretrained EfficientNet-B3 model before being fed into the model, including resizing and center cropping to the model's required input resolution, followed by ImageNet normalization.

\mypar{Problem Setting}
In our usage of PAD-UFES-20, our privacy unit  is at the example level. Each example corresponds to one patient-lesion sample with an associated smartphone-acquired clinical image and a structured metadata record. We load the public PAD-UFES-20 release, pairing each image file with its corresponding row in the patient metadata table via the sample identifier. In our setting, the image constitutes the \emph{unprotected} modality, while the patient metadata constitutes the \emph{protected} modality, as it encodes sensitive attributes  as discussed above (e.g., age, gender, skin type, and lifestyle/history variables). We preprocess the data as described earlier to obtain ``protected'' and ``unprotected'' features for each data point. Finally, we derive the target label from the lesion diagnosis field, corresponding to the six diagnostic categories present in the dataset (BCC, SCC, ACK, SEK, MEL, and NEV), yielding a 6-class classification problem. For efficiency and reproducibility, the processed image embeddings, protected metadata vectors, and labels are dumped for downstream experiments.

\mypar{Evaluation Metrics} 
PAD-UFES-20 exhibits class imbalance across its six diagnostic categories. Thus, in addition to the overall accuracy, we report the balanced accuracy and macro F1 score. Balanced accuracy gives equal weight to each diagnostic class and is consistent with the evaluation used in the original PAD-UFES-20 work~\cite{pacheco2020pad}, while macro F1 averages the F1 score across classes without weighting by class frequency. In addition to aggregate performance, Appendix~\ref{app:D} reports per-class false positive rate (FPR) and false negative rate (FNR) for each model and privacy setting, enabling us to examine whether privacy mechanisms disproportionately affect particular diagnostic categories.

\subsection{ImageNet-Captions: A Public Proxy Dataset}

ImageNet is a large-scale ontology of images built using WordNet structure \cite{5206848}. It uses the noun hierarchical structure of WordNet \cite{10.7551/mitpress/7287.001.0001}. ``Synset'' or ``synonym set'' refers to multiple words or phrases that describe each meaningful concept in WordNet. ImageNet provides 500-1,000 images on average to illustrate each synset. By structuring categories according to WordNet synsets and scaling to millions of images, it enabled systematic training and evaluation of recognition models at unprecedented scale. Images of each concept are human-annotated using Amazon Mechanical Turk (AMT), an online platform that enables the owners to assign tasks (labeling) for users. The images of this dataset are quality-controlled. The full ImageNet resource contains over 14 million images across more than 21,000 synsets, while the commonly used ImageNet Large Scale Visual Recognition Challenge (ILSVRC) classification subset contains 1,000 object categories with approximately 1.2 million training images, 50,000 validation images, and 100,000 test images \cite{russakovsky2015imagenet}. The ILSVRC subset became the standard benchmark for large-scale object recognition and played a central role in the rapid progress of deep convolutional neural networks.

\subsubsection*{Setup}
\textbf{Problem Setting.} Since our work deals with multi-modal dataset we extract the image-text pairs. The images are obtained from ILSVRC and the corresponding text is obtained from ImageNet captions \cite{mlfoundations_imagenet_captions}. The ImageNet-Captions dataset augments 463,622 ImageNet training images with original Flickr metadata, including titles, descriptions, and user-provided tags, while preserving the original class labels. This setup is particularly useful for controlled experiments because it allows direct comparison between standard supervised image classification and language-image training on the same images \cite{fang2022data}. We subsequently train a suitable vision-language model (VLM) on paired image-text data for the downstream classification task, treating wnids as labels.

\mypar{Data Preprocessing}
We preprocessed the ImageNet and ImageNet-Captions data by first aligning the caption metadata with the ILSVRC training split using a shared WordNet ID (wnid) and filename identifier. Only samples present in both sources were retained. For each matched sample, we constructed a unified multi-modal prompt by concatenating the title, flattened tags, and description, and prefixed the text with a special image token to support paired image-text training. We then restricted the dataset to the Tiny-ImageNet-200 label space, a 200-class subset derived from ImageNet/ILSVRC ~\citep{le2015tinyimagenet,5206848,russakovsky2015imagenet}. Finally, the retained WordNet IDs were mapped to contiguous class indices, and the processed samples were converted into a Hugging Face Dataset containing the prompt, image path, and class label. 

We use SmolVLM-256M-Base, a compact vision-language model from the SmolVLM \footnote{\href{https://huggingface.co/HuggingFaceTB/SmolVLM-256M-Base}{https://huggingface.co/HuggingFaceTB/SmolVLM-256M-Base}}family designed for resource-efficient multi-modal inference~\citep{marafioti2025smolvlmredefiningsmallefficient}. SmolVLM supports interleaved image and text inputs, making it suitable for controlled comparisons between image-only, text-only, and paired image-text settings. We modify the pretrained backbone for classification by adding a linear classifier on top of pooled multi-modal representations.

During batch construction, images and their associated prompts are passed to the processor. The prompts are truncated to the specified maximum sequence length. The data collator ensures consistency between the textual and visual streams by verifying that the number of \texttt{<img>} tokens in the prompt matches the number of images provided for that example. This avoids invalid image-token alignments during the preprocessing. The collator also supports image-only, text-only, and paired image-text configurations through modality flags. This enables efficient comparisons across input modalities without modifying the underlying dataset.

\mypar{Data Split} After preprocessing, the dataset contains a total of 101,926 image-text pairs. We partition the data into training, validation, and test sets using a stratified 60:20:20 split to preserve the class distribution across all subsets. The resulting splits are as follows:

\begin{enumerate}
    \item \textbf{Training set:} 61,155 image-text pairs
    \item \textbf{Validation set:} 20,385 image-text pairs
    \item \textbf{Test set:} 20,386 image-text pairs
\end{enumerate}

\begin{figure}[htbp]
\floatconts
  {fig:tiny_imagenet_img_txt_seq_len}{\caption{Quantile distribution of tokenized sequence lengths for Tiny ImageNet in the image--text setting. Each sample is paired with its corresponding caption-derived prompt. The dashed horizontal line denotes the maximum training sequence length of 131 tokens, which corresponds approximately to the 75th percentile of the observed distribution.}}{\centering
    \includegraphics[width=0.7\linewidth]{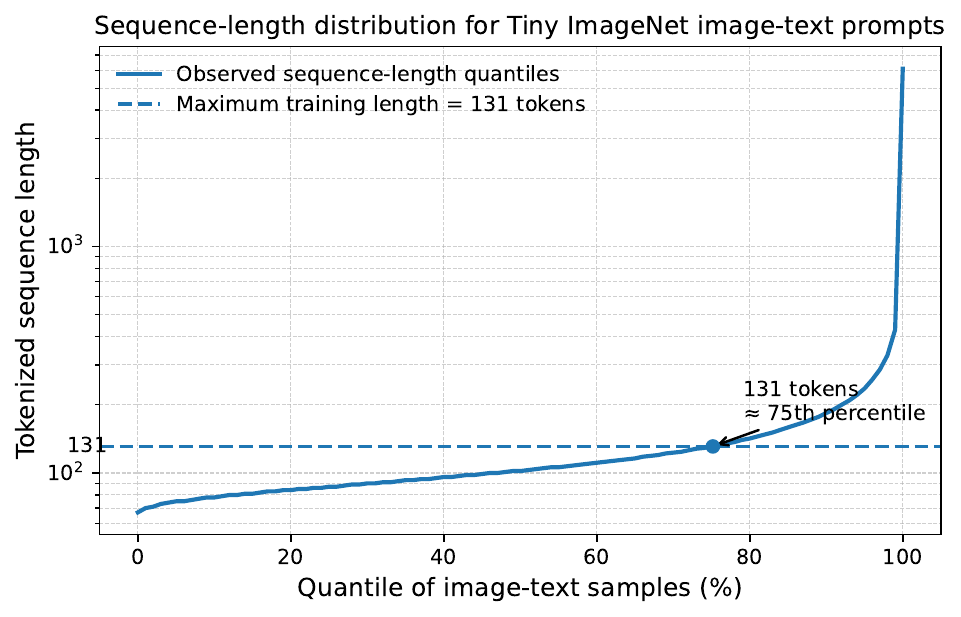}
  }
\end{figure}

Figure~\ref{fig:tiny_imagenet_img_txt_seq_len} shows the distribution of tokenized sequence lengths for the image--text setting, where each Tiny ImageNet sample is paired with its corresponding caption-derived prompt. We set the effective maximum prompt length to 128 tokens. This is obtained from a total sequence budget of 131 tokens after reserving three positions for image-related special tokens, including \texttt{<global-img>} and \texttt{<fake\_token\_around\_image>}. The resulting threshold corresponds approximately to the 75th percentile of the observed sequence-length distribution. This choice preserves the majority of image--text inputs with limited truncation, while keeping the computational cost of training manageable.

\subsection{Dataset Selection Criteria and Alternate Datasets}
\label{sec:dataset-selection}

\mypar{Selection criteria}
The selection of healthcare datasets where the protected modality has privacy-sensitive and clinically relevant data was a key factor in the design of \name. The criteria we took into account are:

\begin{itemize} 
    \item \textbf{Real data and clinical relevance:} The prediction tasks and the modality should come from real, clinically relevant settings.
    
    \item \textbf{Protected modality:} The protected modality should satisfy two conditions: (i) it is clinically relevant and can provide additional predictive value beyond the unprotected modality; and (ii) it should contain real patient information and carry realistic privacy risks with its usage.

    \item \textbf{Availability of data:} Datasets must be publicly available or available under reasonable data use agreements (possibly with required credentials).

    \item \textbf{Size of dataset:} We choose datasets with enough samples to train privacy-preserving models reliably, ideally 10K–100K examples, but also considered smaller datasets if they covered clinically distinct tasks.

    \item \textbf{Diversity:} We aim to include different medical domains, combinations of modalities, prediction tasks, and clinically relevant subgroups.

    \item \textbf{Reproducibility and feasibility:} Datasets should permit clearly defined prediction targets, leakage-controlled preprocessing, reproducible splits, and computationally tractable baseline experiments.
\end{itemize}

\mypar{Alternatives Considered}
We also considered several other health care datasets that were not part of the initial version of \name:

\begin{itemize} 
    \item \textbf{Heartbeat}~\citep{rodriguez2026heartbeat}: The dataset consists of fetal echocardiography images and clinical metadata such as maternal age, gestational age, umbilical cord vessels, and fetal growth percentile. While these attributes are clinically relevant, the limited metadata provides a less compelling protected modality for evaluating the privacy of richer patient information.

    \item \textbf{MILK10k}~\citep{tschandl2026milk10k}: This dataset contains clinical and dermoscopic images for skin lesion classification, and includes metadata such as age, sex, skin tone, and anatomical site. We opted for PAD-UFES-20 that has richer clinical-history information, particularly personal and family cancer history, and is for a similar prediction task.

    \item \textbf{SIIM-ISIC 2020}~\citep{rotemberg2021patientcentric}: This dataset is composed of dermoscopic images along with patient metadata, such as age, sex and anatomical site. It offers a larger dataset, but the metadata available is less extensive than PAD-UFES-20 for our protected-modality setting, and its dermatology task overlaps with PAD-MedMAP.

    \item \textbf{The Cancer Genome Atlas (TCGA)}~\citep{song2025multimodal}: TCGA contains pathology images, genomic profiles, and clinical information for cancer-related prediction tasks. While genomic and clinical data are highly relevant for selective privacy protection, multimodal survival prediction introduces additional modeling complexity, such as high-dimensional inputs and censored outcomes. We therefore chose more computationally tractable tasks for the first benchmark.

    \item \textbf{mBRSET}~\citep{wu2025portable}: This dataset contains retinal fundus images along with clinical and demographic information, such as diabetes history, treatments, and comorbidities. It offers a promising modality-asymmetric privacy setting. However, it involves a small cohort of patients.
\end{itemize}

 Our selection is motivated by complementary clinical tasks with clinically relevant protected modalities, diverse evaluation settings, and reasonable computational load.

\section{Experimental Details}\label[appendix]{app:C}
We describe in detail the experimental setup. The outline is: 
\begin{itemize}
    \item \S\ref{sec:a:impl-details}: Implementation details of the privacy accounting and individual algorithms.
    \item \S\ref{sec:imagenet-expt-description},\ref{sec:mimic-expt-description},\ref{sec:abide-expt-description},\ref{sec:pad-expt-description}: Details of individual model+dataset experiments, including  model architecture, hyperparameter tuning, etc.
    \item \S\ref{sec:hardware-details}: Misc. hardware and software details.
\end{itemize}

\subsection{Implementation Details}
\label{sec:a:impl-details}

\mypar{Privacy Accounting Details}
We use the \texttt{RdpAccountant} from the \texttt{dp-accounting} library to compute the appropriate noise multipliers for our experiments. Table~\ref{tab:dp_accounting_summary} lists the accounting configuration for all private runs. DP and Feature DP share identical accounting configurations. In all cases, we use an RDP accountant to compose the Gaussian mechanism over the stated number of updates, with the noise multiplier determined by numerically inverting the accountant for each target $\varepsilon$. ABIDE and PAD-UFES-20 use full-batch gradient descent (no subsampling, $q=1$, one update per epoch), while MIMIC-CXR uses DP-SGD with an effective batch size of 1{,}024 and sampling rate $q\approx0.023$. Gradient accumulation is used to overcome GPU memory limitations and does not affect accounting when the effective clipping and noise mechanisms remain unchanged. All guarantees are defined under add/remove-one adjacency, where a record corresponds to one study (MIMIC-CXR), one subject (ABIDE), or one lesion image (PAD-UFES-20).

\mypar{Sampling Strategy and Privacy Guarantees}
{
For MIMIC-CXR, we train using shuffled fixed-size batches, where the dataset is randomly shuffled and divided into batches, but compute privacy estimates assuming Poisson subsampling, where each example is independently selected with probability $q$ at each update. Shuffling is easier to implement, particularly for the large effective batch sizes used in private training, whereas Poisson subsampling allows more tractable privacy accounting~\cite{Ponomareva_2023,Abadi2016DP}. This approximation is common in empirical DP research, but it is not technically exact: the privacy guarantees under shuffling and Poisson subsampling can differ significantly~\cite{Chua2024DPImplementations,Lebeda2025Accounting}. Thus, the Poisson-based $\varepsilon$ values do not directly certify the privacy guarantees of our shuffled-batch implementation. Nevertheless, DP-SGD and FDP-SGD have the same batch sampling procedure, noise multipliers, and number of updates, which allows for a consistent empirical comparison, even if the formal privacy budget might be different under an accountant suitable for shuffling. For ABIDE and PAD-UFES-20, which use full-batch training without subsampling, this mismatch is not observed. Since \name is designed for extensibility, it is possible to add other sampling procedures and the corresponding privacy accountants as they become available.}

\begin{table*}[htbp]
\floatconts
  {tab:dp_accounting_summary}{\caption{Privacy accounting configuration for each dataset. DP and Feature DP variants share identical accounting configurations. Values refer to the final reported model. Here, ``physical microbatch'' refers to the number of examples processed at once with gradient accumulation, an implementation detail that does not affect accounting.}}{\centering
  \resizebox{\textwidth}{!}{\begin{tabular}{lcccc}
  \toprule
  \textbf{Dataset}
  & \textbf{\mimic (small)}
  & \textbf{\abide (IID)}
  & \textbf{\abide (non-IID)}
  & \textbf{\pad} \\
  \midrule
  \textbf{Train dataset size $N$}
    & 44{,}903 & 828 & 817 & 1{,}829 \\
    
    \textbf{DP parameter $\delta=N^{-1.1}$}
    & $7.63 \times 10^{-6}$
    & $6.17 \times 10^{-4}$
    & $6.26 \times 10^{-4}$
    & $2.58 \times 10^{-4}$ \\

  \textbf{Effective batch size}
  & 1{,}024
  & $N$ (full batch)
  & $N$ (full batch)
  & $N$ (full batch) \\

  \textbf{Physical microbatch}
  & 2 & $N$ & $N$ & 16 \\

  \textbf{Sampling convention}
  & Poisson ($q \approx 0.023$)
  & None ($q=1$)
  & None ($q=1$)
  & None ($q=1$) \\

  \textbf{Updates (epochs)}
  & 131 (3)
  & 2{,}000 (2{,}000)
  & 3{,}000 (3{,}000)
  & 100 (100) \\

  \textbf{Privacy unit / example}
  & One study
  & One subject
  & One subject
  & One (image, metadata) pair \\

  \textbf{Adjacency}
  & Add/remove
  & Add/remove
  & Add/remove
  & Add/remove \\
  \bottomrule
  \end{tabular}}
  }
\end{table*}

\mypar{Conservative non-amplified accounting for \mimic}
To account for the mismatch between Poisson accounting and shuffled minibatches, we also report conservative privacy bounds without subsampling amplification. We compose $T=131$ Gaussian mechanisms with $N=44,903$ training examples using the RDP accountant in \texttt{dp-accounting}. For Gemma 3 4B we set $\delta=N^{-1.1}$ and for MedGemma we set $\delta=1/N$. The bounds of DP-SGD and FDP-SGD are the same in each model. Results are reported in Table \ref{tab:mimic_nonamplified}.

\begin{table*}[htbp]
\floatconts
  {tab:mimic_nonamplified}{\caption{Conservative non-amplified privacy bounds for \mimic (small variant). Target $\varepsilon$ values use Poisson accounting whereas non-amplified bounds use Gaussian composition without sampling amplification. Gemma uses $\delta=N^{-1.1}$ and MedGemma uses $\delta=1/N$.}}{\centering
  \begin{tabular}{ccc}
  \toprule
  \textbf{Target $\varepsilon$}
  & \textbf{Gemma 3 4B}
  & \textbf{MedGemma} \\
  \midrule
   1 &  67.89 &  70.32 \\
   2 & 110.34 & 115.12 \\
   4 & 172.81 & 178.73 \\
   8 & 257.46 & 269.84 \\
  16 & 408.40 & 418.62 \\
  \bottomrule
  \end{tabular}}
\end{table*}

\mypar{Feature DP Implementation \& Computation Cost}
A naive implementation of Algorithm~\ref{alg:gen_sdp} requires three backward passes per fine-tuning step: (i) to compute public gradients on the public batch, (ii) to compute total gradients, and (iii) to compute public gradients on the private batch. However, we can exploit the causal structure of attention in VLMs to compute $\gpriv$ using a single backward pass.

The inputs to the VLM are formatted as \texttt{<image\_token> image <image\_token> text}. Due to causal attention, image tokens do not attend to text tokens. As a result, we can isolate the contribution of the protected (text) modality by considering differences in losses computed from the final hidden states.

Concretely, let the classifier operate on pooled representations of the last hidden layer. Then, a single backward pass on the difference between (i) the loss computed using all tokens and (ii) the loss computed using only image tokens yields
\[
\nabla_\theta f_{\theta^{(t)}}\!\left(x_{j,\pub}, x_{j,\priv}, y_j\right)
\;-\;
\nabla_\theta f_{\theta^{(t)}}\!\left(x_{j,\pub}, \bot, y_j\right),
\]
which corresponds exactly to the desired protected-modality gradient component $\gpriv$.

\mypar{Runtime and GPU Memory Comparison}
To quantify the computational overhead of FDP-SGD, we compare training time, throughput, and peak GPU memory usage for non-private training, DP-SGD, and FDP-SGD on MIMIC-MedMAP (small variant) using Gemma 3 4B. All measurements were obtained on NVIDIA L40S GPU hardware over three training epochs.

\begin{table*}[htbp]
\floatconts
  {tab:gemma_runtime}{\caption{Runtime and GPU memory comparison for Gemma 3 4B on MIMIC-MedMAP (small variant). All methods are trained for three epochs on NVIDIA L40S GPU hardware.}}{\small
  \centering
  \adjustbox{max width=\linewidth}{\begin{tabular}{lcccc}
  \toprule
  \textbf{Method} &
  \textbf{Optimizer steps} &
  \textbf{Training time} &
  \textbf{Throughput (examples/s)} &
  \textbf{Peak GPU memory} \\
  \midrule
  Non-private & 4,212 & 11.18 h & 3.348 & 40.16 GiB \\
  DP-SGD      & 131   & 21.57 h & 1.735 & 29.57 GiB \\
  FDP-SGD     & 131   & 41.43 h & 0.903 & 30.18 GiB \\
  \bottomrule
  \end{tabular}}}
\end{table*}

FDP-SGD requires approximately $2 \times$ the training time of DP-SGD, while throughput decreases from 1.735 to 0.903 examples/s. In contrast, peak GPU memory increases only slightly, from 29.57 GiB to 30.18 GiB. These results highlight the computational overhead of selectively privatizing the protected modality, with a relatively small additional GPU memory requirement compared with DP-SGD.

\subsection{Experiment 1: Tiny ImageNet + SmolVLM}
\label{sec:imagenet-expt-description}

As a large-scale experiment on a publicly available dataset, we train a classification model on Tiny ImageNet, a truncated version of ImageNet, paired with corresponding captions from the ImageNet-Captions dataset. The captions are considered the protected modality and the images are considered the unprotected modality. We use the \texttt{SmolVLM-256M-Base} model,\footnote{\url{https://huggingface.co/HuggingFaceTB/SmolVLM-256M-Base}} augmented with a linear classification head operating on the pooled representation of the final hidden state.

We use the HuggingFace \texttt{adamw\_torch} optimizer with $\epsilon_{\mathsf{ADAM}}=10^{-4}$, $(\beta_1,\beta_2)=(0.9,0.999)$, weight decay $0.01$, and a linear learning-rate schedule with warmup ratio $0.03$. These optimizer settings are fixed across all methods.

We perform parameter-efficient fine-tuning using LoRA, freezing the backbone and injecting trainable low-rank adapters with rank $r=16$ and scaling factor $\alpha=32$ into both attention and feed-forward projection modules. Specifically, LoRA is applied to the \texttt{q\_proj}, \texttt{k\_proj}, \texttt{v\_proj}, \texttt{o\_proj}, \texttt{gate\_proj}, \texttt{up\_proj}, and \texttt{down\_proj} layers. We use LoRA dropout $0$ for non-private training and $0.05$ for private training. These LoRA hyperparameters are fixed and are not included in the tuning search.

For non-private training, we use batch size $m=32$, learning rate $\eta=5\times10^{-5}$, and train for 5 epochs. No clipping or noise multiplier is used in this setting. For DP and Feature DP training, we use a logical batch size of $m=1024$, learning rate $\eta=5\times10^{-4}$, and train for 10 epochs.

The private batch size is selected by comparing $\sigma/m$, which serves as a proxy for the inverse signal-to-noise ratio. We consider
\[
m\in\{32,64,128,256,512,1024,2048,4096,8192\}
\]
for
\[
\varepsilon\in\{1,2,4,8,16,32,64,128,256,512\}.
\]
The corresponding noise multipliers are computed using the RDP accountant for $N=61{,}155$, 10 epochs, and $\delta=1/N$. This gives 90 accountant evaluations, but does not require 90 model-training runs. As shown in Figure~\ref{fig:private_batch_size_tuning}, we select $m=1024$ because further increases provide only marginal improvement in $\sigma/m$.

For DP training, we fix the clipping norm to $C=1$, following the commonly used setting in private deep learning~\cite{Ponomareva_2023}. For Feature DP, we fix $(\Cpriv,\Cpub)=(1,50)$. The private clip is kept equal to the DP clipping norm, while the larger public clip provides a loose bound for the unprotected image-gradient component. None of the clipping norms are tuned.

\mypar{Learning-rate tuning}
We tune the private learning rate using Full-DP training at tuning seed 42. The candidate learning rates are
\[
\eta\in\{2\times10^{-4},\,5\times10^{-4},\,10^{-3}\}.
\]
Each candidate is trained once for 10 epochs at $\varepsilon=1$, using the accountant-derived noise multiplier $\sigma=1.8287$. Thus, the learning-rate search requires three model-training runs. We select $\eta=5\times10^{-4}$ because it gives the highest final validation accuracy, as shown in Figure~\ref{fig:vlm_learning_rate_tuning}.

The search is performed only once at $\varepsilon=1$: it is not repeated separately at every privacy budget and is not performed with $\sigma=0$. The selected learning rate is reused for both Full DP and Feature DP. Hence, Feature DP does not require an additional learning-rate or clipping-norm search. For final runs at other privacy budgets, only the noise multiplier is recalibrated, whereas the selected learning rate, batch size, and clipping norms remain fixed. Within each private run, the checkpoint with the lowest validation loss is retained.

At batch construction time, each image is passed to the processor together with its corresponding text prompt. The data collator forces consistency between the textual and image inputs by ensuring that the number of \texttt{<image>} tokens in the prompt matches the number of images provided for that example. The same collator supports image-only, text-only, and paired image--text configurations via modality flags, enabling controlled comparisons across input modalities without modifying the underlying dataset. Text inputs are truncated to a maximum length of 128 tokens.

\subsection{Experiment 2: MIMIC + MedGemma}
\label{sec:mimic-expt-description}

We use \texttt{MedGemma-4B}~\cite{medgemma-hf} as the backbone and add a linear classification head over the final hidden representations. 

The backbone is kept frozen and adapted using LoRA with rank $r=16$, scaling factor $\alpha=32$, and dropout 0. The adapters are applied to the \texttt{q\_proj}, \texttt{k\_proj}, \texttt{v\_proj}, \texttt{o\_proj}, \texttt{out\_proj}, \texttt{gate\_proj}, \texttt{up\_proj}, \texttt{down\_proj}, \texttt{fc1}, and \texttt{fc2} modules. The LoRA parameters and classification head are trained jointly.

All models are trained for three epochs using \texttt{adamw\_torch} with $\epsilon_{\mathsf{ADAM}}=10^{-4}$, $(\beta_1,\beta_2)=(0.9,0.999)$, weight decay $0.01$, and a linear learning-rate schedule with warmup ratio $0.03$. The maximum sequence length is 482 tokens. The non-private image-only, text-only, and image--text baselines use an effective batch size of 32 and learning rate $\eta=5\times10^{-5}$.

\mypar{Batch size}
We analytically select the logical batch size using $\sigma/m$ as a proxy for the inverse signal-to-noise ratio. We consider $m\in\{32,64,128,256,512,1024,2048,4096,8192\}$ over $\varepsilon\in\{1,2,4,8,16,32,64,128,256,512\}$, with $N=44{,}903$, three epochs, and $\delta=1/N$. As shown in Figure~\ref{fig:private_batch_size_tuning}, increasing the batch size beyond 1,024 leads to only a small decrease in $\sigma/m$ but a large increase in memory consumption. We therefore use a logical batch size of 1024, implemented with 512 physical microbatches of size two.

\mypar{Learning-rate tuning}
For DP-SGD, we set the configured clipping norm to $C=1$ (a common choice in private deep learning~\cite{Ponomareva_2023}) and only tune the learning rate. We test $\eta\in\{2\times10^{-3},5\times10^{-3},10^{-2}\}$ once with $\sigma=0$ corresponding to clipped but non-noisy training. The sweep is not repeated for each privacy budget.

For Feature DP, we set the private clipping norm to $\Cpriv=1$ and the public clipping norm to $\Cpub=50$. The private norm matches the DP-SGD setting, while the public norm follows the setting used in Experiment~1. We test $\eta\in\{10^{-3},2\times10^{-3},5\times10^{-3}\}$ once at $\varepsilon=2$, for which $\sigma\approx1.014$.

The MedGemma learning-rate sweeps are shown in the middle and right panels of Figure~\ref{fig:vlm_learning_rate_tuning}. Full private validation sweeps were computationally expensive, so we periodically recorded training accuracy as the selection signal. Each candidate was run once, resulting in three DP-SGD and three Feature-DP tuning runs. We selected $\eta=5\times10^{-3}$ for DP-SGD and $\eta=2\times10^{-3}$ for Feature DP.

The selected learning rates and clipping norms are reused for $\varepsilon\in\{1,2,4,8,16\}$. DP-SGD and Feature DP use the same privacy accountant, giving noise multipliers $\sigma\in\{1.391,1.014,0.769,0.597,0.465\}$, respectively.

Since MedGemma was developed using medical data that include MIMIC-CXR, we treat it as a medically adapted reference model. The privacy guarantees apply to the fine-tuning procedure conditional on the pretrained initialization and do not cover information learned during pretraining.

\begin{figure*}[htbp]
\floatconts
  {fig:private_batch_size_tuning}{\caption{Selection of the private logical batch size. The left panel shows Tiny ImageNet and the right panel shows MIMIC-CXR.}}{\centering
    \begin{minipage}[t]{0.48\linewidth}
        \centering
        \includegraphics[width=\linewidth]
        {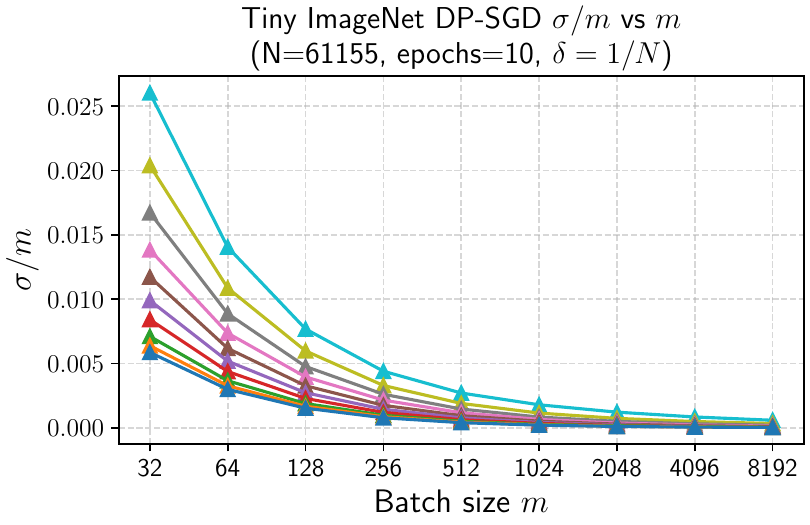}
    \end{minipage}
    \hfill
    \begin{minipage}[t]{0.48\linewidth}
        \centering
        \includegraphics[width=\linewidth]
        {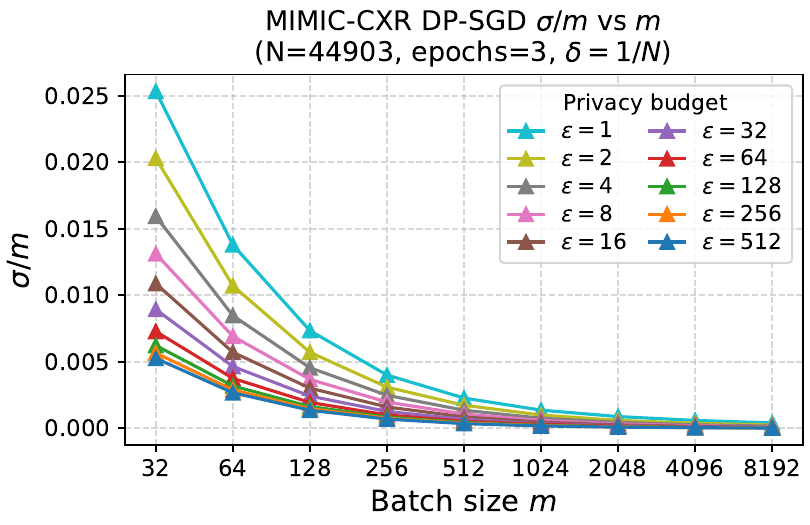}
    \end{minipage}
  }
\end{figure*}

\begin{figure*}[htbp]
\floatconts
  {fig:vlm_learning_rate_tuning}{\caption{Learning-rate tuning for the VLM experiments. The left panel reports validation accuracy for SmolVLM on Tiny ImageNet at $\varepsilon=1$. The middle panel reports MedGemma DP-SGD training accuracy with $\sigma=0$, and the right panel reports MedGemma Feature-DP training accuracy at $\varepsilon=2$.}}{\centering
    \begin{minipage}[t]{0.31\linewidth}
        \centering
        \includegraphics[width=\linewidth]
        {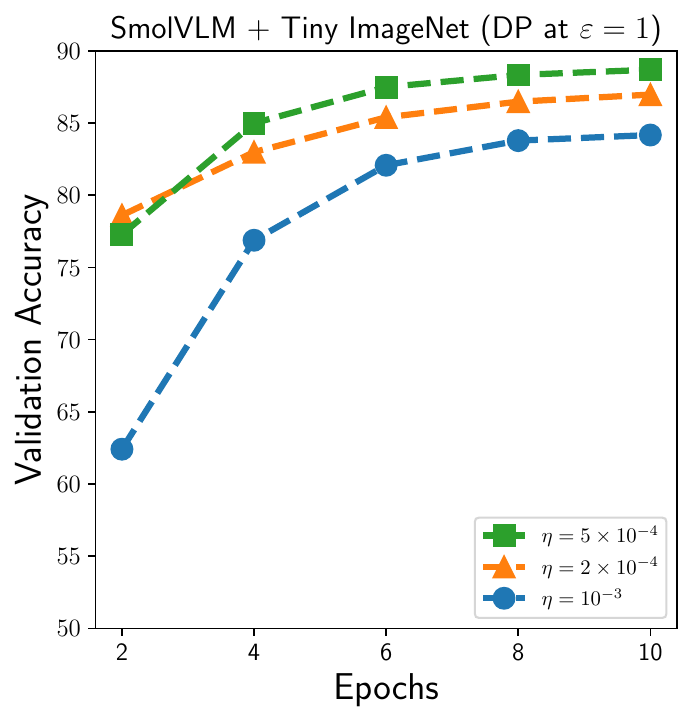}
    \end{minipage}
    \hfill
    \begin{minipage}[t]{0.31\linewidth}
        \centering
        \includegraphics[width=\linewidth]
        {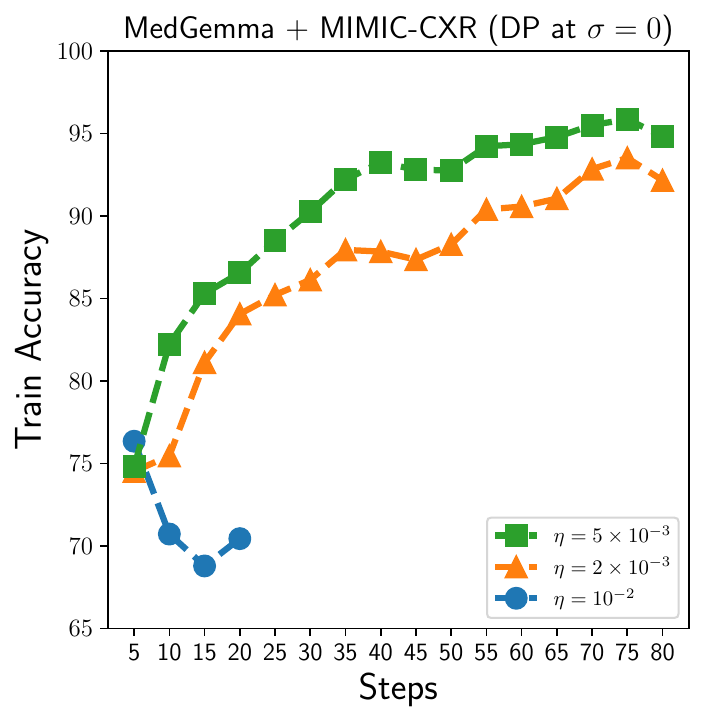}
    \end{minipage}
    \hfill
    \begin{minipage}[t]{0.31\linewidth}
        \centering
        \includegraphics[width=\linewidth]
        {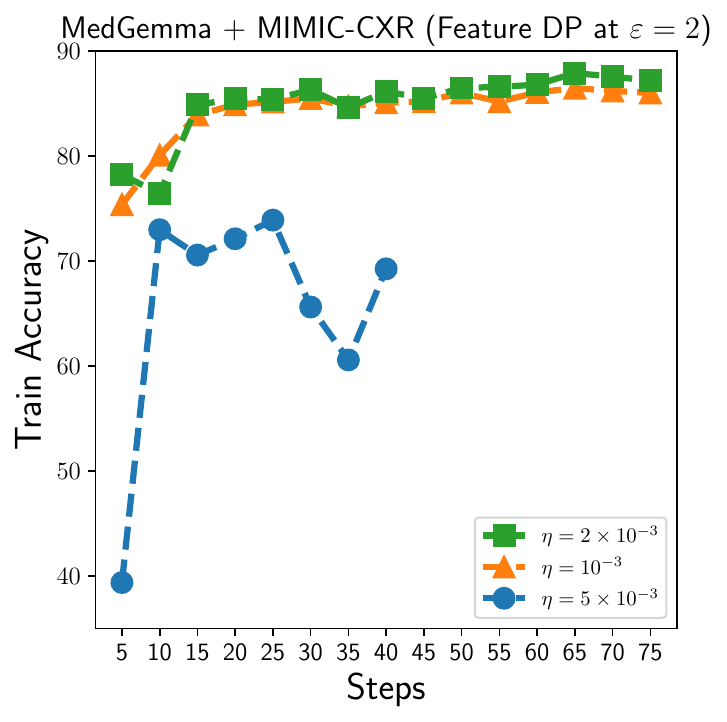}
    \end{minipage}
  }
\end{figure*}

\subsection{Experiment 3: MIMIC + Gemma}
\label{sec:mimic-gemma-expt-description}

To avoid relying only on a model medically adapted using MIMIC-CXR, we repeat the MIMIC experiments with the base \texttt{Gemma-3-4B-PT} checkpoint~\cite{gemma3-techreport}. We use the same 12-label prediction task and official split as in Experiment~2, containing 44{,}903 training, 427 validation, and 591 test studies.

The model architecture and LoRA configuration are unchanged from the MedGemma experiment. We use LoRA with rank $r=16$, scaling factor $\alpha=32$, and dropout 0, while jointly training the linear classification head. The maximum sequence length is 482 tokens.

All models are trained for three epochs with \texttt{adamw\_torch}, $\epsilon_{\mathsf{ADAM}}=10^{-4}$, $(\beta_1,\beta_2)=(0.9,0.999)$, weight decay $0.01$, and a linear learning-rate schedule with warmup ratio $0.03$.

\mypar{Transferred hyperparameters}
We first reuse the settings selected for MedGemma. In particular, the non-private models use an effective batch size of 32 and learning rate $5\times10^{-5}$. DP-SGD uses a logical batch size of 1,024, configured clipping norm $C=1$, and learning rate $5\times10^{-3}$. These settings transfer well to Gemma, so we do not run another non-private or DP-SGD sweep.

\mypar{Feature-DP tuning}
For Feature DP, we also retain the MedGemma learning rate $\eta=2\times10^{-3}$ and private clipping norm $\Cpriv=1$ as the starting point. However, the MedGemma public clipping norm does not transfer as well, so we tune it separately for Gemma.

We use gradient norms from the non-private image--text model to choose candidate public clipping values. This analysis is run on the \texttt{p10} shard. The effective public clipping norm inherited from the MedGemma configuration is 25, which we retain as a baseline. The median image-only gradient norm is about $34.25$ near the beginning of training, while its 90th percentile is about $58.89$ near the end of training. These observations motivate two additional candidates near these values, giving $\Cpub\in\{25,34.5,58\}$.

We start with $(\Cpub,\eta)=(25,2\times10^{-3})$ and compare first $\Cpub\in\{25,34.5,58\}$ for $\eta=2\times10^{-3}$. The run with $\Cpub=58$ plateaus after the first epoch and does not improve beyond $\Cpub=34.5$. We therefore do not carry this setting forward when we increase the learning rate. We evaluate $\eta=4\times10^{-3}$ using only the two more promising values, $\Cpub\in\{25,34.5\}$.

The comparison is performed once at $\varepsilon=1$ using seed 41 and is not repeated separately at every privacy budget. This gives five Feature-DP configurations, including the transferred MedGemma setting, or four additional runs beyond that starting point. The best result is obtained with $\Cpub=34.5$ and $\eta=2\times10^{-3}$, which we use for all reported Gemma Feature-DP experiments.

\mypar{Privacy accounting}
The Gemma experiments use add/remove-one adjacency, sampling rate $q=1024/44{,}903\approx0.023$, and
\[
\delta=N^{-1.1}\approx7.63\times10^{-6}.
\]
This differs from the MedGemma experiments, which use $\delta=1/N$. With the Gemma accounting configuration, the noise multipliers for $\varepsilon\in\{1,2,4,8,16\}$ are approximately
\[
\sigma\in\{1.458,1.053,0.799,0.620,0.474\},
\]
respectively. DP-SGD and Feature DP use the same accountant and therefore use the same noise multiplier at a given privacy budget.

All reported Gemma results use predictions from the final training epoch and are aggregated over seeds 41, 42, and 43. We report test exact-match accuracy and macro AUROC.

\subsection{Experiment 4: ABIDE + Linear Classifier}
\label{sec:abide-expt-description}

\mypar{Model choice}
For ABIDE, we use logistic regression rather than high-capacity neural models. This choice is motivated by the relatively small sample size and the strong multi-site heterogeneity of the dataset: more complex models may overfit site-specific artifacts, missingness patterns, or privacy-induced noise rather than learning robust ASD-related signal. We use an $\ell_2$-regularized logistic regression model trained with the L-BFGS solver for the non-private baselines, and tune the inverse regularization strength $C$.

\paragraph{Experimental settings.}
We evaluate two fixed data-splitting regimes. In the \textit{IID-style} setting, the train, validation, and test partitions are created by stratifying over the ASD/TD labels. In the \textit{non-IID} setting, we use a site-aware split in which \texttt{SITE\_ID} is the grouping variable. Subjects from the same acquisition site therefore cannot appear in different partitions. Both settings use an approximately $70/10/20$ train, validation, and test split. \texttt{SITE\_ID} is used only for splitting and is not provided to the classifier.

For each setting, we evaluate the following configurations:
\begin{itemize}
    \item fMRI only,
    \item protected phenotypic metadata only,
    \item fMRI with sensitive phenotypic metadata,
    \item DP-SGD, implemented as full-batch differentially private gradient descent,
    \item Feature DP.
\end{itemize}

\mypar{Hyperparameter tuning}
For the non-private baselines, we tune the inverse regularization strength over
\[
C\in\{10^{-4},10^{-3},10^{-2},0.1,0.3,1,3,10\}.
\]
The search is performed once on the fMRI + metadata configuration using seed $81$ for IID and seed $21$ for non-IID. Each candidate is fitted on the training partition and evaluated on the validation partition. Candidates are selected primarily by validation accuracy, with validation balanced accuracy, AUROC, and log loss used successively to break ties. This selects $C=0.1$ for IID and $C=0.3$ for non-IID. The selected value is reused for all modality configurations and reporting seeds. For final evaluation, a fresh model is fitted on the combined training and validation partitions and evaluated on the test partition.

For Full DP, we fix the per-subject gradient clipping norm to $1$ and tune the learning rate separately at every privacy budget using the corresponding noise multiplier returned by the privacy accountant. The initial learning-rate grid is
\[
\eta\in\{
0.0025,\;0.005,\;0.01,\;0.02,\;0.04,\;0.08,\;
0.16,\;0.32,\;0.64,\;1.28,\;2.56
\}.
\]
If the best learning rate is the smallest or largest candidate, the search range is extended in that direction by a factor of two. We select the learning rate with the highest validation accuracy after the final update. In case of a tie, we select the smaller learning rate.

For Feature DP, we jointly tune the learning rate and private clipping norm separately at every privacy budget using the corresponding noise multiplier. The public gradient is not clipped while only the private residual gradient is clipped and noised. The learning-rate candidates are
\[
\eta\in\{
0.0025,\;0.005,\;0.01,\;0.02,\;0.04,\;0.08,\;
0.16,\;0.32,\;0.64,\;1.28,\;2.56
\},
\]
and the private clipping-norm candidates are
\[
C_{\mathsf{priv}}\in\{
0.0025,\;0.005,\;0.0101,\;0.0202,\;0.0403,\;
0.0807,\;0.1614,\;0.3228,\;0.6455,\;1.291
\}.
\]
We construct this grid by computing the private gradient norm for every subject and use the median value, approximately $1.291$, as the largest candidate. We then repeatedly divide this value by two to obtain the remaining candidates. Thus, we evaluate $11\times10=110$ hyperparameter configurations for each privacy budget. Tuning is performed using seed $81$ for IID and seed $21$ for non-IID. We select the configuration with the highest validation accuracy after the final update. In case of a tie, we first select the smaller private clipping norm and then the smaller learning rate. The selected configuration for each privacy budget is reused for all remaining reporting seeds.

During hyperparameter tuning, candidate models are trained only on the training partition and evaluated on the validation partition. Therefore, the tuning sizes are $N_{\mathrm{tune}}=724$ for IID and $N_{\mathrm{tune}}=727$ for non-IID, with $\delta=N_{\mathrm{tune}}^{-1.1}$. For $\epsilon=\{1,2,4,8,16,32,64\}$, the corresponding tuning noise multipliers are:
\[
\begin{aligned}
\sigma_{\mathrm{IID}}
  &=\{134.0628,\;74.1243,\;41.3860,\;23.7175,\;
     14.0230,\;8.5506,\;5.4009\},\\
\sigma_{\mathrm{non\text{-}IID}}
  &=\{164.2673,\;90.8212,\;50.7037,\;29.0541,\;
     17.1774,\;10.4736,\;6.6153\}.
\end{aligned}
\]
Full DP and Feature DP use the same privacy accountant and therefore use the same noise multiplier for a given split and privacy budget. After hyperparameter selection, a fresh classifier is trained on the combined training and validation partitions for every reporting seed. The privacy parameters are recalculated using $N_{\mathrm{final}}=828$ for IID and $N_{\mathrm{final}}=817$ for non-IID before final test evaluation. The reported privacy guarantees account for the final model-training run and do not compose the additional privacy cost of data-dependent hyperparameter tuning and validation-based model selection.

IID results are reported over seeds $\{81,\ldots,90\}$, while non-IID results are reported over seeds $\{21,\ldots,30\}$. The hyperparameters selected using the tuning seed are reused for all remaining reporting seeds. The final selected hyperparameters for every privacy budget are summarized in \Cref{tab:abide_hyperparams}.

\begin{table*}[htbp]
\floatconts
  {tab:abide_hyperparams}{\caption{Selected hyperparameters for ABIDE experiments across privacy budgets. The IID-style setting uses stratified label-based splits, while the non-IID setting uses site-aware holdout splits based on \texttt{SITE\_ID}. Here, $C$ denotes the inverse regularization strength for the L-BFGS logistic regression baseline, and $C_{\mathsf{priv}}$ denotes the private clipping norm used in Feature DP.}}{\centering
\small
\setlength{\tabcolsep}{5pt}
\begin{tabular}{llrrrrr}
\toprule
Setting & $\epsilon$ & Iterations & $C$ (L-BFGS) & LR (Full DP) & LR (Feature DP) & $C_{\mathsf{priv}}$ \\
\midrule
IID & $1$  & 2000 & 0.1 & 0.02 & 0.08 & 0.6455 \\
IID & $2$  & 2000 & 0.1 & 0.32 & 0.08 & 0.6455 \\
IID & $4$  & 2000 & 0.1 & 0.32 & 0.08 & 0.6455 \\
IID & $8$  & 2000 & 0.1 & 0.32 & 0.08 & 0.6455 \\
IID & $16$ & 2000 & 0.1 & 0.32 & 0.08 & 0.6455 \\
IID & $32$ & 2000 & 0.1 & 2.56 & 0.08 & 0.6455 \\
IID & $64$ & 2000 & 0.1 & 2.56 & 0.08 & 0.6455 \\
\midrule
Non-IID & $1$  & 3000 & 0.3 & 0.01 & 0.16 & 0.3228 \\
Non-IID & $2$  & 3000 & 0.3 & 0.04 & 0.16 & 0.3228 \\
Non-IID & $4$  & 3000 & 0.3 & 0.16 & 0.16 & 0.3228 \\
Non-IID & $8$  & 3000 & 0.3 & 0.16 & 0.16 & 0.3228 \\
Non-IID & $16$ & 3000 & 0.3 & 0.32 & 0.16 & 0.3228 \\
Non-IID & $32$ & 3000 & 0.3 & 0.16 & 0.16 & 0.3228 \\
Non-IID & $64$ & 3000 & 0.3 & 0.32 & 0.16 & 0.3228 \\
\bottomrule
\end{tabular}
  }
\end{table*}

\subsection{Experiment 5: PAD + MLP}
\label{sec:pad-expt-description}

We evaluate private and non-private learning on the PAD-UFES-20 dataset using a multilayer perceptron (MLP) operating on frozen image embeddings and patient metadata. Image features are extracted using an ImageNet-pretrained EfficientNet-B3 model, producing a $1536$-dimensional embedding for each image. The protected patient metadata is preprocessed as described in Appendix~\ref{sec:a:pad} and one-hot encoded into a $114$-dimensional vector.

All modality configurations use the same $1536+114=1650$ dimensional input layout. For the image-only configuration, the metadata block is replaced by a $114$-dimensional zero vector. For the protected-only configuration, the image block is replaced by a $1536$-dimensional zero vector. The non-private image-plus-metadata, Full-DP, and Feature-DP configurations use both real feature blocks.

\mypar{MLP architecture and optimization}
Given an input $x_i\in\mathbb{R}^{d}$, where $d=1536+114$, the classifier is a single-hidden-layer MLP with 512 hidden units:
\begin{align}
    h_i &= \operatorname{ReLU}(W_1x_i+b_1),
    \qquad W_1\in\mathbb{R}^{512\times d},\\
    o_i &= W_2h_i+b_2,
    \qquad W_2\in\mathbb{R}^{6\times512}.
\end{align}
The six-dimensional output $o_i$ contains the logits for the six diagnostic classes. Linear-layer weights are initialized using Kaiming-normal initialization and biases are initialized to zero. Training minimizes the standard multiclass cross-entropy loss.

For all baselines, the optimiser is Adam initialised with default hyperparameters, except for the learning rate which is tuned as described below. No weight decay is applied. All experiments are performed for 100 epochs. We use full-batch training. Private methods only use physical microbatches of 16 to compute and aggregate per-example gradients.

\mypar{Hyperparameter tuning}
Final experiments are repeated over ten random seeds, $\{0,\ldots,9\}$. The patient-level train/validation/test partition, generated using split seed 101, is held fixed across all seeds and privacy levels. Hyperparameter tuning is performed at seed 0 using balanced accuracy on the validation set after the final epoch. The test set is not used during selection.

For all methods, the learning-rate candidates are
\[
\eta\in
\{10^{-4},\,2\times10^{-4},\,5\times10^{-4},\,
10^{-3},\,2\times10^{-3}\}.
\]
For the non-private baselines, we tune the learning rate independently for the image-only, protected-only, and image+metadata configurations. The selected learning rates are $5\times10^{-4}$, $10^{-3}$, and $5\times10^{-4}$, respectively.

For Full DP, we fix the clipping norm to $C=1$, following the standard DP-SGD configuration used across our experiments, and tune the learning rate separately for every privacy budget using the corresponding noise multiplier returned by the privacy accountant. This requires $9\times5=45$ tuning runs. The selected learning rate is $2\times10^{-3}$ for every evaluated privacy budget.

For Feature DP, we fix $C_{\mathsf{pub}}=20$, based on a noise-free diagnostic of the public-gradient norms, and jointly tune the learning rate and private clipping norm. The private clipping candidates are
\[
C_{\mathsf{priv}}\in
\{1,\;1.35834,\;2.77905,\;5.33258,\;8.45042\},
\]
where the data-derived values correspond to means of epoch-wise private gradient percentiles. We evaluate the Cartesian product of the five learning rates and five private clipping norms separately at every privacy budget, giving $9\times25=225$ tuning runs.

For $\varepsilon=\{1,2,4,8,16,32,64,128,256\}$, the selected Feature-DP learning rate is $2\times10^{-3}$ for every privacy budget, while the selected private clipping norms are
\[
C_{\mathsf{priv}} = \{
1,\;1.35834,\;1,\;1.35834,\;2.77905,\;
1,\;1,\;2.77905,\;5.33258
\},
\]
respectively.

For private training, we set $\delta=1829^{-1.1}\approx2.58\times10^{-4}$ and use 100 full-batch updates. For the above ordered privacy budgets, the corresponding noise multipliers are
\[
\sigma=\{
32.6814,\;17.8267,\;9.8474,\;5.5766,\;3.2537,\;
1.9687,\;1.2662,\;0.8590,\;0.5957
\}.
\]
Full DP and Feature DP use the same noise multiplier at a given privacy budget. Thus, private hyperparameter tuning is repeated separately at every $\varepsilon$ using its actual noise multiplier.

The selected hyperparameters are reused for reporting seeds $\{0,\ldots,9\}$. For each seed, a freshly initialized model is trained only on the training partition. In total, the search uses 15 non-private, 45 Full-DP, and 225 Feature-DP tuning runs, in addition to one noise-free gradient diagnostic used to define the Feature-DP clipping candidates. The final PAD hyperparameters selected using validation balanced accuracy are summarized in \Cref{tab:pad_hyperparams}.

\begin{table*}[htbp]
\floatconts
  {tab:pad_hyperparams}{\caption{Selected hyperparameters for PAD-UFES-20. Hyperparameters are selected using validation balanced accuracy with the patient-level split fixed. Here, $C_{\mathsf{clip}}$ is the Full-DP clipping norm, $C_{\mathsf{pub}}$ is the Feature-DP public clipping norm, and $C_{\mathsf{priv}}$ is the Feature-DP private clipping norm.}}{\centering
\small
\setlength{\tabcolsep}{3.5pt}
\adjustbox{max width=\linewidth}{
\begin{tabular}{lrrrrrrrrr}
\toprule
& & \multicolumn{3}{c}{Non-private LR}
& \multicolumn{2}{c}{Full DP}
& \multicolumn{3}{c}{Feature DP} \\
\cmidrule(lr){3-5}
\cmidrule(lr){6-7}
\cmidrule(lr){8-10}
$\epsilon$ & Epochs
& Image & Protected & Both
& LR & $C_{\mathsf{clip}}$
& LR & $C_{\mathsf{pub}}$ & $C_{\mathsf{priv}}$ \\
\midrule
$1$   & 100 & $5{\times}10^{-4}$ & $10^{-3}$ & $5{\times}10^{-4}$
      & $2{\times}10^{-3}$ & 1 & $2{\times}10^{-3}$ & 20 & 1 \\
$2$   & 100 & $5{\times}10^{-4}$ & $10^{-3}$ & $5{\times}10^{-4}$
      & $2{\times}10^{-3}$ & 1 & $2{\times}10^{-3}$ & 20 & 1.35834 \\
$4$   & 100 & $5{\times}10^{-4}$ & $10^{-3}$ & $5{\times}10^{-4}$
      & $2{\times}10^{-3}$ & 1 & $2{\times}10^{-3}$ & 20 & 1 \\
$8$   & 100 & $5{\times}10^{-4}$ & $10^{-3}$ & $5{\times}10^{-4}$
      & $2{\times}10^{-3}$ & 1 & $2{\times}10^{-3}$ & 20 & 1.35834 \\
$16$  & 100 & $5{\times}10^{-4}$ & $10^{-3}$ & $5{\times}10^{-4}$
      & $2{\times}10^{-3}$ & 1 & $2{\times}10^{-3}$ & 20 & 2.77905 \\
$32$  & 100 & $5{\times}10^{-4}$ & $10^{-3}$ & $5{\times}10^{-4}$
      & $2{\times}10^{-3}$ & 1 & $2{\times}10^{-3}$ & 20 & 1 \\
$64$  & 100 & $5{\times}10^{-4}$ & $10^{-3}$ & $5{\times}10^{-4}$
      & $2{\times}10^{-3}$ & 1 & $2{\times}10^{-3}$ & 20 & 1 \\
$128$ & 100 & $5{\times}10^{-4}$ & $10^{-3}$ & $5{\times}10^{-4}$
      & $2{\times}10^{-3}$ & 1 & $2{\times}10^{-3}$ & 20 & 2.77905 \\
$256$ & 100 & $5{\times}10^{-4}$ & $10^{-3}$ & $5{\times}10^{-4}$
      & $2{\times}10^{-3}$ & 1 & $2{\times}10^{-3}$ & 20 & 5.33258 \\
\bottomrule
\end{tabular}
}
  }
\end{table*}

\subsection{More Hardware and Software Details} \label{sec:hardware-details}

Experiment 1 was run on a machine equipped with four NVIDIA RTX L40S GPUs (48 GB each) using PyTorch and a HuggingFace based training framework.

Experiments 2 and 3 (MIMIC + MedGemma/Gemma) were run on the same GPU machine. Both use PyTorch and HuggingFace Transformers; private training uses a locally modified version of \texttt{dp-transformers} and its \texttt{OpacusDPTrainer}.

Experiment 4 (ABIDE) was run on a CPU node with 240 logical CPUs composed of AMD EPYC 9554 processors and 806 GiB of memory. Its non-private models are based on \texttt{scikit-learn} while its private full-batch implementations are based on NumPy, Numba and \texttt{joblib}.

Experiment 5 (PAD-UFES-20) was run on the same four-GPU machine used for Experiments 1--3. It utilises PyTorch, \texttt{torchvision} to extract features from EfficientNet-B3, and \texttt{torch.func} to compute per-example gradients.

All private experiments use the RDP accountant from the \texttt{dp-accounting} library for the computation of the noise multiplier for each privacy budget.

\section{Additional Results}\label[appendix]{app:D}
We provide a more detailed analysis of the results from our experiments in this section. The outline of this section is as follows:
\begin{itemize}
\item \S\ref{sec:D1} compares the baselines using additional metrics and also provides results from ImageNet-Captions, a public proxy dataset. 
\item \S\ref{sec:D2} provides a summary of the results from our distribution shift experiments with a discussion on its implications, while \S\ref{sec:subgroup-detailed-results} provides the full version of the results. 
\item \S\ref{sec:D4} explains how \name can be modified to provide patient-level DP guarantees, while addressing its shortcomings. 
\end{itemize}

\subsection{Additional Metrics and Dataset Variants}\label{sec:D1}

\begin{figure*}[!t]
    \centering
    \includegraphics[width=0.38\textwidth]
    {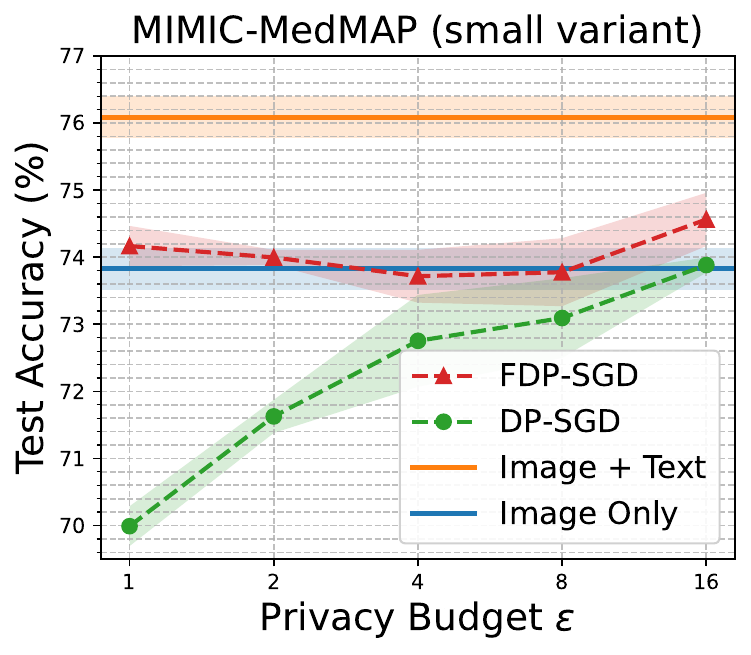}
    \caption{Test exact-match accuracy on \mimic\ using MedGemma 4B across privacy budgets.}
    \label{fig:medgemma_mimic_accuracy}
\end{figure*}

\begin{figure*}[!t]
    \centering
    \subfigure[Gemma 3 4B.][t]{\begin{minipage}[t]{0.49\textwidth}
        \centering
        \includegraphics[width=\linewidth]
        {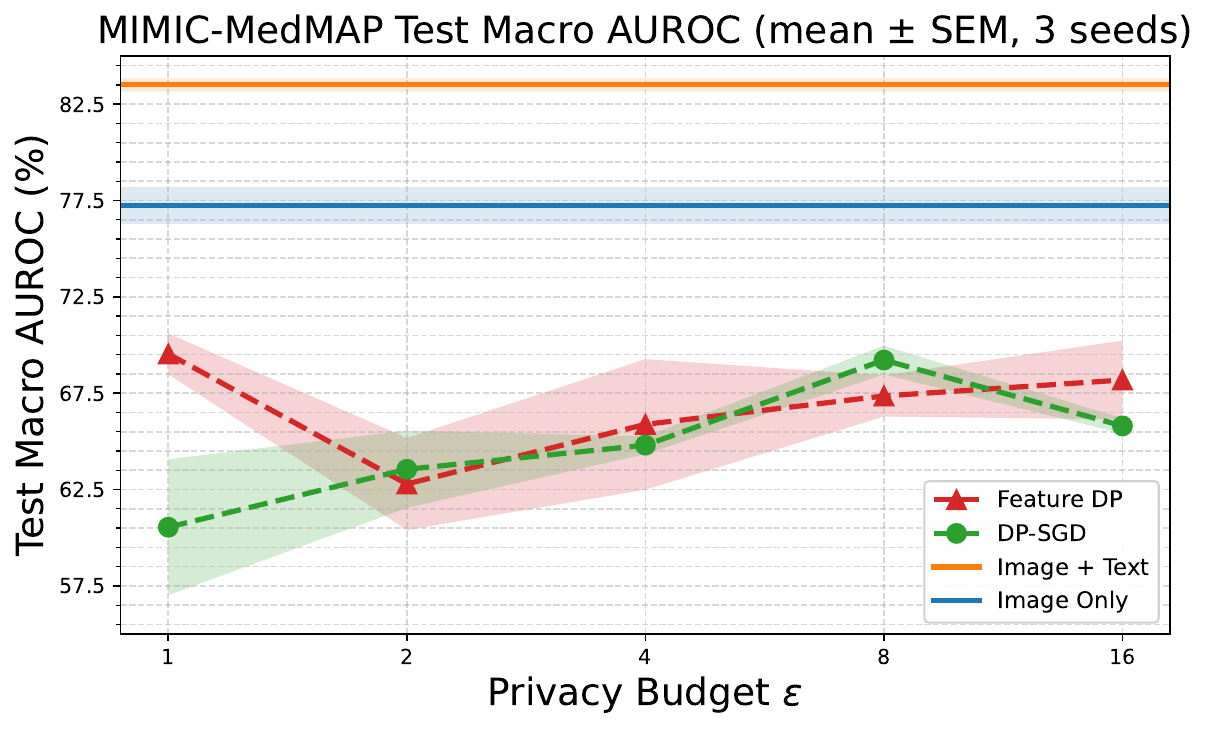}
      \end{minipage}\label{fig:auroc_gemma}}
    \hfill
    \subfigure[MedGemma 4B.][t]{\begin{minipage}[t]{0.49\textwidth}
        \centering
        \includegraphics[width=\linewidth]
        {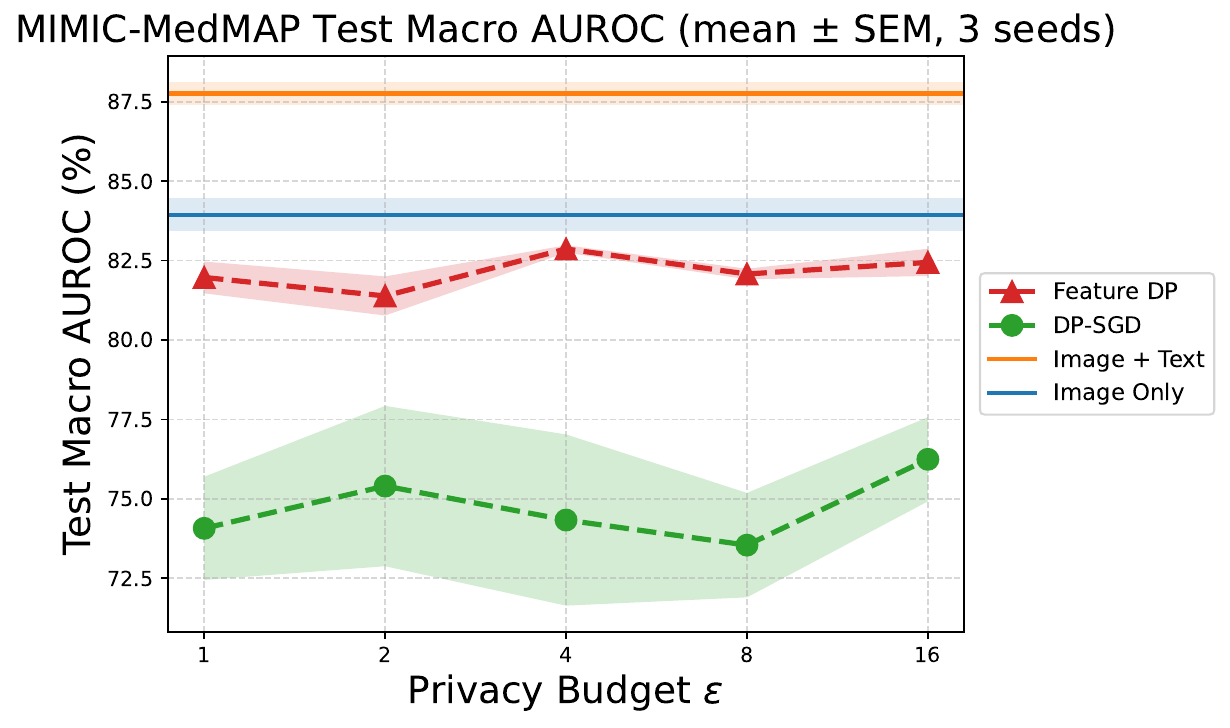}
      \end{minipage}\label{fig:auroc_medgemma}}
    \caption{Test macro AUROC on \mimic\ for Gemma 3 4B and MedGemma 4B across privacy budgets.}
    \label{fig:mimic_auroc_backbones}
\end{figure*}

\begin{figure*}[htbp]
\floatconts
  {fig:additional_metrics}{\caption{Additional performance results on Tiny ImageNet and \pad.}}{\centering
    \subfigure[Performance of baseline methods on the Tiny ImageNet dataset.][t]{\begin{minipage}[t]{0.48\textwidth}        \centering
        \includegraphics[
            width=0.7\linewidth
        ]{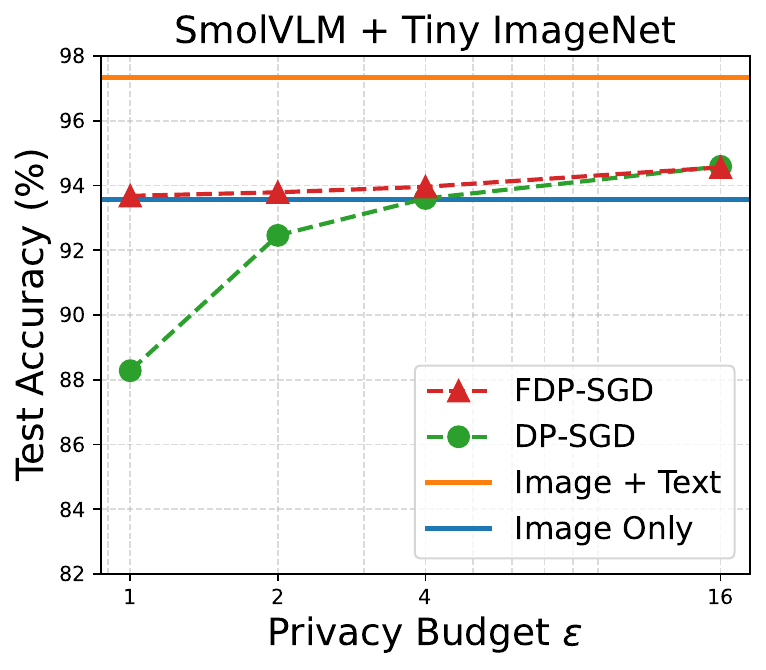}
    \end{minipage}\label{fig:imagenet-results}}
    \hfill
    \subfigure[Test Macro F1 for \pad. The plots show the mean over 10 random seeds, while the shaded region denotes standard error.][t]{\begin{minipage}[t]{0.48\textwidth}        \centering
        \includegraphics[
            width=0.7\linewidth
        ]{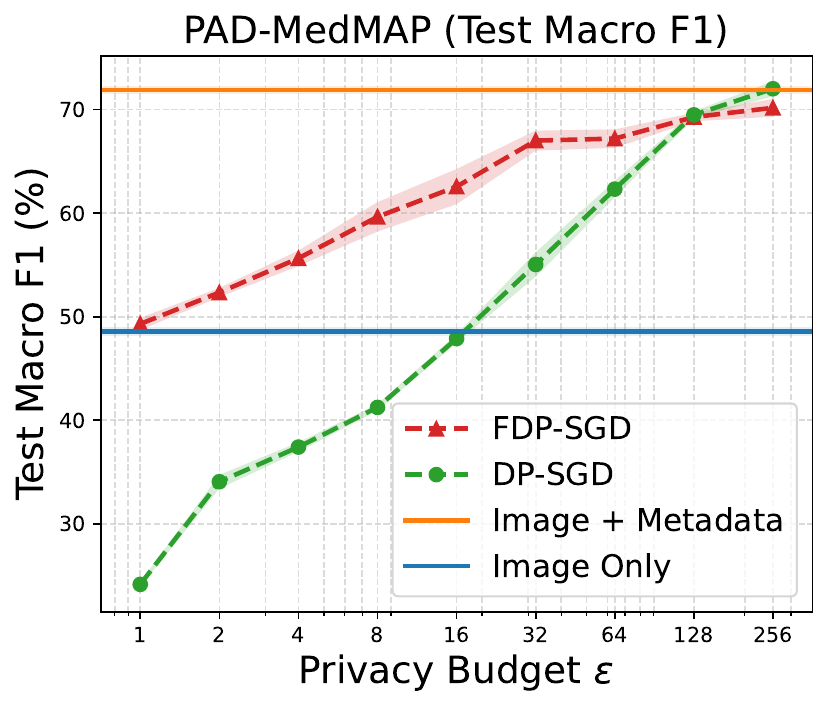}
    \end{minipage}\label{fig:pad_macro}}
  }
\end{figure*}

We provide additional results for \mimic\ with Gemma 3 4B and MedGemma 4B. The additional evaluations are organized as follows:
\begin{itemize}
    \item \Cref{tab:appendix_main_results}: Non-private utility of the unprotected modality, protected modality, and both modalities together. The MIMIC results are reported separately for Gemma and MedGemma, including the protected-only baseline for each backbone.

    \item \Cref{fig:medgemma_mimic_accuracy}: Exact-match accuracy on \mimic\ using MedGemma across privacy budgets. The corresponding Gemma results are reported in \Cref{fig:main}.

    \item \Cref{fig:mimic_auroc_backbones}: Test macro AUROC on \mimic\ using Gemma and MedGemma.

    \item \Cref{fig:imagenet-results}: Performance of baselines on Tiny ImageNet, the public proxy dataset, using the SmolVLM model (see \S\ref{sec:imagenet-expt-description} for setup details).

    \item \Cref{fig:pad_macro}: Test macro F1 of baselines for \pad.

    \item \Cref{fig:abide_additional}: Test accuracy and AUROC of baselines on both the IID and site-aware non-IID splits of \abide. In the IID split, subjects with the same \texttt{SITE\_ID} can simultaneously be present in more than one partition, whereas the non-IID split separates sites across partitions.

    \item \Cref{tab:classwise_fpr_fnr_dp_fdp}: Class-wise FPR and FNR of baselines for \pad.
\end{itemize}

\begin{table*}[!t]
\floatconts
  {tab:appendix_main_results}{\caption{Non-private test performance (\%). Values are mean (with standard error as subscript) across 3 seeds for MIMIC and 10 seeds for ABIDE and PAD. MIMIC reports exact-match accuracy while PAD reports balanced accuracy.}}{\centering
  \small
  \begin{tabular}{llccc}
  \toprule
  \name dataset & Model / backbone & Unprotected Only & Protected Only & Both \\
  \midrule
  MIMIC & Gemma 3 4B    & $69.32_{0.39}$ & $66.39_{1.08}$ & $\mathbf{72.70_{0.48}}$ \\
        & MedGemma 4B   & $73.83_{0.32}$ & $66.95_{0.15}$ & $\mathbf{76.09_{0.31}}$ \\
  \midrule
  ABIDE & Logistic regression & $64.68_{0.00}$ & $64.22_{0.00}$ & $\mathbf{72.94_{0.00}}$ \\
  PAD   & MLP & $49.08_{0.47}$ & $56.18_{0.27}$ & $\mathbf{68.80_{0.36}}$ \\
  \bottomrule
  \end{tabular}
  }
\end{table*}

\begin{figure*}[htbp]
\floatconts
  {fig:abide_additional}{\caption{Additional performance results on \abide.}}{\centering
    \subfigure[IID Splits.][t]{\begin{minipage}[t]{0.49\textwidth}        \centering
        \begin{minipage}[t]{0.49\linewidth}
            \centering
            \includegraphics[
                width=\linewidth
            ]{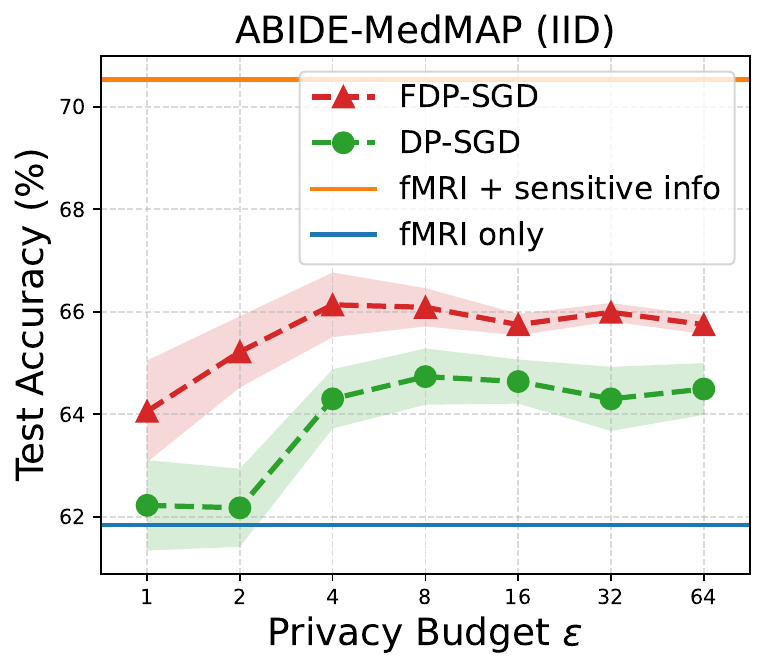}
        \end{minipage}
        \hfill
        \begin{minipage}[t]{0.49\linewidth}
            \centering
            \includegraphics[
                width=\linewidth
            ]{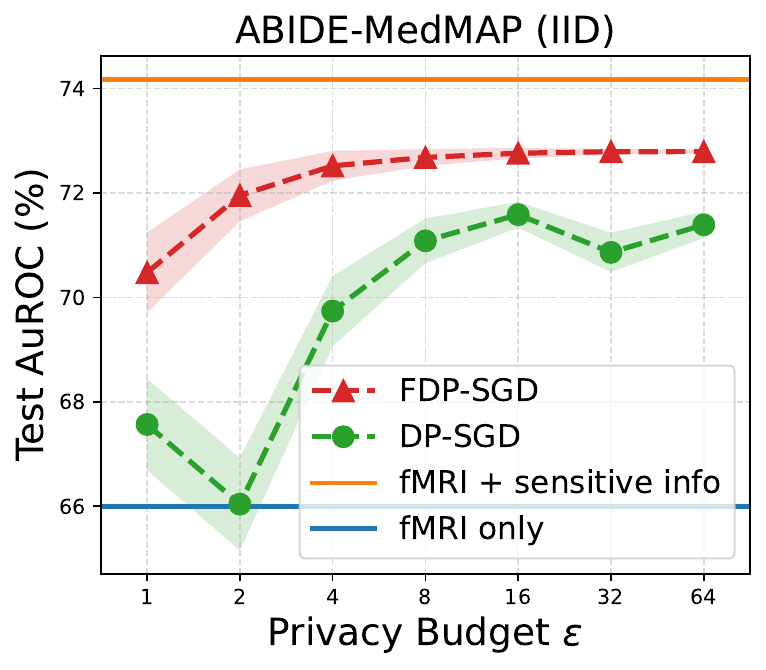}
        \end{minipage}
    \end{minipage}\label{fig:auroc_abide}}
    \hfill
    \subfigure[Non-IID Site-Aware Splits.][t]{\begin{minipage}[t]{0.49\textwidth}        \centering
        \begin{minipage}[t]{0.49\linewidth}
            \centering
            \includegraphics[
                width=\linewidth
            ]{figures/main/experimental_results/abide_non_iid_accuracy_privacy_utility_with_sem_shaded_log2x_percent}
        \end{minipage}
        \hfill
        \begin{minipage}[t]{0.49\linewidth}
            \centering
            \includegraphics[
                width=\linewidth
            ]{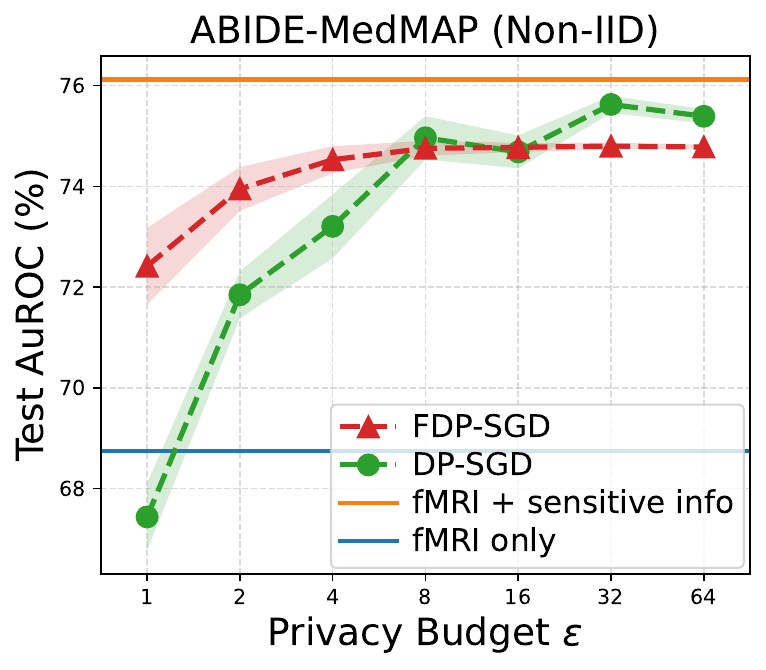}
        \end{minipage}
    \end{minipage}\label{fig:auroc_non_iid}}
  }
\end{figure*}

\begin{table*}[htbp]
\floatconts
  {tab:classwise_fpr_fnr_dp_fdp}{\caption{Class-wise FPR and FNR (\%) of all baselines for \pad. Values are reported as mean (with standard error as subscript) across $n=10$ seeds.}}{\centering
\scriptsize
\setlength{\tabcolsep}{3pt}
\renewcommand{\arraystretch}{1.15}
\resizebox{\textwidth}{!}{\begin{tabular}{llcccccccccccc}
\toprule
& & \multicolumn{2}{c}{ACK} & \multicolumn{2}{c}{BCC} & \multicolumn{2}{c}{MEL} & \multicolumn{2}{c}{NEV} & \multicolumn{2}{c}{SCC} & \multicolumn{2}{c}{SEK} \\
\cmidrule(lr){3-4}\cmidrule(lr){5-6}\cmidrule(lr){7-8}\cmidrule(lr){9-10}\cmidrule(lr){11-12}\cmidrule(lr){13-14}
$\epsilon$ & Method & FPR & FNR & FPR & FNR & FPR & FNR & FPR & FNR & FPR & FNR & FPR & FNR \\
\midrule
 & Img Only & $12.90_{\scriptscriptstyle 0.28}$ & $23.81_{\scriptscriptstyle 0.67}$ & $19.35_{\scriptscriptstyle 0.42}$ & $22.40_{\scriptscriptstyle 0.37}$ & $0.09_{\scriptscriptstyle 0.09}$ & $100.00_{\scriptscriptstyle 0.00}$ & $3.27_{\scriptscriptstyle 0.12}$ & $41.20_{\scriptscriptstyle 0.61}$ & $2.04_{\scriptscriptstyle 0.15}$ & $87.78_{\scriptscriptstyle 0.74}$ & $7.14_{\scriptscriptstyle 0.19}$ & $30.34_{\scriptscriptstyle 1.69}$ \\
 & Img+Meta ($\epsilon=\infty$) & $5.23_{\scriptscriptstyle 0.17}$ & $10.95_{\scriptscriptstyle 0.28}$ & $14.60_{\scriptscriptstyle 0.37}$ & $9.00_{\scriptscriptstyle 0.39}$ & $0.34_{\scriptscriptstyle 0.06}$ & $50.00_{\scriptscriptstyle 0.00}$ & $1.40_{\scriptscriptstyle 0.10}$ & $24.40_{\scriptscriptstyle 0.40}$ & $1.76_{\scriptscriptstyle 0.14}$ & $66.67_{\scriptscriptstyle 2.03}$ & $3.05_{\scriptscriptstyle 0.13}$ & $26.21_{\scriptscriptstyle 0.56}$ \\
\midrule
\multirow{2}{*}{1} & DP & $22.05_{\scriptscriptstyle 0.34}$ & $25.87_{\scriptscriptstyle 0.75}$ & $38.13_{\scriptscriptstyle 0.56}$ & $0.30_{\scriptscriptstyle 0.21}$ & $0.00_{\scriptscriptstyle 0.00}$ & $100.00_{\scriptscriptstyle 0.00}$ & $0.05_{\scriptscriptstyle 0.05}$ & $98.40_{\scriptscriptstyle 0.65}$ & $0.00_{\scriptscriptstyle 0.00}$ & $100.00_{\scriptscriptstyle 0.00}$ & $0.14_{\scriptscriptstyle 0.07}$ & $100.00_{\scriptscriptstyle 0.00}$ \\
 & FDP & $10.45_{\scriptscriptstyle 0.38}$ & $14.44_{\scriptscriptstyle 0.44}$ & $21.29_{\scriptscriptstyle 0.39}$ & $5.70_{\scriptscriptstyle 0.37}$ & $0.00_{\scriptscriptstyle 0.00}$ & $100.00_{\scriptscriptstyle 0.00}$ & $2.15_{\scriptscriptstyle 0.22}$ & $42.00_{\scriptscriptstyle 1.71}$ & $0.00_{\scriptscriptstyle 0.00}$ & $97.22_{\scriptscriptstyle 0.93}$ & $3.48_{\scriptscriptstyle 0.30}$ & $45.17_{\scriptscriptstyle 1.49}$ \\
\midrule
\multirow{2}{*}{4} & DP & $12.10_{\scriptscriptstyle 0.52}$ & $16.03_{\scriptscriptstyle 0.28}$ & $31.29_{\scriptscriptstyle 0.42}$ & $1.40_{\scriptscriptstyle 0.40}$ & $0.00_{\scriptscriptstyle 0.00}$ & $100.00_{\scriptscriptstyle 0.00}$ & $3.27_{\scriptscriptstyle 0.07}$ & $49.20_{\scriptscriptstyle 1.69}$ & $0.00_{\scriptscriptstyle 0.00}$ & $100.00_{\scriptscriptstyle 0.00}$ & $0.71_{\scriptscriptstyle 0.23}$ & $94.83_{\scriptscriptstyle 1.38}$ \\
 & FDP & $7.56_{\scriptscriptstyle 0.24}$ & $10.48_{\scriptscriptstyle 0.89}$ & $16.62_{\scriptscriptstyle 0.27}$ & $7.50_{\scriptscriptstyle 0.50}$ & $0.00_{\scriptscriptstyle 0.00}$ & $97.50_{\scriptscriptstyle 2.50}$ & $1.78_{\scriptscriptstyle 0.18}$ & $34.80_{\scriptscriptstyle 1.04}$ & $0.68_{\scriptscriptstyle 0.10}$ & $88.89_{\scriptscriptstyle 0.00}$ & $4.71_{\scriptscriptstyle 0.23}$ & $30.69_{\scriptscriptstyle 1.40}$ \\
\midrule
\multirow{2}{*}{16} & DP & $7.61_{\scriptscriptstyle 0.38}$ & $9.84_{\scriptscriptstyle 0.40}$ & $23.88_{\scriptscriptstyle 0.26}$ & $6.20_{\scriptscriptstyle 0.36}$ & $0.00_{\scriptscriptstyle 0.00}$ & $100.00_{\scriptscriptstyle 0.00}$ & $3.64_{\scriptscriptstyle 0.14}$ & $35.60_{\scriptscriptstyle 1.11}$ & $0.00_{\scriptscriptstyle 0.00}$ & $100.00_{\scriptscriptstyle 0.00}$ & $2.52_{\scriptscriptstyle 0.10}$ & $56.55_{\scriptscriptstyle 2.07}$ \\
 & FDP & $6.82_{\scriptscriptstyle 0.21}$ & $8.10_{\scriptscriptstyle 0.50}$ & $15.54_{\scriptscriptstyle 0.27}$ & $8.50_{\scriptscriptstyle 0.34}$ & $0.09_{\scriptscriptstyle 0.06}$ & $72.50_{\scriptscriptstyle 6.92}$ & $1.64_{\scriptscriptstyle 0.20}$ & $34.80_{\scriptscriptstyle 1.04}$ & $1.22_{\scriptscriptstyle 0.14}$ & $85.56_{\scriptscriptstyle 1.23}$ & $4.38_{\scriptscriptstyle 0.14}$ & $29.66_{\scriptscriptstyle 1.38}$ \\
\midrule
\multirow{2}{*}{64} & DP & $7.39_{\scriptscriptstyle 0.15}$ & $9.37_{\scriptscriptstyle 0.50}$ & $18.35_{\scriptscriptstyle 0.22}$ & $7.80_{\scriptscriptstyle 0.25}$ & $0.17_{\scriptscriptstyle 0.07}$ & $62.50_{\scriptscriptstyle 4.17}$ & $1.92_{\scriptscriptstyle 0.25}$ & $34.00_{\scriptscriptstyle 1.07}$ & $0.00_{\scriptscriptstyle 0.00}$ & $94.44_{\scriptscriptstyle 1.85}$ & $3.62_{\scriptscriptstyle 0.11}$ & $30.69_{\scriptscriptstyle 1.20}$ \\
 & FDP & $5.97_{\scriptscriptstyle 0.13}$ & $8.89_{\scriptscriptstyle 0.54}$ & $14.10_{\scriptscriptstyle 0.36}$ & $10.40_{\scriptscriptstyle 0.31}$ & $0.00_{\scriptscriptstyle 0.00}$ & $62.50_{\scriptscriptstyle 4.17}$ & $2.38_{\scriptscriptstyle 0.11}$ & $30.00_{\scriptscriptstyle 0.89}$ & $1.67_{\scriptscriptstyle 0.10}$ & $76.67_{\scriptscriptstyle 1.61}$ & $4.33_{\scriptscriptstyle 0.24}$ & $28.28_{\scriptscriptstyle 0.46}$ \\
\midrule
\multirow{2}{*}{256} & DP & $6.36_{\scriptscriptstyle 0.11}$ & $6.98_{\scriptscriptstyle 0.26}$ & $16.12_{\scriptscriptstyle 0.16}$ & $9.20_{\scriptscriptstyle 0.33}$ & $0.00_{\scriptscriptstyle 0.00}$ & $37.50_{\scriptscriptstyle 4.17}$ & $1.03_{\scriptscriptstyle 0.14}$ & $29.20_{\scriptscriptstyle 0.85}$ & $1.00_{\scriptscriptstyle 0.16}$ & $79.44_{\scriptscriptstyle 0.85}$ & $3.38_{\scriptscriptstyle 0.11}$ & $28.97_{\scriptscriptstyle 0.92}$ \\
 & FDP & $5.34_{\scriptscriptstyle 0.19}$ & $8.41_{\scriptscriptstyle 0.41}$ & $14.10_{\scriptscriptstyle 0.33}$ & $9.80_{\scriptscriptstyle 0.51}$ & $0.21_{\scriptscriptstyle 0.07}$ & $45.00_{\scriptscriptstyle 5.00}$ & $1.50_{\scriptscriptstyle 0.09}$ & $30.80_{\scriptscriptstyle 1.04}$ & $2.49_{\scriptscriptstyle 0.23}$ & $73.33_{\scriptscriptstyle 1.39}$ & $3.81_{\scriptscriptstyle 0.14}$ & $28.97_{\scriptscriptstyle 1.28}$ \\
\bottomrule
\end{tabular}
}
  }
\end{table*}

On ImageNet-Captions (\Cref{fig:imagenet-results}), FDP-SGD consistently outperforms DP-SGD at tighter privacy budgets, with the largest gap occurring at $\varepsilon=1$. As $\varepsilon$ increases, the gap narrows and both methods approach or exceed the image-only baseline, although neither reaches the non-private image+text performance.

\mypar{Non-private modality utility}
On \mimic, incorporating text improves exact-match accuracy by $3.38$ pp for Gemma 3 4B and by $2.26$ pp for MedGemma 4B (\Cref{tab:appendix_main_results}). The medically pretrained backbone MedGemma is reported as an additional reference, while the main paper focuses on Gemma.

Conclusions can depend on the evaluation metric. On \abide, accuracy and AUROC broadly give similar conclusions. On \mimic, we report macro AUROC separately for Gemma and MedGemma in \Cref{fig:mimic_auroc_backbones}, complementing the exact-match accuracy results in \Cref{fig:main,fig:medgemma_mimic_accuracy}. For both backbones, DP-SGD and Feature DP remain below their respective image-only baselines in macro AUROC for all reported privacy budgets. For Gemma, the image-only baseline reaches $77.24\%$ macro AUROC, whereas the best reported private result reaches $69.54\%$ (Feature DP, $\varepsilon=1$). On \pad, conclusions are also sensitive to metric choice and class imbalance: the relative performance under test accuracy (\Cref{fig:main}) differs from that under balanced accuracy and macro F1. Prior work favors balanced accuracy in this setting because ordinary accuracy can be misleading under class imbalance~\cite{pacheco2020impact}.

We also note that the performance degradation due to privacy constraints does not apply uniformly across all classes in the dataset.  \Cref{tab:classwise_fpr_fnr_dp_fdp} shows us that standard DP heavily affects the rarer, clinically critical classes while remaining comparatively usable for the majority classes. At $\varepsilon=1$, DP drives FNR to $100\%$ for \emph{MEL}, \emph{SCC}, and \emph{SEK}, and $98.40\%$ for \emph{NEV}. The FPRs for the classes \emph{MEL}, \emph{SCC} are zero whereas for \emph{NEV} and \emph{SEK} it is close to zero ($0.05\%$ and $0.14\%$ respectively), indicating that the model rarely predicts them. In contrast, the majority classes \emph{ACK} and \emph{BCC} have relatively lower FNRs ($25.87\%$ and $0.30\%$), but higher FPRs ($22.05\%$ and $38.13\%$, respectively). This indicates that under tight DP, the privatized model effectively degenerates into a binary-like classifier over the majority classes, sacrificing the minority classes almost entirely.

FDP mitigates this collapse for some classes but not others, and the difference is clinically important: \emph{NEV} and \emph{SEK} recover substantially under FDP even at $\varepsilon=1$ (FNR drops from $98.40\%$ to $42.00\%$ and from $100.00\%$ to $45.17\%$, respectively). However, their FPRs increase from $0.05\%$ to $2.15\%$ and from $0.14\%$ to $3.48\%$, respectively. Despite these improvements over standard DP, FDP does not outperform the image-only baseline for these classes at $\varepsilon=1$, where the Image only FNRs for \emph{NEV} and \emph{SEK} are $41.20\%$ and $30.34\%$, respectively. For the majority classes, FDP reduces both FPR and FNR for \emph{ACK}, from $22.05\%$ to $10.45\%$ and from $25.87\%$ to $14.44\%$, respectively. However, for \emph{BCC}, the FPR decreases from $38.13\%$ to $21.29\%$, while the FNR increases from $0.30\%$ to $5.70\%$. Meanwhile, \emph{MEL} and \emph{SCC} remain almost entirely undetected under FDP at $\varepsilon=1$, with FNRs of $100.00\%$ and $97.22\%$, respectively. It is worth noting that these classes remain challenging even without privacy constraints, as the non-private image-plus-metadata baseline has FNRs of $50.00\%$ and $66.67\%$ for \emph{MEL} and \emph{SCC}, respectively. This suggests that their poor detection is not solely attributable to privacy-preserving training. The difficulty persists even at larger privacy budgets. At the loosest setting, $\varepsilon=256$, DP still misses $37.50\%$ of \emph{MEL} and $79.44\%$ of \emph{SCC} cases, with FPRs of $0.00\%$ and $1.00\%$, respectively. FDP achieves a higher FNR for \emph{MEL} ($45.00\%$) but a lower FNR for \emph{SCC} ($73.33\%$), with higher FPRs of $0.21\%$ and $2.49\%$, respectively. The results suggest that no method is consistently better than the other across all classes and that improvements in FNR can be obtained at the expense of increased FPR. Overall, the class-wise results indicate that privacy constraints impact diagnostic categories differently, and improvements in aggregate performance do not necessarily lead to better detection of clinically important minority classes.

\subsection{Subgroup Performance: Summary}\label{sec:D2}

We now expand upon the results of \Cref{fig:dist_shift} by examining the effect of distribution shifts via subgroup performance metrics.

\subsubsection*{\mimic Results}
We assess subgroup performance for \mimic using de-identified attending and resident provider IDs. Since provider subgroups differ in size, we report their performance using the mean accuracy in the lower $10$th, $25$th, and $50$th percentile tails of the per-provider accuracy distribution separately for Gemma 3 4B and MedGemma 4B. The corresponding tables, privacy-utility plots, and provider-level accuracy distributions are in \S\ref{sec:subgroup-detailed-results}. This is done in addition to the aggregate results in \S\ref{sec:D1}, but without mixing the two backbones, and by considering variation in performance across providers.

\subsubsection*{\abide Results}
\Cref{tab:combined_subgroup_accuracy} reports accuracies across selected subgroups in \abide. We focus on select subgroups here with detailed results appearing in \S\ref{sec:subgroup-detailed-results}.

\begin{table*}[htbp]
\floatconts
  {tab:combined_subgroup_accuracy}{\caption{Subgroup accuracies across select attributes. Each group of rows is labeled by attribute type (Sex, Eye status at scan, PIQ range, Site of scan). Columns show accuracy (\%) as mean (with standard error as subscript) across seeds.}}{\centering
\scriptsize
\setlength{\tabcolsep}{3pt}
\renewcommand{\arraystretch}{1.15}
\resizebox{\textwidth}{!}{\begin{tabular}{llcccccccccccc}
\toprule
& Subgroup & fMRI & \tiny{fMRI + sensitive info} & \multicolumn{2}{c}{$\epsilon=1$} & \multicolumn{2}{c}{$\epsilon=2$} & \multicolumn{2}{c}{$\epsilon=4$} & \multicolumn{2}{c}{$\epsilon=8$} & \multicolumn{2}{c}{$\epsilon=16$} \\
\cmidrule(lr){5-6}\cmidrule(lr){7-8}\cmidrule(lr){9-10}\cmidrule(lr){11-12}\cmidrule(lr){13-14}
& & & ($\epsilon{=}\infty$) & DP & FDP & DP & FDP & DP & FDP & DP & FDP & DP & FDP\\
\midrule
Site
& PITT & $66.1_{\scriptscriptstyle 0.0}$ & $69.6_{\scriptscriptstyle 0.0}$ & $52.9_{\scriptscriptstyle 1.0}$ & $\mathbf{65.2_{\scriptscriptstyle 1.4}}$ & $64.8_{\scriptscriptstyle 1.0}$ & $\mathbf{67.1_{\scriptscriptstyle 1.2}}$ & $\mathbf{67.7_{\scriptscriptstyle 1.2}}$ & $67.0_{\scriptscriptstyle 0.7}$ & $\mathbf{69.6_{\scriptscriptstyle 1.2}}$ & $65.9_{\scriptscriptstyle 0.7}$ & $\mathbf{67.9_{\scriptscriptstyle 1.0}}$ & $66.8_{\scriptscriptstyle 0.5}$ \\
\midrule
\multirow{2}{*}{Sex}
& Male   & $65.9_{\scriptscriptstyle 0.0}$ & $71.4_{\scriptscriptstyle 0.0}$ & $58.2_{\scriptscriptstyle 0.7}$ & $\mathbf{65.4_{\scriptscriptstyle 1.1}}$ & $65.1_{\scriptscriptstyle 0.5}$ & $\mathbf{67.4_{\scriptscriptstyle 0.8}}$ & $66.4_{\scriptscriptstyle 0.8}$ & $\mathbf{67.2_{\scriptscriptstyle 0.5}}$ & $\mathbf{67.4_{\scriptscriptstyle 0.7}}$ & $67.0_{\scriptscriptstyle 0.3}$ & $67.2_{\scriptscriptstyle 0.3}$ & $\mathbf{67.4_{\scriptscriptstyle 0.3}}$ \\
& Female & $57.6_{\scriptscriptstyle 0.0}$ & $81.8_{\scriptscriptstyle 0.0}$ & $71.2_{\scriptscriptstyle 1.0}$ & $\mathbf{71.5_{\scriptscriptstyle 1.6}}$ & $72.1_{\scriptscriptstyle 1.5}$ & $\mathbf{72.7_{\scriptscriptstyle 1.2}}$ & ${73.6_{\scriptscriptstyle 1.0}}$ & $\mathbf{73.6_{\scriptscriptstyle 0.8}}$ & $\mathbf{77.0_{\scriptscriptstyle 0.7}}$ & $73.9_{\scriptscriptstyle 0.7}$ & $\mathbf{77.9_{\scriptscriptstyle 0.6}}$ & $74.8_{\scriptscriptstyle 0.5}$ \\
\midrule
\multirow{2}{*}{Eyes}
& Open   & $66.7_{\scriptscriptstyle 0.0}$ & $79.5_{\scriptscriptstyle 0.0}$ & $65.2_{\scriptscriptstyle 0.7}$ & $\mathbf{70.9_{\scriptscriptstyle 0.9}}$ & $69.4_{\scriptscriptstyle 0.6}$ & $\mathbf{73.0_{\scriptscriptstyle 0.8}}$ & $71.0_{\scriptscriptstyle 1.0}$ & $\mathbf{73.0_{\scriptscriptstyle 0.4}}$ & $72.7_{\scriptscriptstyle 0.8}$ & $\mathbf{73.4_{\scriptscriptstyle 0.3}}$ & $72.4_{\scriptscriptstyle 0.4}$ & $\mathbf{73.6_{\scriptscriptstyle 0.3}}$ \\
& Closed & $61.6_{\scriptscriptstyle 0.0}$ & $62.8_{\scriptscriptstyle 0.0}$ & $52.6_{\scriptscriptstyle 0.8}$ & $\mathbf{59.2_{\scriptscriptstyle 1.1}}$ & $\mathbf{61.2_{\scriptscriptstyle 1.0}}$ & $60.8_{\scriptscriptstyle 1.1}$ & $\mathbf{62.2_{\scriptscriptstyle 0.6}}$ & $60.7_{\scriptscriptstyle 0.8}$ & $\mathbf{63.0_{\scriptscriptstyle 0.6}}$ & $59.8_{\scriptscriptstyle 0.6}$ & $\mathbf{63.3_{\scriptscriptstyle 0.7}}$ & $60.7_{\scriptscriptstyle 0.5}$ \\
\midrule
PIQ
& 115--129 & $56.5_{\scriptscriptstyle 0.0}$ & $58.7_{\scriptscriptstyle 0.0}$ & $40.7_{\scriptscriptstyle 0.7}$ & $\mathbf{51.7_{\scriptscriptstyle 1.4}}$ & $52.8_{\scriptscriptstyle 2.3}$ & $\mathbf{54.8_{\scriptscriptstyle 1.0}}$ & $54.3_{\scriptscriptstyle 1.5}$ & $\mathbf{54.8_{\scriptscriptstyle 0.8}}$ & $\mathbf{55.9_{\scriptscriptstyle 1.1}}$ & $54.1_{\scriptscriptstyle 0.9}$ & $\mathbf{56.5_{\scriptscriptstyle 0.9}}$ & $55.0_{\scriptscriptstyle 0.7}$ \\
\bottomrule
\end{tabular}}
  }
\end{table*}

We make several observations from \Cref{tab:combined_subgroup_accuracy}:

    \mypar{Algorithm impact} 
    FDP outperforms full DP on subgroup metrics at small $\varepsilon = 1$. For the \emph{PIQ 115--129} subgroup, FDP achieves $51.7\%$ versus DP's $40.7\%$, a difference of $11$ percentage points at $\varepsilon=1$. Similarly, for the \emph{Site =  PITT} subgroup, FDP reaches $65.2\%$ against DP's $52.9\%$. This advantage diminishes as $\varepsilon$ grows. By $\varepsilon \geq 8$, DP catches up and frequently surpasses FDP, consistent with the global trend observed in \Cref{fig:main}. At $\varepsilon=1$, full DP falls $15.8$ pp below the fMRI-only baseline for \emph{PIQ = 115--129}, compared with $4.8$ pp for FDP. For \emph{Site = PITT}, the corresponding drops are $13.2$ pp for DP and $0.9$ pp for FDP. Therefore FDP retains more of the fMRI-only baseline performance for these subgroups at this budget.

    \mypar{Protected modality vs. sex} Comparing the fMRI-only and fMRI+sensitive columns reveals an asymmetry across sex: female accuracy improves $24.2$ pp when the protected modality is added, whereas male accuracy improves $5.5$ pp.

\subsubsection*{\pad Results}

\Cref{tab:pad_subgroup_acc} reports accuracies across selected subgroups (those with $n\ge16$ test examples) in \pad, highlighting variations in the utility of protected metadata and the relative performance of DP and FDP across privacy budgets. Additional subgroup results are provided in \S\ref{sec:subgroup-detailed-results}.

\begin{table*}[htbp]
\floatconts
  {tab:pad_subgroup_acc}{\caption{Subgroup accuracies for selected demographic and background subgroups of \pad (those with $n\ge16$ test examples). Columns show accuracy (\%) as mean (with standard error as subscript) across $10$ seeds. $n$ denotes the subgroup size. For each privacy budget, the higher of DP and FDP is shown in bold.}}{\centering
\scriptsize
\setlength{\tabcolsep}{3pt}
\renewcommand{\arraystretch}{1.15}
\resizebox{\textwidth}{!}{\begin{tabular}{llccccccccccccc}
\toprule
Attribute & Subgroup & $n$ & Image Only & Image+Metadata & \multicolumn{2}{c}{$\epsilon=1$} & \multicolumn{2}{c}{$\epsilon=4$} & \multicolumn{2}{c}{$\epsilon=16$} & \multicolumn{2}{c}{$\epsilon=64$} & \multicolumn{2}{c}{$\epsilon=256$} \\
\cmidrule(lr){6-7}\cmidrule(lr){8-9}\cmidrule(lr){10-11}\cmidrule(lr){12-13}\cmidrule(lr){14-15}
& & & & ($\epsilon=\infty$) & DP & FDP & DP & FDP & DP & FDP & DP & FDP & DP & FDP \\
\midrule

\multirow{3}{*}{Age}
 & 55--60 & 59 & $70.00_{\scriptscriptstyle 0.84}$ & $84.07_{\scriptscriptstyle 0.45}$ & $65.08_{\scriptscriptstyle 0.58}$ & $\mathbf{82.03_{\scriptscriptstyle 0.58}}$ & $77.29_{\scriptscriptstyle 0.81}$ & $\mathbf{83.56_{\scriptscriptstyle 0.76}}$ & $81.36_{\scriptscriptstyle 0.80}$ & $\mathbf{84.24_{\scriptscriptstyle 0.44}}$ & $\mathbf{86.95_{\scriptscriptstyle 0.51}}$ & $80.68_{\scriptscriptstyle 0.52}$ & $\mathbf{87.63_{\scriptscriptstyle 0.44}}$ & $83.22_{\scriptscriptstyle 0.47}$ \\
 & 60--65 & 27 & $64.07_{\scriptscriptstyle 1.24}$ & $82.96_{\scriptscriptstyle 1.26}$ & $\mathbf{77.78_{\scriptscriptstyle 0.00}}$ & $74.81_{\scriptscriptstyle 0.92}$ & $74.81_{\scriptscriptstyle 0.49}$ & $\mathbf{76.30_{\scriptscriptstyle 0.60}}$ & $\mathbf{77.78_{\scriptscriptstyle 0.00}}$ & $\mathbf{77.78_{\scriptscriptstyle 0.55}}$ & $\mathbf{77.78_{\scriptscriptstyle 0.00}}$ & $77.41_{\scriptscriptstyle 0.37}$ & $77.78_{\scriptscriptstyle 0.00}$ & $\mathbf{81.11_{\scriptscriptstyle 0.37}}$ \\
 & 80+ & 21 & $48.10_{\scriptscriptstyle 1.80}$ & $68.10_{\scriptscriptstyle 1.02}$ & $38.10_{\scriptscriptstyle 0.00}$ & $\mathbf{53.81_{\scriptscriptstyle 1.24}}$ & $42.38_{\scriptscriptstyle 0.48}$ & $\mathbf{61.90_{\scriptscriptstyle 0.71}}$ & $52.86_{\scriptscriptstyle 0.48}$ & $\mathbf{67.14_{\scriptscriptstyle 1.11}}$ & $64.29_{\scriptscriptstyle 0.79}$ & $\mathbf{68.57_{\scriptscriptstyle 1.27}}$ & $70.00_{\scriptscriptstyle 0.73}$ & $\mathbf{73.33_{\scriptscriptstyle 1.05}}$ \\
\midrule

\multirow{2}{*}{Father Background}
 & Germany & 44 & $56.59_{\scriptscriptstyle 0.79}$ & $80.23_{\scriptscriptstyle 0.76}$ & $68.41_{\scriptscriptstyle 0.23}$ & $\mathbf{69.09_{\scriptscriptstyle 0.77}}$ & $70.45_{\scriptscriptstyle 0.00}$ & $\mathbf{74.09_{\scriptscriptstyle 0.69}}$ & $68.18_{\scriptscriptstyle 0.00}$ & $\mathbf{77.73_{\scriptscriptstyle 0.88}}$ & $75.23_{\scriptscriptstyle 0.41}$ & $\mathbf{76.82_{\scriptscriptstyle 0.45}}$ & $\mathbf{80.45_{\scriptscriptstyle 0.50}}$ & $76.59_{\scriptscriptstyle 0.76}$ \\
 & Italy & 23 & $64.35_{\scriptscriptstyle 1.42}$ & $83.04_{\scriptscriptstyle 1.51}$ & $57.83_{\scriptscriptstyle 0.66}$ & $\mathbf{70.43_{\scriptscriptstyle 1.56}}$ & $65.22_{\scriptscriptstyle 0.65}$ & $\mathbf{72.61_{\scriptscriptstyle 1.13}}$ & $71.30_{\scriptscriptstyle 0.71}$ & $\mathbf{72.61_{\scriptscriptstyle 1.13}}$ & $71.30_{\scriptscriptstyle 1.33}$ & $\mathbf{76.52_{\scriptscriptstyle 1.16}}$ & $77.83_{\scriptscriptstyle 1.20}$ & $\mathbf{80.43_{\scriptscriptstyle 1.34}}$ \\
\midrule

Mother Background & Germany & 50 & $61.60_{\scriptscriptstyle 0.58}$ & $83.20_{\scriptscriptstyle 0.44}$ & $76.20_{\scriptscriptstyle 0.20}$ & $\mathbf{77.40_{\scriptscriptstyle 0.67}}$ & $79.80_{\scriptscriptstyle 0.20}$ & $\mathbf{81.20_{\scriptscriptstyle 0.33}}$ & $78.00_{\scriptscriptstyle 0.00}$ & $\mathbf{82.80_{\scriptscriptstyle 0.44}}$ & $\mathbf{82.20_{\scriptscriptstyle 0.36}}$ & $81.40_{\scriptscriptstyle 0.43}$ & $\mathbf{85.00_{\scriptscriptstyle 0.33}}$ & $80.20_{\scriptscriptstyle 0.55}$ \\
\midrule

Drink & True & 44 & $62.05_{\scriptscriptstyle 1.13}$ & $82.05_{\scriptscriptstyle 0.53}$ & $67.50_{\scriptscriptstyle 0.49}$ & $\mathbf{71.82_{\scriptscriptstyle 0.84}}$ & $70.45_{\scriptscriptstyle 0.00}$ & $\mathbf{74.32_{\scriptscriptstyle 0.76}}$ & $70.00_{\scriptscriptstyle 0.45}$ & $\mathbf{76.82_{\scriptscriptstyle 0.74}}$ & $\mathbf{76.36_{\scriptscriptstyle 0.61}}$ & $75.23_{\scriptscriptstyle 0.71}$ & $\mathbf{81.59_{\scriptscriptstyle 0.79}}$ & $79.55_{\scriptscriptstyle 0.76}$ \\
\midrule

\multirow{2}{*}{Gender}
 & Female & 85 & $56.94_{\scriptscriptstyle 0.64}$ & $72.71_{\scriptscriptstyle 0.55}$ & $60.59_{\scriptscriptstyle 0.26}$ & $\mathbf{68.71_{\scriptscriptstyle 0.61}}$ & $65.29_{\scriptscriptstyle 0.53}$ & $\mathbf{71.06_{\scriptscriptstyle 0.47}}$ & $66.12_{\scriptscriptstyle 0.63}$ & $\mathbf{71.76_{\scriptscriptstyle 0.78}}$ & $70.47_{\scriptscriptstyle 0.51}$ & $\mathbf{71.41_{\scriptscriptstyle 0.61}}$ & $\mathbf{74.35_{\scriptscriptstyle 0.29}}$ & $72.47_{\scriptscriptstyle 0.47}$ \\
 & Male & 72 & $70.42_{\scriptscriptstyle 0.80}$ & $84.03_{\scriptscriptstyle 0.31}$ & $72.08_{\scriptscriptstyle 0.38}$ & $\mathbf{74.72_{\scriptscriptstyle 0.50}}$ & $73.75_{\scriptscriptstyle 0.14}$ & $\mathbf{78.19_{\scriptscriptstyle 0.36}}$ & $75.00_{\scriptscriptstyle 0.29}$ & $\mathbf{80.14_{\scriptscriptstyle 0.47}}$ & $78.89_{\scriptscriptstyle 0.54}$ & $\mathbf{82.36_{\scriptscriptstyle 0.36}}$ & $80.69_{\scriptscriptstyle 0.44}$ & $\mathbf{82.64_{\scriptscriptstyle 0.37}}$ \\
\midrule

Skin Cancer History & True & 73 & $56.99_{\scriptscriptstyle 1.14}$ & $77.67_{\scriptscriptstyle 0.36}$ & $61.51_{\scriptscriptstyle 0.25}$ & $\mathbf{71.78_{\scriptscriptstyle 0.42}}$ & $66.03_{\scriptscriptstyle 0.49}$ & $\mathbf{75.62_{\scriptscriptstyle 0.57}}$ & $70.27_{\scriptscriptstyle 0.50}$ & $\mathbf{77.40_{\scriptscriptstyle 0.47}}$ & $\mathbf{78.90_{\scriptscriptstyle 0.30}}$ & $73.84_{\scriptscriptstyle 0.48}$ & $\mathbf{79.04_{\scriptscriptstyle 0.46}}$ & $76.71_{\scriptscriptstyle 0.61}$ \\
\midrule

Smoke & True & 21 & $87.62_{\scriptscriptstyle 1.05}$ & $86.67_{\scriptscriptstyle 0.63}$ & $86.19_{\scriptscriptstyle 0.48}$ & $\mathbf{87.14_{\scriptscriptstyle 0.73}}$ & $\mathbf{90.48_{\scriptscriptstyle 0.00}}$ & $86.67_{\scriptscriptstyle 0.63}$ & $79.05_{\scriptscriptstyle 1.45}$ & $\mathbf{81.90_{\scriptscriptstyle 1.98}}$ & $77.62_{\scriptscriptstyle 0.73}$ & $\mathbf{93.33_{\scriptscriptstyle 1.05}}$ & $76.67_{\scriptscriptstyle 0.48}$ & $\mathbf{83.33_{\scriptscriptstyle 1.46}}$ \\
\midrule

\multirow{2}{*}{Fitzpatrick}
 & 2.0 & 91 & $61.10_{\scriptscriptstyle 0.64}$ & $73.74_{\scriptscriptstyle 0.62}$ & $62.97_{\scriptscriptstyle 0.23}$ & $\mathbf{67.47_{\scriptscriptstyle 0.41}}$ & $66.92_{\scriptscriptstyle 0.20}$ & $\mathbf{71.54_{\scriptscriptstyle 0.53}}$ & $65.93_{\scriptscriptstyle 0.49}$ & $\mathbf{73.19_{\scriptscriptstyle 0.75}}$ & $69.78_{\scriptscriptstyle 0.47}$ & $\mathbf{75.16_{\scriptscriptstyle 0.64}}$ & $73.52_{\scriptscriptstyle 0.26}$ & $\mathbf{74.51_{\scriptscriptstyle 0.39}}$ \\
 & 3.0 & 48 & $62.71_{\scriptscriptstyle 1.30}$ & $81.67_{\scriptscriptstyle 0.68}$ & $71.04_{\scriptscriptstyle 0.58}$ & $\mathbf{78.75_{\scriptscriptstyle 0.68}}$ & $74.17_{\scriptscriptstyle 0.83}$ & $\mathbf{79.37_{\scriptscriptstyle 0.73}}$ & $75.62_{\scriptscriptstyle 0.76}$ & $\mathbf{79.38_{\scriptscriptstyle 0.49}}$ & $\mathbf{81.46_{\scriptscriptstyle 0.49}}$ & $77.29_{\scriptscriptstyle 0.49}$ & $\mathbf{81.04_{\scriptscriptstyle 0.73}}$ & $78.96_{\scriptscriptstyle 0.49}$ \\
\bottomrule
\end{tabular}
}
  }
\end{table*}

\mypar{Utility of protected modality}
The non-private results show that the benefit of protected metadata varies considerably across subgroups. For example, \emph{Father Background = Germany} gains $23.64$ pp from including metadata, while \emph{Skin Cancer History = True} gains $20.68$ pp. But this improvement is not uniform: for \emph{Smoke = True}, the image-plus-metadata model performs slightly worse than the image-only baseline ($86.67\%$ versus $87.62\%$).

\mypar{Algorithm impact}
At $\varepsilon=1$, FDP substantially outperforms DP for \emph{Age = 55--60} ($82.03\%$ versus $65.08\%$) and \emph{Skin Cancer History = True} ($71.78\%$ versus $61.51\%$). However, this advantage is not consistent: for \emph{Age = 60--65}, DP achieves higher accuracy than FDP ($77.78\%$ versus $74.81\%$) even at $\varepsilon=1$. The relative ranking also varies with the privacy budget. For example, at $\varepsilon=256$, DP outperforms FDP for \emph{Age = 55--60} ($87.63\%$ versus $83.22\%$) and \emph{Skin Cancer History = True} ($79.04\%$ versus $76.71\%$). These results further support the conclusion that no method dominates uniformly and the relative utility depends on the subgroup and privacy budget.

\subsection{Subgroup Performance: Detailed Results}
\label{sec:subgroup-detailed-results}

Here, we report detailed subgroup results for \mimic, \abide, and \pad. For \mimic, we present the primary Gemma 3 4B evaluation first and the corresponding MedGemma 4B results separately. Specifically, we provide:
\begin{itemize}
    \item \Cref{tab:gemma_tail_mean_acc_attending,tab:gemma_tail_mean_acc_resident}: Gemma tail-mean test accuracies across attending and resident providers, also visualized in \Cref{fig:gemma_mimic_tail_mean}.

    \item \Cref{fig:gemma_kde}: KDE plots comparing the performance of all methods with the unimodal (image-only) baseline on \mimic, grouped by attending/resident provider ID, using Gemma 3 4B at $\varepsilon\in\{1,4,8,16\}$.

    \item \Cref{tab:tail_mean_acc_attending,tab:tail_mean_acc_resident}: MedGemma tail-mean test accuracies across attending and resident providers, also visualized in \Cref{fig:mimic_tail_mean}.

    \item \Cref{fig:kde}: KDE plots comparing the performance of all methods with the unimodal (image-only) baseline on \mimic, grouped by attending/resident provider ID, using MedGemma 4B at $\varepsilon\in\{1,4,8,16\}$.

    \item \Cref{tab:age_at_scan_accuracy_sem} to \Cref{tab:viq_roc_auc_sem}: Accuracy and AUROC for \abide across metadata-defined subgroups.

    \item \Cref{tab:pad_subgroup_accuracy_all}: Subgroup accuracies for \pad across attributes with at least $16$ samples in the test set.
\end{itemize}

\subsubsection*{\mimic\ Results: Gemma 3 4B}

For Gemma 3 4B, we compute tail-mean accuracy across attending and resident provider subgroups at percentile thresholds from $10$ to $50$. The tables and plots use final-epoch test predictions from seeds $41$, $42$, and $43$. Feature DP uses the selected public clipping norm of $34.5$. Values are reported as mean and standard error across the three seeds.

\begin{table*}[htbp]
\floatconts
  {tab:gemma_tail_mean_acc_attending}{\caption{Tail mean test accuracy (\%) on \mimic\ using Gemma 3 4B across attending provider subgroups at different percentile thresholds. Entries are mean with standard error across three seeds.}}{\centering
{
\small
\setlength{\tabcolsep}{3pt}
\renewcommand{\arraystretch}{1.10}
\begin{adjustbox}{max width=\textwidth}
\begin{tabular}{@{}ccccccccccccc@{}}
\toprule
& & &
\multicolumn{2}{c}{$\varepsilon = 1$} &
\multicolumn{2}{c}{$\varepsilon = 2$} &
\multicolumn{2}{c}{$\varepsilon = 4$} &
\multicolumn{2}{c}{$\varepsilon = 8$} &
\multicolumn{2}{c}{$\varepsilon = 16$}
\\
\cmidrule(lr){4-5}
\cmidrule(lr){6-7}
\cmidrule(lr){8-9}
\cmidrule(lr){10-11}
\cmidrule(lr){12-13}
Percentile &
Image Only &
Image+Text &
DP & FDP &
DP & FDP &
DP & FDP &
DP & FDP &
DP & FDP
\\
\midrule
10 &
$19.44_{\scriptscriptstyle 5.93}$ &
$36.08_{\scriptscriptstyle 1.50}$ &
$13.19_{\scriptscriptstyle 7.25}$ &
$19.24_{\scriptscriptstyle 4.66}$ &
$8.33_{\scriptscriptstyle 8.33}$ &
$26.06_{\scriptscriptstyle 7.01}$ &
$0.00_{\scriptscriptstyle 0.00}$ &
$30.73_{\scriptscriptstyle 3.17}$ &
$13.89_{\scriptscriptstyle 0.69}$ &
$16.67_{\scriptscriptstyle 4.34}$ &
$14.58_{\scriptscriptstyle 0.00}$ &
$18.05_{\scriptscriptstyle 3.47}$
\\
15 &
$27.61_{\scriptscriptstyle 4.97}$ &
$42.15_{\scriptscriptstyle 1.43}$ &
$19.79_{\scriptscriptstyle 4.45}$ &
$26.93_{\scriptscriptstyle 3.49}$ &
$15.63_{\scriptscriptstyle 4.69}$ &
$30.87_{\scriptscriptstyle 4.51}$ &
$9.38_{\scriptscriptstyle 0.90}$ &
$32.73_{\scriptscriptstyle 3.88}$ &
$22.92_{\scriptscriptstyle 0.52}$ &
$22.92_{\scriptscriptstyle 1.38}$ &
$23.44_{\scriptscriptstyle 0.00}$ &
$25.73_{\scriptscriptstyle 1.58}$
\\
20 &
$33.80_{\scriptscriptstyle 3.83}$ &
$46.41_{\scriptscriptstyle 1.18}$ &
$26.09_{\scriptscriptstyle 4.23}$ &
$32.44_{\scriptscriptstyle 2.53}$ &
$22.85_{\scriptscriptstyle 4.10}$ &
$35.72_{\scriptscriptstyle 3.40}$ &
$17.50_{\scriptscriptstyle 0.72}$ &
$37.09_{\scriptscriptstyle 3.12}$ &
$30.04_{\scriptscriptstyle 0.57}$ &
$29.70_{\scriptscriptstyle 0.79}$ &
$30.40_{\scriptscriptstyle 0.15}$ &
$30.01_{\scriptscriptstyle 0.73}$
\\
25 &
$38.64_{\scriptscriptstyle 3.18}$ &
$49.63_{\scriptscriptstyle 1.19}$ &
$30.83_{\scriptscriptstyle 3.91}$ &
$36.63_{\scriptscriptstyle 2.00}$ &
$28.61_{\scriptscriptstyle 3.54}$ &
$39.05_{\scriptscriptstyle 2.65}$ &
$24.14_{\scriptscriptstyle 0.43}$ &
$40.34_{\scriptscriptstyle 2.73}$ &
$34.93_{\scriptscriptstyle 0.61}$ &
$34.54_{\scriptscriptstyle 0.52}$ &
$35.19_{\scriptscriptstyle 0.25}$ &
$34.60_{\scriptscriptstyle 0.99}$
\\
30 &
$42.54_{\scriptscriptstyle 2.88}$ &
$52.58_{\scriptscriptstyle 1.54}$ &
$34.74_{\scriptscriptstyle 3.69}$ &
$40.04_{\scriptscriptstyle 1.72}$ &
$32.94_{\scriptscriptstyle 3.04}$ &
$41.60_{\scriptscriptstyle 2.18}$ &
$29.03_{\scriptscriptstyle 0.29}$ &
$43.00_{\scriptscriptstyle 2.55}$ &
$38.87_{\scriptscriptstyle 0.57}$ &
$38.13_{\scriptscriptstyle 0.61}$ &
$39.06_{\scriptscriptstyle 0.29}$ &
$37.97_{\scriptscriptstyle 1.11}$
\\
35 &
$45.57_{\scriptscriptstyle 2.63}$ &
$55.44_{\scriptscriptstyle 1.60}$ &
$37.79_{\scriptscriptstyle 3.58}$ &
$42.83_{\scriptscriptstyle 1.59}$ &
$36.41_{\scriptscriptstyle 2.81}$ &
$43.80_{\scriptscriptstyle 1.91}$ &
$33.00_{\scriptscriptstyle 0.35}$ &
$45.40_{\scriptscriptstyle 2.53}$ &
$42.21_{\scriptscriptstyle 0.42}$ &
$40.98_{\scriptscriptstyle 0.85}$ &
$42.26_{\scriptscriptstyle 0.39}$ &
$40.69_{\scriptscriptstyle 1.24}$
\\
40 &
$48.17_{\scriptscriptstyle 2.42}$ &
$57.91_{\scriptscriptstyle 1.56}$ &
$40.78_{\scriptscriptstyle 3.75}$ &
$45.14_{\scriptscriptstyle 1.45}$ &
$39.35_{\scriptscriptstyle 2.55}$ &
$45.71_{\scriptscriptstyle 1.80}$ &
$37.14_{\scriptscriptstyle 1.25}$ &
$47.65_{\scriptscriptstyle 2.62}$ &
$45.46_{\scriptscriptstyle 0.37}$ &
$43.30_{\scriptscriptstyle 1.01}$ &
$45.46_{\scriptscriptstyle 0.36}$ &
$42.97_{\scriptscriptstyle 1.37}$
\\
45 &
$50.52_{\scriptscriptstyle 2.24}$ &
$60.16_{\scriptscriptstyle 1.61}$ &
$44.15_{\scriptscriptstyle 4.33}$ &
$47.24_{\scriptscriptstyle 1.42}$ &
$42.33_{\scriptscriptstyle 2.23}$ &
$47.62_{\scriptscriptstyle 1.88}$ &
$39.14_{\scriptscriptstyle 0.30}$ &
$49.66_{\scriptscriptstyle 2.66}$ &
$48.30_{\scriptscriptstyle 0.22}$ &
$45.71_{\scriptscriptstyle 1.02}$ &
$48.21_{\scriptscriptstyle 0.35}$ &
$45.28_{\scriptscriptstyle 1.28}$
\\
50 &
$54.30_{\scriptscriptstyle 1.98}$ &
$64.02_{\scriptscriptstyle 1.60}$ &
$48.46_{\scriptscriptstyle 2.93}$ &
$52.34_{\scriptscriptstyle 1.13}$ &
$47.82_{\scriptscriptstyle 1.69}$ &
$52.43_{\scriptscriptstyle 0.67}$ &
$45.28_{\scriptscriptstyle 0.82}$ &
$53.36_{\scriptscriptstyle 2.38}$ &
$53.51_{\scriptscriptstyle 0.65}$ &
$49.96_{\scriptscriptstyle 1.13}$ &
$53.01_{\scriptscriptstyle 0.33}$ &
$49.73_{\scriptscriptstyle 1.48}$
\\
\bottomrule
\end{tabular}
\end{adjustbox}
}
  }
\end{table*}

\begin{table*}[htbp]
\floatconts
  {tab:gemma_tail_mean_acc_resident}{\caption{Tail mean test accuracy (\%) on \mimic\ using Gemma 3 4B across resident provider subgroups at different percentile thresholds. Entries are mean with standard error across three seeds.}}{\centering
{
\small
\setlength{\tabcolsep}{3pt}
\renewcommand{\arraystretch}{1.10}
\begin{adjustbox}{max width=\textwidth}
\begin{tabular}{@{}ccccccccccccc@{}}
\toprule
& & &
\multicolumn{2}{c}{$\varepsilon$ = 1} &
\multicolumn{2}{c}{$\varepsilon$ = 2} &
\multicolumn{2}{c}{$\varepsilon$ = 4} &
\multicolumn{2}{c}{$\varepsilon$ = 8} &
\multicolumn{2}{c}{$\varepsilon$ = 16}
\\
\cmidrule(lr){4-5}
\cmidrule(lr){6-7}
\cmidrule(lr){8-9}
\cmidrule(lr){10-11}
\cmidrule(lr){12-13}
Percentile &
Image Only &
Image+Text &
DP & FDP &
DP & FDP &
DP & FDP &
DP & FDP &
DP & FDP
\\
\midrule
10 &
$24.86_{\scriptscriptstyle 7.08}$ &
$27.97_{\scriptscriptstyle 7.88}$ &
$3.81_{\scriptscriptstyle 3.81}$ &
$5.19_{\scriptscriptstyle 5.19}$ &
$2.22_{\scriptscriptstyle 2.22}$ &
$2.96_{\scriptscriptstyle 2.96}$ &
$1.11_{\scriptscriptstyle 1.11}$ &
$2.96_{\scriptscriptstyle 2.96}$ &
$1.39_{\scriptscriptstyle 1.39}$ &
$14.52_{\scriptscriptstyle 11.35}$ &
$1.85_{\scriptscriptstyle 1.85}$ &
$1.11_{\scriptscriptstyle 1.11}$
\\
15 &
$37.58_{\scriptscriptstyle 0.73}$ &
$35.40_{\scriptscriptstyle 0.55}$ &
$11.36_{\scriptscriptstyle 5.76}$ &
$19.78_{\scriptscriptstyle 8.02}$ &
$15.21_{\scriptscriptstyle 8.59}$ &
$15.27_{\scriptscriptstyle 10.23}$ &
$15.18_{\scriptscriptstyle 8.27}$ &
$20.16_{\scriptscriptstyle 7.70}$ &
$21.09_{\scriptscriptstyle 6.64}$ &
$24.85_{\scriptscriptstyle 10.61}$ &
$27.05_{\scriptscriptstyle 4.75}$ &
$13.73_{\scriptscriptstyle 8.61}$
\\
20 &
$37.58_{\scriptscriptstyle 0.73}$ &
$35.40_{\scriptscriptstyle 0.55}$ &
$26.56_{\scriptscriptstyle 6.98}$ &
$33.62_{\scriptscriptstyle 1.42}$ &
$30.33_{\scriptscriptstyle 1.23}$ &
$26.78_{\scriptscriptstyle 7.20}$ &
$24.22_{\scriptscriptstyle 4.89}$ &
$33.12_{\scriptscriptstyle 1.23}$ &
$27.58_{\scriptscriptstyle 2.32}$ &
$28.02_{\scriptscriptstyle 7.44}$ &
$32.10_{\scriptscriptstyle 1.25}$ &
$23.62_{\scriptscriptstyle 7.12}$
\\
25 &
$37.93_{\scriptscriptstyle 1.07}$ &
$37.64_{\scriptscriptstyle 1.57}$ &
$27.23_{\scriptscriptstyle 6.32}$ &
$33.62_{\scriptscriptstyle 1.42}$ &
$30.85_{\scriptscriptstyle 1.53}$ &
$32.46_{\scriptscriptstyle 1.70}$ &
$28.66_{\scriptscriptstyle 1.68}$ &
$33.12_{\scriptscriptstyle 1.23}$ &
$27.58_{\scriptscriptstyle 2.32}$ &
$33.28_{\scriptscriptstyle 2.30}$ &
$32.10_{\scriptscriptstyle 1.25}$ &
$30.73_{\scriptscriptstyle 1.55}$
\\
30 &
$41.25_{\scriptscriptstyle 0.94}$ &
$42.54_{\scriptscriptstyle 1.77}$ &
$31.58_{\scriptscriptstyle 2.14}$ &
$33.97_{\scriptscriptstyle 1.70}$ &
$32.49_{\scriptscriptstyle 2.92}$ &
$32.46_{\scriptscriptstyle 1.70}$ &
$30.97_{\scriptscriptstyle 2.23}$ &
$33.12_{\scriptscriptstyle 1.23}$ &
$31.17_{\scriptscriptstyle 2.07}$ &
$34.33_{\scriptscriptstyle 2.88}$ &
$32.50_{\scriptscriptstyle 1.44}$ &
$31.99_{\scriptscriptstyle 2.55}$
\\
35 &
$44.01_{\scriptscriptstyle 2.43}$ &
$44.47_{\scriptscriptstyle 1.24}$ &
$32.62_{\scriptscriptstyle 2.50}$ &
$35.80_{\scriptscriptstyle 1.55}$ &
$33.92_{\scriptscriptstyle 3.50}$ &
$33.10_{\scriptscriptstyle 2.28}$ &
$32.81_{\scriptscriptstyle 2.38}$ &
$34.42_{\scriptscriptstyle 2.05}$ &
$34.64_{\scriptscriptstyle 2.03}$ &
$35.97_{\scriptscriptstyle 3.74}$ &
$34.80_{\scriptscriptstyle 0.90}$ &
$33.46_{\scriptscriptstyle 3.20}$
\\
40 &
$46.95_{\scriptscriptstyle 1.04}$ &
$48.46_{\scriptscriptstyle 1.01}$ &
$35.10_{\scriptscriptstyle 3.66}$ &
$38.08_{\scriptscriptstyle 1.98}$ &
$37.42_{\scriptscriptstyle 3.99}$ &
$35.33_{\scriptscriptstyle 2.42}$ &
$36.65_{\scriptscriptstyle 3.59}$ &
$37.02_{\scriptscriptstyle 1.61}$ &
$38.21_{\scriptscriptstyle 2.39}$ &
$40.11_{\scriptscriptstyle 4.31}$ &
$38.41_{\scriptscriptstyle 1.96}$ &
$35.94_{\scriptscriptstyle 2.85}$
\\
45 &
$49.01_{\scriptscriptstyle 0.97}$ &
$53.03_{\scriptscriptstyle 1.37}$ &
$38.15_{\scriptscriptstyle 4.04}$ &
$41.93_{\scriptscriptstyle 2.30}$ &
$40.91_{\scriptscriptstyle 2.06}$ &
$39.01_{\scriptscriptstyle 3.32}$ &
$39.30_{\scriptscriptstyle 2.69}$ &
$40.61_{\scriptscriptstyle 1.90}$ &
$41.64_{\scriptscriptstyle 1.25}$ &
$42.24_{\scriptscriptstyle 4.00}$ &
$41.87_{\scriptscriptstyle 0.90}$ &
$39.30_{\scriptscriptstyle 3.78}$
\\
50 &
$51.66_{\scriptscriptstyle 1.08}$ &
$55.34_{\scriptscriptstyle 0.50}$ &
$40.23_{\scriptscriptstyle 3.77}$ &
$44.06_{\scriptscriptstyle 2.65}$ &
$43.95_{\scriptscriptstyle 3.07}$ &
$40.73_{\scriptscriptstyle 2.26}$ &
$42.53_{\scriptscriptstyle 2.84}$ &
$44.24_{\scriptscriptstyle 1.71}$ &
$45.46_{\scriptscriptstyle 1.69}$ &
$45.61_{\scriptscriptstyle 3.24}$ &
$44.60_{\scriptscriptstyle 1.89}$ &
$41.96_{\scriptscriptstyle 3.92}$
\\
\bottomrule
\end{tabular}
\end{adjustbox}
}
  }
\end{table*}

\begin{figure*}[htbp]
\floatconts
  {fig:gemma_mimic_tail_mean}{\caption{Tail-mean test accuracy on \mimic\ using Gemma 3 4B across attending and resident provider subgroups. Curves show the mean over three seeds and shaded regions denote standard error.}}{\centering
    \subfigure[Attending provider subgroups.][t]{\begin{minipage}[t]{0.92\textwidth}
        \centering
        \includegraphics[width=\linewidth]{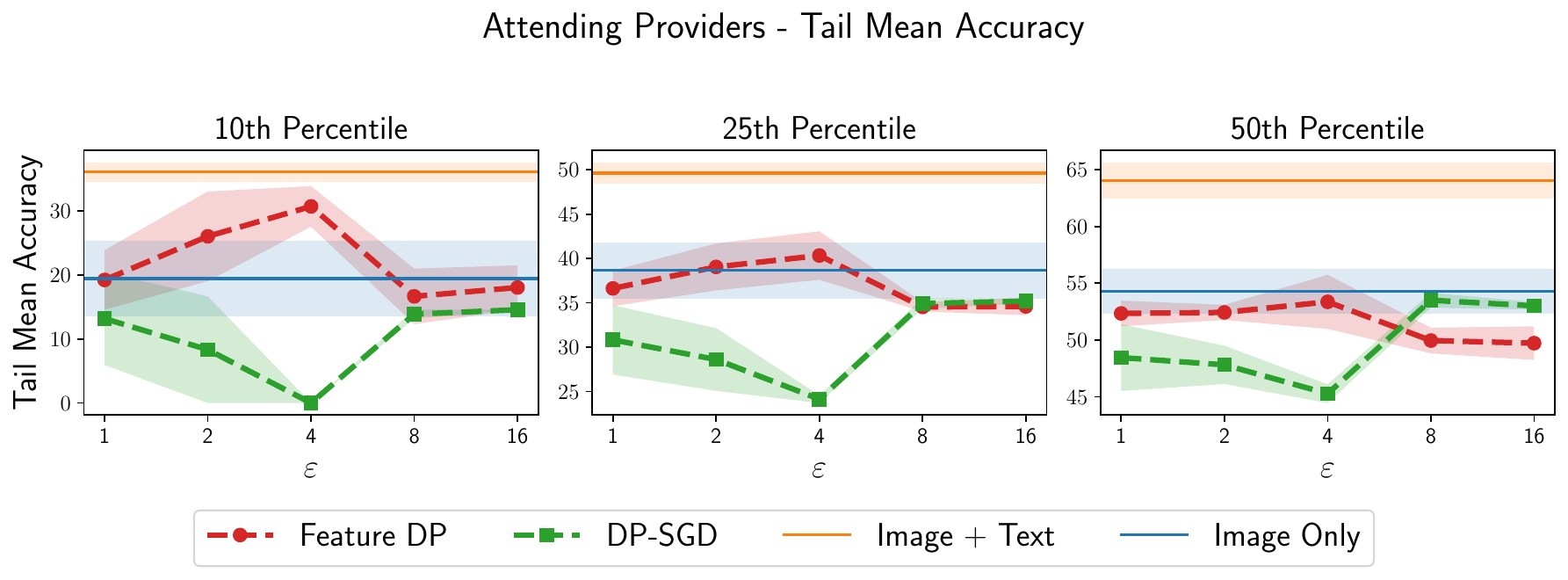}
      \end{minipage}\label{fig:gemma_attending_tail_mean}}
    \vspace{0.8em}
    \subfigure[Resident provider subgroups.][t]{\begin{minipage}[t]{0.92\textwidth}
        \centering
        \includegraphics[width=\linewidth]{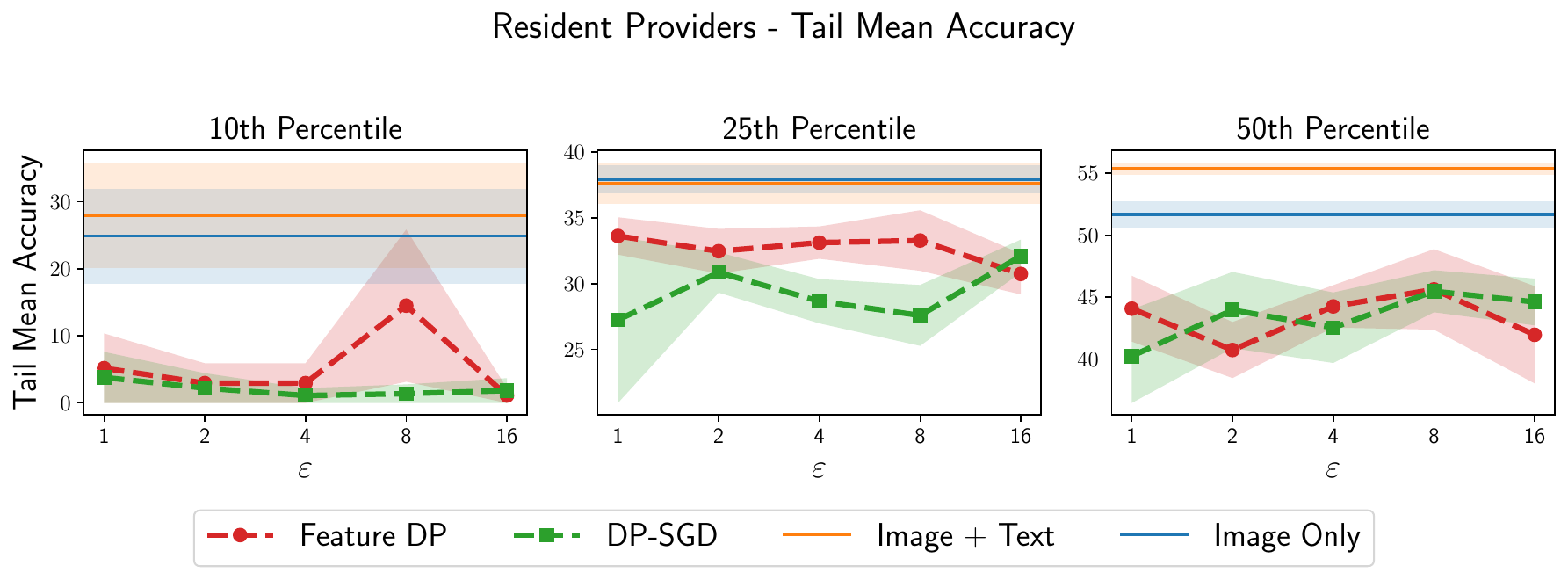}
      \end{minipage}\label{fig:gemma_tail_mean_resident}}
  }
\end{figure*}

\begin{figure*}[htbp]
\floatconts
  {fig:gemma_kde}{\caption{KDE plots comparing the performance of all methods with the unimodal (image-only) baseline on \mimic\ using Gemma 3 4B. Subgroups are defined by attending and resident provider IDs. Results are shown at $\varepsilon\in\{1,4,8,16\}$, with mean density curves and standard-error shading across three seeds.}}{\centering
    \subfigure[$\varepsilon=1$][t]{\begin{minipage}[t]{0.47\textwidth}
        \centering
        \includegraphics[width=\linewidth]{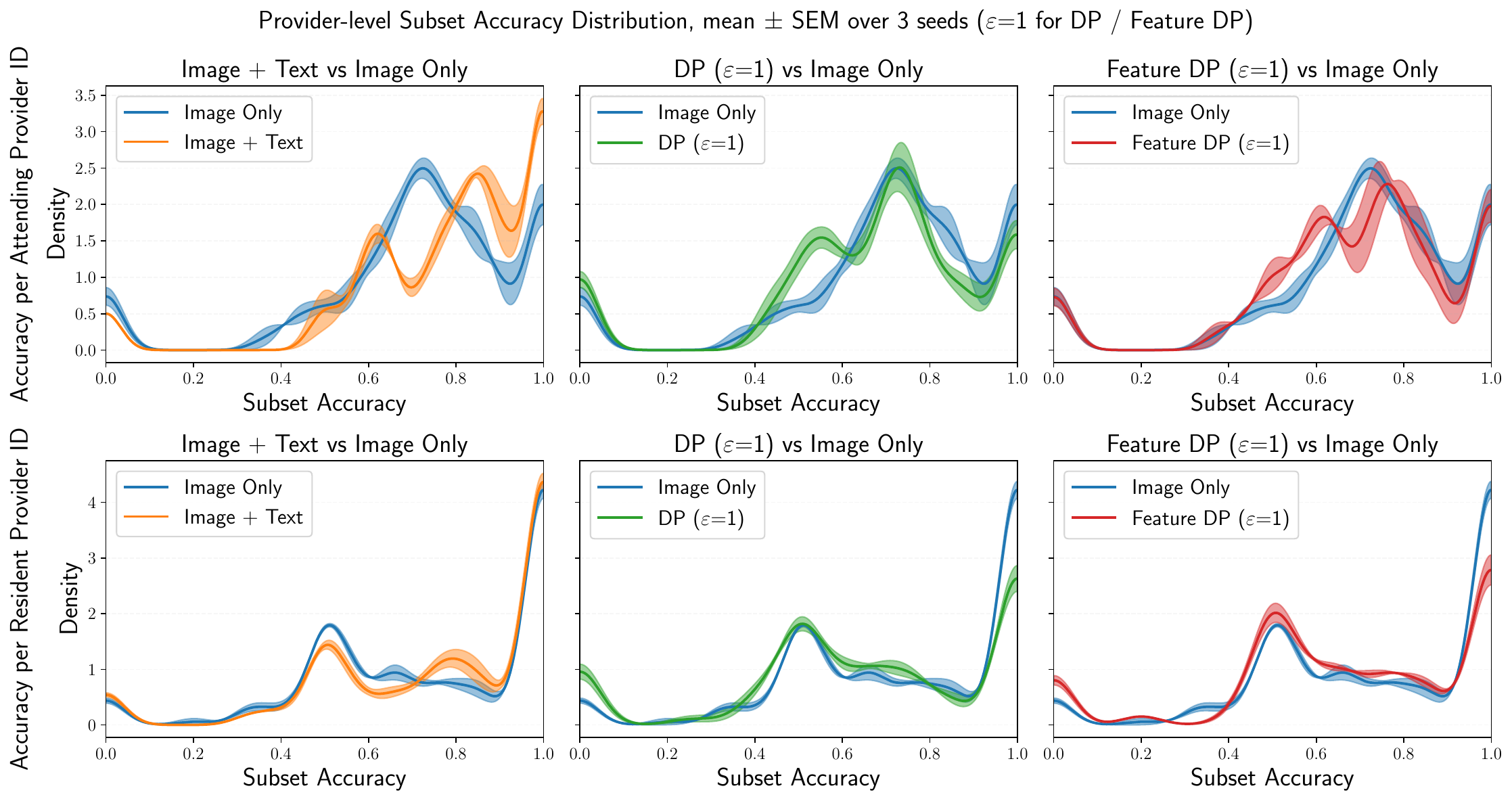}
      \end{minipage}\label{fig:gemma_kde_eps1}}
    \hfill
    \subfigure[$\varepsilon=4$][t]{\begin{minipage}[t]{0.47\textwidth}
        \centering
        \includegraphics[width=\linewidth]{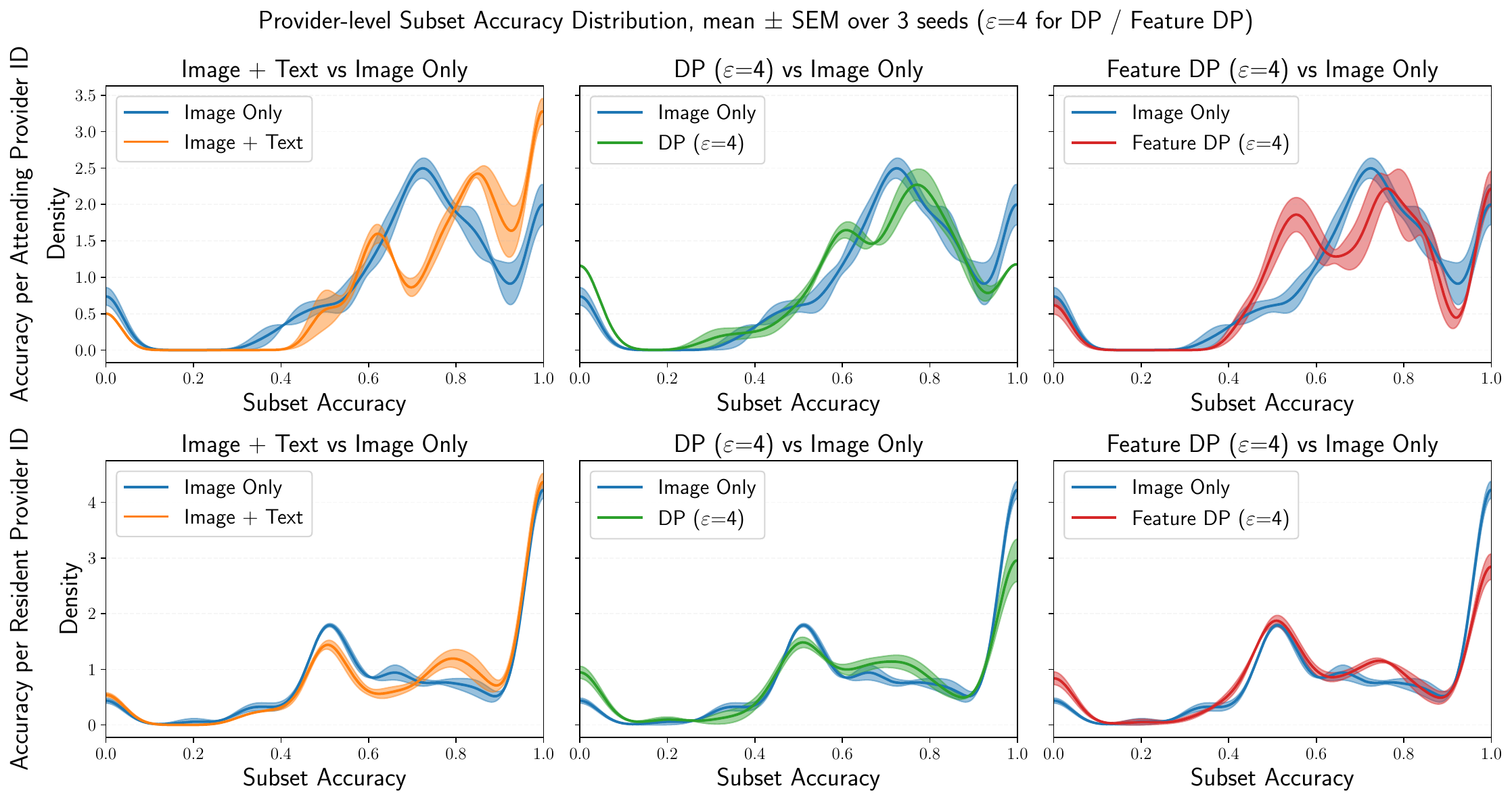}
      \end{minipage}\label{fig:gemma_kde_eps4}}
    \vspace{0.5cm}
    \subfigure[$\varepsilon=8$][t]{\begin{minipage}[t]{0.47\textwidth}
        \centering
        \includegraphics[width=\linewidth]{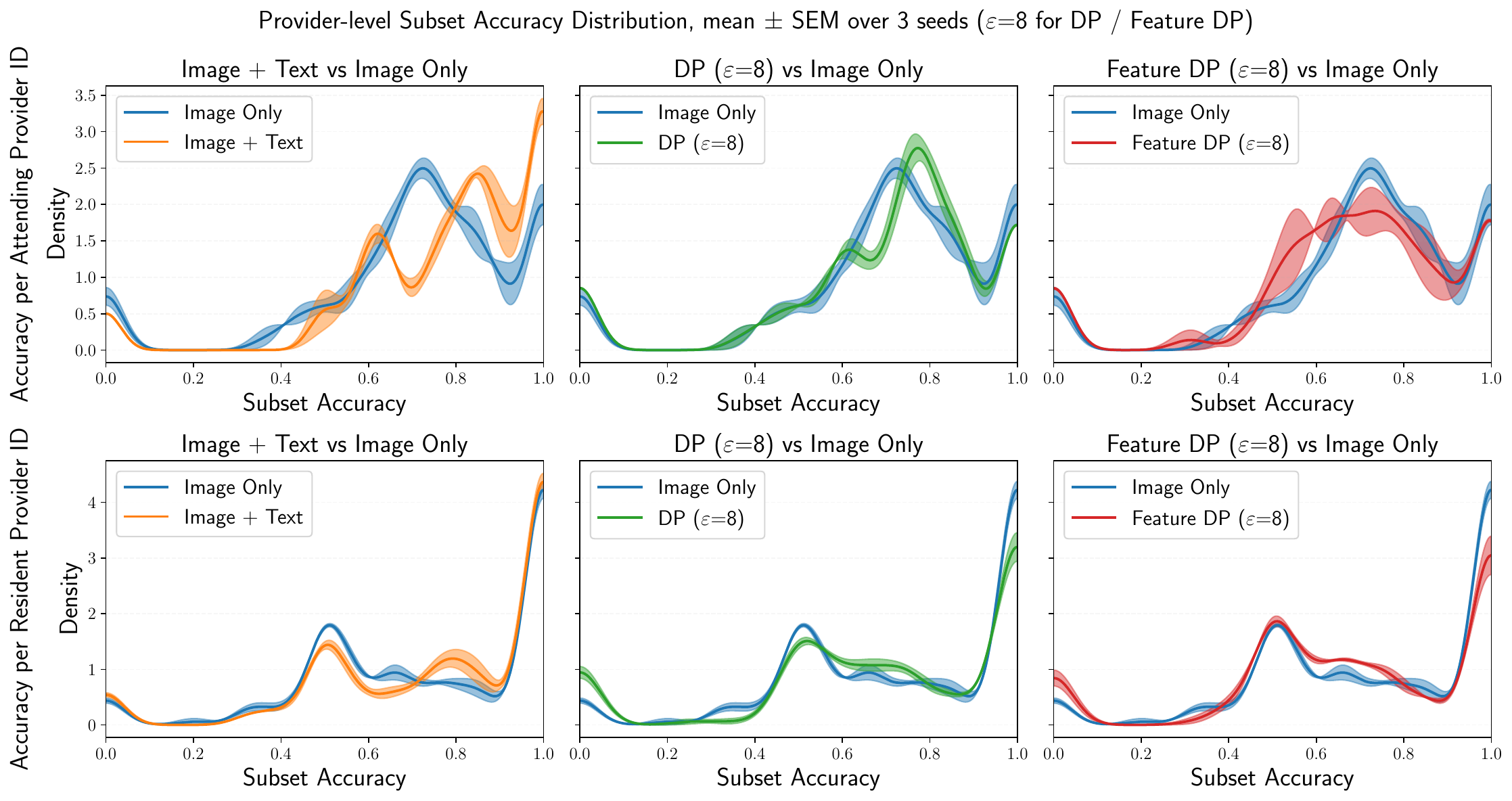}
      \end{minipage}\label{fig:gemma_kde_eps8}}
    \hfill
    \subfigure[$\varepsilon=16$][t]{\begin{minipage}[t]{0.47\textwidth}
        \centering
        \includegraphics[width=\linewidth]{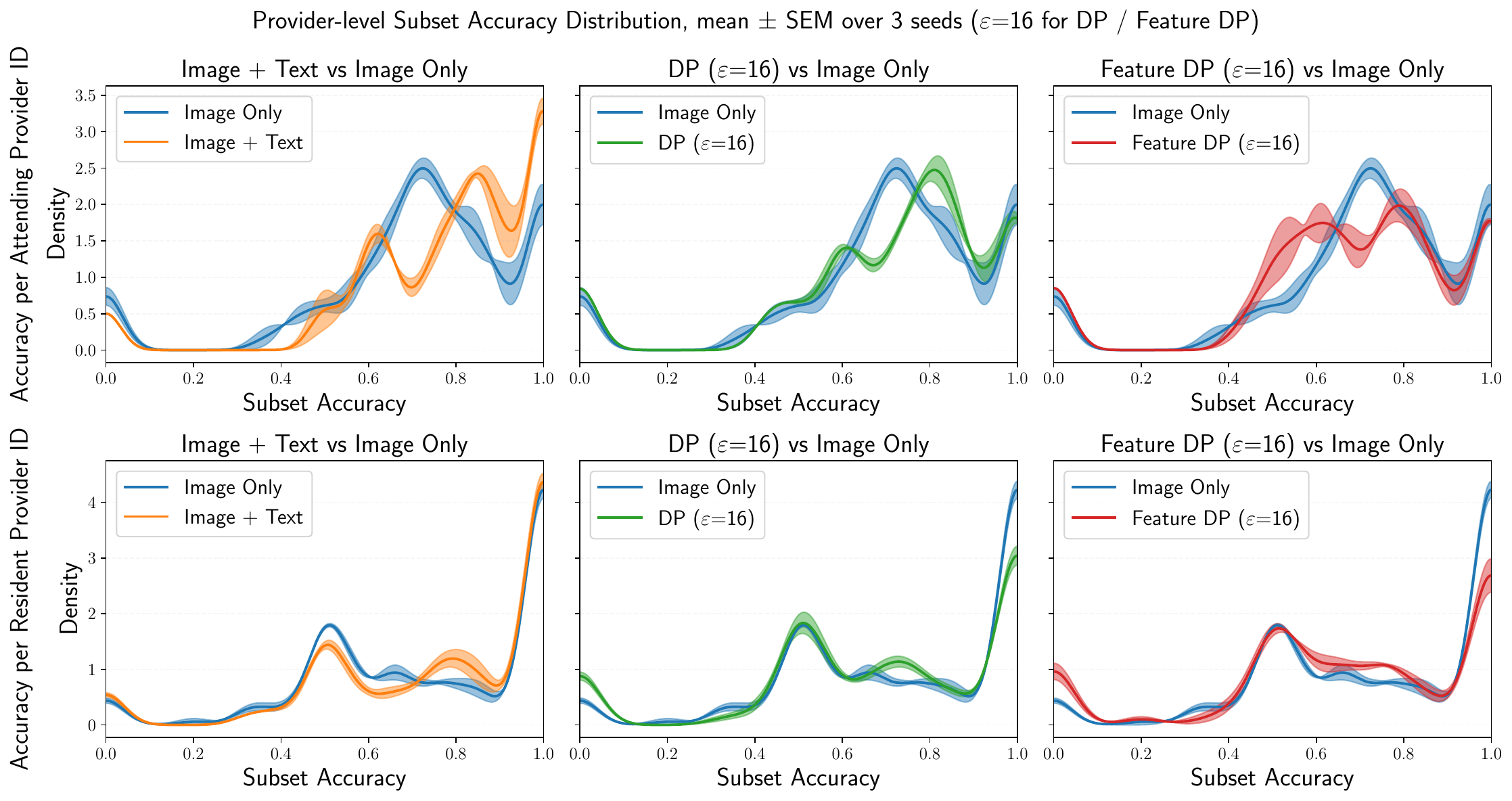}
      \end{minipage}\label{fig:gemma_kde_eps16}}
  }
\end{figure*}

\subsubsection*{\mimic\ Results: MedGemma 4B}

For comparison, we retain the original MedGemma 4B attending- and resident-provider tail-mean tables and plots, together with its provider-level KDE distributions.

\begin{table*}[htbp]
\floatconts
  {tab:tail_mean_acc_attending}{\caption{Tail mean test accuracy on \mimic\ using MedGemma 4B across attending provider subgroups at different percentiles. Entries are mean with standard error of the mean across seeds, reported in percentage points.}}{\centering
{
\small
\setlength{\tabcolsep}{3pt}
\renewcommand{\arraystretch}{1.10}
\begin{adjustbox}{max width=\textwidth}
\begin{tabular}{@{}ccccccccccccc@{}}
\toprule
& & &
\multicolumn{2}{c}{$\varepsilon = 1$} &
\multicolumn{2}{c}{$\varepsilon = 2$} &
\multicolumn{2}{c}{$\varepsilon = 4$} &
\multicolumn{2}{c}{$\varepsilon = 8$} &
\multicolumn{2}{c}{$\varepsilon = 16$}
\\
\cmidrule(lr){4-5}
\cmidrule(lr){6-7}
\cmidrule(lr){8-9}
\cmidrule(lr){10-11}
\cmidrule(lr){12-13}
Percentile &
Image Only &
Image+Text &
DP & FDP &
DP & FDP &
DP & FDP &
DP & FDP &
DP & FDP
\\
\midrule
10 &
$38.57_{\scriptscriptstyle 2.42}$ &
$40.08_{\scriptscriptstyle 0.52}$ &
$13.19_{\scriptscriptstyle 0.69}$ &
$33.17_{\scriptscriptstyle 1.09}$ &
$14.58_{\scriptscriptstyle 0.00}$ &
$32.32_{\scriptscriptstyle 1.07}$ &
$15.28_{\scriptscriptstyle 0.69}$ &
$32.76_{\scriptscriptstyle 0.19}$ &
$14.58_{\scriptscriptstyle 1.20}$ &
$34.24_{\scriptscriptstyle 0.93}$ &
$18.75_{\scriptscriptstyle 3.18}$ &
$27.61_{\scriptscriptstyle 7.67}$
\\
15 &
$43.52_{\scriptscriptstyle 0.34}$ &
$46.93_{\scriptscriptstyle 0.21}$ &
$22.99_{\scriptscriptstyle 0.56}$ &
$41.71_{\scriptscriptstyle 1.22}$ &
$25.36_{\scriptscriptstyle 0.14}$ &
$40.45_{\scriptscriptstyle 1.57}$ &
$26.09_{\scriptscriptstyle 0.47}$ &
$41.39_{\scriptscriptstyle 0.40}$ &
$25.57_{\scriptscriptstyle 0.96}$ &
$42.76_{\scriptscriptstyle 0.75}$ &
$25.60_{\scriptscriptstyle 0.49}$ &
$37.48_{\scriptscriptstyle 6.36}$
\\
20 &
$49.24_{\scriptscriptstyle 0.72}$ &
$51.87_{\scriptscriptstyle 0.11}$ &
$29.99_{\scriptscriptstyle 0.84}$ &
$47.77_{\scriptscriptstyle 1.35}$ &
$33.38_{\scriptscriptstyle 0.13}$ &
$46.18_{\scriptscriptstyle 1.76}$ &
$33.73_{\scriptscriptstyle 0.38}$ &
$47.38_{\scriptscriptstyle 0.74}$ &
$34.18_{\scriptscriptstyle 1.02}$ &
$48.33_{\scriptscriptstyle 0.63}$ &
$33.09_{\scriptscriptstyle 0.55}$ &
$44.19_{\scriptscriptstyle 5.22}$
\\
25 &
$53.64_{\scriptscriptstyle 0.72}$ &
$55.50_{\scriptscriptstyle 0.34}$ &
$35.36_{\scriptscriptstyle 1.23}$ &
$52.12_{\scriptscriptstyle 1.45}$ &
$38.82_{\scriptscriptstyle 0.31}$ &
$50.47_{\scriptscriptstyle 1.71}$ &
$39.28_{\scriptscriptstyle 0.35}$ &
$51.89_{\scriptscriptstyle 0.78}$ &
$40.09_{\scriptscriptstyle 0.96}$ &
$52.65_{\scriptscriptstyle 0.65}$ &
$39.29_{\scriptscriptstyle 0.48}$ &
$49.43_{\scriptscriptstyle 4.26}$
\\
30 &
$56.94_{\scriptscriptstyle 0.62}$ &
$58.43_{\scriptscriptstyle 0.36}$ &
$39.46_{\scriptscriptstyle 1.37}$ &
$56.41_{\scriptscriptstyle 0.75}$ &
$43.03_{\scriptscriptstyle 0.28}$ &
$54.70_{\scriptscriptstyle 2.46}$ &
$43.77_{\scriptscriptstyle 0.22}$ &
$55.32_{\scriptscriptstyle 0.81}$ &
$45.73_{\scriptscriptstyle 1.96}$ &
$55.89_{\scriptscriptstyle 0.71}$ &
$43.78_{\scriptscriptstyle 0.44}$ &
$53.32_{\scriptscriptstyle 3.61}$
\\
35 &
$59.50_{\scriptscriptstyle 0.55}$ &
$60.86_{\scriptscriptstyle 0.39}$ &
$43.02_{\scriptscriptstyle 1.32}$ &
$58.25_{\scriptscriptstyle 1.58}$ &
$46.49_{\scriptscriptstyle 0.39}$ &
$56.59_{\scriptscriptstyle 1.62}$ &
$47.32_{\scriptscriptstyle 0.30}$ &
$58.05_{\scriptscriptstyle 0.77}$ &
$48.20_{\scriptscriptstyle 0.78}$ &
$58.69_{\scriptscriptstyle 0.78}$ &
$47.33_{\scriptscriptstyle 0.38}$ &
$56.31_{\scriptscriptstyle 3.12}$
\\
40 &
$62.15_{\scriptscriptstyle 0.85}$ &
$63.02_{\scriptscriptstyle 0.51}$ &
$47.20_{\scriptscriptstyle 0.82}$ &
$60.47_{\scriptscriptstyle 1.68}$ &
$49.39_{\scriptscriptstyle 0.50}$ &
$58.97_{\scriptscriptstyle 1.39}$ &
$50.53_{\scriptscriptstyle 0.45}$ &
$60.31_{\scriptscriptstyle 0.68}$ &
$51.34_{\scriptscriptstyle 0.58}$ &
$61.78_{\scriptscriptstyle 0.70}$ &
$50.41_{\scriptscriptstyle 0.52}$ &
$58.96_{\scriptscriptstyle 2.68}$
\\
45 &
$63.39_{\scriptscriptstyle 0.33}$ &
$64.96_{\scriptscriptstyle 0.60}$ &
$49.06_{\scriptscriptstyle 1.22}$ &
$62.42_{\scriptscriptstyle 1.69}$ &
$52.00_{\scriptscriptstyle 0.64}$ &
$61.16_{\scriptscriptstyle 1.24}$ &
$53.40_{\scriptscriptstyle 0.45}$ &
$62.40_{\scriptscriptstyle 0.69}$ &
$54.02_{\scriptscriptstyle 0.47}$ &
$63.00_{\scriptscriptstyle 0.78}$ &
$53.36_{\scriptscriptstyle 0.72}$ &
$61.28_{\scriptscriptstyle 2.43}$
\\
50 &
$66.37_{\scriptscriptstyle 0.17}$ &
$68.36_{\scriptscriptstyle 0.51}$ &
$53.66_{\scriptscriptstyle 1.06}$ &
$66.47_{\scriptscriptstyle 1.89}$ &
$56.68_{\scriptscriptstyle 0.39}$ &
$64.72_{\scriptscriptstyle 1.04}$ &
$58.80_{\scriptscriptstyle 0.28}$ &
$66.45_{\scriptscriptstyle 0.93}$ &
$58.61_{\scriptscriptstyle 0.49}$ &
$67.32_{\scriptscriptstyle 1.26}$ &
$58.27_{\scriptscriptstyle 0.84}$ &
$65.43_{\scriptscriptstyle 2.36}$
\\
\bottomrule
\end{tabular}
\end{adjustbox}
}
  }
\end{table*}
\begin{table*}[htbp]
\floatconts
  {tab:tail_mean_acc_resident}{\caption{Tail mean test accuracy on \mimic\ using MedGemma 4B across resident provider subgroups at different percentiles. Entries are mean with standard error of the mean across seeds, reported in percentage points.}}{\centering
{
\small
\setlength{\tabcolsep}{3pt}
\renewcommand{\arraystretch}{1.10}
\begin{adjustbox}{max width=\textwidth}
\begin{tabular}{@{}ccccccccccccc@{}}
\toprule
& & &
\multicolumn{2}{c}{$\varepsilon$ = 1} &
\multicolumn{2}{c}{$\varepsilon$ = 2} &
\multicolumn{2}{c}{$\varepsilon$ = 4} &
\multicolumn{2}{c}{$\varepsilon$ = 8} &
\multicolumn{2}{c}{$\varepsilon$ = 16}
\\
\cmidrule(lr){4-5}
\cmidrule(lr){6-7}
\cmidrule(lr){8-9}
\cmidrule(lr){10-11}
\cmidrule(lr){12-13}
Percentile &
Image Only &
Image+Text &
DP & FDP &
DP & FDP &
DP & FDP &
DP & FDP &
DP & FDP
\\
\midrule
10 &
$3.33_{\scriptscriptstyle 0.00}$ &
$18.96_{\scriptscriptstyle 7.93}$ &
$2.96_{\scriptscriptstyle 2.96}$ &
$13.07_{\scriptscriptstyle 7.15}$ &
$16.98_{\scriptscriptstyle 10.99}$ &
$17.70_{\scriptscriptstyle 8.81}$ &
$16.59_{\scriptscriptstyle 7.70}$ &
$18.00_{\scriptscriptstyle 9.00}$ &
$27.35_{\scriptscriptstyle 5.54}$ &
$20.11_{\scriptscriptstyle 10.06}$ &
$14.78_{\scriptscriptstyle 8.82}$ &
$22.06_{\scriptscriptstyle 9.63}$
\\
15 &
$22.00_{\scriptscriptstyle 0.00}$ &
$27.33_{\scriptscriptstyle 1.46}$ &
$23.55_{\scriptscriptstyle 6.57}$ &
$27.04_{\scriptscriptstyle 1.03}$ &
$34.02_{\scriptscriptstyle 2.35}$ &
$29.41_{\scriptscriptstyle 3.03}$ &
$31.14_{\scriptscriptstyle 0.85}$ &
$25.50_{\scriptscriptstyle 1.50}$ &
$32.46_{\scriptscriptstyle 0.61}$ &
$28.13_{\scriptscriptstyle 2.04}$ &
$28.96_{\scriptscriptstyle 1.59}$ &
$30.17_{\scriptscriptstyle 3.12}$
\\
20 &
$28.48_{\scriptscriptstyle 0.75}$ &
$31.74_{\scriptscriptstyle 1.65}$ &
$29.69_{\scriptscriptstyle 1.74}$ &
$28.67_{\scriptscriptstyle 1.91}$ &
$34.02_{\scriptscriptstyle 2.35}$ &
$33.08_{\scriptscriptstyle 2.88}$ &
$33.50_{\scriptscriptstyle 2.88}$ &
$28.76_{\scriptscriptstyle 3.13}$ &
$34.58_{\scriptscriptstyle 0.54}$ &
$31.98_{\scriptscriptstyle 4.02}$ &
$30.39_{\scriptscriptstyle 2.00}$ &
$34.73_{\scriptscriptstyle 3.83}$
\\
25 &
$37.03_{\scriptscriptstyle 0.83}$ &
$36.36_{\scriptscriptstyle 2.36}$ &
$29.69_{\scriptscriptstyle 1.74}$ &
$35.86_{\scriptscriptstyle 2.45}$ &
$35.64_{\scriptscriptstyle 3.27}$ &
$39.84_{\scriptscriptstyle 2.43}$ &
$38.62_{\scriptscriptstyle 2.55}$ &
$36.19_{\scriptscriptstyle 3.46}$ &
$43.56_{\scriptscriptstyle 1.62}$ &
$39.92_{\scriptscriptstyle 3.50}$ &
$38.87_{\scriptscriptstyle 2.16}$ &
$42.51_{\scriptscriptstyle 4.35}$
\\
30 &
$41.48_{\scriptscriptstyle 0.25}$ &
$41.81_{\scriptscriptstyle 2.47}$ &
$34.32_{\scriptscriptstyle 2.24}$ &
$43.48_{\scriptscriptstyle 1.14}$ &
$39.70_{\scriptscriptstyle 3.31}$ &
$44.75_{\scriptscriptstyle 2.25}$ &
$42.54_{\scriptscriptstyle 2.90}$ &
$41.65_{\scriptscriptstyle 3.15}$ &
$46.01_{\scriptscriptstyle 1.16}$ &
$45.07_{\scriptscriptstyle 3.20}$ &
$43.17_{\scriptscriptstyle 2.93}$ &
$46.34_{\scriptscriptstyle 3.49}$
\\
35 &
$45.19_{\scriptscriptstyle 0.62}$ &
$45.12_{\scriptscriptstyle 2.42}$ &
$37.58_{\scriptscriptstyle 1.59}$ &
$44.83_{\scriptscriptstyle 2.36}$ &
$43.07_{\scriptscriptstyle 3.84}$ &
$47.50_{\scriptscriptstyle 2.56}$ &
$46.00_{\scriptscriptstyle 1.10}$ &
$45.15_{\scriptscriptstyle 3.21}$ &
$48.46_{\scriptscriptstyle 0.57}$ &
$46.50_{\scriptscriptstyle 3.76}$ &
$45.23_{\scriptscriptstyle 1.10}$ &
$48.72_{\scriptscriptstyle 3.07}$
\\
40 &
$48.96_{\scriptscriptstyle 0.30}$ &
$50.90_{\scriptscriptstyle 2.33}$ &
$40.91_{\scriptscriptstyle 2.00}$ &
$48.42_{\scriptscriptstyle 1.11}$ &
$46.74_{\scriptscriptstyle 3.54}$ &
$51.58_{\scriptscriptstyle 2.67}$ &
$48.60_{\scriptscriptstyle 2.24}$ &
$48.35_{\scriptscriptstyle 2.34}$ &
$50.90_{\scriptscriptstyle 0.63}$ &
$50.93_{\scriptscriptstyle 3.72}$ &
$48.01_{\scriptscriptstyle 1.49}$ &
$52.88_{\scriptscriptstyle 3.08}$
\\
45 &
$52.24_{\scriptscriptstyle 0.26}$ &
$53.27_{\scriptscriptstyle 1.91}$ &
$42.98_{\scriptscriptstyle 1.15}$ &
$51.96_{\scriptscriptstyle 1.04}$ &
$49.27_{\scriptscriptstyle 2.77}$ &
$54.66_{\scriptscriptstyle 1.57}$ &
$51.36_{\scriptscriptstyle 2.27}$ &
$52.37_{\scriptscriptstyle 1.70}$ &
$53.91_{\scriptscriptstyle 0.49}$ &
$53.99_{\scriptscriptstyle 3.48}$ &
$51.84_{\scriptscriptstyle 1.74}$ &
$56.55_{\scriptscriptstyle 2.52}$
\\
50 &
$55.58_{\scriptscriptstyle 0.27}$ &
$56.07_{\scriptscriptstyle 2.13}$ &
$46.86_{\scriptscriptstyle 0.76}$ &
$54.80_{\scriptscriptstyle 1.25}$ &
$51.57_{\scriptscriptstyle 3.16}$ &
$57.41_{\scriptscriptstyle 1.72}$ &
$53.58_{\scriptscriptstyle 1.76}$ &
$55.60_{\scriptscriptstyle 1.63}$ &
$56.33_{\scriptscriptstyle 0.30}$ &
$70.87_{\scriptscriptstyle 9.70}$ &
$54.12_{\scriptscriptstyle 1.46}$ &
$65.41_{\scriptscriptstyle 8.23}$
\\
\bottomrule
\end{tabular}
\end{adjustbox}
}
  }
\end{table*}

\begin{figure*}[htbp]
\floatconts
  {fig:mimic_tail_mean}{\caption{Tail mean accuracy on \mimic\ using MedGemma 4B across attending and resident provider subgroups.}}{\centering
    \subfigure[Tail Mean Accuracy on MIMIC-CXR across Attending Provider subgroups.][t]{\begin{minipage}[t]{0.92\textwidth}        \centering
        \includegraphics[
            width=\linewidth
        ]{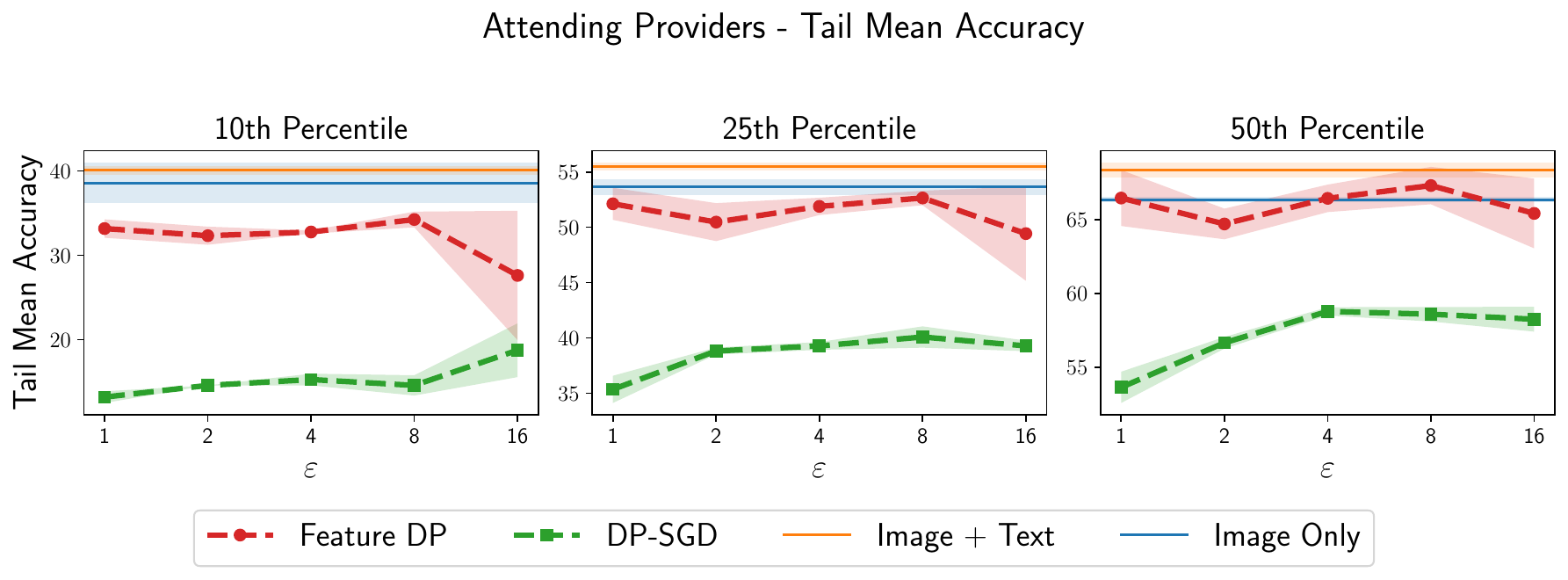}
    \end{minipage}\label{fig:attending_tail_mean}}
    \vspace{0.8em}
    \subfigure[Tail Mean Accuracy on MIMIC-CXR across Resident Provider subgroups.][t]{\begin{minipage}[t]{0.92\textwidth}        \centering
        \includegraphics[
            width=\linewidth
        ]{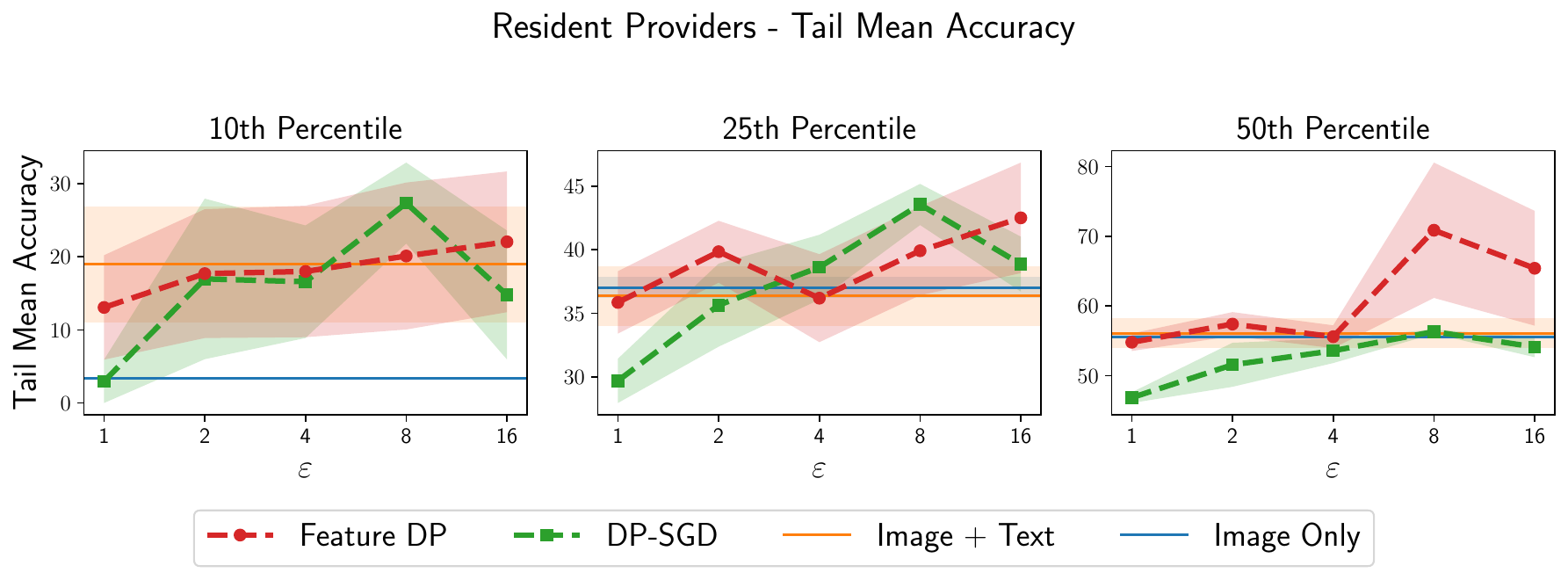}
    \end{minipage}\label{fig:tail_mean_resident}}
  }
\end{figure*}

\begin{figure*}[htbp]
\floatconts
  {fig:kde}{\caption{KDE plots comparing the performance of all methods with the unimodal (image-only) baseline on \mimic\ using MedGemma 4B. Subgroups are defined by attending and resident provider IDs. Results are shown at $\varepsilon\in\{1,4,8,16\}$.}}{\centering
    \subfigure[$\varepsilon = 1$][t]{\begin{minipage}[t]{0.47\textwidth}        \centering
        \includegraphics[
            width=\linewidth
        ]{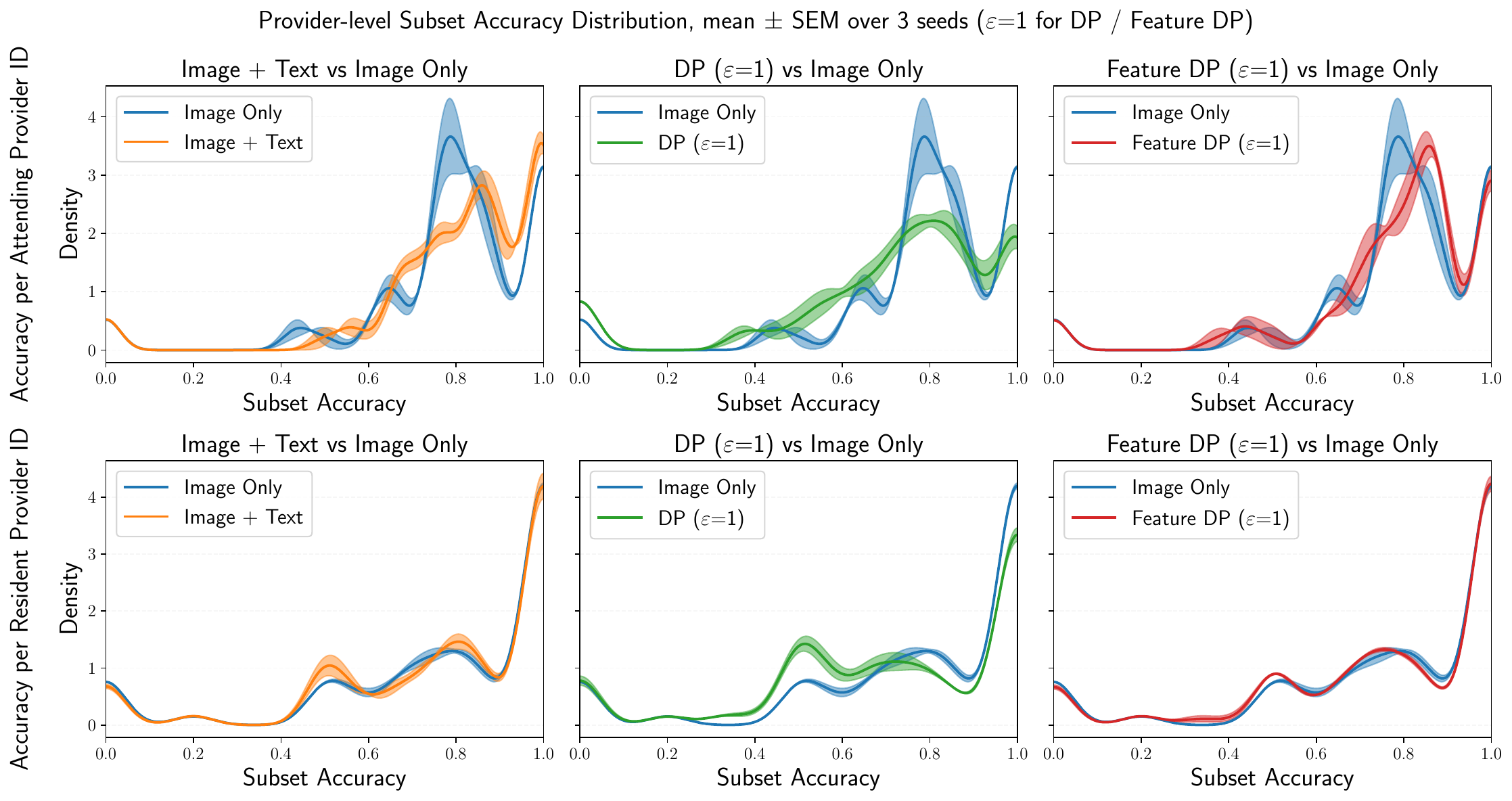}
    \end{minipage}\label{fig:kde_eps1}}
    \hfill
    \subfigure[$\varepsilon = 4$][t]{\begin{minipage}[t]{0.47\textwidth}        \centering
        \includegraphics[
            width=\linewidth
        ]{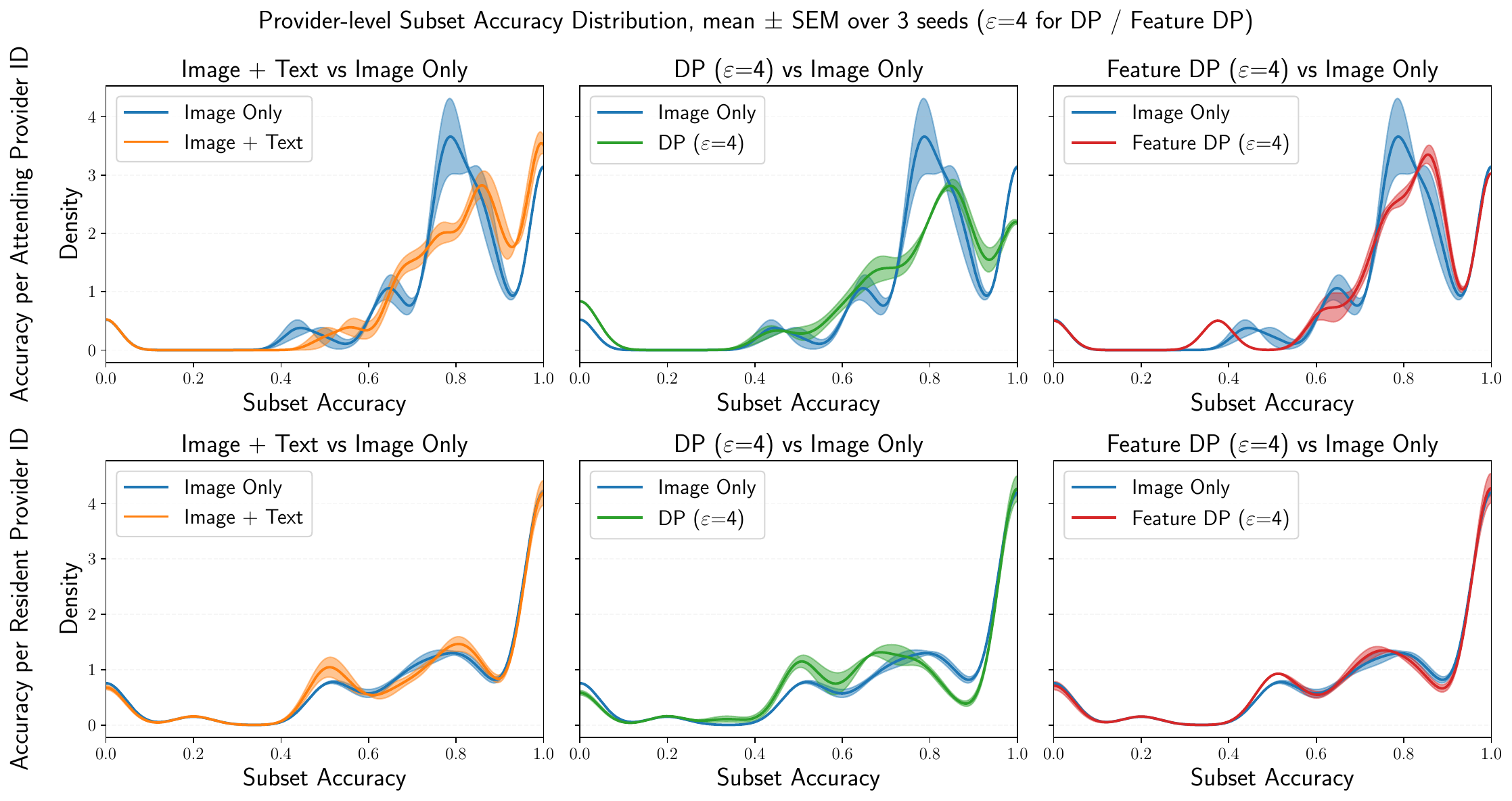}
    \end{minipage}\label{fig:kde_eps4}}
    \vspace{0.5cm}
    \subfigure[$\varepsilon = 8$][t]{\begin{minipage}[t]{0.47\textwidth}        \centering
        \includegraphics[
            width=\linewidth
        ]{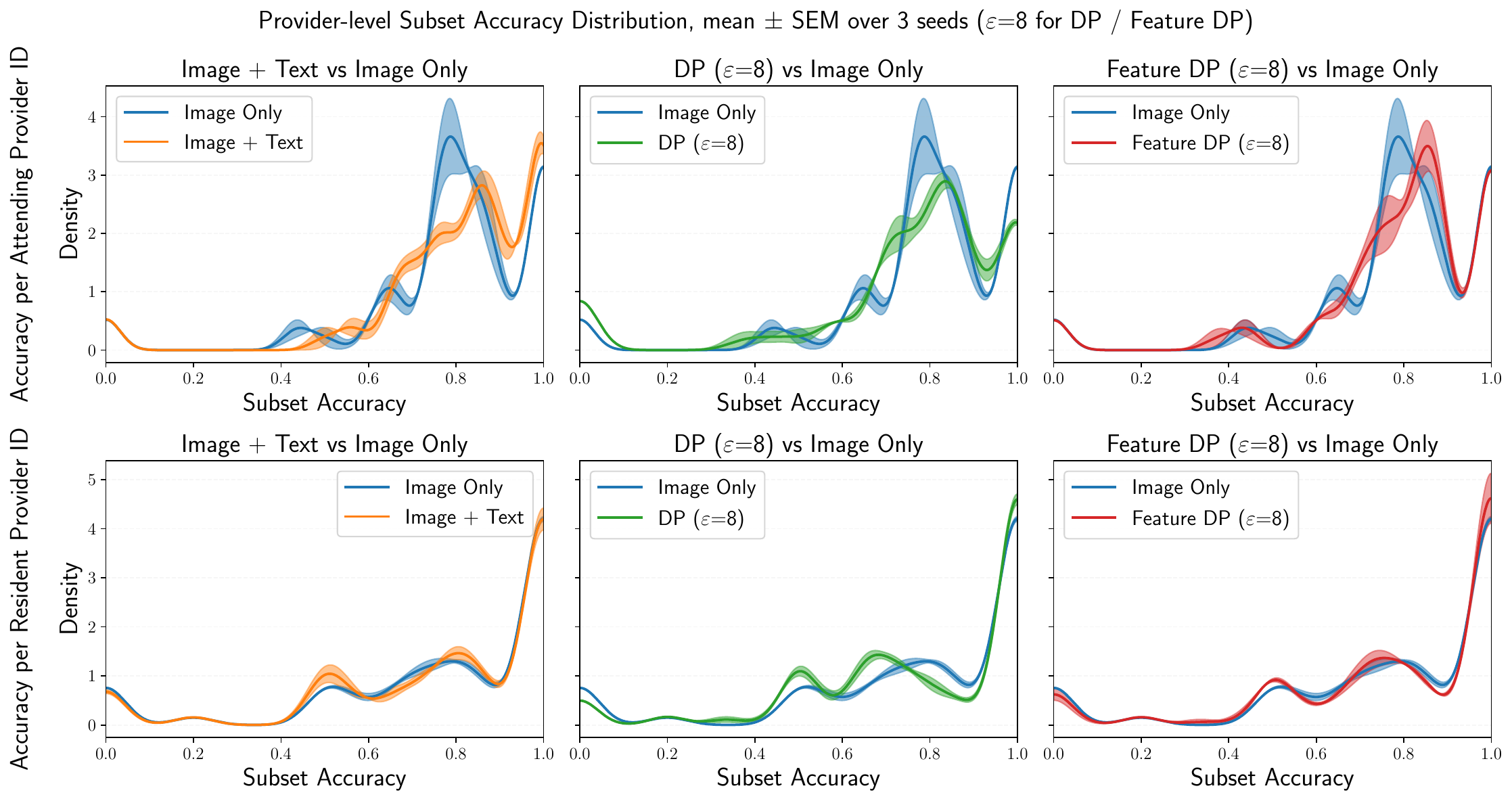}
    \end{minipage}\label{fig:kde_eps8}}
    \hfill
    \subfigure[$\varepsilon = 16$][t]{\begin{minipage}[t]{0.47\textwidth}        \centering
        \includegraphics[
            width=\linewidth
        ]{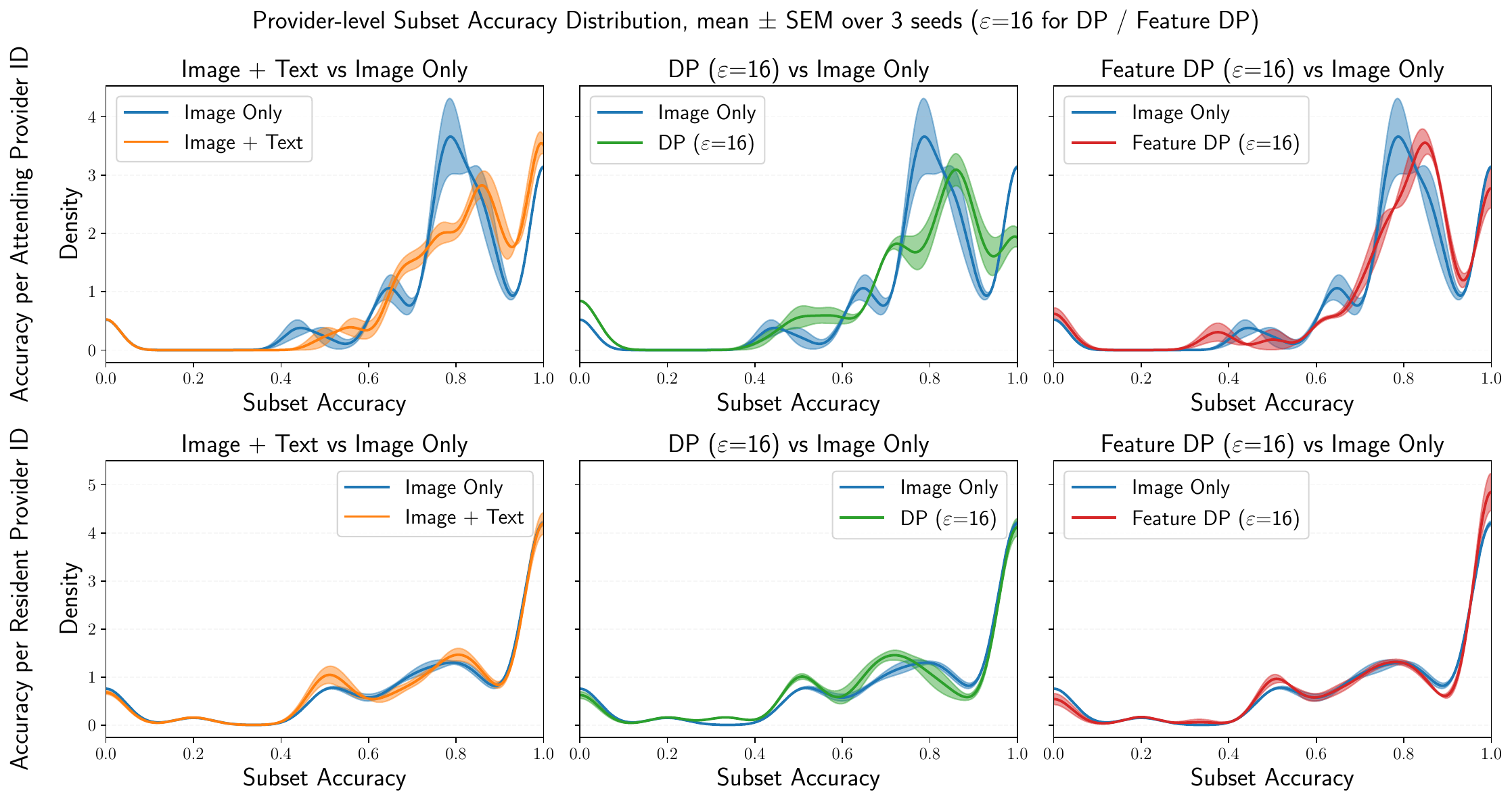}
    \end{minipage}\label{fig:kde_eps16}}
  }
\end{figure*}

\subsubsection*{\abide Results}

We report detailed subgroup accuracy and AUROC for \abide across age, site, sex, handedness, medication status, eye status, and IQ measures. The results show that the relative performance of DP and FDP varies across subgroups and privacy budgets. For example, at $\varepsilon=1$, FDP achieves $65.2\%$ accuracy for the PITT site compared with DP's $52.9\%$, whereas DP performs better for SBL ($52.0\%$ versus $48.0\%$). The relative differences also depend on the evaluation metric. For PITT, the difference in AUROC is considerably smaller ($73.9\%$ for FDP versus $72.8\%$ for DP). Similarly, for the age group 10--14, FDP improves accuracy from $58.8\%$ to $68.7\%$ and AUROC from $67.9\%$ to $73.4\%$ at $\varepsilon=1$. These results further illustrate that the benefit of selectively protecting metadata depends on both the subgroup and the evaluation metric.

\subsubsection*{\pad Results}

\Cref{tab:pad_subgroup_accuracy_all} reports detailed subgroup accuracies across age, gender, skin cancer history, smoking and drinking habits, Fitzpatrick skin type, and family background. At $\varepsilon=1$, FDP achieves substantially higher accuracy than DP for the age group 55--60 ($82.03\%$ versus $65.08\%$), but this advantage reverses for the age group 60--65, where DP performs better ($77.78\%$ versus $74.81\%$). The relative ranking also changes with the privacy budget. For example, for patients with prior skin cancer history, FDP outperforms DP at $\varepsilon=1$ ($71.78\%$ versus $61.51\%$), whereas DP performs better at $\varepsilon=64$ ($78.90\%$ versus $73.84\%$). These results highlight that no single privacy mechanism consistently performs better across all subgroups and privacy budgets.

\begin{table*}[htbp]
\floatconts
  {tab:age_at_scan_accuracy_sem}{\caption{Accuracy subgroup results for AGE\_AT\_SCAN. Entries are mean with standard error of the mean across seeds, reported in percentage points.}}{\centering
\scriptsize
\setlength{\tabcolsep}{3pt}
\renewcommand{\arraystretch}{1.15}
\resizebox{\textwidth}{!}{
\begin{tabular}{lcccccccccccccccc}
\toprule
AGE\_AT\_SCAN & fMRI & fMRI+sensitive info ($\epsilon=\infty$) & \multicolumn{2}{c}{$\epsilon=1$} & \multicolumn{2}{c}{$\epsilon=2$} & \multicolumn{2}{c}{$\epsilon=4$} & \multicolumn{2}{c}{$\epsilon=8$} & \multicolumn{2}{c}{$\epsilon=16$} & \multicolumn{2}{c}{$\epsilon=32$} & \multicolumn{2}{c}{$\epsilon=64$} \\
\cmidrule(lr){4-5}\cmidrule(lr){6-7}\cmidrule(lr){8-9}\cmidrule(lr){10-11}\cmidrule(lr){12-13}\cmidrule(lr){14-15}\cmidrule(lr){16-17}
 &  &  & Full DP & Feature DP & Full DP & Feature DP & Full DP & Feature DP & Full DP & Feature DP & Full DP & Feature DP & Full DP & Feature DP & Full DP & Feature DP \\
\midrule
$<10$ & $53.8_{\scriptscriptstyle 0.0}$ & $65.4_{\scriptscriptstyle 0.0}$ & $58.5_{\scriptscriptstyle 2.8}$ & $58.1_{\scriptscriptstyle 2.3}$ & $57.3_{\scriptscriptstyle 2.9}$ & $58.8_{\scriptscriptstyle 1.8}$ & $61.5_{\scriptscriptstyle 1.5}$ & $60.0_{\scriptscriptstyle 0.6}$ & $62.3_{\scriptscriptstyle 1.4}$ & $60.4_{\scriptscriptstyle 0.6}$ & $60.0_{\scriptscriptstyle 1.9}$ & $60.4_{\scriptscriptstyle 0.6}$ & $59.2_{\scriptscriptstyle 0.9}$ & $61.5_{\scriptscriptstyle 0.0}$ & $58.5_{\scriptscriptstyle 0.8}$ & $61.5_{\scriptscriptstyle 0.0}$ \\
10-14 & $64.1_{\scriptscriptstyle 0.0}$ & $77.2_{\scriptscriptstyle 0.0}$ & $58.8_{\scriptscriptstyle 1.0}$ & $68.7_{\scriptscriptstyle 1.6}$ & $66.2_{\scriptscriptstyle 0.5}$ & $70.5_{\scriptscriptstyle 0.8}$ & $67.8_{\scriptscriptstyle 1.2}$ & $70.1_{\scriptscriptstyle 0.7}$ & $69.7_{\scriptscriptstyle 0.9}$ & $69.8_{\scriptscriptstyle 0.5}$ & $68.8_{\scriptscriptstyle 0.6}$ & $70.0_{\scriptscriptstyle 0.4}$ & $70.0_{\scriptscriptstyle 0.4}$ & $70.8_{\scriptscriptstyle 0.3}$ & $70.1_{\scriptscriptstyle 0.2}$ & $71.0_{\scriptscriptstyle 0.2}$ \\
\bottomrule
\end{tabular}}
  }
\end{table*}

\begin{table*}[htbp]
\floatconts
  {tab:site_id_accuracy_sem}{\caption{Accuracy subgroup results for SITE\_ID. Entries are mean with standard error of the mean across seeds, reported in percentage points.}}{\centering
\scriptsize
\setlength{\tabcolsep}{3pt}
\renewcommand{\arraystretch}{1.15}
\resizebox{\textwidth}{!}{\begin{tabular}{lcccccccccccccccc}
\toprule
SITE\_ID & fMRI & fMRI+sensitive info ($\epsilon=\infty$) & \multicolumn{2}{c}{$\epsilon=1$} & \multicolumn{2}{c}{$\epsilon=2$} & \multicolumn{2}{c}{$\epsilon=4$} & \multicolumn{2}{c}{$\epsilon=8$} & \multicolumn{2}{c}{$\epsilon=16$} & \multicolumn{2}{c}{$\epsilon=32$} & \multicolumn{2}{c}{$\epsilon=64$} \\
\cmidrule(lr){4-5}\cmidrule(lr){6-7}\cmidrule(lr){8-9}\cmidrule(lr){10-11}\cmidrule(lr){12-13}\cmidrule(lr){14-15}\cmidrule(lr){16-17}
 &  &  & Full DP & Feature DP & Full DP & Feature DP & Full DP & Feature DP & Full DP & Feature DP & Full DP & Feature DP & Full DP & Feature DP & Full DP & Feature DP \\
\midrule
OHSU & $50.0_{\scriptscriptstyle 0.0}$ & $65.4_{\scriptscriptstyle 0.0}$ & $47.7_{\scriptscriptstyle 2.3}$ & $51.9_{\scriptscriptstyle 2.1}$ & $53.1_{\scriptscriptstyle 2.1}$ & $54.6_{\scriptscriptstyle 1.9}$ & $59.6_{\scriptscriptstyle 1.8}$ & $55.4_{\scriptscriptstyle 0.9}$ & $58.5_{\scriptscriptstyle 1.5}$ & $57.7_{\scriptscriptstyle 0.6}$ & $54.6_{\scriptscriptstyle 2.4}$ & $58.8_{\scriptscriptstyle 0.6}$ & $54.6_{\scriptscriptstyle 1.4}$ & $61.2_{\scriptscriptstyle 0.4}$ & $54.6_{\scriptscriptstyle 1.3}$ & $61.2_{\scriptscriptstyle 0.4}$ \\
PITT & $66.1_{\scriptscriptstyle 0.0}$ & $69.6_{\scriptscriptstyle 0.0}$ & $52.9_{\scriptscriptstyle 1.0}$ & $65.2_{\scriptscriptstyle 1.4}$ & $64.8_{\scriptscriptstyle 1.0}$ & $67.1_{\scriptscriptstyle 1.2}$ & $67.7_{\scriptscriptstyle 1.2}$ & $67.0_{\scriptscriptstyle 0.7}$ & $69.6_{\scriptscriptstyle 1.2}$ & $65.9_{\scriptscriptstyle 0.7}$ & $67.9_{\scriptscriptstyle 1.0}$ & $66.8_{\scriptscriptstyle 0.5}$ & $70.7_{\scriptscriptstyle 1.0}$ & $67.0_{\scriptscriptstyle 0.5}$ & $69.5_{\scriptscriptstyle 0.3}$ & $67.5_{\scriptscriptstyle 0.2}$ \\
\bottomrule
\end{tabular}}
  }
\end{table*}
\begin{table*}[htbp]
\floatconts
  {tab:sex_accuracy_sem}{\caption{Accuracy subgroup results for SEX. Entries are mean with standard error of the mean across seeds, reported in percentage points.}}{\centering
\scriptsize
\setlength{\tabcolsep}{3pt}
\renewcommand{\arraystretch}{1.15}
\resizebox{\textwidth}{!}{\begin{tabular}{lcccccccccccccccc}
\toprule
SEX & fMRI & fMRI+sensitive info ($\epsilon=\infty$) & \multicolumn{2}{c}{$\epsilon=1$} & \multicolumn{2}{c}{$\epsilon=2$} & \multicolumn{2}{c}{$\epsilon=4$} & \multicolumn{2}{c}{$\epsilon=8$} & \multicolumn{2}{c}{$\epsilon=16$} & \multicolumn{2}{c}{$\epsilon=32$} & \multicolumn{2}{c}{$\epsilon=64$} \\
\cmidrule(lr){4-5}\cmidrule(lr){6-7}\cmidrule(lr){8-9}\cmidrule(lr){10-11}\cmidrule(lr){12-13}\cmidrule(lr){14-15}\cmidrule(lr){16-17}
 &  &  & Full DP & Feature DP & Full DP & Feature DP & Full DP & Feature DP & Full DP & Feature DP & Full DP & Feature DP & Full DP & Feature DP & Full DP & Feature DP \\
\midrule
Male & $65.9_{\scriptscriptstyle 0.0}$ & $71.4_{\scriptscriptstyle 0.0}$ & $58.2_{\scriptscriptstyle 0.7}$ & $65.4_{\scriptscriptstyle 1.1}$ & $65.1_{\scriptscriptstyle 0.5}$ & $67.4_{\scriptscriptstyle 0.8}$ & $66.4_{\scriptscriptstyle 0.8}$ & $67.2_{\scriptscriptstyle 0.5}$ & $67.4_{\scriptscriptstyle 0.7}$ & $67.0_{\scriptscriptstyle 0.3}$ & $67.2_{\scriptscriptstyle 0.3}$ & $67.4_{\scriptscriptstyle 0.3}$ & $67.3_{\scriptscriptstyle 0.3}$ & $68.1_{\scriptscriptstyle 0.2}$ & $67.3_{\scriptscriptstyle 0.3}$ & $68.2_{\scriptscriptstyle 0.1}$ \\
Female & $57.6_{\scriptscriptstyle 0.0}$ & $81.8_{\scriptscriptstyle 0.0}$ & $71.2_{\scriptscriptstyle 1.0}$ & $71.5_{\scriptscriptstyle 1.6}$ & $72.1_{\scriptscriptstyle 1.5}$ & $72.7_{\scriptscriptstyle 1.2}$ & $73.6_{\scriptscriptstyle 1.0}$ & $73.6_{\scriptscriptstyle 0.8}$ & $77.0_{\scriptscriptstyle 0.7}$ & $73.9_{\scriptscriptstyle 0.7}$ & $77.9_{\scriptscriptstyle 0.6}$ & $74.8_{\scriptscriptstyle 0.5}$ & $78.5_{\scriptscriptstyle 0.3}$ & $74.8_{\scriptscriptstyle 0.5}$ & $78.5_{\scriptscriptstyle 0.3}$ & $75.8_{\scriptscriptstyle 0.0}$ \\
\bottomrule
\end{tabular}}
  }
\end{table*}
\begin{table*}[htbp]
\floatconts
  {tab:handedness_category_accuracy_sem}{\caption{Accuracy subgroup results for HANDEDNESS\_CATEGORY. Entries are mean with standard error of the mean across seeds, reported in percentage points.}}{\centering
\scriptsize
\setlength{\tabcolsep}{3pt}
\renewcommand{\arraystretch}{1.15}
\resizebox{\textwidth}{!}{\begin{tabular}{lcccccccccccccccc}
\toprule
HANDEDNESS\_CATEGORY & fMRI & fMRI+sensitive info ($\epsilon=\infty$) & \multicolumn{2}{c}{$\epsilon=1$} & \multicolumn{2}{c}{$\epsilon=2$} & \multicolumn{2}{c}{$\epsilon=4$} & \multicolumn{2}{c}{$\epsilon=8$} & \multicolumn{2}{c}{$\epsilon=16$} & \multicolumn{2}{c}{$\epsilon=32$} & \multicolumn{2}{c}{$\epsilon=64$} \\
\cmidrule(lr){4-5}\cmidrule(lr){6-7}\cmidrule(lr){8-9}\cmidrule(lr){10-11}\cmidrule(lr){12-13}\cmidrule(lr){14-15}\cmidrule(lr){16-17}
 &  &  & Full DP & Feature DP & Full DP & Feature DP & Full DP & Feature DP & Full DP & Feature DP & Full DP & Feature DP & Full DP & Feature DP & Full DP & Feature DP \\
\midrule
Right & $64.2_{\scriptscriptstyle 0.0}$ & $75.5_{\scriptscriptstyle 0.0}$ & $61.8_{\scriptscriptstyle 0.7}$ & $68.9_{\scriptscriptstyle 1.0}$ & $67.8_{\scriptscriptstyle 0.4}$ & $70.9_{\scriptscriptstyle 0.8}$ & $69.4_{\scriptscriptstyle 0.7}$ & $70.3_{\scriptscriptstyle 0.4}$ & $71.1_{\scriptscriptstyle 0.7}$ & $70.3_{\scriptscriptstyle 0.3}$ & $70.2_{\scriptscriptstyle 0.3}$ & $70.8_{\scriptscriptstyle 0.2}$ & $71.3_{\scriptscriptstyle 0.4}$ & $71.5_{\scriptscriptstyle 0.1}$ & $70.9_{\scriptscriptstyle 0.2}$ & $71.7_{\scriptscriptstyle 0.0}$ \\
Left & $73.7_{\scriptscriptstyle 0.0}$ & $73.7_{\scriptscriptstyle 0.0}$ & $51.1_{\scriptscriptstyle 2.1}$ & $65.3_{\scriptscriptstyle 2.4}$ & $62.1_{\scriptscriptstyle 3.0}$ & $66.3_{\scriptscriptstyle 2.1}$ & $66.8_{\scriptscriptstyle 3.3}$ & $68.9_{\scriptscriptstyle 1.2}$ & $68.4_{\scriptscriptstyle 2.9}$ & $68.4_{\scriptscriptstyle 1.6}$ & $68.4_{\scriptscriptstyle 1.9}$ & $68.4_{\scriptscriptstyle 1.1}$ & $70.5_{\scriptscriptstyle 1.2}$ & $68.4_{\scriptscriptstyle 1.1}$ & $70.0_{\scriptscriptstyle 0.8}$ & $68.9_{\scriptscriptstyle 0.9}$ \\
\bottomrule
\end{tabular}}
  }
\end{table*}
\begin{table*}[htbp]
\floatconts
  {tab:current_med_status_accuracy_sem}{\caption{Accuracy subgroup results for CURRENT\_MED\_STATUS. Entries are mean with standard error of the mean across seeds, reported in percentage points.}}{\centering
\scriptsize
\setlength{\tabcolsep}{3pt}
\renewcommand{\arraystretch}{1.15}
\resizebox{\textwidth}{!}{\begin{tabular}{lcccccccccccccccc}
\toprule
CURRENT\_MED\_STATUS & fMRI & fMRI+sensitive info ($\epsilon=\infty$) & \multicolumn{2}{c}{$\epsilon=1$} & \multicolumn{2}{c}{$\epsilon=2$} & \multicolumn{2}{c}{$\epsilon=4$} & \multicolumn{2}{c}{$\epsilon=8$} & \multicolumn{2}{c}{$\epsilon=16$} & \multicolumn{2}{c}{$\epsilon=32$} & \multicolumn{2}{c}{$\epsilon=64$} \\
\cmidrule(lr){4-5}\cmidrule(lr){6-7}\cmidrule(lr){8-9}\cmidrule(lr){10-11}\cmidrule(lr){12-13}\cmidrule(lr){14-15}\cmidrule(lr){16-17}
 &  &  & Full DP & Feature DP & Full DP & Feature DP & Full DP & Feature DP & Full DP & Feature DP & Full DP & Feature DP & Full DP & Feature DP & Full DP & Feature DP \\
\midrule
No Current Meds & $66.7_{\scriptscriptstyle 0.0}$ & $68.7_{\scriptscriptstyle 0.0}$ & $60.9_{\scriptscriptstyle 0.5}$ & $65.1_{\scriptscriptstyle 0.9}$ & $62.3_{\scriptscriptstyle 0.8}$ & $66.7_{\scriptscriptstyle 0.7}$ & $63.3_{\scriptscriptstyle 1.0}$ & $66.1_{\scriptscriptstyle 0.4}$ & $64.8_{\scriptscriptstyle 0.8}$ & $65.6_{\scriptscriptstyle 0.3}$ & $65.9_{\scriptscriptstyle 0.5}$ & $65.8_{\scriptscriptstyle 0.3}$ & $65.6_{\scriptscriptstyle 0.3}$ & $66.1_{\scriptscriptstyle 0.2}$ & $66.1_{\scriptscriptstyle 0.3}$ & $66.1_{\scriptscriptstyle 0.1}$ \\
On Current Meds & $66.7_{\scriptscriptstyle 0.0}$ & $97.2_{\scriptscriptstyle 0.0}$ & $69.2_{\scriptscriptstyle 5.1}$ & $83.1_{\scriptscriptstyle 2.5}$ & $94.4_{\scriptscriptstyle 0.7}$ & $85.0_{\scriptscriptstyle 1.8}$ & $94.2_{\scriptscriptstyle 0.8}$ & $87.2_{\scriptscriptstyle 1.3}$ & $95.8_{\scriptscriptstyle 0.6}$ & $86.7_{\scriptscriptstyle 0.7}$ & $94.4_{\scriptscriptstyle 0.4}$ & $87.8_{\scriptscriptstyle 0.5}$ & $96.7_{\scriptscriptstyle 0.4}$ & $87.8_{\scriptscriptstyle 0.5}$ & $94.4_{\scriptscriptstyle 0.4}$ & $88.9_{\scriptscriptstyle 0.0}$ \\
\bottomrule
\end{tabular}}
  }
\end{table*}
\begin{table*}[htbp]
\floatconts
  {tab:eye_status_at_scan_accuracy_sem}{\caption{Accuracy subgroup results for EYE\_STATUS\_AT\_SCAN. Entries are mean with standard error of the mean across seeds, reported in percentage points.}}{\centering
\scriptsize
\setlength{\tabcolsep}{3pt}
\renewcommand{\arraystretch}{1.15}
\resizebox{\textwidth}{!}{\begin{tabular}{lcccccccccccccccc}
\toprule
EYE\_STATUS\_AT\_SCAN & fMRI & fMRI+sensitive info ($\epsilon=\infty$) & \multicolumn{2}{c}{$\epsilon=1$} & \multicolumn{2}{c}{$\epsilon=2$} & \multicolumn{2}{c}{$\epsilon=4$} & \multicolumn{2}{c}{$\epsilon=8$} & \multicolumn{2}{c}{$\epsilon=16$} & \multicolumn{2}{c}{$\epsilon=32$} & \multicolumn{2}{c}{$\epsilon=64$} \\
\cmidrule(lr){4-5}\cmidrule(lr){6-7}\cmidrule(lr){8-9}\cmidrule(lr){10-11}\cmidrule(lr){12-13}\cmidrule(lr){14-15}\cmidrule(lr){16-17}
 &  &  & Full DP & Feature DP & Full DP & Feature DP & Full DP & Feature DP & Full DP & Feature DP & Full DP & Feature DP & Full DP & Feature DP & Full DP & Feature DP \\
\midrule
Eyes Open & $66.7_{\scriptscriptstyle 0.0}$ & $79.5_{\scriptscriptstyle 0.0}$ & $65.2_{\scriptscriptstyle 0.7}$ & $70.9_{\scriptscriptstyle 0.9}$ & $69.4_{\scriptscriptstyle 0.6}$ & $73.0_{\scriptscriptstyle 0.8}$ & $71.0_{\scriptscriptstyle 1.0}$ & $73.0_{\scriptscriptstyle 0.4}$ & $72.7_{\scriptscriptstyle 0.8}$ & $73.4_{\scriptscriptstyle 0.3}$ & $72.4_{\scriptscriptstyle 0.4}$ & $73.6_{\scriptscriptstyle 0.3}$ & $72.8_{\scriptscriptstyle 0.3}$ & $74.4_{\scriptscriptstyle 0.2}$ & $72.9_{\scriptscriptstyle 0.2}$ & $74.5_{\scriptscriptstyle 0.1}$ \\
Eyes Closed & $61.6_{\scriptscriptstyle 0.0}$ & $62.8_{\scriptscriptstyle 0.0}$ & $52.6_{\scriptscriptstyle 0.8}$ & $59.2_{\scriptscriptstyle 1.1}$ & $61.2_{\scriptscriptstyle 1.0}$ & $60.8_{\scriptscriptstyle 1.1}$ & $62.2_{\scriptscriptstyle 0.6}$ & $60.7_{\scriptscriptstyle 0.8}$ & $63.0_{\scriptscriptstyle 0.6}$ & $59.8_{\scriptscriptstyle 0.6}$ & $63.3_{\scriptscriptstyle 0.7}$ & $60.7_{\scriptscriptstyle 0.5}$ & $63.1_{\scriptscriptstyle 0.5}$ & $60.9_{\scriptscriptstyle 0.4}$ & $63.0_{\scriptscriptstyle 0.4}$ & $61.4_{\scriptscriptstyle 0.2}$ \\
\bottomrule
\end{tabular}}
  }
\end{table*}
\begin{table*}[htbp]
\floatconts
  {tab:fiq_accuracy_sem}{\caption{Accuracy subgroup results for FIQ. Entries are mean with standard error of the mean across seeds, reported in percentage points.}}{\centering
\scriptsize
\setlength{\tabcolsep}{3pt}
\renewcommand{\arraystretch}{1.15}
\resizebox{\textwidth}{!}{\begin{tabular}{lcccccccccccccccc}
\toprule
FIQ & fMRI & fMRI+sensitive info ($\epsilon=\infty$) & \multicolumn{2}{c}{$\epsilon=1$} & \multicolumn{2}{c}{$\epsilon=2$} & \multicolumn{2}{c}{$\epsilon=4$} & \multicolumn{2}{c}{$\epsilon=8$} & \multicolumn{2}{c}{$\epsilon=16$} & \multicolumn{2}{c}{$\epsilon=32$} & \multicolumn{2}{c}{$\epsilon=64$} \\
\cmidrule(lr){4-5}\cmidrule(lr){6-7}\cmidrule(lr){8-9}\cmidrule(lr){10-11}\cmidrule(lr){12-13}\cmidrule(lr){14-15}\cmidrule(lr){16-17}
 &  &  & Full DP & Feature DP & Full DP & Feature DP & Full DP & Feature DP & Full DP & Feature DP & Full DP & Feature DP & Full DP & Feature DP & Full DP & Feature DP \\
\midrule
$<85$ & $70.0_{\scriptscriptstyle 0.0}$ & $100.0_{\scriptscriptstyle 0.0}$ & $47.0_{\scriptscriptstyle 4.5}$ & $79.0_{\scriptscriptstyle 5.5}$ & $80.0_{\scriptscriptstyle 3.0}$ & $81.0_{\scriptscriptstyle 4.8}$ & $88.0_{\scriptscriptstyle 3.9}$ & $84.0_{\scriptscriptstyle 1.6}$ & $92.0_{\scriptscriptstyle 2.9}$ & $81.0_{\scriptscriptstyle 1.0}$ & $89.0_{\scriptscriptstyle 1.8}$ & $80.0_{\scriptscriptstyle 0.0}$ & $93.0_{\scriptscriptstyle 2.6}$ & $80.0_{\scriptscriptstyle 0.0}$ & $90.0_{\scriptscriptstyle 2.1}$ & $80.0_{\scriptscriptstyle 0.0}$ \\
85-99 & $71.1_{\scriptscriptstyle 0.0}$ & $75.6_{\scriptscriptstyle 0.0}$ & $61.1_{\scriptscriptstyle 2.1}$ & $71.6_{\scriptscriptstyle 1.1}$ & $66.4_{\scriptscriptstyle 1.2}$ & $72.7_{\scriptscriptstyle 1.3}$ & $69.6_{\scriptscriptstyle 1.5}$ & $73.3_{\scriptscriptstyle 0.7}$ & $71.1_{\scriptscriptstyle 1.4}$ & $74.0_{\scriptscriptstyle 0.7}$ & $70.2_{\scriptscriptstyle 0.6}$ & $74.7_{\scriptscriptstyle 0.4}$ & $71.8_{\scriptscriptstyle 0.7}$ & $75.1_{\scriptscriptstyle 0.3}$ & $71.1_{\scriptscriptstyle 0.5}$ & $75.6_{\scriptscriptstyle 0.0}$ \\
\bottomrule
\end{tabular}}
  }
\end{table*}
\begin{table*}[htbp]
\floatconts
  {tab:piq_accuracy_sem}{\caption{Accuracy subgroup results for PIQ. Entries are mean with standard error of the mean across seeds, reported in percentage points.}}{\centering
\scriptsize
\setlength{\tabcolsep}{3pt}
\renewcommand{\arraystretch}{1.15}
\resizebox{\textwidth}{!}{\begin{tabular}{lcccccccccccccccc}
\toprule
PIQ & fMRI & fMRI+sensitive info ($\epsilon=\infty$) & \multicolumn{2}{c}{$\epsilon=1$} & \multicolumn{2}{c}{$\epsilon=2$} & \multicolumn{2}{c}{$\epsilon=4$} & \multicolumn{2}{c}{$\epsilon=8$} & \multicolumn{2}{c}{$\epsilon=16$} & \multicolumn{2}{c}{$\epsilon=32$} & \multicolumn{2}{c}{$\epsilon=64$} \\
\cmidrule(lr){4-5}\cmidrule(lr){6-7}\cmidrule(lr){8-9}\cmidrule(lr){10-11}\cmidrule(lr){12-13}\cmidrule(lr){14-15}\cmidrule(lr){16-17}
 &  &  & Full DP & Feature DP & Full DP & Feature DP & Full DP & Feature DP & Full DP & Feature DP & Full DP & Feature DP & Full DP & Feature DP & Full DP & Feature DP \\
\midrule
$<85$ & $75.0_{\scriptscriptstyle 0.0}$ & $85.0_{\scriptscriptstyle 0.0}$ & $59.5_{\scriptscriptstyle 3.5}$ & $78.5_{\scriptscriptstyle 2.0}$ & $74.0_{\scriptscriptstyle 1.9}$ & $77.5_{\scriptscriptstyle 1.9}$ & $76.5_{\scriptscriptstyle 1.5}$ & $78.0_{\scriptscriptstyle 0.8}$ & $79.0_{\scriptscriptstyle 1.0}$ & $75.5_{\scriptscriptstyle 0.5}$ & $78.5_{\scriptscriptstyle 1.1}$ & $75.0_{\scriptscriptstyle 0.0}$ & $80.0_{\scriptscriptstyle 0.0}$ & $75.0_{\scriptscriptstyle 0.0}$ & $80.0_{\scriptscriptstyle 0.0}$ & $75.0_{\scriptscriptstyle 0.0}$ \\
85-99 & $75.0_{\scriptscriptstyle 0.0}$ & $85.0_{\scriptscriptstyle 0.0}$ & $71.2_{\scriptscriptstyle 1.8}$ & $78.5_{\scriptscriptstyle 2.3}$ & $75.2_{\scriptscriptstyle 1.3}$ & $82.8_{\scriptscriptstyle 1.7}$ & $78.2_{\scriptscriptstyle 1.9}$ & $83.5_{\scriptscriptstyle 0.9}$ & $82.8_{\scriptscriptstyle 1.5}$ & $84.5_{\scriptscriptstyle 1.0}$ & $81.8_{\scriptscriptstyle 1.1}$ & $84.5_{\scriptscriptstyle 0.5}$ & $84.5_{\scriptscriptstyle 0.8}$ & $85.0_{\scriptscriptstyle 0.4}$ & $83.0_{\scriptscriptstyle 0.5}$ & $85.2_{\scriptscriptstyle 0.2}$ \\
\bottomrule
\end{tabular}}
  }
\end{table*}
\begin{table*}[htbp]
\floatconts
  {tab:viq_accuracy_sem}{\caption{Accuracy subgroup results for VIQ. Entries are mean with standard error of the mean across seeds, reported in percentage points.}}{\centering
\scriptsize
\setlength{\tabcolsep}{3pt}
\renewcommand{\arraystretch}{1.15}
\resizebox{\textwidth}{!}{\begin{tabular}{lcccccccccccccccc}
\toprule
VIQ & fMRI & fMRI+sensitive info ($\epsilon=\infty$) & \multicolumn{2}{c}{$\epsilon=1$} & \multicolumn{2}{c}{$\epsilon=2$} & \multicolumn{2}{c}{$\epsilon=4$} & \multicolumn{2}{c}{$\epsilon=8$} & \multicolumn{2}{c}{$\epsilon=16$} & \multicolumn{2}{c}{$\epsilon=32$} & \multicolumn{2}{c}{$\epsilon=64$} \\
\cmidrule(lr){4-5}\cmidrule(lr){6-7}\cmidrule(lr){8-9}\cmidrule(lr){10-11}\cmidrule(lr){12-13}\cmidrule(lr){14-15}\cmidrule(lr){16-17}
 &  &  & Full DP & Feature DP & Full DP & Feature DP & Full DP & Feature DP & Full DP & Feature DP & Full DP & Feature DP & Full DP & Feature DP & Full DP & Feature DP \\
\midrule
$<85$ & $85.7_{\scriptscriptstyle 0.0}$ & $85.7_{\scriptscriptstyle 0.0}$ & $57.1_{\scriptscriptstyle 2.1}$ & $82.9_{\scriptscriptstyle 1.9}$ & $74.3_{\scriptscriptstyle 2.9}$ & $82.9_{\scriptscriptstyle 1.9}$ & $77.1_{\scriptscriptstyle 2.3}$ & $85.7_{\scriptscriptstyle 0.0}$ & $81.4_{\scriptscriptstyle 2.2}$ & $85.7_{\scriptscriptstyle 0.0}$ & $77.1_{\scriptscriptstyle 2.3}$ & $85.7_{\scriptscriptstyle 0.0}$ & $81.4_{\scriptscriptstyle 2.2}$ & $85.7_{\scriptscriptstyle 0.0}$ & $77.1_{\scriptscriptstyle 2.3}$ & $85.7_{\scriptscriptstyle 0.0}$ \\
85-99 & $79.1_{\scriptscriptstyle 0.0}$ & $86.0_{\scriptscriptstyle 0.0}$ & $63.3_{\scriptscriptstyle 2.0}$ & $78.8_{\scriptscriptstyle 1.6}$ & $74.2_{\scriptscriptstyle 1.5}$ & $81.2_{\scriptscriptstyle 1.6}$ & $76.5_{\scriptscriptstyle 2.2}$ & $82.8_{\scriptscriptstyle 0.6}$ & $80.0_{\scriptscriptstyle 1.8}$ & $83.0_{\scriptscriptstyle 0.5}$ & $79.1_{\scriptscriptstyle 1.1}$ & $83.3_{\scriptscriptstyle 0.3}$ & $81.6_{\scriptscriptstyle 0.6}$ & $83.7_{\scriptscriptstyle 0.0}$ & $80.9_{\scriptscriptstyle 0.5}$ & $83.7_{\scriptscriptstyle 0.0}$ \\
\bottomrule
\end{tabular}}
  }
\end{table*}

\begin{table*}[htbp]
\floatconts
  {tab:age_at_scan_roc_auc_sem}{\caption{AUROC subgroup results for AGE\_AT\_SCAN. Entries are mean with standard error of the mean across seeds, reported in percentage points.}}{\centering
\scriptsize
\setlength{\tabcolsep}{3pt}
\renewcommand{\arraystretch}{1.15}
\resizebox{\textwidth}{!}{\begin{tabular}{lcccccccccccccccc}
\toprule
AGE\_AT\_SCAN & fMRI & fMRI+sensitive info ($\epsilon=\infty$) & \multicolumn{2}{c}{$\epsilon=1$} & \multicolumn{2}{c}{$\epsilon=2$} & \multicolumn{2}{c}{$\epsilon=4$} & \multicolumn{2}{c}{$\epsilon=8$} & \multicolumn{2}{c}{$\epsilon=16$} & \multicolumn{2}{c}{$\epsilon=32$} & \multicolumn{2}{c}{$\epsilon=64$} \\
\cmidrule(lr){4-5}\cmidrule(lr){6-7}\cmidrule(lr){8-9}\cmidrule(lr){10-11}\cmidrule(lr){12-13}\cmidrule(lr){14-15}\cmidrule(lr){16-17}
 &  &  & Full DP & Feature DP & Full DP & Feature DP & Full DP & Feature DP & Full DP & Feature DP & Full DP & Feature DP & Full DP & Feature DP & Full DP & Feature DP \\
\midrule
$<10$ & $54.4_{\scriptscriptstyle 0.0}$ & $62.1_{\scriptscriptstyle 0.0}$ & $62.4_{\scriptscriptstyle 2.8}$ & $62.6_{\scriptscriptstyle 1.5}$ & $66.9_{\scriptscriptstyle 2.0}$ & $63.7_{\scriptscriptstyle 0.8}$ & $67.3_{\scriptscriptstyle 1.9}$ & $64.1_{\scriptscriptstyle 0.4}$ & $69.9_{\scriptscriptstyle 1.4}$ & $64.5_{\scriptscriptstyle 0.3}$ & $70.0_{\scriptscriptstyle 1.2}$ & $64.6_{\scriptscriptstyle 0.3}$ & $70.9_{\scriptscriptstyle 0.7}$ & $65.0_{\scriptscriptstyle 0.2}$ & $70.3_{\scriptscriptstyle 0.4}$ & $65.1_{\scriptscriptstyle 0.2}$ \\
10-14 & $69.1_{\scriptscriptstyle 0.0}$ & $80.1_{\scriptscriptstyle 0.0}$ & $67.9_{\scriptscriptstyle 1.2}$ & $73.4_{\scriptscriptstyle 1.0}$ & $72.0_{\scriptscriptstyle 0.7}$ & $75.7_{\scriptscriptstyle 0.6}$ & $74.5_{\scriptscriptstyle 0.9}$ & $76.7_{\scriptscriptstyle 0.4}$ & $76.6_{\scriptscriptstyle 0.6}$ & $77.0_{\scriptscriptstyle 0.2}$ & $76.7_{\scriptscriptstyle 0.5}$ & $77.2_{\scriptscriptstyle 0.2}$ & $77.6_{\scriptscriptstyle 0.2}$ & $77.1_{\scriptscriptstyle 0.1}$ & $77.5_{\scriptscriptstyle 0.2}$ & $77.0_{\scriptscriptstyle 0.1}$ \\
\bottomrule
\end{tabular}}
  }
\end{table*}
\begin{table*}[htbp]
\floatconts
  {tab:site_id_roc_auc_sem}{\caption{AUROC subgroup results for SITE\_ID. Entries are mean with standard error of the mean across seeds, reported in percentage points.}}{\centering
\scriptsize
\setlength{\tabcolsep}{3pt}
\renewcommand{\arraystretch}{1.15}
\resizebox{\textwidth}{!}{\begin{tabular}{lcccccccccccccccc}
\toprule
SITE\_ID & fMRI & fMRI+sensitive info ($\epsilon=\infty$) & \multicolumn{2}{c}{$\epsilon=1$} & \multicolumn{2}{c}{$\epsilon=2$} & \multicolumn{2}{c}{$\epsilon=4$} & \multicolumn{2}{c}{$\epsilon=8$} & \multicolumn{2}{c}{$\epsilon=16$} & \multicolumn{2}{c}{$\epsilon=32$} & \multicolumn{2}{c}{$\epsilon=64$} \\
\cmidrule(lr){4-5}\cmidrule(lr){6-7}\cmidrule(lr){8-9}\cmidrule(lr){10-11}\cmidrule(lr){12-13}\cmidrule(lr){14-15}\cmidrule(lr){16-17}
 &  &  & Full DP & Feature DP & Full DP & Feature DP & Full DP & Feature DP & Full DP & Feature DP & Full DP & Feature DP & Full DP & Feature DP & Full DP & Feature DP \\
\midrule
OHSU & $57.1_{\scriptscriptstyle 0.0}$ & $63.1_{\scriptscriptstyle 0.0}$ & $45.0_{\scriptscriptstyle 2.8}$ & $58.9_{\scriptscriptstyle 2.3}$ & $57.4_{\scriptscriptstyle 1.9}$ & $58.6_{\scriptscriptstyle 1.6}$ & $65.1_{\scriptscriptstyle 2.2}$ & $58.0_{\scriptscriptstyle 1.0}$ & $67.0_{\scriptscriptstyle 1.4}$ & $58.8_{\scriptscriptstyle 0.7}$ & $67.7_{\scriptscriptstyle 0.9}$ & $59.2_{\scriptscriptstyle 0.3}$ & $67.2_{\scriptscriptstyle 0.7}$ & $59.2_{\scriptscriptstyle 0.4}$ & $67.7_{\scriptscriptstyle 0.7}$ & $59.2_{\scriptscriptstyle 0.2}$ \\
PITT & $69.5_{\scriptscriptstyle 0.0}$ & $77.9_{\scriptscriptstyle 0.0}$ & $72.8_{\scriptscriptstyle 1.0}$ & $73.9_{\scriptscriptstyle 1.0}$ & $77.0_{\scriptscriptstyle 1.3}$ & $75.3_{\scriptscriptstyle 0.6}$ & $75.4_{\scriptscriptstyle 1.5}$ & $75.7_{\scriptscriptstyle 0.4}$ & $77.1_{\scriptscriptstyle 1.0}$ & $75.9_{\scriptscriptstyle 0.2}$ & $76.6_{\scriptscriptstyle 0.7}$ & $75.7_{\scriptscriptstyle 0.2}$ & $77.9_{\scriptscriptstyle 0.4}$ & $75.6_{\scriptscriptstyle 0.1}$ & $76.9_{\scriptscriptstyle 0.3}$ & $75.6_{\scriptscriptstyle 0.1}$ \\
\bottomrule
\end{tabular}}
  }
\end{table*}
\begin{table*}[htbp]
\floatconts
  {tab:sex_roc_auc_sem}{\caption{AUROC subgroup results for SEX. Entries are mean with standard error of the mean across seeds, reported in percentage points.}}{\centering
\scriptsize
\setlength{\tabcolsep}{3pt}
\renewcommand{\arraystretch}{1.15}
\resizebox{\textwidth}{!}{\begin{tabular}{lcccccccccccccccc}
\toprule
SEX & fMRI & fMRI+sensitive info ($\epsilon=\infty$) & \multicolumn{2}{c}{$\epsilon=1$} & \multicolumn{2}{c}{$\epsilon=2$} & \multicolumn{2}{c}{$\epsilon=4$} & \multicolumn{2}{c}{$\epsilon=8$} & \multicolumn{2}{c}{$\epsilon=16$} & \multicolumn{2}{c}{$\epsilon=32$} & \multicolumn{2}{c}{$\epsilon=64$} \\
\cmidrule(lr){4-5}\cmidrule(lr){6-7}\cmidrule(lr){8-9}\cmidrule(lr){10-11}\cmidrule(lr){12-13}\cmidrule(lr){14-15}\cmidrule(lr){16-17}
 &  &  & Full DP & Feature DP & Full DP & Feature DP & Full DP & Feature DP & Full DP & Feature DP & Full DP & Feature DP & Full DP & Feature DP & Full DP & Feature DP \\
\midrule
Male & $68.5_{\scriptscriptstyle 0.0}$ & $75.1_{\scriptscriptstyle 0.0}$ & $67.2_{\scriptscriptstyle 0.6}$ & $71.6_{\scriptscriptstyle 0.9}$ & $71.6_{\scriptscriptstyle 0.6}$ & $73.1_{\scriptscriptstyle 0.6}$ & $72.6_{\scriptscriptstyle 0.7}$ & $73.7_{\scriptscriptstyle 0.4}$ & $74.5_{\scriptscriptstyle 0.5}$ & $73.9_{\scriptscriptstyle 0.2}$ & $74.2_{\scriptscriptstyle 0.4}$ & $73.9_{\scriptscriptstyle 0.1}$ & $75.2_{\scriptscriptstyle 0.2}$ & $73.9_{\scriptscriptstyle 0.1}$ & $75.0_{\scriptscriptstyle 0.2}$ & $73.9_{\scriptscriptstyle 0.1}$ \\
Female & $64.7_{\scriptscriptstyle 0.0}$ & $76.6_{\scriptscriptstyle 0.0}$ & $62.7_{\scriptscriptstyle 2.2}$ & $71.5_{\scriptscriptstyle 2.1}$ & $66.0_{\scriptscriptstyle 1.1}$ & $73.7_{\scriptscriptstyle 1.3}$ & $71.0_{\scriptscriptstyle 1.3}$ & $74.5_{\scriptscriptstyle 0.7}$ & $70.8_{\scriptscriptstyle 0.9}$ & $74.8_{\scriptscriptstyle 0.4}$ & $71.8_{\scriptscriptstyle 1.1}$ & $75.0_{\scriptscriptstyle 0.2}$ & $71.3_{\scriptscriptstyle 0.4}$ & $75.3_{\scriptscriptstyle 0.2}$ & $71.6_{\scriptscriptstyle 0.5}$ & $75.3_{\scriptscriptstyle 0.1}$ \\
\bottomrule
\end{tabular}}
  }
\end{table*}
\begin{table*}[htbp]
\floatconts
  {tab:handedness_category_roc_auc_sem}{\caption{AUROC subgroup results for HANDEDNESS\_CATEGORY. Entries are mean with standard error of the mean across seeds, reported in percentage points.}}{\centering
\scriptsize
\setlength{\tabcolsep}{3pt}
\renewcommand{\arraystretch}{1.15}
\resizebox{\textwidth}{!}{\begin{tabular}{lcccccccccccccccc}
\toprule
HANDEDNESS\_CATEGORY & fMRI & fMRI+sensitive info ($\epsilon=\infty$) & \multicolumn{2}{c}{$\epsilon=1$} & \multicolumn{2}{c}{$\epsilon=2$} & \multicolumn{2}{c}{$\epsilon=4$} & \multicolumn{2}{c}{$\epsilon=8$} & \multicolumn{2}{c}{$\epsilon=16$} & \multicolumn{2}{c}{$\epsilon=32$} & \multicolumn{2}{c}{$\epsilon=64$} \\
\cmidrule(lr){4-5}\cmidrule(lr){6-7}\cmidrule(lr){8-9}\cmidrule(lr){10-11}\cmidrule(lr){12-13}\cmidrule(lr){14-15}\cmidrule(lr){16-17}
 &  &  & Full DP & Feature DP & Full DP & Feature DP & Full DP & Feature DP & Full DP & Feature DP & Full DP & Feature DP & Full DP & Feature DP & Full DP & Feature DP \\
\midrule
Right & $70.1_{\scriptscriptstyle 0.0}$ & $77.7_{\scriptscriptstyle 0.0}$ & $68.2_{\scriptscriptstyle 0.7}$ & $74.2_{\scriptscriptstyle 0.7}$ & $73.2_{\scriptscriptstyle 0.5}$ & $75.7_{\scriptscriptstyle 0.4}$ & $74.8_{\scriptscriptstyle 0.8}$ & $76.3_{\scriptscriptstyle 0.2}$ & $76.3_{\scriptscriptstyle 0.5}$ & $76.5_{\scriptscriptstyle 0.1}$ & $76.0_{\scriptscriptstyle 0.4}$ & $76.6_{\scriptscriptstyle 0.1}$ & $77.0_{\scriptscriptstyle 0.2}$ & $76.6_{\scriptscriptstyle 0.1}$ & $76.6_{\scriptscriptstyle 0.2}$ & $76.6_{\scriptscriptstyle 0.0}$ \\
Left & $69.3_{\scriptscriptstyle 0.0}$ & $75.0_{\scriptscriptstyle 0.0}$ & $65.1_{\scriptscriptstyle 3.6}$ & $70.3_{\scriptscriptstyle 2.1}$ & $72.7_{\scriptscriptstyle 1.8}$ & $71.8_{\scriptscriptstyle 1.3}$ & $77.0_{\scriptscriptstyle 3.5}$ & $73.3_{\scriptscriptstyle 0.7}$ & $79.9_{\scriptscriptstyle 2.7}$ & $73.2_{\scriptscriptstyle 0.5}$ & $79.1_{\scriptscriptstyle 1.5}$ & $72.5_{\scriptscriptstyle 0.3}$ & $81.6_{\scriptscriptstyle 1.3}$ & $72.5_{\scriptscriptstyle 0.2}$ & $81.4_{\scriptscriptstyle 0.5}$ & $72.5_{\scriptscriptstyle 0.2}$ \\
Mixed/Ambi & -- & -- & -- & -- & -- & -- & -- & -- & -- & -- & -- & -- & -- & -- & -- & -- \\
\bottomrule
\end{tabular}}
  }
\end{table*}
\begin{table*}[htbp]
\floatconts
  {tab:current_med_status_roc_auc_sem}{\caption{AUROC subgroup results for CURRENT\_MED\_STATUS. Entries are mean with standard error of the mean across seeds, reported in percentage points.}}{\centering
\scriptsize
\setlength{\tabcolsep}{3pt}
\renewcommand{\arraystretch}{1.15}
\resizebox{\textwidth}{!}{\begin{tabular}{lcccccccccccccccc}
\toprule
CURRENT\_MED\_STATUS & fMRI & fMRI+sensitive info ($\epsilon=\infty$) & \multicolumn{2}{c}{$\epsilon=1$} & \multicolumn{2}{c}{$\epsilon=2$} & \multicolumn{2}{c}{$\epsilon=4$} & \multicolumn{2}{c}{$\epsilon=8$} & \multicolumn{2}{c}{$\epsilon=16$} & \multicolumn{2}{c}{$\epsilon=32$} & \multicolumn{2}{c}{$\epsilon=64$} \\
\cmidrule(lr){4-5}\cmidrule(lr){6-7}\cmidrule(lr){8-9}\cmidrule(lr){10-11}\cmidrule(lr){12-13}\cmidrule(lr){14-15}\cmidrule(lr){16-17}
 &  &  & Full DP & Feature DP & Full DP & Feature DP & Full DP & Feature DP & Full DP & Feature DP & Full DP & Feature DP & Full DP & Feature DP & Full DP & Feature DP \\
\midrule
No Current Meds & $66.8_{\scriptscriptstyle 0.0}$ & $68.4_{\scriptscriptstyle 0.0}$ & $57.2_{\scriptscriptstyle 1.1}$ & $65.8_{\scriptscriptstyle 1.0}$ & $60.5_{\scriptscriptstyle 0.9}$ & $66.7_{\scriptscriptstyle 0.5}$ & $62.5_{\scriptscriptstyle 1.3}$ & $67.1_{\scriptscriptstyle 0.3}$ & $64.5_{\scriptscriptstyle 0.9}$ & $67.1_{\scriptscriptstyle 0.2}$ & $63.9_{\scriptscriptstyle 0.7}$ & $67.0_{\scriptscriptstyle 0.1}$ & $65.3_{\scriptscriptstyle 0.3}$ & $66.9_{\scriptscriptstyle 0.1}$ & $64.9_{\scriptscriptstyle 0.3}$ & $66.9_{\scriptscriptstyle 0.1}$ \\
On Current Meds & $34.3_{\scriptscriptstyle 0.0}$ & $62.9_{\scriptscriptstyle 0.0}$ & $63.4_{\scriptscriptstyle 8.0}$ & $52.6_{\scriptscriptstyle 4.8}$ & $80.3_{\scriptscriptstyle 3.3}$ & $55.1_{\scriptscriptstyle 3.0}$ & $83.4_{\scriptscriptstyle 4.0}$ & $53.7_{\scriptscriptstyle 2.2}$ & $86.0_{\scriptscriptstyle 2.4}$ & $54.9_{\scriptscriptstyle 1.4}$ & $75.1_{\scriptscriptstyle 4.0}$ & $55.4_{\scriptscriptstyle 0.8}$ & $86.3_{\scriptscriptstyle 1.6}$ & $55.4_{\scriptscriptstyle 0.6}$ & $80.9_{\scriptscriptstyle 1.8}$ & $54.9_{\scriptscriptstyle 0.6}$ \\
\bottomrule
\end{tabular}}
  }
\end{table*}
\begin{table*}[htbp]
\floatconts
  {tab:eye_status_at_scan_roc_auc_sem}{\caption{AUROC subgroup results for EYE\_STATUS\_AT\_SCAN. Entries are mean with standard error of the mean across seeds, reported in percentage points.}}{\centering
\scriptsize
\setlength{\tabcolsep}{3pt}
\renewcommand{\arraystretch}{1.15}
\resizebox{\textwidth}{!}{\begin{tabular}{lcccccccccccccccc}
\toprule
EYE\_STATUS\_AT\_SCAN & fMRI & fMRI+sensitive info ($\epsilon=\infty$) & \multicolumn{2}{c}{$\epsilon=1$} & \multicolumn{2}{c}{$\epsilon=2$} & \multicolumn{2}{c}{$\epsilon=4$} & \multicolumn{2}{c}{$\epsilon=8$} & \multicolumn{2}{c}{$\epsilon=16$} & \multicolumn{2}{c}{$\epsilon=32$} & \multicolumn{2}{c}{$\epsilon=64$} \\
\cmidrule(lr){4-5}\cmidrule(lr){6-7}\cmidrule(lr){8-9}\cmidrule(lr){10-11}\cmidrule(lr){12-13}\cmidrule(lr){14-15}\cmidrule(lr){16-17}
 &  &  & Full DP & Feature DP & Full DP & Feature DP & Full DP & Feature DP & Full DP & Feature DP & Full DP & Feature DP & Full DP & Feature DP & Full DP & Feature DP \\
\midrule
Eyes Open & $72.6_{\scriptscriptstyle 0.0}$ & $81.0_{\scriptscriptstyle 0.0}$ & $72.5_{\scriptscriptstyle 0.8}$ & $77.0_{\scriptscriptstyle 0.8}$ & $76.7_{\scriptscriptstyle 0.7}$ & $78.8_{\scriptscriptstyle 0.5}$ & $77.5_{\scriptscriptstyle 0.6}$ & $79.6_{\scriptscriptstyle 0.3}$ & $79.6_{\scriptscriptstyle 0.3}$ & $79.9_{\scriptscriptstyle 0.2}$ & $79.7_{\scriptscriptstyle 0.3}$ & $80.0_{\scriptscriptstyle 0.1}$ & $80.6_{\scriptscriptstyle 0.1}$ & $80.1_{\scriptscriptstyle 0.1}$ & $80.6_{\scriptscriptstyle 0.1}$ & $80.0_{\scriptscriptstyle 0.0}$ \\
Eyes Closed & $62.9_{\scriptscriptstyle 0.0}$ & $69.0_{\scriptscriptstyle 0.0}$ & $67.6_{\scriptscriptstyle 1.0}$ & $66.5_{\scriptscriptstyle 0.8}$ & $70.1_{\scriptscriptstyle 0.9}$ & $67.3_{\scriptscriptstyle 0.4}$ & $68.7_{\scriptscriptstyle 1.2}$ & $67.5_{\scriptscriptstyle 0.3}$ & $70.3_{\scriptscriptstyle 0.7}$ & $67.5_{\scriptscriptstyle 0.2}$ & $70.0_{\scriptscriptstyle 0.7}$ & $67.4_{\scriptscriptstyle 0.1}$ & $70.9_{\scriptscriptstyle 0.3}$ & $67.3_{\scriptscriptstyle 0.1}$ & $70.3_{\scriptscriptstyle 0.3}$ & $67.3_{\scriptscriptstyle 0.1}$ \\
\bottomrule
\end{tabular}}
  }
\end{table*}
\begin{table*}[htbp]
\floatconts
  {tab:fiq_roc_auc_sem}{\caption{AUROC subgroup results for FIQ. Entries are mean with standard error of the mean across seeds, reported in percentage points.}}{\centering
\scriptsize
\setlength{\tabcolsep}{3pt}
\renewcommand{\arraystretch}{1.15}
\resizebox{\textwidth}{!}{\begin{tabular}{lcccccccccccccccc}
\toprule
FIQ & fMRI & fMRI+sensitive info ($\epsilon=\infty$) & \multicolumn{2}{c}{$\epsilon=1$} & \multicolumn{2}{c}{$\epsilon=2$} & \multicolumn{2}{c}{$\epsilon=4$} & \multicolumn{2}{c}{$\epsilon=8$} & \multicolumn{2}{c}{$\epsilon=16$} & \multicolumn{2}{c}{$\epsilon=32$} & \multicolumn{2}{c}{$\epsilon=64$} \\
\cmidrule(lr){4-5}\cmidrule(lr){6-7}\cmidrule(lr){8-9}\cmidrule(lr){10-11}\cmidrule(lr){12-13}\cmidrule(lr){14-15}\cmidrule(lr){16-17}
 &  &  & Full DP & Feature DP & Full DP & Feature DP & Full DP & Feature DP & Full DP & Feature DP & Full DP & Feature DP & Full DP & Feature DP & Full DP & Feature DP \\
\midrule
$<85$ & -- & -- & -- & -- & -- & -- & -- & -- & -- & -- & -- & -- & -- & -- & -- & -- \\
85-99 & $74.6_{\scriptscriptstyle 0.0}$ & $86.2_{\scriptscriptstyle 0.0}$ & $69.6_{\scriptscriptstyle 0.9}$ & $77.8_{\scriptscriptstyle 1.5}$ & $75.3_{\scriptscriptstyle 0.9}$ & $80.4_{\scriptscriptstyle 0.9}$ & $78.9_{\scriptscriptstyle 1.2}$ & $81.0_{\scriptscriptstyle 0.6}$ & $80.5_{\scriptscriptstyle 0.6}$ & $81.2_{\scriptscriptstyle 0.4}$ & $80.3_{\scriptscriptstyle 0.5}$ & $81.2_{\scriptscriptstyle 0.2}$ & $80.6_{\scriptscriptstyle 0.3}$ & $81.3_{\scriptscriptstyle 0.1}$ & $80.0_{\scriptscriptstyle 0.2}$ & $81.4_{\scriptscriptstyle 0.1}$ \\
100-114 & $79.2_{\scriptscriptstyle 0.0}$ & $87.8_{\scriptscriptstyle 0.0}$ & $74.1_{\scriptscriptstyle 1.1}$ & $81.1_{\scriptscriptstyle 1.1}$ & $79.9_{\scriptscriptstyle 0.7}$ & $83.5_{\scriptscriptstyle 0.7}$ & $80.4_{\scriptscriptstyle 1.0}$ & $84.3_{\scriptscriptstyle 0.4}$ & $84.2_{\scriptscriptstyle 0.7}$ & $84.5_{\scriptscriptstyle 0.2}$ & $85.3_{\scriptscriptstyle 0.6}$ & $84.5_{\scriptscriptstyle 0.1}$ & $86.3_{\scriptscriptstyle 0.2}$ & $84.5_{\scriptscriptstyle 0.1}$ & $86.6_{\scriptscriptstyle 0.2}$ & $84.3_{\scriptscriptstyle 0.1}$ \\
\bottomrule
\end{tabular}}
  }
\end{table*}
\begin{table*}[htbp]
\floatconts
  {tab:piq_roc_auc_sem}{\caption{AUROC subgroup results for PIQ. Entries are mean with standard error of the mean across seeds, reported in percentage points.}}{\centering
\scriptsize
\setlength{\tabcolsep}{3pt}
\renewcommand{\arraystretch}{1.15}
\resizebox{\textwidth}{!}{\begin{tabular}{lcccccccccccccccc}
\toprule
PIQ & fMRI & fMRI+sensitive info ($\epsilon=\infty$) & \multicolumn{2}{c}{$\epsilon=1$} & \multicolumn{2}{c}{$\epsilon=2$} & \multicolumn{2}{c}{$\epsilon=4$} & \multicolumn{2}{c}{$\epsilon=8$} & \multicolumn{2}{c}{$\epsilon=16$} & \multicolumn{2}{c}{$\epsilon=32$} & \multicolumn{2}{c}{$\epsilon=64$} \\
\cmidrule(lr){4-5}\cmidrule(lr){6-7}\cmidrule(lr){8-9}\cmidrule(lr){10-11}\cmidrule(lr){12-13}\cmidrule(lr){14-15}\cmidrule(lr){16-17}
 &  &  & Full DP & Feature DP & Full DP & Feature DP & Full DP & Feature DP & Full DP & Feature DP & Full DP & Feature DP & Full DP & Feature DP & Full DP & Feature DP \\
\midrule
$<85$ & $66.7_{\scriptscriptstyle 0.0}$ & $92.0_{\scriptscriptstyle 0.0}$ & $65.5_{\scriptscriptstyle 1.4}$ & $81.7_{\scriptscriptstyle 2.5}$ & $81.1_{\scriptscriptstyle 1.8}$ & $84.0_{\scriptscriptstyle 1.2}$ & $82.9_{\scriptscriptstyle 1.0}$ & $84.5_{\scriptscriptstyle 0.6}$ & $86.4_{\scriptscriptstyle 0.9}$ & $85.6_{\scriptscriptstyle 0.5}$ & $84.4_{\scriptscriptstyle 1.2}$ & $85.9_{\scriptscriptstyle 0.3}$ & $86.1_{\scriptscriptstyle 0.5}$ & $86.0_{\scriptscriptstyle 0.2}$ & $85.7_{\scriptscriptstyle 0.7}$ & $86.1_{\scriptscriptstyle 0.2}$ \\
85-99 & $77.7_{\scriptscriptstyle 0.0}$ & $91.7_{\scriptscriptstyle 0.0}$ & $78.6_{\scriptscriptstyle 2.1}$ & $85.2_{\scriptscriptstyle 1.3}$ & $84.4_{\scriptscriptstyle 0.7}$ & $88.0_{\scriptscriptstyle 0.7}$ & $87.8_{\scriptscriptstyle 1.4}$ & $88.7_{\scriptscriptstyle 0.4}$ & $90.5_{\scriptscriptstyle 1.0}$ & $88.8_{\scriptscriptstyle 0.2}$ & $91.0_{\scriptscriptstyle 0.9}$ & $88.7_{\scriptscriptstyle 0.2}$ & $91.9_{\scriptscriptstyle 0.3}$ & $88.6_{\scriptscriptstyle 0.1}$ & $92.0_{\scriptscriptstyle 0.4}$ & $88.4_{\scriptscriptstyle 0.1}$ \\
\bottomrule
\end{tabular}}
  }
\end{table*}
\begin{table*}[htbp]
\floatconts
  {tab:viq_roc_auc_sem}{\caption{AUROC subgroup results for VIQ. Entries are mean with standard error of the mean across seeds, reported in percentage points.}}{\centering
\scriptsize
\setlength{\tabcolsep}{3pt}
\renewcommand{\arraystretch}{1.15}
\resizebox{\textwidth}{!}{\begin{tabular}{lcccccccccccccccc}
\toprule
VIQ & fMRI & fMRI+sensitive info ($\epsilon=\infty$) & \multicolumn{2}{c}{$\epsilon=1$} & \multicolumn{2}{c}{$\epsilon=2$} & \multicolumn{2}{c}{$\epsilon=4$} & \multicolumn{2}{c}{$\epsilon=8$} & \multicolumn{2}{c}{$\epsilon=16$} & \multicolumn{2}{c}{$\epsilon=32$} & \multicolumn{2}{c}{$\epsilon=64$} \\
\cmidrule(lr){4-5}\cmidrule(lr){6-7}\cmidrule(lr){8-9}\cmidrule(lr){10-11}\cmidrule(lr){12-13}\cmidrule(lr){14-15}\cmidrule(lr){16-17}
 &  &  & Full DP & Feature DP & Full DP & Feature DP & Full DP & Feature DP & Full DP & Feature DP & Full DP & Feature DP & Full DP & Feature DP & Full DP & Feature DP \\
\midrule
$<85$ & -- & -- & -- & -- & -- & -- & -- & -- & -- & -- & -- & -- & -- & -- & -- & -- \\
85-99 & $85.0_{\scriptscriptstyle 0.0}$ & $92.4_{\scriptscriptstyle 0.0}$ & $80.4_{\scriptscriptstyle 1.5}$ & $88.4_{\scriptscriptstyle 0.7}$ & $85.6_{\scriptscriptstyle 0.6}$ & $90.8_{\scriptscriptstyle 0.5}$ & $87.7_{\scriptscriptstyle 1.0}$ & $91.3_{\scriptscriptstyle 0.3}$ & $89.9_{\scriptscriptstyle 0.5}$ & $91.8_{\scriptscriptstyle 0.2}$ & $90.3_{\scriptscriptstyle 0.4}$ & $91.9_{\scriptscriptstyle 0.2}$ & $91.0_{\scriptscriptstyle 0.3}$ & $92.0_{\scriptscriptstyle 0.1}$ & $91.0_{\scriptscriptstyle 0.2}$ & $92.0_{\scriptscriptstyle 0.1}$ \\
100-114 & $71.5_{\scriptscriptstyle 0.0}$ & $85.2_{\scriptscriptstyle 0.0}$ & $70.9_{\scriptscriptstyle 1.3}$ & $78.8_{\scriptscriptstyle 1.2}$ & $74.7_{\scriptscriptstyle 1.0}$ & $80.3_{\scriptscriptstyle 0.7}$ & $78.5_{\scriptscriptstyle 1.4}$ & $80.8_{\scriptscriptstyle 0.3}$ & $81.3_{\scriptscriptstyle 0.9}$ & $80.6_{\scriptscriptstyle 0.2}$ & $81.1_{\scriptscriptstyle 0.7}$ & $80.2_{\scriptscriptstyle 0.1}$ & $82.7_{\scriptscriptstyle 0.4}$ & $79.9_{\scriptscriptstyle 0.1}$ & $82.6_{\scriptscriptstyle 0.3}$ & $79.8_{\scriptscriptstyle 0.1}$ \\
\bottomrule
\end{tabular}}
  }
\end{table*}

\begin{table*}[htbp]
\floatconts
  {tab:pad_subgroup_accuracy_all}{\caption{Subgroup accuracies across demographic and background attributes, restricted to groups with at least $16$ test examples. Columns show accuracy (\%) as mean (with standard error as subscript) computed across $10$ seeds. $n$ refers to the size of each subgroup. For each privacy budget, the higher of DP and FDP is shown in bold.}}

  {\centering
\scriptsize
\setlength{\tabcolsep}{3pt}
\renewcommand{\arraystretch}{1.15}
\resizebox{\textwidth}{!}{\begin{tabular}{llccccccccccccc}
\toprule
Attribute & Subgroup & $n$ & Image Only & Image+Metadata & \multicolumn{2}{c}{$\epsilon=1$} & \multicolumn{2}{c}{$\epsilon=4$} & \multicolumn{2}{c}{$\epsilon=16$} & \multicolumn{2}{c}{$\epsilon=64$} & \multicolumn{2}{c}{$\epsilon=256$} \\
\cmidrule(lr){6-7}\cmidrule(lr){8-9}\cmidrule(lr){10-11}\cmidrule(lr){12-13}\cmidrule(lr){14-15}
& & & & ($\epsilon=\infty$) & DP & FDP & DP & FDP & DP & FDP & DP & FDP & DP & FDP \\
\midrule
\multirow{7}{*}{Age} 
 & 35--45 & 17 & $74.71_{\scriptscriptstyle 0.90}$ & $92.94_{\scriptscriptstyle 0.78}$ & $23.53_{\scriptscriptstyle 0.00}$ & $\mathbf{65.88_{\scriptscriptstyle 0.78}}$ & $47.06_{\scriptscriptstyle 1.24}$ & $\mathbf{77.06_{\scriptscriptstyle 1.37}}$ & $70.59_{\scriptscriptstyle 1.24}$ & $\mathbf{75.88_{\scriptscriptstyle 1.37}}$ & $72.94_{\scriptscriptstyle 2.35}$ & $\mathbf{82.94_{\scriptscriptstyle 0.59}}$ & $81.18_{\scriptscriptstyle 1.18}$ & $\mathbf{81.76_{\scriptscriptstyle 2.05}}$ \\
 & 50--55 & 27 & $71.11_{\scriptscriptstyle 0.92}$ & $84.07_{\scriptscriptstyle 0.57}$ & $81.48_{\scriptscriptstyle 0.00}$ & $\mathbf{83.33_{\scriptscriptstyle 0.62}}$ & $\mathbf{82.22_{\scriptscriptstyle 0.49}}$ & $78.52_{\scriptscriptstyle 1.21}$ & $\mathbf{81.11_{\scriptscriptstyle 1.03}}$ & $\mathbf{81.11_{\scriptscriptstyle 0.66}}$ & $81.85_{\scriptscriptstyle 0.66}$ & $\mathbf{82.59_{\scriptscriptstyle 0.79}}$ & $81.48_{\scriptscriptstyle 0.00}$ & $\mathbf{85.19_{\scriptscriptstyle 0.00}}$ \\
 & 55--60 & 59 & $70.00_{\scriptscriptstyle 0.84}$ & $84.07_{\scriptscriptstyle 0.45}$ & $65.08_{\scriptscriptstyle 0.58}$ & $\mathbf{82.03_{\scriptscriptstyle 0.58}}$ & $77.29_{\scriptscriptstyle 0.81}$ & $\mathbf{83.56_{\scriptscriptstyle 0.76}}$ & $81.36_{\scriptscriptstyle 0.80}$ & $\mathbf{84.24_{\scriptscriptstyle 0.44}}$ & $\mathbf{86.95_{\scriptscriptstyle 0.51}}$ & $80.68_{\scriptscriptstyle 0.52}$ & $\mathbf{87.63_{\scriptscriptstyle 0.44}}$ & $83.22_{\scriptscriptstyle 0.47}$ \\
\bottomrule
\end{tabular}
}
  }
\end{table*}

\subsection{Group Privacy}
\label{sec:D4}

Across all experiments, we define our privacy units at the example level. We focus on this rather than patient-level DP (known also as ``user-level DP'' in the literature) in part because it is more common in the private deep learning literature, and also because it is challenging to get good utility at strong user-level privacy~\cite{charles2024finetuning}. However, \name is flexible enough to accommodate patient-level DP guarantees as well.

As an example, we use the sharp group privacy reductions of \cite{ganesh2024tight} to convert the example-level DP guarantees in \mimic and \pad to patient-level guarantees:

\begin{table}[htbp]
\floatconts
  {tab:group_privacy}{}{\centering
    {\begin{tabular}{@{}ccc@{}}
      \hline
      Example-level $\varepsilon$
        & \multicolumn{2}{c}{Patient-level $\varepsilon_{\mathsf{group}}$} \\
        & \mimic & \pad \\
      \hline
      1  & 355.043  & 14.164  \\
      2  & 683.627  & 33.569  \\
      4  & 1202.310 & 84.402  \\
      8  & 2023.8 & 219.381 \\
      16 & 3506.290 & 573.339 \\
      \hline
    \end{tabular}}
  }
\caption{Record-level vs.\ patient-level (group) privacy budget for \mimic and \pad.}
\end{table}

The \mimic train set contains at most 110 records per patient, whereas the \pad train set contains at most 10 records per patient. Moreover, for the example-level guarantees, we use the dataset-specific values of $\delta$ reported in \Cref{tab:dp_accounting_summary}: $\delta = 1/N^{1.1}$ for \mimic and \pad, where $N$ denotes the number of records in the training data ($N=44{,}903$ for MIMIC-MedMAP and $N=1{,}829$ for PAD-MedMAP). For patient-level DP, we set $\delta_{\mathsf{group}} = 1/P^{1.1}$, where $P$ is the number of unique patients in the training data ($\approx 12$k for \mimic and $\approx 1.1$k for \pad). As we can see, a very strong example-level guarantee still translates to a very weak group-level guarantee. This happens as the number of unique groups in the dataset is considerably lower than the number of data points. Generally, achieving good utility at strong user/patient-level DP is challenging, and continues to remain an open research problem.


\begin{thebibliography}{110}
\providecommand{\natexlab}[1]{#1}
\providecommand{\url}[1]{\texttt{#1}}
\expandafter\ifx\csname urlstyle\endcsname\relax
  \providecommand{\doi}[1]{doi: #1}\else
  \providecommand{\doi}{doi: \begingroup \urlstyle{rm}\Url}\fi

\bibitem[Abadi et~al.(2016)Abadi, Chu, Goodfellow, McMahan, Mironov, Talwar,
  and Zhang]{Abadi2016DP}
Martin Abadi, Andy Chu, Ian Goodfellow, H.~Brendan McMahan, Ilya Mironov, Kunal
  Talwar, and Li~Zhang.
\newblock Deep learning with differential privacy.
\newblock In \emph{Proceedings of the 2016 ACM SIGSAC Conference on Computer
  and Communications Security}, pages 308--318. ACM, 2016.
\newblock \doi{10.1145/2976749.2978318}.

\bibitem[Adnan et~al.(2022)Adnan, Kalra, Cresswell, Taylor, and
  Tizhoosh]{adnan2022federated}
Mohammed Adnan, Shivam Kalra, Jesse~C. Cresswell, Graham~W. Taylor, and
  Hamid~R. Tizhoosh.
\newblock Federated learning and differential privacy for medical image
  analysis.
\newblock \emph{Scientific Reports}, 12\penalty0 (1):\penalty0 1953, 2022.

\bibitem[Amal et~al.(2022)Amal, Safarnejad, Omiye, Ghanzouri, Cabot, and
  Ross]{amal2022use}
Saeed Amal, Lida Safarnejad, Jesutofunmi~A Omiye, Ilies Ghanzouri, John~Hanson
  Cabot, and Elsie~Gyang Ross.
\newblock Use of multi-modal data and machine learning to improve
  cardiovascular disease care.
\newblock \emph{Frontiers in cardiovascular medicine}, 9:\penalty0 840262,
  2022.

\bibitem[Bagdasaryan et~al.(2019)Bagdasaryan, Poursaeed, and
  Shmatikov]{bagdasaryan2019differential}
Eugene Bagdasaryan, Omid Poursaeed, and Vitaly Shmatikov.
\newblock {Differential Privacy Has Disparate Impact on Model Accuracy}.
\newblock \emph{Advances in neural information processing systems}, 32, 2019.
\newblock URL
  \url{https://proceedings.neurips.cc/paper/2019/hash/fc0de4e0396fff257ea362983c2dda5a-Abstract.html}.

\bibitem[Baltrušaitis et~al.(2019)Baltrušaitis, Ahuja, and
  Morency]{baltrusaitis2019multimodal}
Tadas Baltrušaitis, Chaitanya Ahuja, and Louis-Philippe Morency.
\newblock {Multimodal Machine Learning: A Survey and Taxonomy}.
\newblock \emph{IEEE Transactions on Pattern Analysis and Machine
  Intelligence}, 41\penalty0 (2):\penalty0 423--443, 2019.
\newblock \doi{10.1109/TPAMI.2018.2798607}.

\bibitem[{Brasil}(2018)]{brazil2018lgpd}
{Brasil}.
\newblock Lei geral de proteção de dados pessoais ({LGPD}), 2018.
\newblock URL
  \url{https://www.planalto.gov.br/ccivil_03/_ato2015-2018/2018/lei/l13709.htm}.
\newblock Lei n\textsuperscript{o} 13.709, de 14 de agosto de 2018.

\bibitem[Bulten et~al.(2022)Bulten, Kartasalo, Chen, Str{\"o}m, Pinckaers,
  Nagpal, Cai, Steiner, van Boven, Vink, et~al.]{bulten2022artificial}
Wouter Bulten, Kimmo Kartasalo, Po-Hsuan~Cameron Chen, Peter Str{\"o}m, Hans
  Pinckaers, Kunal Nagpal, Yuannan Cai, David~F Steiner, Hester van Boven,
  Robert Vink, et~al.
\newblock {Artificial intelligence for diagnosis and Gleason grading of
  prostate cancer: the PANDA challenge}.
\newblock \emph{Nature medicine}, 28\penalty0 (1):\penalty0 154--163, 2022.
\newblock \doi{10.1038/s41591-021-01620-2}.

\bibitem[Bustos et~al.(2020)Bustos, Pertusa, Salinas, and de~la
  Iglesia-Vay{\'a}]{bustos2020padchest}
Aurelia Bustos, Antonio Pertusa, Jose-Maria Salinas, and Maria de~la
  Iglesia-Vay{\'a}.
\newblock {PadChest}: A large chest x-ray image dataset with multi-label
  annotated reports.
\newblock \emph{Medical image analysis}, 66:\penalty0 101797, 2020.
\newblock \doi{10.1016/j.media.2020.101797}.

\bibitem[Cai and Zhu(2026)]{cai2026learning}
Jialing Cai and Fei Zhu.
\newblock Learning fair representations without labeling sensitive attribute
  via dynamic environment partitioning and invariant learning.
\newblock \emph{Inf. Process. Manag.}, 63\penalty0 (2):\penalty0 104469, 2026.

\bibitem[{\c{C}}all{\i} et~al.(2021){\c{C}}all{\i}, Sogancioglu, van Ginneken,
  van Leeuwen, and Murphy]{CALLI2021102125}
Erdi {\c{C}}all{\i}, Ecem Sogancioglu, Bram van Ginneken, Kicky~G. van Leeuwen,
  and Keelin Murphy.
\newblock Deep learning for chest x-ray analysis: A survey.
\newblock \emph{Medical Image Analysis}, 72:\penalty0 102125, 2021.
\newblock ISSN 1361-8415.
\newblock \doi{10.1016/j.media.2021.102125}.

\bibitem[Castillo et~al.(2021)Castillo, Steffens, Sim, and
  Caffery]{castillo2021effect}
Chelsea Castillo, Tom Steffens, Lawrence Sim, and Liam Caffery.
\newblock The effect of clinical information on radiology reporting: a
  systematic review.
\newblock \emph{Journal of medical radiation sciences}, 68\penalty0
  (1):\penalty0 60--74, 2021.

\bibitem[Charles et~al.(2025)Charles, Ganesh, McKenna, McMahan, Mitchell,
  Pillutla, and Rush]{charles2024finetuning}
Zachary Charles, Arun Ganesh, Ryan McKenna, H.~Brendan McMahan, Nicole
  Mitchell, Krishna Pillutla, and Keith Rush.
\newblock Learning with user-level differential privacy under fixed compute
  budgets.
\newblock In \emph{2025 IEEE Conference on Secure and Trustworthy Machine
  Learning (SaTML)}, pages 901--920. IEEE, 2025.
\newblock \doi{10.1109/SaTML64287.2025.00055}.

\bibitem[Chhetri et~al.(2026)Chhetri, Niroula, Shrestha, Shrestha, Anderson,
  Gyawali, Bazzani, and Bhattarai]{chhetri2026med}
Aavash Chhetri, Bibek Niroula, Pratik Shrestha, Yash~Raj Shrestha, Lesley~A.
  Anderson, Prashnna~K. Gyawali, Loris Bazzani, and Binod Bhattarai.
\newblock {Med-MMFL: {A} Multimodal Federated Learning Benchmark in
  Healthcare}, 2026.
\newblock URL \url{https://arxiv.org/abs/2602.04416}.

\bibitem[Chua et~al.(2024)Chua, Ghazi, Kamath, Kumar, Manurangsi, Sinha, and
  Zhang]{Chua2024DPImplementations}
Lynn Chua, Badih Ghazi, Pritish Kamath, Ravi Kumar, Pasin Manurangsi, Amer
  Sinha, and Chiyuan Zhang.
\newblock How private are {DP-SGD} implementations?
\newblock In \emph{Proceedings of the 41st International Conference on Machine
  Learning}, volume 235 of \emph{Proceedings of Machine Learning Research},
  pages 8904--8918. PMLR, 2024.
\newblock URL \url{https://proceedings.mlr.press/v235/chua24a.html}.

\bibitem[Cohen et~al.(2022)Cohen, Viviano, Bertin, Morrison, Torabian,
  Guarrera, Lungren, Chaudhari, Brooks, Hashir, and
  Bertrand]{cohen2022torchxrayvision}
Joseph~Paul Cohen, Joseph~D Viviano, Paul Bertin, Paul Morrison, Parsa
  Torabian, Matteo Guarrera, Matthew~P Lungren, Akshay Chaudhari, Rupert
  Brooks, Mohammad Hashir, and Hadrien Bertrand.
\newblock {TorchXRayVision: A library of chest X-ray datasets and models}.
\newblock In \emph{Proceedings of The 5th International Conference on Medical
  Imaging with Deep Learning}, volume 172 of \emph{Proceedings of Machine
  Learning Research}, pages 231--249. PMLR, 2022.
\newblock URL \url{https://proceedings.mlr.press/v172/cohen22a.html}.

\bibitem[Craddock et~al.(2013)Craddock, Benhajali, Chu, Chouinard, Evans,
  Jakab, Khundrakpam, Lewis, Li, Milham, Yan, and Bellec]{craddock2013neuro}
Cameron Craddock, Yassine Benhajali, Carlton Chu, Francois Chouinard, Alan
  Evans, Andr{\'a}s Jakab, Budhachandra~S. Khundrakpam, John~D. Lewis, Qingyang
  Li, Michael Milham, Chaogan Yan, and Pierre Bellec.
\newblock {The Neuro Bureau Preprocessing Initiative: open sharing of
  preprocessed neuroimaging data and derivatives}.
\newblock In \emph{Conference Abstract: Neuroinformatics 2013}. Frontiers,
  2013.
\newblock \doi{10.3389/conf.fninf.2013.09.00041}.

\bibitem[Cummings et~al.(2024)Cummings, Desfontaines, Evans, Geambasu, Huang,
  Jagielski, Kairouz, Kamath, Oh, Ohrimenko, et~al.]{cummings2023advancing}
Rachel Cummings, Damien Desfontaines, David Evans, Roxana Geambasu, Yangsibo
  Huang, Matthew Jagielski, Peter Kairouz, Gautam Kamath, Sewoong Oh, Olga
  Ohrimenko, et~al.
\newblock {Advancing Differential Privacy: Where We Are Now and Future
  Directions for Real-World Deployment}.
\newblock \emph{Harvard Data Science Review}, 2024.
\newblock \doi{10.1162/99608f92.d3197524}.

\bibitem[de~Verdier et~al.(2024)de~Verdier, Saluja, Gagnon, LaBella, Baid,
  Tahon, Foltyn-Dumitru, Zhang, Alafif, Baig, et~al.]{de20242024}
Maria~Correia de~Verdier, Rachit Saluja, Louis Gagnon, Dominic LaBella, Ujjwall
  Baid, Nourel~Hoda Tahon, Martha Foltyn-Dumitru, Jikai Zhang, Maram Alafif,
  Saif Baig, et~al.
\newblock {The 2024 Brain Tumor Segmentation (BraTS) Challenge: Glioma
  Segmentation on Post-treatment MRI}.
\newblock \emph{arXiv preprint arXiv:2405.18368}, 2024.
\newblock URL \url{https://arxiv.org/abs/2405.18368}.

\bibitem[Deng et~al.(2009)Deng, Dong, Socher, Li, {Kai Li}, and {Li
  Fei-Fei}]{5206848}
Jia Deng, Wei Dong, Richard Socher, Li-Jia Li, {Kai Li}, and {Li Fei-Fei}.
\newblock {ImageNet}: A large-scale hierarchical image database.
\newblock In \emph{2009 IEEE Conference on Computer Vision and Pattern
  Recognition}, pages 248--255, 2009.
\newblock \doi{10.1109/CVPR.2009.5206848}.

\bibitem[Di~Martino et~al.(2014)Di~Martino, Yan, Li, Denio, Castellanos,
  Alaerts, Anderson, Assaf, Bookheimer, Dapretto, et~al.]{di2014autism}
Adriana Di~Martino, Chao-Gan Yan, Qingyang Li, Erin Denio, Francisco~X
  Castellanos, Kaat Alaerts, Jeffrey~S Anderson, Michal Assaf, Susan~Y
  Bookheimer, Mirella Dapretto, et~al.
\newblock The autism brain imaging data exchange: towards a large-scale
  evaluation of the intrinsic brain architecture in autism.
\newblock \emph{Molecular psychiatry}, 19\penalty0 (6):\penalty0 659--667,
  2014.
\newblock \doi{10.1038/mp.2013.78}.

\bibitem[Di~Martino et~al.(2017)Di~Martino, O'Connor, Chen, Alaerts, Anderson,
  Assaf, Balsters, Baxter, Beggiato, Bernaerts, et~al.]{di2017enhancing}
Adriana Di~Martino, David O'Connor, Bosi Chen, Kaat Alaerts, Jeffrey~S
  Anderson, Michal Assaf, Joshua~H Balsters, Leslie Baxter, Anita Beggiato,
  Sylvie Bernaerts, et~al.
\newblock Enhancing studies of the connectome in autism using the autism brain
  imaging data exchange ii.
\newblock \emph{Scientific data}, 4\penalty0 (1):\penalty0 1--15, 2017.
\newblock \doi{10.1038/sdata.2017.10}.

\bibitem[du~Terrail et~al.(2022)du~Terrail, Ayed, Cyffers, Grimberg, He, Loeb,
  Mangold, Marchand, Marfoq, Mushtaq, Muzellec, Philippenko, Silva, Telenczuk,
  Albarqouni, Avestimehr, Bellet, Dieuleveut, Jaggi, Karimireddy, Lorenzi,
  Neglia, Tommasi, and Andreux]{terrail2022flamby}
Jean~Ogier du~Terrail, Samy{-}Safwan Ayed, Edwige Cyffers, Felix Grimberg,
  Chaoyang He, Regis Loeb, Paul Mangold, Tanguy Marchand, Othmane Marfoq, Erum
  Mushtaq, Boris Muzellec, Constantin Philippenko, Santiago Silva, Maria
  Telenczuk, Shadi Albarqouni, Salman Avestimehr, Aur{\'{e}}lien Bellet,
  Aymeric Dieuleveut, Martin Jaggi, Sai~Praneeth Karimireddy, Marco Lorenzi,
  Giovanni Neglia, Marc Tommasi, and Mathieu Andreux.
\newblock {FLamby: Datasets and Benchmarks for Cross-Silo Federated Learning in
  Realistic Healthcare Settings}.
\newblock In \emph{Advances in Neural Information Processing Systems}, 2022.

\bibitem[Dvornek et~al.(2017)Dvornek, Ventola, Pelphrey, and
  Duncan]{dvornek2017identifying}
Nicha~C. Dvornek, Pamela Ventola, Kevin~A. Pelphrey, and James~S. Duncan.
\newblock {Identifying Autism from Resting-State fMRI Using Long Short-Term
  Memory Networks}.
\newblock In \emph{Machine Learning in Medical Imaging}, volume 10541, pages
  362--370. Springer, September 2017.
\newblock \doi{10.1007/978-3-319-67389-9_42}.

\bibitem[Dvornek et~al.(2018)Dvornek, Ventola, and
  Duncan]{dvornek2018combining}
Nicha~C Dvornek, Pamela Ventola, and James~S Duncan.
\newblock Combining phenotypic and resting-state fmri data for autism
  classification with recurrent neural networks.
\newblock In \emph{2018 IEEE 15th International Symposium on Biomedical Imaging
  (ISBI 2018)}, pages 725--728. IEEE, 2018.

\bibitem[Dwork and Roth(2014)]{dwork2014algorithmic}
Cynthia Dwork and Aaron Roth.
\newblock The algorithmic foundations of differential privacy.
\newblock \emph{Foundations and trends{\textregistered} in theoretical computer
  science}, 9\penalty0 (3--4):\penalty0 211--407, 2014.
\newblock \doi{10.1561/0400000042}.

\bibitem[Dwork et~al.(2006)Dwork, McSherry, Nissim, and Smith]{DMNS}
Cynthia Dwork, Frank McSherry, Kobbi Nissim, and Adam Smith.
\newblock {Calibrating Noise to Sensitivity in Private Data Analysis}.
\newblock In \emph{Proc. of Theory of Cryptography Conference (TCC)}, 2006.

\bibitem[Elsharief et~al.(2025)Elsharief, Shurrab, Jorf, Lopez, Geras, and
  Shamout]{elsharief2025medmod}
Shaza Elsharief, Saeed Shurrab, Baraa~Al Jorf, Leopoldo Julian~Lechuga Lopez,
  Krzysztof~J. Geras, and Farah~E. Shamout.
\newblock {MedMod: Multimodal Benchmark for Medical Prediction Tasks with
  Electronic Health Records and Chest X-Ray Scans}.
\newblock In \emph{Proceedings of the sixth Conference on Health, Inference,
  and Learning}, volume 287 of \emph{Proceedings of Machine Learning Research},
  pages 781--803. PMLR, 25--27 Jun 2025.

\bibitem[Fang et~al.(2022)Fang, Ilharco, Wortsman, Wan, Shankar, Dave, and
  Schmidt]{fang2022data}
Alex Fang, Gabriel Ilharco, Mitchell Wortsman, Yuhao Wan, Vaishaal Shankar,
  Achal Dave, and Ludwig Schmidt.
\newblock {Data Determines Distributional Robustness in Contrastive
  Language-Image Pre-training (CLIP)}.
\newblock In \emph{Proceedings of the 39th International Conference on Machine
  Learning}, volume 162 of \emph{Proceedings of Machine Learning Research},
  pages 6216--6234. PMLR, 2022.

\bibitem[Farmer et~al.(2020)Farmer, Bourne, O'Connor, Jarvik, and
  Buchbinder]{farmer202enhancing}
Caitlin~I. Farmer, Allison~M. Bourne, Denise O'Connor, Jeffrey~G. Jarvik, and
  Rachelle Buchbinder.
\newblock Enhancing clinician and patient understanding of radiology reports: a
  scoping review of international guidelines.
\newblock \emph{Insights into Imaging}, 11\penalty0 (1):\penalty0 62, 2020.
\newblock ISSN 1869-4101.
\newblock \doi{10.1186/s13244-020-00864-9}.
\newblock URL \url{https://doi.org/10.1186/s13244-020-00864-9}.

\bibitem[Faustini et~al.(2026)Faustini, McIver, Sullivan, and
  Dras]{faustini2025identification}
Pedro Faustini, Annabelle McIver, Ryan Sullivan, and Mark Dras.
\newblock De-identification of clinical data: A systematic review of free text,
  image and tabular data approaches.
\newblock \emph{International Journal of Medical Informatics}, 208:\penalty0
  106225, 2026.
\newblock \doi{10.1016/j.ijmedinf.2025.106225}.

\bibitem[Fellbaum(1998)]{10.7551/mitpress/7287.001.0001}
Christiane Fellbaum, editor.
\newblock \emph{{WordNet}: An Electronic Lexical Database}.
\newblock The MIT Press, 05 1998.
\newblock ISBN 9780262272551.
\newblock \doi{10.7551/mitpress/7287.001.0001}.
\newblock URL \url{https://doi.org/10.7551/mitpress/7287.001.0001}.

\bibitem[Feng et~al.(2023)Feng, Bose, Zhang, Hebbar, Ramakrishna, Gupta, Zhang,
  Avestimehr, and Narayanan]{feng2023fedmultimodal}
Tiantian Feng, Digbalay Bose, Tuo Zhang, Rajat Hebbar, Anil Ramakrishna, Rahul
  Gupta, Mi~Zhang, Salman Avestimehr, and Shrikanth Narayanan.
\newblock {FedMultimodal: A Benchmark for Multimodal Federated Learning}.
\newblock In \emph{Proceedings of the 29th ACM SIGKDD Conference on Knowledge
  Discovery and Data Mining}, pages 4035--4045. Association for Computing
  Machinery, 2023.
\newblock ISBN 9798400701030.
\newblock \doi{10.1145/3580305.3599825}.

\bibitem[Ford et~al.(2025)Ford, Pillinger, Stewart, Jones, Roberts, Casey,
  Goddard, and Nenadic]{ford2025patient}
Elizabeth Ford, Simon Pillinger, Robert Stewart, Kerina Jones, Angus Roberts,
  Arlene Casey, Katie Goddard, and Goran Nenadic.
\newblock What is the patient re-identification risk from using de-identified
  clinical free text data for health research?
\newblock \emph{AI and Ethics}, 5\penalty0 (5):\penalty0 4441--4454, 2025.

\bibitem[Fredrikson et~al.(2015)Fredrikson, Jha, and
  Ristenpart]{fredrikson2015model}
Matt Fredrikson, Somesh Jha, and Thomas Ristenpart.
\newblock {Model Inversion Attacks that Exploit Confidence Information and
  Basic Countermeasures}.
\newblock In \emph{{ACM} {SIGSAC} CCS}, pages 1322--1333. {ACM}, 2015.

\bibitem[Fredrikson et~al.(2014)Fredrikson, Lantz, Jha, Lin, Page, and
  Ristenpart]{fredrikson2014privacy}
Matthew Fredrikson, Eric Lantz, Somesh Jha, Simon~M. Lin, David Page, and
  Thomas Ristenpart.
\newblock {Privacy in Pharmacogenetics: An End-to-End Case Study of
  Personalized Warfarin Dosing}.
\newblock In \emph{Proceedings of the 23rd {USENIX} Security Symposium}, pages
  17--32. {USENIX} Association, 2014.

\bibitem[Ganesh(2024)]{ganesh2024tight}
Arun Ganesh.
\newblock Tight group-level {DP} guarantees for {DP-SGD} with sampling via
  mixture of gaussians mechanisms, 2024.
\newblock URL \url{https://arxiv.org/abs/2401.10294}.

\bibitem[{Gemma Team} et~al.(2025){Gemma Team}, Kamath, Ferret, Pathak,
  Vieillard, et~al.]{gemma3-techreport}
{Gemma Team}, Aishwarya Kamath, Johan Ferret, Shreya Pathak, Nino Vieillard,
  et~al.
\newblock Gemma 3 technical report, 2025.
\newblock URL \url{https://arxiv.org/abs/2503.19786}.

\bibitem[Gulrajani and Lopez{-}Paz(2021)]{gulrajani2021search}
Ishaan Gulrajani and David Lopez{-}Paz.
\newblock {In Search of Lost Domain Generalization}.
\newblock In \emph{International Conference on Learning Representations}, 2021.

\bibitem[Hao et~al.(2025)Hao, Cheng, Li, Li, Di, Zeng, Jin, Han, Liu, Wang,
  Luo, Zeng, and Li]{hao2025multimodal}
Yan Hao, Chao Cheng, Juanjuan Li, Hongwen Li, Xingsi Di, Xiaoxia Zeng, Shoumei
  Jin, Xiaodong Han, Chongsong Liu, Qianqian Wang, Bingying Luo, Xianhai Zeng,
  and Ke~Li.
\newblock Multimodal integration in health care: development with applications
  in disease management.
\newblock \emph{Journal of medical Internet research}, 27:\penalty0 e76557,
  2025.

\bibitem[Harrison et~al.(2015)Harrison, Woolrich, Robinson, Glasser, Beckmann,
  Jenkinson, and Smith]{harrison2015large}
Samuel~J Harrison, Mark~W Woolrich, Emma~C Robinson, Matthew~F Glasser,
  Christian~F Beckmann, Mark Jenkinson, and Stephen~M Smith.
\newblock {Large-scale Probabilistic Functional Modes from resting state fMRI}.
\newblock \emph{NeuroImage}, 109:\penalty0 217--231, 2015.

\bibitem[Hayat et~al.(2022)Hayat, Geras, and Shamout]{hayat2022medfuse}
Nasir Hayat, Krzysztof~J. Geras, and Farah~E. Shamout.
\newblock {MedFuse: Multi-modal fusion with clinical time-series data and chest
  X-ray images}.
\newblock In \emph{Proceedings of the 7th Machine Learning for Healthcare
  Conference}, volume 182 of \emph{Proceedings of Machine Learning Research},
  pages 479--503. {PMLR}, 2022.
\newblock URL \url{https://proceedings.mlr.press/v182/hayat22a.html}.

\bibitem[Heinsfeld et~al.(2018)Heinsfeld, Franco, Craddock, Buchweitz, and
  Meneguzzi]{heinsfeld2018identification}
Anibal~S{\'o}lon Heinsfeld, Alexandre~Rosa Franco, R~Cameron Craddock, Augusto
  Buchweitz, and Felipe Meneguzzi.
\newblock Identification of autism spectrum disorder using deep learning and
  the abide dataset.
\newblock \emph{NeuroImage: clinical}, 17:\penalty0 16--23, 2018.

\bibitem[Hsieh et~al.(2023)Hsieh, Nobre, Sousa, Ouyang, Brereton, Nascimento,
  Jorge, and Moreira]{hsieh2023mdf}
Chihcheng Hsieh, Isabel~Blanco Nobre, Sandra~Costa Sousa, Chun Ouyang, Margot
  Brereton, Jacinto~C Nascimento, Joaquim Jorge, and Catarina Moreira.
\newblock {MDF-Net for abnormality detection by fusing X-rays with clinical
  data}.
\newblock \emph{Scientific Reports}, 13\penalty0 (1):\penalty0 15873, 2023.

\bibitem[Huerta and Lord(2012)]{huerta2012diagnostic}
Marisela Huerta and Catherine Lord.
\newblock Diagnostic evaluation of autism spectrum disorders.
\newblock \emph{Pediatric Clinics of North America}, 59\penalty0 (1):\penalty0
  103, 2012.

\bibitem[Hwang et~al.(2025)Hwang, Goo, and Park]{hwang2025ai}
Eui~Jin Hwang, Jin~Mo Goo, and Chang~Min Park.
\newblock Ai applications for thoracic imaging: considerations for best
  practice.
\newblock \emph{Radiology}, 314\penalty0 (2):\penalty0 e240650, 2025.

\bibitem[Irvin et~al.(2019)Irvin, Rajpurkar, Ko, Yu, Ciurea-Ilcus, Chute,
  Marklund, Haghgoo, Ball, Shpanskaya, et~al.]{irvin2019chexpert}
Jeremy Irvin, Pranav Rajpurkar, Michael Ko, Yifan Yu, Silviana Ciurea-Ilcus,
  Chris Chute, Henrik Marklund, Behzad Haghgoo, Robyn Ball, Katie Shpanskaya,
  et~al.
\newblock {CheXpert: A Large Chest Radiograph Dataset with Uncertainty Labels
  and Expert Comparison}.
\newblock In \emph{Proceedings of the AAAI conference on artificial
  intelligence}, volume~33, pages 590--597, 2019.

\bibitem[Jayaraman and Evans(2022)]{jayaram2022attribute}
Bargav Jayaraman and David Evans.
\newblock {Are Attribute Inference Attacks Just Imputation?}
\newblock In \emph{{ACM} {SIGSAC} {CCS}}, pages 1569--1582. {ACM}, 2022.

\bibitem[Jin et~al.(2021)Jin, Pan, Oufattole, Weng, Fang, and
  Szolovits]{jin2021whatdisease}
Di~Jin, Eileen Pan, Nassim Oufattole, Wei-Hung Weng, Hanyi Fang, and Peter
  Szolovits.
\newblock {What Disease Does This Patient Have? A Large-Scale Open Domain
  Question Answering Dataset from Medical Exams}.
\newblock \emph{Applied Sciences}, 11\penalty0 (14):\penalty0 6421, 2021.
\newblock \doi{10.3390/app11146421}.

\bibitem[Johnson et~al.(2024{\natexlab{a}})Johnson, Lungren, Peng, Lu, Mark,
  Berkowitz, and Horng]{PhysioNet-mimic-cxr-jpg-2.1.0}
Alistair Johnson, Matthew Lungren, Yifan Peng, Zhiyong Lu, Roger Mark, Seth
  Berkowitz, and Steven Horng.
\newblock {MIMIC-CXR-JPG - chest radiographs with structured labels}.
\newblock \emph{{PhysioNet}}, March 2024{\natexlab{a}}.
\newblock \doi{10.13026/jsn5-t979}.
\newblock URL \url{https://doi.org/10.13026/jsn5-t979}.
\newblock Version 2.1.0.

\bibitem[Johnson et~al.(2024{\natexlab{b}})Johnson, Pollard, Mark, Berkowitz,
  and Horng]{PhysioNet-mimic-cxr-2.1.0}
Alistair Johnson, Tom Pollard, Roger Mark, Seth Berkowitz, and Steven Horng.
\newblock {MIMIC-CXR Database}.
\newblock \emph{{PhysioNet}}, jul 2024{\natexlab{b}}.
\newblock \doi{10.13026/4jqj-jw95}.
\newblock URL \url{https://doi.org/10.13026/4jqj-jw95}.
\newblock Version 2.1.0.

\bibitem[Johnson et~al.(2023)Johnson, Bulgarelli, Shen, Gayles, Shammout,
  Horng, Pollard, Hao, Moody, Gow, wei H.~Lehman, Celi, and
  Mark]{johnson2023mimiciv}
Alistair E.~W. Johnson, Lucas Bulgarelli, Lu~Shen, Alvin Gayles, Ayad Shammout,
  Steven Horng, Tom~J. Pollard, Sicheng Hao, Benjamin Moody, Brian Gow, Li~wei
  H.~Lehman, Leo~A. Celi, and Roger~G. Mark.
\newblock {MIMIC-IV, a freely accessible electronic health record dataset}.
\newblock \emph{Scientific Data}, 10, January 2023.
\newblock ISSN 2052-4463.
\newblock \doi{10.1038/s41597-022-01899-x}.

\bibitem[Jones et~al.(2020)Jones, Ford, Lea, Griffiths, Hassan, Heys, Squires,
  and Nenadic]{jones2020toward}
Kerina~H Jones, Elizabeth~M Ford, Nathan Lea, Lucy~J Griffiths, Lamiece Hassan,
  Sharon Heys, Emma Squires, and Goran Nenadic.
\newblock Toward the development of data governance standards for using
  clinical free-text data in health research: position paper.
\newblock \emph{Journal of medical Internet research}, 22\penalty0
  (6):\penalty0 e16760, 2020.

\bibitem[Kim et~al.(2021)Kim, Park, Hwang, Lee, and Park]{kim2021applications}
Yisak Kim, Ji~Yoon Park, Eui~Jin Hwang, Sang~Min Lee, and Chang~Min Park.
\newblock Applications of artificial intelligence in the thorax: a narrative
  review focusing on thoracic radiology.
\newblock \emph{Journal of Thoracic Disease}, 13\penalty0 (12):\penalty0 6943,
  2021.

\bibitem[Koh et~al.(2021)Koh, Sagawa, Marklund, Xie, Zhang, Balsubramani, Hu,
  Yasunaga, Phillips, Gao, Lee, David, Stavness, Guo, Earnshaw, Haque, Beery,
  Leskovec, Kundaje, Pierson, Levine, Finn, and Liang]{koh2021wilds}
Pang~Wei Koh, Shiori Sagawa, Henrik Marklund, Sang~Michael Xie, Marvin Zhang,
  Akshay Balsubramani, Weihua Hu, Michihiro Yasunaga, Richard~Lanas Phillips,
  Irena Gao, Tony Lee, Etienne David, Ian Stavness, Wei Guo, Berton Earnshaw,
  Imran~S. Haque, Sara~M. Beery, Jure Leskovec, Anshul Kundaje, Emma Pierson,
  Sergey Levine, Chelsea Finn, and Percy Liang.
\newblock {WILDS}: A benchmark of in-the-wild distribution shifts.
\newblock In \emph{Proceedings of the 38th International Conference on Machine
  Learning}, volume 139 of \emph{Proceedings of Machine Learning Research},
  pages 5637--5664. {PMLR}, 2021.
\newblock URL \url{https://proceedings.mlr.press/v139/koh21a.html}.

\bibitem[Le and Yang(2015)]{le2015tinyimagenet}
Ya~Le and Xuan Yang.
\newblock {Tiny ImageNet Visual Recognition Challenge}.
\newblock CS231n Course Project, Stanford University, 2015.
\newblock URL
  \url{https://cs231n.stanford.edu/reports/2015/pdfs/yle_project.pdf}.
\newblock Tiny-ImageNet-200 dataset:
  \url{http://cs231n.stanford.edu/tiny-imagenet-200.zip}.

\bibitem[Lebeda et~al.(2025)Lebeda, Regehr, Kamath, and
  Steinke]{Lebeda2025Accounting}
Christian~Janos Lebeda, Matthew Regehr, Gautam Kamath, and Thomas Steinke.
\newblock Avoiding pitfalls for privacy accounting of subsampled mechanisms
  under composition.
\newblock In \emph{2025 IEEE Conference on Secure and Trustworthy Machine
  Learning (SaTML)}, pages 996--1006. IEEE, 2025.
\newblock \doi{10.1109/SaTML64287.2025.00060}.

\bibitem[Levy et~al.(2021)Levy, Sun, Amin, Kale, Kulesza, Mohri, and
  Suresh]{levy2021learning}
Daniel Levy, Ziteng Sun, Kareem Amin, Satyen Kale, Alex Kulesza, Mehryar Mohri,
  and Ananda~Theertha Suresh.
\newblock Learning with user-level privacy.
\newblock \emph{Advances in Neural Information Processing Systems},
  34:\penalty0 12466--12479, 2021.

\bibitem[Li and Qin(2017)]{li2017anonymizing}
Xiao-Bai Li and Jialun Qin.
\newblock Anonymizing and sharing medical text records.
\newblock \emph{Information Systems Research}, 28\penalty0 (2):\penalty0
  332--352, 2017.

\bibitem[Litjens et~al.(2018)Litjens, Bandi, Ehteshami~Bejnordi, Geessink,
  Balkenhol, Bult, Halilovic, Hermsen, van~de Loo, Vogels,
  et~al.]{litjens20181399}
Geert Litjens, Peter Bandi, Babak Ehteshami~Bejnordi, Oscar Geessink, Maschenka
  Balkenhol, Peter Bult, Altuna Halilovic, Meyke Hermsen, Rob van~de Loo, Rob
  Vogels, et~al.
\newblock {1399 H\&E-stained sentinel lymph node sections of breast cancer
  patients: the CAMELYON dataset}.
\newblock \emph{GigaScience}, 7\penalty0 (6):\penalty0 giy065, 2018.
\newblock \doi{10.1093/gigascience/giy065}.

\bibitem[Lord et~al.(2020)Lord, Brugha, Charman, Cusack, Dumas, Frazier, Jones,
  Jones, Pickles, State, et~al.]{lord2020autism}
Catherine Lord, Traolach~S Brugha, Tony Charman, James Cusack, Guillaume Dumas,
  Thomas Frazier, Emily~JH Jones, Rebecca~M Jones, Andrew Pickles, Matthew~W
  State, et~al.
\newblock Autism spectrum disorder.
\newblock \emph{Nature reviews Disease primers}, 6\penalty0 (1):\penalty0 5,
  2020.

\bibitem[Mahloujifar et~al.(2025)Mahloujifar, Guo, Suh, and
  Chaudhuri]{mahloujifar2025machinelearningprivacyprotected}
Saeed Mahloujifar, Chuan Guo, G.~Edward Suh, and Kamalika Chaudhuri.
\newblock {Machine Learning with Privacy for Protected Attributes}.
\newblock In \emph{2025 IEEE Symposium on Security and Privacy (SP)}, 2025.
\newblock \doi{10.1109/SP61157.2025.00179}.

\bibitem[Malo et~al.(2026)Malo, Bouhouita-Guermech, Gallois, Ravitsky,
  {{Bridge2AI Voice Consortium}}, and B{\'e}lisle-Pipon]{malo2026using}
Marie-Fran{\c{c}}oise Malo, Sarah Bouhouita-Guermech, Hortense Gallois, Vardit
  Ravitsky, {{Bridge2AI Voice Consortium}}, and Jean-Christophe
  B{\'e}lisle-Pipon.
\newblock Using voice and speech data in healthcare: a scoping review of the
  ethical, legal and social implications.
\newblock \emph{Frontiers in Digital Health}, 8:\penalty0 1750111, 2026.
\newblock \doi{10.3389/fdgth.2026.1750111}.

\bibitem[Marafioti et~al.(2025)Marafioti, Zohar, Farré, Noyan, Bakouch,
  Cuenca, Zakka, Allal, Lozhkov, Tazi, Srivastav, Lochner, Larcher, Morlon,
  Tunstall, von Werra, and Wolf]{marafioti2025smolvlmredefiningsmallefficient}
Andrés Marafioti, Orr Zohar, Miquel Farré, Merve Noyan, Elie Bakouch, Pedro
  Cuenca, Cyril Zakka, Loubna~Ben Allal, Anton Lozhkov, Nouamane Tazi, Vaibhav
  Srivastav, Joshua Lochner, Hugo Larcher, Mathieu Morlon, Lewis Tunstall,
  Leandro von Werra, and Thomas Wolf.
\newblock {SmolVLM: Redefining small and efficient multimodal models}, 2025.
\newblock URL \url{https://arxiv.org/abs/2504.05299}.

\bibitem[Menze et~al.(2015)Menze, Jakab, Bauer, Kalpathy-Cramer, Farahani,
  Kirby, Burren, Porz, Slotboom, Wiest, et~al.]{menze2014multimodal}
Bjoern~H. Menze, Andras Jakab, Stefan Bauer, Jayashree Kalpathy-Cramer, Keyvan
  Farahani, Justin Kirby, Yuliya Burren, Nicole Porz, Johannes Slotboom, Roland
  Wiest, et~al.
\newblock {The Multimodal Brain Tumor Image Segmentation Benchmark (BRATS)}.
\newblock \emph{IEEE Transactions on Medical Imaging}, 34\penalty0
  (10):\penalty0 1993--2024, October 2015.
\newblock \doi{10.1109/TMI.2014.2377694}.

\bibitem[{ML Foundations}(2022)]{mlfoundations_imagenet_captions}
{ML Foundations}.
\newblock imagenet-captions: Release of imagenet-captions.
\newblock \url{https://github.com/mlfoundations/imagenet-captions}, 2022.
\newblock GitHub repository, accessed April 6, 2026.

\bibitem[Mohsen et~al.(2022)Mohsen, Ali, El~Hajj, and
  Shah]{mohsen2022artificial}
Farida Mohsen, Hazrat Ali, Nady El~Hajj, and Zubair Shah.
\newblock Artificial intelligence-based methods for fusion of electronic health
  records and imaging data.
\newblock \emph{Scientific Reports}, 12\penalty0 (1):\penalty0 17981, 2022.

\bibitem[Nash et~al.(2020)Nash, Kadavigere, Andrade, Sukumar, Chawla, Shenoy,
  Pande, Huddart, Pai, and Saravu]{nash2020deep}
Madlen Nash, Rajagopal Kadavigere, Jasbon Andrade, Cynthia~Amrutha Sukumar,
  Kiran Chawla, Vishnu~Prasad Shenoy, Tripti Pande, Sophie Huddart, Madhukar
  Pai, and Kavitha Saravu.
\newblock Deep learning, computer-aided radiography reading for tuberculosis: a
  diagnostic accuracy study from a tertiary hospital in india.
\newblock \emph{Scientific reports}, 10\penalty0 (1):\penalty0 210, 2020.

\bibitem[Nguyen et~al.(2022{\natexlab{a}})Nguyen, Lam, Le, Pham, Tran, Nguyen,
  Le, Pham, Tong, Dinh, et~al.]{nguyen2022vindr}
Ha~Q Nguyen, Khanh Lam, Linh~T Le, Hieu~H Pham, Dat~Q Tran, Dung~B Nguyen,
  Dung~D Le, Chi~M Pham, Hang~TT Tong, Diep~H Dinh, et~al.
\newblock {VinDr-CXR: An open dataset of chest X-rays with radiologist’s
  annotations}.
\newblock \emph{Scientific Data}, 9\penalty0 (1):\penalty0 429,
  2022{\natexlab{a}}.

\bibitem[Nguyen et~al.(2022{\natexlab{b}})Nguyen, Nguyen, Nguyen, Nguyen, Pham,
  and Nguyen]{nguyen2022deployment}
Ngoc~Huy Nguyen, Ha~Quy Nguyen, Nghia~Trung Nguyen, Thang~Viet Nguyen, Hieu~Huy
  Pham, and Tuan Ngoc-Minh Nguyen.
\newblock Deployment and validation of an ai system for detecting abnormal
  chest radiographs in clinical settings.
\newblock \emph{Frontiers in Digital Health}, 4:\penalty0 890759,
  2022{\natexlab{b}}.

\bibitem[{NICE}(2011)]{NICE_CG128_2011}
{NICE}.
\newblock Autism spectrum disorder in under 19s: recognition, referral and
  diagnosis.
\newblock Clinical guideline CG128, National Institute for Health and Care
  Excellence, 2011.
\newblock URL \url{https://www.nice.org.uk/guidance/cg128}.
\newblock Published 28 September 2011; last updated 20 December 2017.

\bibitem[{NICE}(2012)]{NICE_CG142_2012}
{NICE}.
\newblock Autism spectrum disorder in adults: diagnosis and management, 2012.
\newblock URL \url{https://www.nice.org.uk/guidance/cg142}.
\newblock Clinical guideline CG142. Published 27 June 2012. Last updated 14
  June 2021.

\bibitem[{OpenAI}(2025)]{openai2025healthbench}
{OpenAI}.
\newblock {Introducing HealthBench: An evaluation for AI systems and human
  health}.
\newblock \url{https://openai.com/index/healthbench/}, May 2025.

\bibitem[Pacheco and Krohling(2020)]{pacheco2020impact}
Andre~GC Pacheco and Renato~A Krohling.
\newblock The impact of patient clinical information on automated skin cancer
  detection.
\newblock \emph{Computers in biology and medicine}, 116:\penalty0 103545, 2020.

\bibitem[Pacheco et~al.(2020)Pacheco, Lima, Salomao, Krohling, Biral,
  De~Angelo, Alves~Jr, Esgario, Simora, Castro, et~al.]{pacheco2020pad}
Andre~GC Pacheco, Gustavo~R Lima, Amanda~S Salomao, Breno Krohling, Igor~P
  Biral, Gabriel~G De~Angelo, F{\'a}bio~CR Alves~Jr, Jos{\'e}~GM Esgario,
  Alana~C Simora, Pedro~BC Castro, et~al.
\newblock {PAD-UFES-20: A skin lesion dataset composed of patient data and
  clinical images collected from smartphones}.
\newblock \emph{Data in brief}, 32:\penalty0 106221, 2020.

\bibitem[Parisot et~al.(2018)Parisot, Ktena, Ferrante, Lee, Guerrero, Glocker,
  and Rueckert]{parisot2018disease}
Sarah Parisot, Sofia~Ira Ktena, Enzo Ferrante, Matthew Lee, Ricardo Guerrero,
  Ben Glocker, and Daniel Rueckert.
\newblock {Disease prediction using graph convolutional networks: Application
  to Autism Spectrum Disorder and Alzheimer's disease}.
\newblock \emph{Medical image analysis}, 48:\penalty0 117--130, 2018.

\bibitem[Peng et~al.(2018)Peng, Wang, Lu, Bagheri, Summers, and
  Lu]{peng2018negbio}
Yifan Peng, Xiaosong Wang, Le~Lu, Mohammadhadi Bagheri, Ronald~M. Summers, and
  Zhiyong Lu.
\newblock {NegBio: A High-Performance Tool for Negation and Uncertainty
  Detection in Radiology Reports}.
\newblock \emph{AMIA Joint Summits on Translational Science Proceedings},
  2018:\penalty0 188--196, 2018.

\bibitem[Ponomareva et~al.(2023)Ponomareva, Hazimeh, Kurakin, Xu, Denison,
  McMahan, Vassilvitskii, Chien, and Thakurta]{Ponomareva_2023}
Natalia Ponomareva, Hussein Hazimeh, Alex Kurakin, Zheng Xu, Carson Denison,
  H.~Brendan McMahan, Sergei Vassilvitskii, Steve Chien, and Abhradeep~Guha
  Thakurta.
\newblock {How to DP-fy ML: A Practical Guide to Machine Learning with
  Differential Privacy}.
\newblock \emph{Journal of Artificial Intelligence Research}, 77:\penalty0
  1113--–1201, July 2023.
\newblock ISSN 1076-9757.
\newblock \doi{10.1613/jair.1.14649}.
\newblock URL \url{http://dx.doi.org/10.1613/jair.1.14649}.

\bibitem[Post et~al.(1995)Post, Wood, and Pillay]{post1995pulmonary}
FA~Post, R~Wood, and GP~Pillay.
\newblock Pulmonary tuberculosis in hiv infection: radiographic appearance is
  related to cd4+ t-lymphocyte count.
\newblock \emph{Tubercle and lung disease}, 76\penalty0 (6):\penalty0 518--521,
  1995.

\bibitem[{Radiological Society of North America
  (RSNA)}(2018)]{rsna_pneumonia_2018}
{Radiological Society of North America (RSNA)}.
\newblock {RSNA Pneumonia Detection Challenge}.
\newblock \url{https://www.kaggle.com/c/rsna-pneumonia-detection-challenge},
  2018.
\newblock Kaggle competition.

\bibitem[Rajpurkar et~al.(2020)Rajpurkar, O’Connell, Schechter, Asnani, Li,
  Kiani, Ball, Mendelson, Maartens, van Hoving, et~al.]{rajpurkar2020chexaid}
Pranav Rajpurkar, Chloe O’Connell, Amit Schechter, Nishit Asnani, Jason Li,
  Amirhossein Kiani, Robyn~L Ball, Marc Mendelson, Gary Maartens, Dani{\"e}l~J
  van Hoving, et~al.
\newblock {CheXaid: deep learning assistance for physician diagnosis of
  tuberculosis using chest x-rays in patients with HIV}.
\newblock \emph{NPJ digital medicine}, 3\penalty0 (1):\penalty0 115, 2020.

\bibitem[Rodr{\'i}guez et~al.(2026)Rodr{\'i}guez, P{\'e}rez, Echeverry,
  Castillo, et~al.]{rodriguez2026heartbeat}
Santiago Rodr{\'i}guez, Alejandra P{\'e}rez, Lina~Marcela Echeverry, {\'A}ngela
  Castillo, et~al.
\newblock {Heartbeat}: A multimodal dataset of fetal echocardiography and
  clinical metadata for early detection of congenital heart disease.
\newblock \emph{Frontiers in Cardiovascular Medicine}, 13:\penalty0 1726484,
  2026.
\newblock \doi{10.3389/fcvm.2026.1726484}.

\bibitem[Roest et~al.(2024)Roest, Yakar, Sitar, Bosma, Rouw, Fransen, Huisman,
  and Kwee]{roest2024multimodal}
Christian Roest, Derya Yakar, Dorjan Ivan~Rener Sitar, Joeran~S Bosma, Dennis~B
  Rouw, Stefan~Johannes Fransen, Henkjan Huisman, and Thomas~C Kwee.
\newblock {Multimodal AI Combining Clinical and Imaging Inputs Improves
  Prostate Cancer Detection}.
\newblock \emph{Investigative Radiology}, 59\penalty0 (12):\penalty0 854--860,
  2024.

\bibitem[Rotemberg et~al.(2021)Rotemberg, Kurtansky, Betz-Stablein, Caffery,
  et~al.]{rotemberg2021patientcentric}
Veronica Rotemberg, Nicholas~R. Kurtansky, Brigid Betz-Stablein, Liam~J.
  Caffery, et~al.
\newblock A patient-centric dataset of images and metadata for identifying
  melanomas using clinical context.
\newblock \emph{Scientific Data}, 8:\penalty0 34, 2021.
\newblock \doi{10.1038/s41597-021-00815-z}.

\bibitem[Russakovsky et~al.(2015)Russakovsky, Deng, Su, Krause, Satheesh, Ma,
  Huang, Karpathy, Khosla, Bernstein, Berg, and {Li
  Fei-Fei}]{russakovsky2015imagenet}
Olga Russakovsky, Jia Deng, Hao Su, Jonathan Krause, Sanjeev Satheesh, Sean Ma,
  Zhiheng Huang, Andrej Karpathy, Aditya Khosla, Michael Bernstein,
  Alexander~C. Berg, and {Li Fei-Fei}.
\newblock {ImageNet Large Scale Visual Recognition Challenge}.
\newblock \emph{International Journal of Computer Vision}, 115\penalty0
  (3):\penalty0 211--252, 2015.
\newblock \doi{10.1007/s11263-015-0816-y}.

\bibitem[Sagawa et~al.(2022)Sagawa, Koh, Lee, Gao, Xie, Shen, Kumar, Hu,
  Yasunaga, Marklund, Beery, David, Stavness, Guo, Leskovec, Saenko, Hashimoto,
  Levine, Finn, and Liang]{sagawa2022wilds}
Shiori Sagawa, Pang~Wei Koh, Tony Lee, Irena Gao, Sang~Michael Xie, Kendrick
  Shen, Ananya Kumar, Weihua Hu, Michihiro Yasunaga, Henrik Marklund, Sara
  Beery, Etienne David, Ian Stavness, Wei Guo, Jure Leskovec, Kate Saenko,
  Tatsunori Hashimoto, Sergey Levine, Chelsea Finn, and Percy Liang.
\newblock {Extending the WILDS Benchmark for Unsupervised Adaptation}.
\newblock In \emph{The Tenth International Conference on Learning
  Representations}, 2022.

\bibitem[Santurkar et~al.(2021)Santurkar, Tsipras, and
  Madry]{santurkar2021breeds}
Shibani Santurkar, Dimitris Tsipras, and Aleksander Madry.
\newblock {BREEDS: Benchmarks for Subpopulation Shift}.
\newblock In \emph{International Conference on Learning Representations}, 2021.

\bibitem[Sarkar et~al.(2024)Sarkar, Chuang, Mohammed, and
  Jiang]{sarkar2024identification}
Atiquer~Rahman Sarkar, Yao-Shun Chuang, Noman Mohammed, and Xiaoqian Jiang.
\newblock De-identification is not enough: a comparison between de-identified
  and synthetic clinical notes.
\newblock \emph{Scientific reports}, 14\penalty0 (1):\penalty0 29669, 2024.

\bibitem[Schwartz et~al.(2015)Schwartz, Caine, Alpert, Meslin, Carroll, and
  Tierney]{schwartz2015patient}
Peter~H Schwartz, Kelly Caine, Sheri~A Alpert, Eric~M Meslin, Aaron~E Carroll,
  and William~M Tierney.
\newblock Patient preferences in controlling access to their electronic health
  records: a prospective cohort study in primary care.
\newblock \emph{Journal of general internal medicine}, 30\penalty0 (Suppl
  1):\penalty0 25--30, 2015.

\bibitem[Sellergren et~al.(2025)Sellergren, Kazemzadeh, Jaroensri, Kiraly,
  Traverse, Kohlberger, Xu, Jamil, Hughes, Lau, et~al.]{medgemma-hf}
Andrew Sellergren, Sahar Kazemzadeh, Tiam Jaroensri, Atilla Kiraly, Madeleine
  Traverse, Timo Kohlberger, Shawn Xu, Fayaz Jamil, C{\'i}an Hughes, Charles
  Lau, et~al.
\newblock Medgemma technical report, 2025.
\newblock URL \url{https://arxiv.org/abs/2507.05201}.

\bibitem[{Society for Imaging Informatics in Medicine (SIIM)} and {American
  College of Radiology (ACR)}(2019)]{siim_acr_pneumothorax_2019}
{Society for Imaging Informatics in Medicine (SIIM)} and {American College of
  Radiology (ACR)}.
\newblock {SIIM-ACR Pneumothorax Segmentation Challenge}.
\newblock \url{https://www.kaggle.com/c/siim-acr-pneumothorax-segmentation},
  2019.

\bibitem[Soenksen et~al.(2022)Soenksen, Ma, Zeng, Boussioux,
  Villalobos~Carballo, Na, Wiberg, Li, Fuentes, and
  Bertsimas]{soenksen2022integrated}
Luis~R Soenksen, Yu~Ma, Cynthia Zeng, Leonard Boussioux, Kimberly
  Villalobos~Carballo, Liangyuan Na, Holly~M Wiberg, Michael~L Li, Ignacio
  Fuentes, and Dimitris Bertsimas.
\newblock Integrated multimodal artificial intelligence framework for
  healthcare applications.
\newblock \emph{NPJ digital medicine}, 5\penalty0 (1):\penalty0 149, 2022.

\bibitem[Song et~al.(2025)Song, Borjigin-Wang, Madejski, and
  Grossman]{song2025multimodal}
Steven Song, Morgan Borjigin-Wang, Irene Madejski, and Robert~L. Grossman.
\newblock Multimodal survival modeling in the age of foundation models.
\newblock \emph{arXiv preprint arXiv:2505.07683}, 2025.
\newblock URL \url{https://arxiv.org/abs/2505.07683}.

\bibitem[Sridharan et~al.(2024)Sridharan, Hui, Venkataraman, Tirukonda,
  Jeyaratnam, John, Babu, Liew, Francis, Tzan, et~al.]{sridharan2024real}
Srinath Sridharan, Alicia Seah~Xin Hui, Narayan Venkataraman, Prasanna~Sivanath
  Tirukonda, Ram~Pratab Jeyaratnam, Sindhu John, Saraswathy~Suresh Babu, Perry
  Liew, Joe Francis, Tsai~Koh Tzan, et~al.
\newblock {Real-World evaluation of an AI triaging system for chest X-rays: A
  prospective clinical study}.
\newblock \emph{European Journal of Radiology}, 181:\penalty0 111783, 2024.

\bibitem[Staab et~al.(2024)Staab, Vero, Balunovi{\'c}, and
  Vechev]{staab2024beyond}
Robin Staab, Mark Vero, Mislav Balunovi{\'c}, and Martin Vechev.
\newblock {Beyond Memorization: Violating Privacy via Inference with Large
  Language Models}.
\newblock In \emph{The Twelfth International Conference on Learning
  Representations}, 2024.
\newblock URL \url{https://openreview.net/forum?id=kmn0BhQk7p}.

\bibitem[Subramanian et~al.(2025)Subramanian, Jaikumar, Shastry, Kumarasami,
  Sivasailam, D, R, M, and Venkatesh]{subramanian2025autonomous}
Bargava Subramanian, Shajeev Jaikumar, Praveen Shastry, Naveen Kumarasami,
  Kalyan Sivasailam, Anandakumar D, Keerthana R, Mounigasri M, and
  Kishore~Prasath Venkatesh.
\newblock {Autonomous AI for Multi-Pathology Detection in Chest X-Rays: A
  Multi-Site Study in the Indian Healthcare System}, 2025.
\newblock URL \url{https://arxiv.org/abs/2504.00022}.

\bibitem[Sweeney(2000)]{sweeney2000simple}
Latanya Sweeney.
\newblock {Simple Demographics Often Identify People Uniquely}.
\newblock Data Privacy Working Paper~3, Carnegie Mellon University, Pittsburgh,
  PA, 2000.

\bibitem[T{\"{o}}mek{\c{c}}e et~al.(2024)T{\"{o}}mek{\c{c}}e, Vero, Staab, and
  Vechev]{tomekce2024private}
Batuhan T{\"{o}}mek{\c{c}}e, Mark Vero, Robin Staab, and Martin Vechev.
\newblock {Private Attribute Inference from Images with Vision-Language
  Models}.
\newblock In \emph{Advances in Neural Information Processing Systems},
  volume~37, 2024.
\newblock \doi{10.52202/079017-3291}.

\bibitem[Tram\`{e}r et~al.(2024)Tram\`{e}r, Kamath, and
  Carlini]{tramer2024position}
Florian Tram\`{e}r, Gautam Kamath, and Nicholas Carlini.
\newblock {Position: Considerations for Differentially Private Learning with
  Large-Scale Public Pretraining}.
\newblock In \emph{Proceedings of the 41st International Conference on Machine
  Learning}, volume 235 of \emph{Proceedings of Machine Learning Research},
  pages 48453--48467. PMLR, 21--27 Jul 2024.

\bibitem[Tschandl et~al.(2026)Tschandl, Akay, Rosendahl, Rotemberg, Todorovska,
  Weber, Wolber, M{\"u}ller, Kurtansky, Halpern, Weninger, and
  Kittler]{tschandl2026milk10k}
Philipp Tschandl, Bengu~Nisa Akay, Cliff Rosendahl, Veronica Rotemberg, Verche
  Todorovska, Jochen Weber, Anna~Katharina Wolber, Christoph M{\"u}ller,
  Nicholas Kurtansky, Allan Halpern, Wolfgang Weninger, and Harald Kittler.
\newblock {MILK10k}: A hierarchical multimodal imaging-learning toolkit for
  diagnosing pigmented and nonpigmented skin cancer and its simulators.
\newblock \emph{Journal of Investigative Dermatology}, 146\penalty0
  (2):\penalty0 357--364.e7, 2026.
\newblock \doi{10.1016/j.jid.2025.06.1594}.

\bibitem[Vadhan(2017)]{vadhan2017complexity}
Salil Vadhan.
\newblock {The Complexity of Differential Privacy}.
\newblock In \emph{Tutorials on the foundations of cryptography: Dedicated to
  Oded Goldreich}, pages 347--450. Springer, 2017.

\bibitem[Varoquaux and Craddock(2013)]{varoquaux2013learning}
Ga{\"e}l Varoquaux and R~Cameron Craddock.
\newblock Learning and comparing functional connectomes across subjects.
\newblock \emph{NeuroImage}, 80:\penalty0 405--415, 2013.

\bibitem[{WHO}(2014)]{WHO2014_TB_TPP}
{WHO}.
\newblock High-priority target product profiles for new tuberculosis
  diagnostics: report of a consensus meeting.
\newblock Technical Report WHO/HTM/TB/2014.18, World Health Organization,
  Geneva, Switzerland, 2014.
\newblock URL \url{https://www.who.int/publications/i/item/WHO-HTM-TB-2014.18}.

\bibitem[{WHO}(2025)]{WHO2025TB}
{WHO}.
\newblock {Global Tuberculosis Report 2025}.
\newblock Technical report, World Health Organization, 2025.
\newblock URL \url{https://www.who.int/publications/i/item/9789240116924}.

\bibitem[Wu et~al.(2025)Wu, Restrepo, Nakayama, Ribeiro,
  et~al.]{wu2025portable}
Chenwei Wu, David Restrepo, Luis~Filipe Nakayama, Lucas~Zago Ribeiro, et~al.
\newblock A portable retina fundus photos dataset for clinical, demographic,
  and diabetic retinopathy prediction.
\newblock \emph{Scientific Data}, 12:\penalty0 323, 2025.
\newblock \doi{10.1038/s41597-025-04627-3}.

\bibitem[Yang et~al.(2023)Yang, Shi, Wei, Liu, Zhao, Ke, Pfister, and
  Ni]{yang2023medmnistv2}
Jiancheng Yang, Rui Shi, Donglai Wei, Zequan Liu, Lin Zhao, Bilian Ke,
  Hanspeter Pfister, and Bingbing Ni.
\newblock {MedMNIST v2 - A Large-Scale Lightweight Benchmark for 2D and 3D
  Biomedical Image Classification}.
\newblock \emph{Scientific Data}, 10\penalty0 (1):\penalty0 41, 2023.
\newblock \doi{10.1038/s41597-022-01721-8}.

\bibitem[Yao et~al.(2022)Yao, Choi, Cao, Lee, Koh, and Finn]{yao2022wild}
Huaxiu Yao, Caroline Choi, Bochuan Cao, Yoonho Lee, Pang~Wei Koh, and Chelsea
  Finn.
\newblock {Wild-Time: A Benchmark of in-the-Wild Distribution Shift over Time}.
\newblock In \emph{Advances in Neural Information Processing Systems}, 2022.

\bibitem[Yap et~al.(2018)Yap, Yolland, and Tschandl]{yap2018multimodal}
Jordan Yap, William Yolland, and Philipp Tschandl.
\newblock Multimodal skin lesion classification using deep learning.
\newblock \emph{Experimental dermatology}, 27\penalty0 (11):\penalty0
  1261--1267, 2018.

\bibitem[Yeom et~al.(2018)Yeom, Giacomelli, Fredrikson, and
  Jha]{yeom2018privacy}
Samuel Yeom, Irene Giacomelli, Matt Fredrikson, and Somesh Jha.
\newblock {Privacy Risk in Machine Learning: Analyzing the Connection to
  Overfitting}.
\newblock In \emph{2018 IEEE 31st computer security foundations symposium
  (CSF)}, pages 268--282. IEEE, 2018.

\bibitem[Zhang et~al.(2023)Zhang, Li, Chen, Yan, and
  Petzold]{zhang2023improving}
Xinlu Zhang, Shiyang Li, Zhiyu Chen, Xifeng Yan, and Linda~Ruth Petzold.
\newblock {Improving Medical Predictions by Irregular Multimodal Electronic
  Health Records Modeling}.
\newblock In \emph{Proceedings of the 40th International Conference on Machine
  Learning}, volume 202 of \emph{Proceedings of Machine Learning Research},
  pages 41300--41313. PMLR, 2023.

\bibitem[Zong et~al.(2023)Zong, Yang, and Hospedales]{zong2023medfair}
Yongshuo Zong, Yongxin Yang, and Timothy Hospedales.
\newblock {MEDFAIR: Benchmarking Fairness for Medical Imaging}.
\newblock In \emph{International Conference on Learning Representations}, 2023.
\newblock URL \url{https://openreview.net/forum?id=6ve2CkeQe5S}.

\end{thebibliography}
\end{document}